\pdfoutput=1
\documentclass{article}
\usepackage{microtype}
\usepackage{graphicx}
\usepackage{booktabs}
\usepackage{array}
\PassOptionsToPackage{hyphens}{url}
\usepackage{hyperref}

\usepackage[preprint]{icml2027}
\usepackage{algorithm}
\usepackage{algorithmic}
\usepackage{amsmath}
\usepackage{amssymb}
\usepackage{mathtools}
\usepackage{amsthm}
\usepackage{multirow}
\usepackage{makecell}
\usepackage[table]{xcolor}
\definecolor{verm}{HTML}{D55E00}
\definecolor{teal}{HTML}{00805D}
\definecolor{warm}{HTML}{FBEAE0}
\definecolor{mint}{HTML}{E3F3EE}
\usepackage{placeins}
\usepackage{enumitem}
\usepackage{longtable}
\usepackage[capitalize,noabbrev]{cleveref}

\theoremstyle{plain}

\newtheorem{proposition}{Proposition}
\newtheorem{corollary}{Corollary}
\newtheorem{lemma}{Lemma}
\theoremstyle{remark}

\newsavebox{\fitboxbox}
\newcommand{\fitbox}[1]{\sbox{\fitboxbox}{#1}\ifdim\wd\fitboxbox>\linewidth\resizebox{\linewidth}{!}{\usebox{\fitboxbox}}\else\usebox{\fitboxbox}\fi}
\newcommand{\lead}[1]{\textbf{#1}\hspace{0.45em}\ignorespaces}
\newcommand{\neff}{n_{\mathrm{eff}}}
\newcommand{\E}{\mathbb{E}}
\newcommand{\Cov}{\operatorname{Cov}}
\newcommand{\corr}{\operatorname{corr}}
\newcommand{\Var}{\operatorname{Var}}
\newcommand{\swTest}{2{,}993}

\newcommand{\mmOvN}{13}
\newcommand{\mmOvRow}{33.5 [26.6, 41.2]}
\newcommand{\mmCalRow}{41.5 [32.7, 49.7]}

\newcommand{\tOwn}{0.43}
\newcommand{\tOther}{0.25}
\newcommand{\tPlac}{0.25}
\newcommand{\tGap}{$+0.17$}

\newcommand{\pMaj}{72.5}
\newcommand{\pBest}{74.9}
\newcommand{\mWrongN}{85}
\newcommand{\mFitR}{0.96}
\newcommand{\mPairs}{4{,}095}
\newcommand{\cShare}{58.5}
\newcommand{\cLabels}{25}
\newcommand{\cItems}{2{,}312}
\newcommand{\cFlawed}{148}
\newcommand{\cNeffOrig}{1.5}
\newcommand{\cNeffClean}{2.9}
\newcommand{\cWrongN}{10}
\newcommand{\cIllN}{138}

\newcommand{\aSide}{56}
\newcommand{\aSideOf}{92}
\newcommand{\aInfl}{3.7}
\newcommand{\aUp}{five}
\newcommand{\aUpOf}{84}
\newcommand{\aNoneOf}{150}
\newcommand{\aP}{0.006}

\newcommand{\cArith}{84}
\newcommand{\cLogic}{39}

\newcommand{\cNeffElevenOrig}{2.2}
\newcommand{\cNeffElevenClean}{2.9}
\newcommand{\cKopt}{27.9}

\newcommand{\VunanAll}{69}
\newcommand{\VunanRedux}{34}
\newcommand{\VunanReduxHit}{33}
\newcommand{\VunanLeft}{35}
\newcommand{\VsrcWrong}{29}
\newcommand{\VsrcModels}{28}

\newcommand{\VsrcOpen}{six}
\newcommand{\VsrcOpenN}{6}
\newcommand{\VsrcQuoted}{27}
\newcommand{\VsrcProof}{one}
\newcommand{\VsrcLogic}{one}
\newcommand{\VsrcFlawed}{one}
\newcommand{\VcrowdOv}{13}
\newcommand{\VcrowdUp}{two}

\newcommand{\VcrowdUnd}{20}
\newcommand{\VcrowdOvSrc}{12}
\newcommand{\VcrowdUndSrc}{15}
\newcommand{\VunanSettled}{63}
\newcommand{\VunanWrong}{63}
\newcommand{\VunanLoPct}{91}
\newcommand{\VunanModelsRight}{61}
\newcommand{\VknownWrong}{114}

\newcommand{\VkeyFront}{53}
\newcommand{\VkeyFrontCi}{[47, 59]}

\newcommand{\VkeyFrontRedux}{37}
\newcommand{\VkeyFrontReduxCi}{[30, 43]}

\newcommand{\VkeyHelmLowRedux}{5}

\newcommand{\Vsame}{88}
\newcommand{\VkeyFrontUpper}{57}
\newcommand{\VkeyFrontCrowd}{44}
\newcommand{\VrN}{1{,}629}
\newcommand{\VrMissed}{1{,}229}
\newcommand{\VrSample}{400}

\newcommand{\VrJointLo}{185}
\newcommand{\VrJointHi}{180}
\newcommand{\VrKeyLo}{52.9}
\newcommand{\VrKeyHi}{54.9}

\newcommand{\VrReduxLo}{36.6}
\newcommand{\VrReduxHi}{38.3}

\newcommand{\VrUnanLo}{70}
\newcommand{\VrUnanHi}{85}
\newcommand{\VrUnanHiKnown}{75}

\newcommand{\VphiOrig}{0.57}
\newcommand{\VphiRedux}{0.50}
\newcommand{\VphiSrc}{0.44}
\newcommand{\VphiSrcCi}{[0.41, 0.47]}
\newcommand{\VphiOrigCi}{[0.55, 0.60]}
\newcommand{\VcovSrc}{42}
\newcommand{\VcovSrcCi}{[35, 50]}
\newcommand{\VcovRedux}{26}

\newcommand{\VcovReduxHelm}{7}
\newcommand{\VcovReduxHelmCi}{[4, 9]}
\newcommand{\VforcedSrc}{0.27}
\newcommand{\VforcedSrcCi}{[0.22, 0.32]}
\newcommand{\VforcedRedux}{0.17}
\newcommand{\VforcedReduxCi}{[0.13, 0.22]}

\newcommand{\VforcedShare}{47}
\newcommand{\VforcedShareCi}{[40, 54]}
\newcommand{\VforcedShareRedux}{31}
\newcommand{\VerrFlawed}{86}
\newcommand{\VerrSound}{4.4}
\newcommand{\VetaSrc}{2.1}

\newcommand{\VphiOrigHelmTop}{0.53}

\newcommand{\VallMissN}{24}
\newcommand{\VallMissShare}{23}
\newcommand{\VallMissShareCi}{[16, 31]}

\newcommand{\VaccOrigLo}{86.3}
\newcommand{\VaccOrigHi}{96.9}
\newcommand{\VaccSrcLo}{87.6}
\newcommand{\VaccSrcHi}{98.0}
\newcommand{\VnStud}{144}
\newcommand{\VnStudL}{13}
\newcommand{\VnStudT}{94}
\newcommand{\VnStudO}{25}
\newcommand{\VnStudS}{12}
\newcommand{\VownT}{0.43}
\newcommand{\VownTCi}{[0.41, 0.44]}
\newcommand{\VotherT}{0.25}

\newcommand{\VplacT}{0.26}
\newcommand{\VplacTCi}{[0.25, 0.28]}
\newcommand{\VgapT}{$+0.16$}

\newcommand{\VgapTJ}{[0.14, 0.19]}
\newcommand{\VgapOtherT}{$+0.18$}
\newcommand{\VgapOtherTCi}{[0.17, 0.19]}

\newcommand{\VownTApi}{0.29}
\newcommand{\VotherTApi}{0.23}

\newcommand{\VgapTApi}{$+0.17$}
\newcommand{\VownTOpen}{0.56}
\newcommand{\VotherTOpen}{0.26}

\newcommand{\VgapTOpen}{$+0.16$}
\newcommand{\VapiAllT}{$+0.055$}
\newcommand{\VapiAllTCi}{[0.038, 0.072]}
\newcommand{\VapiConsT}{$+0.106$}
\newcommand{\VapiConsTCi}{[0.087, 0.124]}
\newcommand{\VslopeT}{0.94}
\newcommand{\VicptT}{0.15}
\newcommand{\VpairRT}{0.97}
\newcommand{\VaboveT}{65}

\newcommand{\VagOwnTD}{74.0}

\newcommand{\VagPlacTD}{66.5}

\newcommand{\VfirstT}{ten}

\newcommand{\VgainT}{$+10.8$}

\newcommand{\VgainTJ}{[6.8, 14.8]}
\newcommand{\VgainTPlain}{10.8}

\newcommand{\VgainApiT}{5.2}
\newcommand{\VgainOpenT}{16.4}
\newcommand{\VgainPartT}{9.0}
\newcommand{\VgainKindT}{7.7}
\newcommand{\VgainOtherKindT}{0.7}
\newcommand{\VaccHT}{66.7}
\newcommand{\VaccLoT}{59.5}

\newcommand{\VneffST}{2.0}

\newcommand{\VfollowConsT}{73}
\newcommand{\VfollowIncT}{50}
\newcommand{\VtiltLoT}{67}
\newcommand{\VtiltHiT}{78}
\newcommand{\VruleLoT}{86}
\newcommand{\VruleHiT}{91}
\newcommand{\VplAgT}{58}
\newcommand{\VplStAgT}{76}

\newcommand{\VgapO}{$+0.20$}

\newcommand{\VgapOJ}{[0.17, 0.23]}

\newcommand{\VapiAllO}{$+0.056$}

\newcommand{\VapiConsO}{$+0.112$}

\newcommand{\VslopeO}{0.90}
\newcommand{\VicptO}{0.13}
\newcommand{\VpairRO}{0.97}
\newcommand{\VaboveO}{64}

\newcommand{\VaccHO}{68.7}
\newcommand{\VaccLoO}{60.4}

\newcommand{\VneffSO}{2.1}

\newcommand{\VownS}{0.37}

\newcommand{\VgapOtherS}{$+0.16$}

\newcommand{\VpairTeach}{0.33}
\newcommand{\VneffJ}{2.6}
\newcommand{\VneffJCi}{[2.5, 2.7]}
\newcommand{\VaccRule}{61.6}
\newcommand{\VapiB}{$+0.060$}
\newcommand{\VapiBCi}{[0.043, 0.076]}
\newcommand{\VapiConsB}{$+0.105$}
\newcommand{\VapiConsBCi}{[0.087, 0.123]}
\newcommand{\VflipLo}{8}
\newcommand{\VflipHi}{36}

\newcommand{\VownL}{0.54}
\newcommand{\VownLCi}{[0.53, 0.56]}
\newcommand{\VotherL}{0.31}

\newcommand{\VplacL}{0.28}

\newcommand{\VgapL}{$+0.26$}
\newcommand{\VgapLCi}{[0.24, 0.28]}
\newcommand{\VgapLJ}{[0.18, 0.35]}

\newcommand{\VownLApi}{0.47}
\newcommand{\VotherLApi}{0.28}

\newcommand{\VapiAllL}{$+0.187$}
\newcommand{\VapiAllLCi}{[0.163, 0.210]}
\newcommand{\VapiConsL}{$+0.255$}

\newcommand{\VslopeL}{1.05}
\newcommand{\VicptL}{0.07}
\newcommand{\VpairRL}{0.99}
\newcommand{\VaboveL}{15}
\newcommand{\VpairNL}{15}

\newcommand{\VsizeGain}{$+0.13$}
\newcommand{\VsizeGainCi}{[0.11, 0.14]}

\newcommand{\VaccHL}{73.9}
\newcommand{\VaccLoL}{64.2}
\newcommand{\VaccHiL}{70.3}

\newcommand{\VrbLJudgeLo}{33}
\newcommand{\VrbLJudgeHi}{65}
\newcommand{\VrbLPlaceboLo}{17}
\newcommand{\VrbLPlaceboHi}{42}

\newcommand{\VttLabelAcrossL}{$+0.19$}
\newcommand{\VttLabelAcrossLCi}{[0.12, 0.28]}
\newcommand{\VttBaseOtherL}{$+0.15$}
\newcommand{\VttBaseOtherLCi}{[0.09, 0.20]}
\newcommand{\VgpuFirst}{36.2}

\newcommand{\VgpuAhundred}{6.7}
\newcommand{\VgpuLfour}{260.0}

\newcommand{\VtrShareS}{52}

\newcommand{\VtrShareT}{56}

\newcommand{\VtrShareO}{57}

\newcommand{\VtrShareL}{67}

\newcommand{\VtrHshareT}{47}

\newcommand{\VtrHshareO}{48}

\newcommand{\VtrHshareL}{55}

\newcommand{\VtrDmh}{$+3.1$}
\newcommand{\VtrDmhCi}{[1.3, 4.7]}

\newcommand{\VtrNmh}{five}

\newcommand{\VtrTerr}{31}

\newcommand{\VtrDgain}{$+2.2$}
\newcommand{\VtrDgainCi}{[1.2, 3.4]}

\newcommand{\VtrZshareLo}{44}
\newcommand{\VtrZshareHi}{48}
\newcommand{\VttBoth}{0.76}
\newcommand{\VttBaseT}{0.46}

\newcommand{\VttLabTO}{0.55}
\newcommand{\VttNoneTO}{0.34}
\newcommand{\VttLabTS}{0.57}
\newcommand{\VttNoneTS}{0.35}

\newcommand{\VttLabelAcross}{$+0.21$}
\newcommand{\VttLabelAcrossCi}{[0.15, 0.28]}

\newcommand{\VttBaseOther}{$+0.12$}
\newcommand{\VttBaseOtherCi}{[0.10, 0.15]}

\newcommand{\VttInter}{$+0.09$}

\newcommand{\VvcUnits}{78}
\newcommand{\VvcStud}{66}
\newcommand{\VvcN}{3{,}003}
\newcommand{\VvcPar}{86}
\newcommand{\VvcJJ}{0.018}
\newcommand{\VvcSJ}{0.025}
\newcommand{\VvcSS}{0.030}

\newcommand{\VvcMin}{$-$0.01}
\newcommand{\VvcMax}{0.87}
\newcommand{\VvcCellLo}{0.06}
\newcommand{\VvcCellHi}{0.09}

\newcommand{\VvcSdSJ}{0.15}

\newcommand{\VvcSdSS}{0.17}

\newcommand{\VrbTJudgeLo}{23}
\newcommand{\VrbTJudgeHi}{42}
\newcommand{\VrbTPlaceboLo}{18}
\newcommand{\VrbTPlaceboHi}{24}
\newcommand{\VrbOPlaceboLo}{20}
\newcommand{\VrbOPlaceboHi}{23}
\newcommand{\VrbOJudgeLo}{25}
\newcommand{\VrbOJudgeHi}{48}
\newcommand{\VplacSdMean}{0.02}
\newcommand{\VplacSdMax}{0.03}
\newcommand{\VcovSrcD}{42.4}
\newcommand{\VcovSrcDCi}{[34.9, 49.7]}

\newcommand{\VsrcModelsPct}{80}
\newcommand{\VetaRedux}{1.57}

\newcommand{\VphiReduxHelmTop}{0.51}
\newcommand{\VerrFlawedRedux}{81}
\newcommand{\VerrSoundRedux}{4.9}
\newcommand{\VforcedReduxHelmTop}{0.05}

\newcommand{\VkeyRHelmLow}{4.6}
\newcommand{\VkeyRHelmLowCi}{[3.6, 5.6]}

\newcommand{\VkeyRFront}{36.9}
\newcommand{\VkeyRFrontCi}{[30.2, 43.4]}

\newcommand{\VphiOFront}{0.57}

\newcommand{\VphiRFront}{0.50}

\newcommand{\VzMFaccL}{63.7}
\newcommand{\VzMFplacL}{0.06}
\newcommand{\VunanRTwo}{14}
\newcommand{\VunanREight}{37}
\newcommand{\VunanRTwelve}{49}

\newcommand{\VcntRHelmLow}{60}
\newcommand{\VcntRHelmLowCi}{[46, 74]}
\newcommand{\VcntOHelmLow}{1{,}281}

\newcommand{\VcntRFront}{66}
\newcommand{\VcntRFrontCi}{[51, 82]}
\newcommand{\VcntOFront}{117}
\newcommand{\VcntRd}{$+6$}
\newcommand{\VcntRdCi}{[$-$2, 13]}

\newcommand{\VunanRTwelveCi}{[38, 61]}
\newcommand{\VmhNT}{0.20}
\newcommand{\VmhNTCi}{[0.18, 0.22]}

\newcommand{\VmhNO}{0.20}
\newcommand{\VmhNOCi}{[0.17, 0.23]}

\newcommand{\VmhNL}{0.22}
\newcommand{\VmhNLCi}{[0.19, 0.24]}

\newcommand{\VcovUnan}{37}
\newcommand{\VcovUnanCi}{[31, 44]}

\newcommand{\VnWrongAll}{114}

\newcommand{\VpctUnan}{1.3}
\newcommand{\VnAgTwo}{524}

\newcommand{\VredAgTwoN}{74}

\newcommand{\VnAgEight}{171}
\newcommand{\VcovAgEight}{74}
\newcommand{\VcovAgEightCi}{[70, 78]}

\newcommand{\VpctAgEight}{3}

\newcommand{\VkinOwnT}{0.43}
\newcommand{\VkinZOwnT}{0.26}
\newcommand{\VkinPartT}{0.39}

\newcommand{\VkinKindT}{0.36}

\newcommand{\VkinOtherT}{0.17}

\newcommand{\VdOwnPartT}{$+0.04$}
\newcommand{\VdOwnPartTCi}{[0.01, 0.07]}

\newcommand{\VdOwnPartL}{$+0.07$}
\newcommand{\VdOwnPartLCi}{[0.01, 0.14]}

\newcommand{\VremHelmLowD}{2.2}

\newcommand{\VremHelmMidD}{4.1}

\newcommand{\VremHelmTopD}{6.9}

\newcommand{\VsameFullHelmTop}{67}
\newcommand{\VsameFullHelmTopCi}{[63, 71]}

\newcommand{\VremFrontCi}{[19, 34]}
\newcommand{\VremFrontD}{26.4}
\newcommand{\VremFrontDCi}{[18.8, 34.2]}

\newcommand{\VsameFullFront}{84}
\newcommand{\VsameFullFrontCi}{[78, 90]}

\newcommand{\VremdD}{$+19.5$}
\newcommand{\VremdDCi}{[13.8, 26.4]}

\newcommand{\VsameReduxFront}{88}

\newcommand{\VgainSixT}{10.5}
\newcommand{\VgainSixL}{12.7}

\newcommand{\VAerrFlawedReduxHelm}{80}
\newcommand{\VAerrSoundReduxHelm}{16}
\newcommand{\VAphiReduxHelmLow}{0.37}
\newcommand{\VAphiReduxHelmTop}{0.51}
\newcommand{\VAunanReduxRecall}{40}
\newcommand{\VAunanKnownAll}{91}
\newcommand{\VApanPrecOne}{0.43}
\newcommand{\VApanRecOne}{0.61}
\newcommand{\VApanNOne}{3}
\newcommand{\VApanPrecTwo}{0.45}
\newcommand{\VApanRecTwo}{0.59}
\newcommand{\VApanNTwo}{204}
\newcommand{\VApanPrecThree}{0.46}
\newcommand{\VApanRecThree}{0.58}
\newcommand{\VApanNThree}{288}
\newcommand{\VApanDiff}{$+$0.03}
\newcommand{\VApanDiffCi}{[0.01, 0.05]}
\newcommand{\VApanLabA}{0.51}
\newcommand{\VApanLabG}{0.43}
\newcommand{\VApanLabO}{0.36}
\newcommand{\VApanR}{$-$0.18}
\newcommand{\VApanRCi}{[$-$0.44, 0.13]}
\newcommand{\VApanCoef}{8}
\newcommand{\VApanCoefCi}{[4, 11]}

\newcommand{\VgrFirstT}{eleven}

\newcommand{\VgrFirstTCi}{[9, 13]}

\newcommand{\VgrChampT}{eleven}

\newcommand{\VgrChampTCi}{[9, 13]}

\newcommand{\VgrFirstTCap}{Eleven}
\newcommand{\VgrRhoApiT}{0.87}
\newcommand{\VgrRhoOpenT}{0.88}
\newcommand{\VgrRhoCrossT}{$-$0.78}
\newcommand{\VgrRhoCrossTCi}{[$-$0.80, $-$0.71]}
\newcommand{\VgrRhoHApiT}{0.36}
\newcommand{\VgrRhoHOpenT}{0.00}
\newcommand{\VgrFirstO}{ten}

\newcommand{\VgrFirstOCi}{[8, 12]}

\newcommand{\VgrChampO}{eleven}

\newcommand{\VgrRhoApiO}{0.89}
\newcommand{\VgrRhoOpenO}{0.89}
\newcommand{\VgrRhoCrossO}{$-$0.76}

\newcommand{\VgrFirstL}{seven}

\newcommand{\VgrSourcesL}{seven}

\newcommand{\VgrRhoApiL}{0.83}
\newcommand{\VgrRhoOpenL}{0.90}
\newcommand{\VgrRhoCrossL}{$-$0.76}

\newcommand{\VmcOwnT}{0.43}
\newcommand{\VmcMatchT}{0.37}
\newcommand{\VmcGapT}{$+$0.05}
\newcommand{\VmcGapTCi}{[0.03, 0.08]}
\newcommand{\VmcPosT}{eleven}

\newcommand{\VmcAgGapT}{$+$2.2}
\newcommand{\VmcAgGapTCi}{[1.2, 3.2]}

\newcommand{\VmcGapO}{$+$0.05}
\newcommand{\VmcGapOCi}{[0.03, 0.08]}
\newcommand{\VmcPosO}{eleven}

\newcommand{\VmcGapL}{$+$0.06}
\newcommand{\VmcGapLCi}{[0.01, 0.10]}
\newcommand{\VmcPosL}{six}

\newcommand{\VmcPosAll}{28}
\newcommand{\VmcNAll}{30}
\newcommand{\VmcDistMax}{11}
\newcommand{\VbestName}{Claude Fable 5.2}
\newcommand{\VbestAcc}{96.9}
\newcommand{\VbestMiss}{169}
\newcommand{\VbestMissKnown}{91}
\newcommand{\VbestMissRedux}{62}
\newcommand{\VbestShareKnown}{54}
\newcommand{\VbestShareKnownCi}{[46, 61]}

\newcommand{\Vceiling}{97.9}
\newcommand{\VworstName}{GPT-6 Luna}
\newcommand{\VworstShareKnown}{14}
\newcommand{\VkeyPartHelmLow}{0.01}

\newcommand{\VkeyPartHelmTop}{0.04}

\newcommand{\VkeyPartFront}{0.16}
\newcommand{\VkeyPartFrontCi}{[0.11, 0.21]}
\newcommand{\VbetweenFront}{0.17}

\newcommand{\VladSeed}{0.81}

\newcommand{\VladHp}{0.64}

\newcommand{\VladBaseSame}{0.64}

\newcommand{\VladBase}{0.49}

\newcommand{\VladDev}{0.30}

\newcommand{\VpoolEq}{2.6}
\newcommand{\VpoolEqCi}{[2.4, 2.9]}
\newcommand{\VpoolDev}{3.7}
\newcommand{\VpoolDevCi}{[3.5, 3.9]}
\newcommand{\VpoolRoot}{7.8}
\newcommand{\VpoolRootCi}{[6.4, 9.4]}
\newcommand{\VpoolAllen}{2.2}
\newcommand{\VpoolOther}{3.6}
\newcommand{\VpriceMae}{1.2}
\newcommand{\VpriceShared}{1.4}
\newcommand{\VpriceIndep}{9.3}
\newcommand{\VpriceN}{3{,}000}
\newcommand{\VpriceWins}{10}
\newcommand{\VpriceBranchMae}{1.4}
\newcommand{\VpriceBranchShared}{2.2}
\newcommand{\VpriceBranchIndep}{7.4}
\newcommand{\VpriceBranchN}{1{,}000}
\newcommand{\VpriceBranchWins}{9}
\newcommand{\VgenSeries}{0.16}
\newcommand{\VgenSeriesCi}{[0.11, 0.22]}
\newcommand{\VgenLab}{0.04}
\newcommand{\VgenOther}{0.05}
\newcommand{\VgenGap}{$+0.11$}
\newcommand{\VgenGapCi}{[0.06, 0.17]}
\newcommand{\VgenEqCap}{0.10}
\newcommand{\VplatShareCi}{[46.9, 67.9]}
\newcommand{\VplatLabelsCi}{[7, 39]}

\newcommand{\VampTeachT}{70.7}
\newcommand{\VampStudT}{74.7}

\newcommand{\VampPairsT}{66}

\newcommand{\VampPairsL}{15}

\newcommand{\VparGapO}{$+0.04$}
\newcommand{\VparGapOCi}{[$-$0.05, 0.13]}
\newcommand{\VparGapR}{$-0.01$}
\newcommand{\VparGapRCi}{[$-$0.11, 0.08]}
\newcommand{\VparKey}{$+0.06$}
\newcommand{\VparKeyCi}{[0.04, 0.08]}
\newcommand{\VparNTop}{27}
\newcommand{\VrecRhoT}{0.62}
\newcommand{\VrecOneT}{0.18}
\newcommand{\VrecBestT}{0.57}
\newcommand{\VrecAllT}{0.05}
\newcommand{\VrecSerT}{0.26}
\newcommand{\VrecRhoJT}{0.51}
\newcommand{\VrecOneJT}{0.19}
\newcommand{\VrecHalfT}{0.48}

\newcommand{\VrecCeilT}{0.77}
\newcommand{\VrecHrankOneT}{6.6}
\newcommand{\VrecHrankT}{1}
\newcommand{\VrecHfirstT}{82}
\newcommand{\VrecGapApiT}{4.0}
\newcommand{\VrecGapApiTCi}{[3.1, 4.9]}
\newcommand{\VrecGapOpenT}{4.8}
\newcommand{\VrecGapOpenTCi}{[4.0, 5.8]}
\newcommand{\VrecRhoO}{0.65}
\newcommand{\VrecOneO}{0.20}
\newcommand{\VrecBestO}{0.45}
\newcommand{\VrecAllO}{0.26}
\newcommand{\VrecSerO}{0.38}
\newcommand{\VrecRhoJO}{0.56}
\newcommand{\VrecOneJO}{0.22}
\newcommand{\VrecHalfO}{0.49}

\newcommand{\VrecCeilO}{0.69}
\newcommand{\VrecHrankOneO}{6.8}
\newcommand{\VrecHrankO}{1}
\newcommand{\VrecHfirstO}{79}
\newcommand{\VrecGapApiO}{3.1}
\newcommand{\VrecGapApiOCi}{[1.9, 4.3]}
\newcommand{\VrecGapOpenO}{5.7}
\newcommand{\VrecGapOpenOCi}{[4.7, 6.8]}
\newcommand{\VrecRhoL}{0.79}
\newcommand{\VrecOneL}{0.20}
\newcommand{\VrecBestL}{0.64}
\newcommand{\VrecAllL}{$-$0.04}
\newcommand{\VrecSerL}{0.39}
\newcommand{\VrecRhoJL}{0.66}
\newcommand{\VrecOneJL}{0.21}
\newcommand{\VrecHalfL}{0.83}

\newcommand{\VrecCeilL}{0.94}
\newcommand{\VrecHrankOneL}{3.7}
\newcommand{\VrecHrankL}{1}
\newcommand{\VrecHfirstL}{100}
\newcommand{\VrecGapApiL}{7.0}
\newcommand{\VrecGapApiLCi}{[5.6, 8.3]}
\newcommand{\VrecGapOpenL}{3.3}
\newcommand{\VrecGapOpenLCi}{[2.2, 4.5]}
\newcommand{\VrecRhoS}{0.38}
\newcommand{\VrecOneS}{0.20}
\newcommand{\VrecAllS}{0.35}
\newcommand{\VrecCeilS}{0.41}
\newcommand{\VrecSerS}{0.19}
\newcommand{\VrecBestS}{0.56}
\newcommand{\VrecHalfS}{0.19}

\newcommand{\VrecMean}{0.69}
\newcommand{\VrecOneMean}{0.19}
\newcommand{\VrecGain}{$+0.49$}
\newcommand{\VrecGainCi}{[0.19, 0.57]}

\newcommand{\VinhSlopeT}{0.97}
\newcommand{\VinhRT}{0.97}
\newcommand{\VinhSlopeO}{0.91}
\newcommand{\VinhRO}{0.95}
\newcommand{\VinhSlopeL}{1.06}
\newcommand{\VinhRL}{0.99}
\newcommand{\VinhSlopeS}{0.99}
\newcommand{\VinhRS}{0.96}
\newcommand{\VinhPhiSlopeT}{0.94}
\newcommand{\VinhPhiRT}{0.97}
\newcommand{\VinhPhiSlopeO}{0.90}
\newcommand{\VinhPhiRO}{0.97}
\newcommand{\VinhPhiSlopeL}{1.05}
\newcommand{\VinhPhiRL}{0.99}
\newcommand{\VinhPhiSlopeS}{0.93}
\newcommand{\VinhPhiRS}{0.97}
\newcommand{\VinhSlopeTCi}{[0.91, 1.02]}

\newcommand{\VjuryMix}{1.2}
\newcommand{\VjuryMixCi}{[1.0, 1.4]}
\newcommand{\VjuryPairs}{14{,}954}
\newcommand{\VjuryCorr}{1.9}
\newcommand{\VnnCivPar}{93}
\newcommand{\VnnCivSig}{88}
\newcommand{\VnnCivSigN}{17}
\newcommand{\VnnCivP}{0.0001}
\newcommand{\VnnCivSigP}{0.0001}
\newcommand{\VnnWikP}{0.002}
\newcommand{\VnnWikSigP}{0.003}
\newcommand{\VnnWikPar}{93}
\newcommand{\VnnWikSig}{80}
\newcommand{\VnnWikSigN}{10}
\newcommand{\VfitR}{0.96}
\newcommand{\VfitOos}{0.73}
\newcommand{\VfitOosCi}{[0.64, 0.80]}
\newcommand{\VfitPairs}{4{,}095}

\newcommand{\VrecOneCi}{[0.15, 0.22]}

\newcommand{\VrecAllMean}{0.09}
\newcommand{\VrecAllCi}{[0.00, 0.44]}

\newcommand{\VrecBestCi}{[0.45, 0.67]}
\newcommand{\VrecMinusBest}{$+$0.13}
\newcommand{\VrecMinusBestCi}{[$-$0.22, 0.17]}
\newcommand{\VrecAboveBestShare}{81}
\newcommand{\VwithinFront}{$-$0.005}

\newcommand{\VmcMatchTCi}{[0.36, 0.39]}

\newcommand{\VrfLooMin}{0.56}

\newcommand{\VrfPanelO}{0.54}

\newcommand{\VrfPanelL}{0.70}

\newcommand{\VrfS}{0.38}
\newcommand{\VrfSAll}{0.35}
\newcommand{\VrfSOne}{0.20}
\newcommand{\VadSwap}{0.69}
\newcommand{\VadSwapCi}{[0.40, 0.78]}

\newcommand{\VadSwapBest}{0.56}
\newcommand{\VadSwapPolar}{$-$0.78}
\newcommand{\VadSwapW}{0.89}
\newcommand{\VadSwapGainOne}{$+$0.50}
\newcommand{\VadSwapGainOneCi}{[0.23, 0.58]}
\newcommand{\VadSwapGainAll}{$+$0.60}
\newcommand{\VadSwapGainAllCi}{[$-$0.01, 0.73]}
\newcommand{\VadWild}{0.91}

\newcommand{\VadWildOne}{0.82}
\newcommand{\VadWildAll}{0.90}

\newcommand{\VadWildBest}{0.92}
\newcommand{\VadWildPolar}{0.69}

\newcommand{\VadAh}{0.88}

\newcommand{\VadAhOne}{0.81}
\newcommand{\VadAhAll}{0.88}

\newcommand{\VadAhBest}{0.91}
\newcommand{\VadAhPolar}{0.91}
\newcommand{\VadAhW}{0.05}
\newcommand{\VadAhGainOne}{$+$0.07}
\newcommand{\VadAhGainOneCi}{[0.04, 0.10]}

\newcommand{\VadAhN}{21}

\newcommand{\VcrSame}{2.5}
\newcommand{\VcrSameCi}{[1.7, 3.1]}
\newcommand{\VcrOther}{0.4}
\newcommand{\VcrDiff}{$+$2.9}
\newcommand{\VcrDiffCi}{[2.0, 3.5]}
\newcommand{\VcrLlama}{8.3}
\newcommand{\VcrLlamaCi}{[4.3, 9.0]}
\newcommand{\VcrGemini}{3.3}
\newcommand{\VcrGeminiCi}{[1.3, 6.0]}
\newcommand{\VcrGpt}{2.7}
\newcommand{\VcrGptCi}{[1.8, 3.6]}
\newcommand{\VcrClaude}{0.8}
\newcommand{\VcrClaudeCi}{[$-$0.3, 1.4]}
\newcommand{\VcrModels}{19}

\newcommand{\VcrDiffCiTwo}{[0.5, 5.9]}
\newcommand{\VcrDiffTwoPos}{99}
\newcommand{\VcrSameNoLlama}{1.9}

\newcommand{\VampCrossTO}{69.4}
\newcommand{\VampCrossGapTO}{1.2}
\newcommand{\VampCrossGapTOCi}{[0.5, 2.1]}
\newcommand{\VampCrossGapTL}{3.8}
\newcommand{\VampCrossGapTLCi}{[2.9, 4.6]}
\newcommand{\VampCrossAboveTO}{24}
\newcommand{\VampCrossAboveTL}{1}
\newcommand{\VampPairsTL}{15}
\newcommand{\VampSameTeachTO}{79.3}
\newcommand{\VampSameTeachTL}{77.4}
\newcommand{\VinhSlopeCross}{0.78}
\newcommand{\VinhRCross}{0.94}
\newcommand{\VinhSlopeCrossL}{0.71}
\newcommand{\VinhRCrossL}{0.85}
\newcommand{\VflipHBest}{fifth}
\newcommand{\VflipHBestL}{third}
\newcommand{\VflipHAllT}{seventh}
\newcommand{\VflipAllChampT}{Qwen2.5-7B}

\newcommand{\VrfRawT}{0.62}
\newcommand{\VrfCenT}{0.24}
\newcommand{\VrfRawO}{0.65}
\newcommand{\VrfCenO}{0.42}
\newcommand{\VrfRawL}{0.79}
\newcommand{\VrfCenL}{0.68}

\newcommand{\VrmN}{19}
\newcommand{\VrmPairs}{2{,}993}
\newcommand{\VrmOne}{0.62}

\newcommand{\VrmBest}{0.93}
\newcommand{\VrmBestJudge}{Gemini 3.6 Flash}
\newcommand{\VrmOneLo}{0.20}
\newcommand{\VrmOneHi}{0.93}
\newcommand{\VrmAll}{0.93}

\newcommand{\VrmAda}{0.93}

\newcommand{\VrmPolar}{0.06}
\newcommand{\VrmPolarCi}{[$-$0.09, 0.22]}
\newcommand{\VrmW}{0.47}
\newcommand{\VrmGainOne}{0.31}
\newcommand{\VrmGainOneCi}{[0.27, 0.37]}
\newcommand{\VrmGainAll}{0.00}
\newcommand{\VrmGainAllCi}{[$-$0.03, 0.06]}

\newcommand{\VrmKinQwen}{$-$0.59}
\newcommand{\VrmKinQwenCi}{[$-$1.13, $-$0.04]}
\newcommand{\VrmKinGemini}{$-$3.63}
\newcommand{\VrmKinGeminiCi}{[$-$4.38, $-$2.91]}
\newcommand{\VrmKinGpt}{$-$1.82}
\newcommand{\VrmKinGptCi}{[$-$2.55, $-$1.09]}

\newcommand{\VcrowdModels}{78}
\newcommand{\VcrowdModelsCi}{[57, 97]}
\newcommand{\VcrowdKey}{12}
\newcommand{\VcrowdKeyCi}{[0, 26]}
\newcommand{\VsameReduxHelmTop}{68}
\newcommand{\VsameReduxD}{19}
\newcommand{\VsameReduxDCi}{[13, 25]}

\newcommand{\XaAll}{81}
\newcommand{\XaLow}{82}

\newcommand{\XaFront}{81}
\newcommand{\XlawRtwo}{0.997}
\newcommand{\XlawMad}{0.2}
\newcommand{\XerrWeak}{71}
\newcommand{\XerrBest}{2.0}
\newcommand{\XerrBestZ}{2}
\newcommand{\XrightLow}{61}
\newcommand{\XrightFront}{89}
\newcommand{\XwkKey}{82}
\newcommand{\XwkOther}{43}

\newcommand{\XfrOtherD}{4.9}
\newcommand{\XflagFourN}{288}
\newcommand{\XflagFourPct}{5}
\newcommand{\XflagFourPctD}{5.3}
\newcommand{\XflagFourExp}{72}
\newcommand{\XflagFourExpPct}{85}
\newcommand{\XflagFourKnown}{101}

\newcommand{\XrecErr}{828}
\newcommand{\XrecRight}{732}
\newcommand{\XnKnown}{114}
\newcommand{\XaAllCi}{[75, 86]}
\newcommand{\XaDiff}{$-$0.4}
\newcommand{\XaDiffCi}{[$-$7.7, 6.7]}
\newcommand{\XaCorr}{$-$0.06}
\newcommand{\XflagFourCi}{[76, 92]}
\newcommand{\XxLow}{39}
\newcommand{\XownAbove}{30}

\newcommand{\XrangeT}{7.2}
\newcommand{\XoverT}{$+$3.6}
\newcommand{\XoverTCi}{[1.6, 5.3]}
\newcommand{\XrangeJT}{5.5}
\newcommand{\XrangeO}{8.3}
\newcommand{\XoverO}{$+$2.5}
\newcommand{\XoverOCi}{[0.3, 4.8]}
\newcommand{\XrangeJO}{6.1}
\newcommand{\XrangeL}{9.7}
\newcommand{\XoverL}{$+$3.0}
\newcommand{\XoverLCi}{[1.0, 5.0]}
\newcommand{\XrangeJL}{6.1}
\newcommand{\Xvotes}{240}
\newcommand{\XvotesT}{170}
\newcommand{\XvotesO}{290}
\newcommand{\XvotesL}{280}
\newcommand{\XhalfBlind}{0.61}
\newcommand{\XhalfAll}{0.16}
\newcommand{\XhalfOne}{0.17}
\newcommand{\XhalfPick}{0.45}
\newcommand{\XvotesLo}{40}
\newcommand{\XvotesHi}{920}

\newcommand{\XsixLo}{92}
\newcommand{\XsixN}{924}

\newcommand{\XtwoLo}{0.56}
\newcommand{\XtwoHi}{0.72}
\newcommand{\XaccJudge}{Gemini 3.6 Flash}
\newcommand{\XaccRho}{0.53}
\newcommand{\XmajInd}{89.4}

\newcommand{\XotherLo}{$-$1.1}
\newcommand{\XotherHi}{0.0}

\newcommand{\XfamMean}{0.34}
\newcommand{\XfamCi}{[0.22, 0.62]}
\newcommand{\XpoolOne}{0.44}
\newcommand{\XpoolOneCi}{[0.37, 0.48]}
\newcommand{\XpoolAll}{0.66}
\newcommand{\XpoolAllCi}{[0.48, 0.82]}
\newcommand{\XpoolFam}{0.81}
\newcommand{\XpoolFamCi}{[0.65, 0.90]}
\newcommand{\XpoolBest}{0.67}
\newcommand{\XpoolBestCi}{[0.53, 0.80]}
\newcommand{\XpoolBlind}{0.85}
\newcommand{\XpoolBlindCi}{[0.68, 0.88]}
\newcommand{\XpoolDOne}{$+$0.41}
\newcommand{\XpoolDOneCi}{[0.26, 0.47]}
\newcommand{\XpoolDAll}{$+$0.19}
\newcommand{\XpoolDAllCi}{[$-$0.11, 0.37]}
\newcommand{\XpoolDBest}{$+$0.18}
\newcommand{\XpoolDBestCi}{[0.05, 0.24]}
\newcommand{\XpoolN}{45}
\newcommand{\XpoolRange}{17}
\newcommand{\XpoolVotesMax}{1{,}450}
\newcommand{\XpoolVotes}{580}
\newcommand{\XpoolVotesLo}{160}
\newcommand{\XpoolVotesAll}{180}
\newcommand{\XpoolAbove}{89}
\newcommand{\XpoolNoHBlind}{0.83}
\newcommand{\XpoolNoHAll}{0.67}
\newcommand{\XpoolNoHBest}{0.62}
\newcommand{\XpoolSN}{71}
\newcommand{\XpoolSBlind}{0.74}
\newcommand{\XpoolSAll}{0.51}
\newcommand{\XpoolSBest}{0.60}

\newcommand{\XmixBlind}{0.63}
\newcommand{\XmixMeanLo}{0.05}

\newcommand{\XmixBlindLo}{0.59}

\newcommand{\XmixMeanFew}{0.06}
\newcommand{\XmixMeanMany}{0.50}

\newcommand{\XrmDMeanCi}{[0.05, 0.12]}

\newcommand{\XrmDRankCi}{[0.09, 0.17]}

\newcommand{\XnhDMean}{$+$0.22}
\newcommand{\XnhDMeanCi}{[$-$0.25, 0.34]}
\newcommand{\XnhLMean}{$+$0.20}
\newcommand{\XnhLMeanCi}{[$-$0.12, 0.30]}

\newcommand{\XrmBlind}{0.90}

\newcommand{\XrmMeanLo}{0.52}

\newcommand{\XrmBlindLo}{0.84}

\newcommand{\XwildN}{47}
\newcommand{\XnhBlind}{0.52}
\newcommand{\XnhMean}{0.30}
\newcommand{\XnhRank}{0.43}
\newcommand{\XnhGroup}{0.66}
\newcommand{\XplBlind}{0.80}

\newcommand{\XfullLen}{0.24}

\newcommand{\XplacCredT}{3.7}
\newcommand{\XplacCredTCi}{[2.5, 4.7]}
\newcommand{\XnearN}{998}
\newcommand{\XnearOwn}{9.1}
\newcommand{\XnearPlac}{1.3}
\newcommand{\XnearOwnPlac}{7.8}
\newcommand{\XnearOwnPlacCi}{[6.1, 9.4]}
\newcommand{\XallOwnPlac}{8.1}
\newcommand{\XallOwnPlacCi}{[7.3, 9.1]}
\newcommand{\XnearBetween}{$-$0.74}
\newcommand{\XnearBetweenCi}{[$-$0.79, $-$0.59]}
\newcommand{\XallBetween}{$-$0.78}
\newcommand{\XallBetweenCi}{[$-$0.84, $-$0.74]}
\newcommand{\XnearRatio}{1.4}

\newcommand{\XplacApiT}{$-$2.4}
\newcommand{\XplacOpenT}{9.7}

\newcommand{\XknownPctZ}{2}

\newcommand{\XeightAFront}{90}
\newcommand{\XeightALow}{84}
\newcommand{\XeightAD}{$+$5.5}
\newcommand{\XeightADCi}{[0.6, 10.3]}
\newcommand{\XeightRemF}{30.8}
\newcommand{\XeightRemFCi}{[24.8, 37.3]}
\newcommand{\XeightRemL}{2.2}

\newcommand{\XaSd}{3.7}
\newcommand{\XaBinom}{4.3}
\newcommand{\XaMin}{68}
\newcommand{\XaMax}{92}
\newcommand{\XlawTwoR}{0.997}
\newcommand{\XlawTwoA}{86}

\newcommand{\XlawSeven}{0.97}
\newcommand{\XlawNine}{0.98}
\newcommand{\XcapaFo}{0.53}
\newcommand{\XcapaFr}{0.46}
\newcommand{\XcapaFf}{0.40}

\newcommand{\XcapaTr}{0.43}

\newcommand{\XcapaDd}{0.05}

\newcommand{\XcapaDrop}{0.13}
\newcommand{\XcapaDropCi}{[0.10, 0.16]}

\newcommand{\XinSlopeT}{0.60}
\newcommand{\XinSlopeO}{0.57}
\newcommand{\XinSlopeS}{0.59}
\newcommand{\XinSlopeL}{0.86}

\newcommand{\XrmMDMeanCi}{[$-$0.01, 0.20]}

\newcommand{\XrmMLMeanCi}{[0.02, 0.33]}

\newcommand{\XrmMDRankCi}{[0.02, 0.32]}

\newcommand{\XrmMLRankCi}{[0.04, 0.39]}

\newcommand{\XoneApiBlind}{0.82}
\newcommand{\XoneApiMean}{0.88}

\newcommand{\XoneApiAllBlind}{0.89}
\newcommand{\XoneApiAllMean}{0.88}

\newcommand{\XoneOpenBlind}{0.19}
\newcommand{\XoneOpenMean}{0.31}

\newcommand{\XoneOpenAllBlind}{0.74}
\newcommand{\XoneOpenAllMean}{0.89}

\newcommand{\XbestPanels}{2{,}766}
\newcommand{\XbestEach}{922}
\newcommand{\XbestFirst}{94}
\newcommand{\XbestFirstCi}{[75, 98]}
\newcommand{\XbestFirstN}{2{,}601}
\newcommand{\XbestGroupN}{40}
\newcommand{\XbestGroupFirst}{1}
\newcommand{\XbestMean}{0}
\newcommand{\XbestMeanCi}{[0, 1]}
\newcommand{\XregMean}{3.9}
\newcommand{\XregBlind}{0.5}
\newcommand{\XregD}{$+$3.4}
\newcommand{\XregDCi}{[2.2, 4.3]}
\newcommand{\XregRmMean}{1.5}
\newcommand{\XregRmBlind}{1.8}
\newcommand{\XregRmD}{$+$0.2}
\newcommand{\XregRmDCi}{[$-$0.7, 0.7]}

\newcommand{\XavOpenT}{5.3}
\newcommand{\XavOpenTCi}{[4.1, 6.5]}
\newcommand{\XavApiT}{2.4}
\newcommand{\XavApiTCi}{[1.3, 3.6]}
\newcommand{\XavHumanT}{0.3}
\newcommand{\XavHumanTCi}{[$-$1.0, 1.7]}
\newcommand{\XavGapT}{1.8}
\newcommand{\XavQualT}{3.2}
\newcommand{\XavOpenO}{5.4}
\newcommand{\XavOpenOCi}{[4.1, 6.7]}
\newcommand{\XavApiO}{2.1}
\newcommand{\XavApiOCi}{[1.0, 3.2]}
\newcommand{\XavHumanO}{$-$1.0}
\newcommand{\XavHumanOCi}{[$-$2.5, 0.7]}
\newcommand{\XavGapO}{2.1}
\newcommand{\XavQualO}{4.3}
\newcommand{\XavOpenL}{5.6}
\newcommand{\XavOpenLCi}{[4.3, 6.9]}
\newcommand{\XavApiL}{1.2}
\newcommand{\XavApiLCi}{[$-$0.1, 2.6]}
\newcommand{\XavHumanL}{$-$3.5}
\newcommand{\XavHumanLCi}{[$-$5.1, $-$2.0]}
\newcommand{\XavGapL}{2.5}
\newcommand{\XavQualL}{6.6}
\newcommand{\XnohT}{99}
\newcommand{\XnohTCi}{[96, 100]}
\newcommand{\XnohMeanT}{4}

\newcommand{\XnohRankT}{51}
\newcommand{\XnohGroupT}{80}

\newcommand{\XfirstClT}{99}
\newcommand{\XfirstT}{99}
\newcommand{\XcrApiHumT}{$-$2.2}
\newcommand{\XcrOpenHumT}{2.8}
\newcommand{\XcrApiOwnT}{3.2}
\newcommand{\XcrOpenOwnT}{13.7}
\newcommand{\XcrApiOpenT}{$-$3.1}
\newcommand{\XcrOpenApiT}{1.7}
\newcommand{\XnohO}{100}
\newcommand{\XnohOCi}{[71, 100]}
\newcommand{\XnohMeanO}{7}

\newcommand{\XnohRankO}{72}
\newcommand{\XnohGroupO}{98}

\newcommand{\XfirstClO}{94}
\newcommand{\XfirstO}{94}
\newcommand{\XcrApiHumO}{$-$3.9}
\newcommand{\XcrOpenHumO}{2.0}
\newcommand{\XcrApiOwnO}{3.1}
\newcommand{\XcrOpenOwnO}{13.7}
\newcommand{\XcrApiOpenO}{$-$2.8}
\newcommand{\XcrOpenApiO}{1.1}

\newcommand{\XfirstClL}{89}
\newcommand{\XfirstL}{89}
\newcommand{\XcrApiHumL}{$-$2.4}
\newcommand{\XcrOpenHumL}{$-$4.6}
\newcommand{\XcrApiOwnL}{5.6}
\newcommand{\XcrOpenOwnL}{12.6}
\newcommand{\XcrApiOpenL}{$-$1.4}
\newcommand{\XcrOpenApiL}{$-$3.1}
\newcommand{\XcrOutLo}{$-$4.6}
\newcommand{\XcrOutHi}{2.8}
\newcommand{\XcrOwnLo}{3.1}
\newcommand{\XcrOwnHi}{13.7}
\newcommand{\XpanDMean}{$+$0.46}
\newcommand{\XpanDMeanCi}{[$-$0.03, 0.58]}
\newcommand{\XpanRmDMean}{$+$0.04}
\newcommand{\XpanRmDMeanCi}{[0.01, 0.08]}
\newcommand{\XpanDRank}{$+$0.17}
\newcommand{\XpanDRankCi}{[$-$0.05, 0.28]}
\newcommand{\XpanRmDRank}{$+$0.09}
\newcommand{\XpanRmDRankCi}{[0.06, 0.14]}
\newcommand{\XnrRhoBlind}{0.42}
\newcommand{\XnrRhoMean}{0.08}
\newcommand{\XnrRhoRank}{0.11}

\newcommand{\XnrRhoBlindCi}{[0.11, 0.55]}

\newcommand{\XclRho}{0.63}

\newcommand{\XclRhoRm}{0.91}
\newcommand{\XpoolTwo}{29}
\newcommand{\XpoolTwoCl}{87}
\newcommand{\XpoolTwoLo}{9}
\newcommand{\XpoolTwoHi}{49}
\newcommand{\XpoolEqLo}{87}
\newcommand{\XpoolClTLo}{90}
\newcommand{\XpoolClTHi}{99}
\newcommand{\XpoolBlTLo}{12}
\newcommand{\XpoolBlTHi}{99}
\newcommand{\XpoolClOLo}{54}
\newcommand{\XpoolClOHi}{98}
\newcommand{\XpoolBlOLo}{9}
\newcommand{\XpoolBlOHi}{99}
\newcommand{\XpoolClLLo}{87}
\newcommand{\XpoolClLHi}{96}
\newcommand{\XpoolBlLLo}{87}
\newcommand{\XpoolBlLHi}{96}
\newcommand{\XpoolAvHi}{18}
\newcommand{\XpoolApoLo}{25}
\newcommand{\XpoolApoHi}{78}

\newcommand{\Xeq}{0.05}
\newcommand{\XeqStep}{0.62}

\newcommand{\XeqRm}{0.91}
\newcommand{\XeqRmStep}{0.92}

\newcommand{\XeqPoolStep}{0.81}

\newcommand{\XeqD}{$+$0.58}
\newcommand{\XeqDCi}{[0.01, 0.70]}
\newcommand{\XeqRmD}{0.00}
\newcommand{\XeqRmDCi}{[$-$0.09, 0.09]}
\newcommand{\XrbHumT}{21}
\newcommand{\XrbTopT}{40}
\newcommand{\XrbRhoT}{$-$0.55}
\newcommand{\XrbHumO}{21}
\newcommand{\XrbTopO}{48}
\newcommand{\XrbRhoO}{$-$0.64}
\newcommand{\XrbHumL}{41}
\newcommand{\XrbTopL}{65}
\newcommand{\XrbRhoL}{$-$0.14}
\newcommand{\XallLeadT}{1.7}
\newcommand{\XnearLeadT}{0.0}
\newcommand{\XnearSeT}{0.9}
\newcommand{\XallLeadO}{2.1}
\newcommand{\XnearLeadO}{0.1}
\newcommand{\XnearSeO}{1.4}
\newcommand{\XallLeadL}{3.6}
\newcommand{\XnearLeadL}{0.8}
\newcommand{\XnearSeL}{1.3}
\newcommand{\XtieL}{0.03}
\newcommand{\XnohMaxL}{20}
\newcommand{\XfullNohMean}{0.21}
\newcommand{\XfullNohLen}{0.52}
\newcommand{\XfullNohBlind}{0.59}
\newcommand{\XjointKey}{183}

\newcommand{\XjointAll}{106}

\newcommand{\XlenNearApi}{5.2}
\newcommand{\XlenNearApiCi}{[3.8, 6.7]}

\newcommand{\XlenNearOpen}{10.4}
\newcommand{\XlenNearOpenCi}{[8.0, 13.2]}

\newcommand{\XprAvBlind}{0.62}

\newcommand{\XprAvFirstT}{97}

\newcommand{\XprAvFirstO}{93}

\newcommand{\XprAvFirstL}{84}

\newcommand{\XprSiBlind}{0.41}
\newcommand{\XprSiRmBlind}{0.70}

\newcommand{\XprSiRmMean}{0.85}

\newcommand{\XprSiGroup}{0.53}
\newcommand{\XprSiRmGroup}{0.81}

\newcommand{\XprSiOpenApiT}{$-$1.1}

\newcommand{\XprSiOpenApiO}{$-$2.1}

\newcommand{\XprSiOpenApiL}{$-$6.5}

\newcommand{\XprOneBlind}{0.72}
\newcommand{\XprOneMean}{0.21}
\newcommand{\XprOneRank}{0.37}

\newcommand{\XprOneFirst}{97}
\newcommand{\XprSiAcc}{61.9}
\newcommand{\XprPaAcc}{65.4}
\newcommand{\XfitOurs}{0.55}

\newcommand{\XfitRm}{0.85}
\newcommand{\XfitPool}{0.69}
\newcommand{\XfitWild}{0.89}
\newcommand{\XfitFirst}{78}
\newcommand{\XfitTwo}{0.03}
\newcommand{\XsmallLead}{0.2}
\newcommand{\XsmallBlind}{99}
\newcommand{\XsmallMean}{6}
\newcommand{\XsmallRank}{72}
\newcommand{\XsmallGroup}{98}
\newcommand{\XexQapi}{62.5}
\newcommand{\XexQopen}{76.3}
\newcommand{\XexQmean}{69.4}

\newcommand{\XexHapi}{64.5}
\newcommand{\XexHopen}{69.5}
\newcommand{\XexHmean}{67.0}

\newcommand{\XexCut}{7.4}
\newcommand{\XexQd}{13.8}
\newcommand{\XexHd}{5.0}
\newcommand{\XexLead}{2.9}
\newcommand{\XexQout}{63.2}
\newcommand{\XexHout}{69.2}
\newcommand{\XgrpLo}{0.55}

\newcommand{\XgrpRmLo}{0.81}

\newcommand{\XplatShareZ}{59}
\newcommand{\XplatShareZCi}{[47, 68]}
\newcommand{\XtwLrho}{0.68}
\newcommand{\XnanoMarg}{0.05}
\newcommand{\XnanoMargC}{0.16}
\newcommand{\XcapaDdCiM}{[0.03, 0.08]}

\newcommand{\XpiFBlindS}{99}

\newcommand{\XpiFMeanS}{0}

\newcommand{\XpiFRankS}{0}

\newcommand{\XpiFBlindSCi}{[96, 100]}

\newcommand{\XpiLeadS}{1.1}
\newcommand{\XpiLeadSCi}{[$-$0.6, 1.8]}

\newcommand{\XpiCutS}{3.1}
\newcommand{\XpiFBlindB}{99}

\newcommand{\XpiFMeanB}{3}

\newcommand{\XpiFRankB}{21}

\newcommand{\XpiFBlindBCi}{[98, 100]}

\newcommand{\XpiLeadB}{2.1}
\newcommand{\XpiLeadBCi}{[0.6, 3.5]}

\newcommand{\XpiFBlind}{99}

\newcommand{\XpiFBlindCi}{[97, 100]}

\newcommand{\XbrGridOurs}{0.51}
\newcommand{\XbrGridRm}{0.41}

\newcommand{\XotT}{8}
\newcommand{\XotTIn}{69.2}
\newcommand{\XotTOut}{64.7}
\newcommand{\XotTRest}{66.6}
\newcommand{\XotO}{13}

\newcommand{\XotL}{95}

\newcommand{\XotS}{7}

\newcommand{\XotB}{47}

\newcommand{\XotLo}{7}
\newcommand{\XotHi}{47}
\newcommand{\XgapLo}{3}
\newcommand{\XgapHi}{6}
\newcommand{\XpiGapS}{4.9}
\newcommand{\XpiHgapS}{4.7}
\newcommand{\XpiGapB}{2.8}
\newcommand{\XpiHgapB}{3.8}
\newcommand{\XsiOpenHumT}{$-$1.3}
\newcommand{\XsiOpenHumO}{$-$2.8}
\newcommand{\XsiOpenHumL}{$-$8.9}
\newcommand{\XppiVotes}{220}
\newcommand{\XrbRuleLo}{$-$0.33}
\newcommand{\XrbRuleHi}{0.03}

\newcommand{\XriseO}{0.20}
\newcommand{\XriseE}{0.12}
\newcommand{\XrisePct}{36}
\newcommand{\XrisePctCi}{[25, 48]}
\newcommand{\XriseCapaPct}{28}
\newcommand{\XriseCapaPctCi}{[19, 38]}
\newcommand{\XriseCapaTopPct}{67}

\newcommand{\XrisePctM}{[19, 95]}

\newcommand{\XplbL}{0.04}
\newcommand{\XplbS}{0.48}
\newcommand{\XplbLApi}{0.00}
\newcommand{\XplbSApi}{0.46}
\newcommand{\XplbLOpen}{0.15}
\newcommand{\XplbSOpen}{0.82}
\newcommand{\XplbLMix}{0.00}
\newcommand{\XplbSMix}{0.35}
\newcommand{\XjumpT}{6.6}
\newcommand{\XqrangeT}{7.2}
\newcommand{\XstepWT}{0.89}
\newcommand{\XjumpO}{6.4}
\newcommand{\XqrangeO}{8.3}
\newcommand{\XstepWO}{0.90}
\newcommand{\XjumpL}{1.9}
\newcommand{\XqrangeL}{9.7}
\newcommand{\XstepWL}{0.88}
\newcommand{\XjumpS}{7.1}
\newcommand{\XqrangeS}{6.7}

\newcommand{\XpiFCluster}{99}
\newcommand{\XriseCapaPctM}{[15, 57]}
\newcommand{\XthM}{0.56}
\newcommand{\XthGM}{0.20}

\newcommand{\XthOneM}{0.17}

\newcommand{\XthE}{0.48}
\newcommand{\XthGE}{0.20}

\newcommand{\XthOneE}{0.16}

\newcommand{\XthK}{0.42}
\newcommand{\XthGK}{0.19}
\newcommand{\XthGKCi}{[0.18, 0.20]}
\newcommand{\XthOneK}{0.15}
\newcommand{\XthOneKCi}{[0.14, 0.16]}
\newcommand{\XnlN}{998}
\newcommand{\XnlOwnT}{0.18}
\newcommand{\XnlOwnTCi}{[0.14, 0.23]}
\newcommand{\XnlOwnO}{0.22}
\newcommand{\XnlOwnOCi}{[0.17, 0.28]}
\newcommand{\XnlOwnL}{0.32}
\newcommand{\XnlOwnLCi}{[0.17, 0.46]}
\newcommand{\XnlApiOwn}{0.12}

\newcommand{\XnlApiSib}{0.10}

\newcommand{\XnlApiGroup}{0.09}
\newcommand{\XnlApiGroupCi}{[0.07, 0.11]}
\newcommand{\XnlApiOther}{0.07}
\newcommand{\XnlApiOtherCi}{[0.04, 0.11]}
\newcommand{\XnlOpenOwn}{0.25}

\newcommand{\XnlOpenSib}{0.19}

\newcommand{\XnlOpenGroup}{0.16}
\newcommand{\XnlOpenGroupCi}{[0.14, 0.17]}
\newcommand{\XnlOpenOther}{0.07}
\newcommand{\XnlOpenOtherCi}{[0.05, 0.08]}
\newcommand{\XpmApiT}{0.84}
\newcommand{\XpmHalfApiT}{0.69}

\newcommand{\XpmOpenT}{0.14}
\newcommand{\XpmHalfOpenT}{0.52}

\newcommand{\XpmApiO}{1.00}
\newcommand{\XpmHalfApiO}{0.85}

\newcommand{\XpmOpenO}{0.54}
\newcommand{\XpmHalfOpenO}{0.37}

\newcommand{\XpmApiL}{0.50}
\newcommand{\XpmHalfApiL}{0.53}

\newcommand{\XpmOpenL}{0.50}
\newcommand{\XpmHalfOpenL}{0.89}
\newcommand{\XpmRangeOpenL}{2.3}
\newcommand{\XpmApiS}{0.66}
\newcommand{\XpmHalfApiS}{0.67}

\newcommand{\XpmOpenS}{0.03}
\newcommand{\XpmHalfOpenS}{0.13}
\newcommand{\XpmRangeOpenS}{1.5}
\newcommand{\XouRBlind}{0.77}
\newcommand{\XouRBlindCi}{[0.52, 0.80]}
\newcommand{\XouRMean}{0.50}

\newcommand{\XouDMean}{$+$0.27}
\newcommand{\XouDMeanCi}{[0.02, 0.35]}

\newcommand{\XouRGroup}{0.61}

\newcommand{\XouRLower}{0.71}

\newcommand{\XdiMmlu}{0.51}

\newcommand{\XdiExp}{0.45}

\newcommand{\XdiKnown}{0.40}
\newcommand{\XdiKnownCi}{[0.37, 0.43]}
\newcommand{\XdiSubKnown}{0.34}
\newcommand{\XdiOthKnown}{0.38}
\newcommand{\XdiSameKnown}{0.44}
\newcommand{\XdiHelmPhi}{0.42}
\newcommand{\XdiHelm}{0.05}

\newcommand{\XloRMean}{0.05}
\newcommand{\XloRMeanCi}{[$-$0.04, 0.37]}
\newcommand{\XloRGroup}{0.55}
\newcommand{\XloRGroupCi}{[0.38, 0.59]}
\newcommand{\XloRBlind}{0.59}
\newcommand{\XloRBlindCi}{[0.28, 0.68]}
\newcommand{\XloRMeanRm}{0.52}
\newcommand{\XloRMeanRmCi}{[0.00, 0.82]}
\newcommand{\XloRGroupRm}{0.81}
\newcommand{\XloRGroupRmCi}{[0.46, 0.93]}
\newcommand{\XloRBlindRm}{0.84}
\newcommand{\XloRBlindRmCi}{[0.58, 0.92]}
\newcommand{\XcoN}{112}
\newcommand{\XcoShare}{52}
\newcommand{\XcoShareCi}{[46, 58]}

\newcommand{\XcoPhiD}{0.442}
\newcommand{\XcoPhiK}{0.437}
\newcommand{\XcoJoint}{108}

\newcommand{\XouPVotesApiT}{9}

\newcommand{\XouPBlindApiT}{8}

\newcommand{\XouPMeanApiT}{13}

\newcommand{\XouPGroupApiT}{13}

\newcommand{\XouPVotesApiO}{9}

\newcommand{\XouPBlindApiO}{8}

\newcommand{\XouPMeanApiO}{14}

\newcommand{\XouPGroupApiO}{14}

\newcommand{\XouPVotesApiL}{5}

\newcommand{\XouPBlindApiL}{5}

\newcommand{\XouPMeanApiL}{7}

\newcommand{\XouPGroupApiL}{7}

\newcommand{\XexAvgA}{63.4}
\newcommand{\XexAvgB}{70.8}
\newcommand{\XfirstElse}{35}
\newcommand{\XcutT}{7.4}
\newcommand{\XcutO}{7.1}
\newcommand{\XcutHT}{5.0}
\newcommand{\XcutHO}{6.0}
\newcommand{\XcutMT}{2.4}
\newcommand{\XcutMO}{1.2}
\newcommand{\XcutML}{4.2}
\newcommand{\XlowT}{7}
\newcommand{\XlowO}{6}
\newcommand{\XwlBlind}{0.90}
\newcommand{\XpoolOtherLo}{98}

\newcommand{\XjmTwelve}{38}
\newcommand{\XseTwelve}{21}
\newcommand{\XjmEight}{76}
\newcommand{\XseEight}{46}
\newcommand{\XjmFour}{94}
\newcommand{\XseFour}{65}

\newcommand{\XinApiOwn}{0.29}
\newcommand{\XinApiOwnP}{0.12}
\newcommand{\XinApiOwnD}{$+$0.17}
\newcommand{\XinApiSib}{0.26}
\newcommand{\XinApiSibP}{0.11}
\newcommand{\XinApiSibD}{$+$0.15}
\newcommand{\XinApiGroup}{0.24}
\newcommand{\XinApiGroupP}{0.11}
\newcommand{\XinApiGroupD}{$+$0.13}
\newcommand{\XinApiOther}{0.23}
\newcommand{\XinApiOtherP}{0.25}
\newcommand{\XinApiOtherD}{$-$0.02}
\newcommand{\XinOpenOwn}{0.56}
\newcommand{\XinOpenOwnP}{0.41}
\newcommand{\XinOpenOwnD}{$+$0.16}
\newcommand{\XinOpenSib}{0.51}
\newcommand{\XinOpenSibP}{0.41}
\newcommand{\XinOpenSibD}{$+$0.11}
\newcommand{\XinOpenGroup}{0.49}
\newcommand{\XinOpenGroupP}{0.41}
\newcommand{\XinOpenGroupD}{$+$0.08}
\newcommand{\XinOpenOther}{0.11}
\newcommand{\XinOpenOtherP}{0.02}
\newcommand{\XinOpenOtherD}{$+$0.09}
\newcommand{\Xresamples}{4{,}000}
\newcommand{\XpanelsAll}{924}
\newcommand{\XrKeyLoZ}{53}
\newcommand{\XrKeyHiZ}{55}
\newcommand{\XrKeyD}{$+$1.9}
\newcommand{\XrKeyDCi}{[0.6, 3.4]}
\newcommand{\XrReduxD}{$+$1.7}
\newcommand{\XrReduxDCi}{[0.6, 2.9]}
\newcommand{\XaucF}{0.93}
\newcommand{\XaucFCi}{[0.89, 0.96]}
\newcommand{\XaucE}{0.90}
\newcommand{\XaucECi}{[0.86, 0.93]}
\newcommand{\XgrAllFirst}{28}
\newcommand{\XgrAllOf}{33}
\newcommand{\XassAll}{45}
\newcommand{\XplatMost}{85}
\newcommand{\XgrAllCi}{[24, 30]}
\newcommand{\XmajD}{$-$2.4}
\newcommand{\XmajDCi}{[$-$3.1, $-$1.8]}
\newcommand{\XworthOCi}{[1.4, 1.5]}
\newcommand{\XworthCCi}{[2.6, 3.3]}
\newcommand{\XjuryCi}{[1.7, 2.0]}
\newcommand{\XprcLo}{0.7}
\newcommand{\XprcHi}{1.9}
\newcommand{\XprcIndLo}{7.8}
\newcommand{\XprcIndHi}{10.2}
\newcommand{\XprcHigh}{99.9}
\newcommand{\XrJointD}{$-$4.6}
\newcommand{\XrJointDCi}{[$-$9.3, 0.2]}
\newcommand{\XrHaikuGain}{2.8}
\newcommand{\XrLunaGain}{7.5}
\newcommand{\XprcEightN}{444}
\newcommand{\XprcObs}{87.7}
\newcommand{\XprcRec}{87.5}
\newcommand{\XprcOne}{87.4}
\newcommand{\XprcInd}{98.8}

\makeatletter
\def\@mag$+#1\@nil{\@magx#1\@nil}\def\@magx#1$#2\@nil{#1#2}
\newcommand{\nosign}[1]{\expandafter\@mag#1\@nil}
\makeatother

\hypersetup{pdfauthor={Liang Yue, Eric A. Vance}, pdfsubject={}, pdftitle={Taught Alike, Graded Alike: Why Better Models Make the Same Mistakes}}
\makeatletter
\renewcommand{\ICML@preprint}{\textit{Preprint.} Code and data:\newline{\urlstyle{same}\url{https://github.com/liyu2195/taught-alike-graded-alike}}}
\makeatother
\icmltitlerunning{Taught Alike, Graded Alike: Why Better Models Make the Same Mistakes}

\begin{document}

\twocolumn[
  \icmltitle{Taught Alike, Graded Alike: \\ Why Better Models Make the Same Mistakes}

  \icmlsetsymbol{equal}{*}
  \begin{icmlauthorlist}
    \icmlauthor{Liang Yue}{cu}
    \icmlauthor{Eric A. Vance}{cu}
  \end{icmlauthorlist}
  \icmlaffiliation{cu}{University of Colorado Boulder, Boulder, Colorado, USA}
  \icmlcorrespondingauthor{Liang Yue}{liyu2195@colorado.edu}
  \icmlcorrespondingauthor{Eric A. Vance}{Eric.Vance@colorado.edu}
  \icmlkeywords{evaluation, benchmarks, answer keys, LLM-as-a-judge, reward models, correlated errors, label noise}
  \vskip 0.3in
]

\printAffiliationsAndNotice{}

\begin{abstract}
When strong language models make the same mistakes, the usual conclusion is that great models think alike. We show that much of what they get wrong together is made by the evaluation they share. An answer key can be wrong, a teacher passes its errors to the models trained on its labels, and a judge favors the models that err as it does. Better models, more labels and more judges remove independent errors. The evaluation's errors are systematic, so they stay: the better the models, the more of their shared errors are the key's, and an average of judges is only as good as the mix of judges on the panel. The remedy is evidence from outside: check the key where strong models agree against it, and give judges that vote alike one joint vote. A further rule, blind recusal, keeps a group of judges from grading the models that it seems to favor. With over nine in ten of our panels it puts first the models that agree best with people; averages of grades almost never do. We test 91 models on MMLU and \VnStud{} reward models that we train on the labels of judges or people. On \VunanAll{} MMLU questions twelve frontier models agree against the key. Experts corrected \VunanRedux{} of these keys, and our check, mostly by published sources, refutes \VsrcWrong{} more and supports none. Known wrong keys are \XknownPctZ\% of the questions but over half of those that two frontier models both miss, over a third by the experts' corrections alone, and reasoning does not lower the share.

\end{abstract}

\begin{figure}[!t]
  \centering
  \includegraphics[width=\columnwidth]{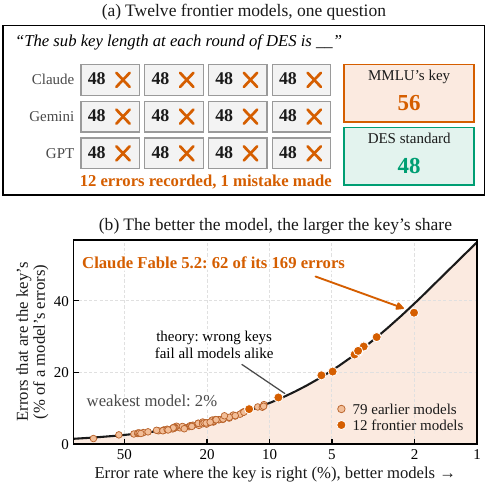}
  \caption{\textbf{Better models shed their own mistakes, not the key's.} (a) Twelve frontier models from three labs answer as the DES standard does, and MMLU's key records twelve errors. (b) Share of each model's errors that fall on the \mWrongN{} keys corrected by the experts of MMLU-Redux, against its error rate on all others. The curve (\cref{eq:law}) assumes only that a wrong key marks every model wrong equally often, and is off by \XlawMad{} points on average.}
  \label{fig:front}
\end{figure}

\begin{figure*}[t]
  \centering
  \includegraphics[width=\textwidth]{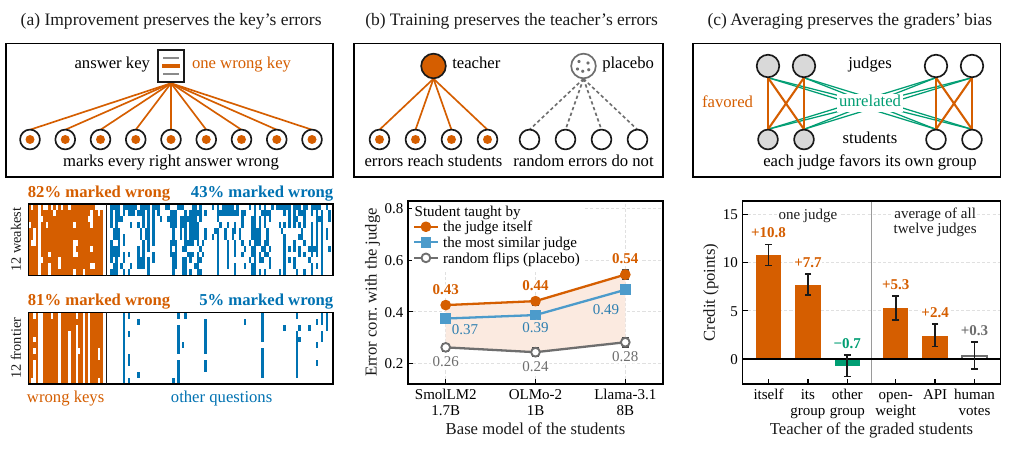}
  \caption{\textbf{Three parties outside the models make mistakes that the models then share, and the usual remedies preserve them.} (a) A wrong key marks every right answer wrong. Below, the twelve weakest and the twelve frontier models (rows) on 30 random questions with a corrected key and 90 others; colored, marked wrong; percentages, all questions. (b) A judge's errors reach the students trained on its labels, and random errors do not. Below, a judge's error correlation with its own student, with that of the most similar judge of another family, and with that of its \emph{placebo}, the human vote flipped at random to match the judge's accuracy and taste for long responses; shaded, what the judge's own labels add. (c) Judges favor the students of their own group (gray and white: API and open-weight), and an average keeps the favor. Below, \emph{credit}: how many points more often one judge, or the average judge, agrees with the students than the human vote does, by their teacher (SmolLM2-1.7B). Error bars: 95\% intervals.}
  \label{fig:overview}
\end{figure*}

\section{Introduction}
\label{sec:intro}

Ask Claude Fable~5.2, GPT-6.2 Astra, Gemini~4 Hydrogen or any of nine other frontier models for the length of a round subkey in the DES cipher, and each answers 48 bits. MMLU's answer key says 56, the length of the full DES key, so a leaderboard records twelve errors, and anyone who compares the models finds that they fail alike. The DES standard says 48.\footnote{It gives each round ``a 48-bit block $K_n$ which is a permuted selection of bits from KEY'' (FIPS~46-1).} One mistake was made here, and the answer key made it (\cref{fig:front}a).

Shared mistakes matter because practice relies on models checking one another. Panels of LLM judges \citep{verga2024replacing}, ensembles of reward models \citep{coste2024reward} and oversight of one model by another are worth less when errors coincide. And they do: two models that miss the same question usually choose the same wrong answer, the more so the more accurate they are \citep{kim2025correlated}, judges favor models whose errors resemble their own \citep{goel2025great}, and models from different labs converge on the same open-ended responses \citep{jiang2025artificial}. The usual explanation looks inside the models: great models think alike \citep{goel2025great}. We ask a question that comes first:

\smallskip
{\centering\emph{When strong models err alike, whose mistake is it?}\par}
\smallskip

A shared error takes two models that agree and a reference that disagrees with them. Three parties outside the models can cause one. A benchmark's \emph{key} is the answer that it counts as right. A \emph{judge} is a language model that picks the better of two responses. When its labels train models, it is their \emph{teacher} and they are its \emph{students} (ours are reward models, which score responses). When it ranks models that do the same task, it is a \emph{grader}, and a model's grade is how often the two pick the same response. Better models, more labels and more judges remove errors that are independent. The errors of a key, a teacher or a grader are systematic, so they stay (\cref{prop:left}, \cref{fig:overview}).

Whose mistake it is decides the remedy. More diverse models and larger panels help against the models' own mistakes and only repeat those of the evaluation. We change one party at a time: a benchmark's key, the teacher of \VnStud{} reward models, and their graders.
\begin{itemize}[leftmargin=1.1em,itemsep=1.5pt,topsep=2pt,parsep=0pt]
\item \textbf{Improvement preserves the key's mistakes.} Twelve frontier models agree against MMLU's key on \VunanAll{} questions. Experts corrected \VunanRedux{} of these keys; of the \VunanLeft{} that they passed, our check refutes \VsrcWrong{} and supports none. Of the \XrecErr{} errors that the key records there, at least \XrecRight{} are right answers. A wrong key marks strong models wrong as often as weak ones, while their other errors fall. So the keys that experts corrected account for \VkeyHelmLowRedux\% of the questions that two weak models both miss and for \VkeyFrontRedux\% at the frontier, or \VkeyFront\% with the \VsrcWrong{} further keys. The experts' corrections remove a third of the rise in error correlation.
\item \textbf{Training preserves the teacher's mistakes.} In \XownAbove{} of \XownAbove{} comparisons a judge errs more like its own student than like a control student, taught human votes with as many random errors. Other judges share most of what passes, so similar judges make similar students; public reward models err the more alike the more of a recipe they share.
\item \textbf{Averaging preserves the graders' bias.} Our judges form two groups, six API and six open-weight models, and each favors its own students. With the wrong mix of six judges, their average's rank correlation with people falls to \XmixMeanLo{} on our models and \XrmMeanLo{} on \VrmN{} public ones. Averaging the two groups' rankings needs no human labels and keeps these at \XgrpLo{} and \XgrpRmLo{} or more. Blind recusal puts the best students first with \XbestFirst\% of our panels, averages with none.
\end{itemize}

\section{Where a shared mistake is made}
\label{sec:setup}

Model $j$ gives item $i$ the answer $y_{ij}$, and a reference gives $r_i$. The model errs against the reference if $m_{ij}=\mathbf 1[y_{ij}\ne r_i]$ is one, and against the truth $y^\ast_i$ if $e_{ij}=\mathbf 1[y_{ij}\ne y^\ast_i]$ is one; a leaderboard sees only $m$. We measure how alike two models err by the correlation of their errors over items, $\phi_{jl}=\corr(m_j,m_l)$. If items have two options, both models are wrong exactly when they agree with each other and the reference disagrees with them:
\begin{equation}
P(m_j{=}m_l{=}1)=\underbrace{P(y_j{=}y_l)}_{\text{the models agree}}\cdot\underbrace{P(r\ne y_j\mid y_j{=}y_l)}_{\text{the reference disagrees}}.\label{eq:three}
\end{equation}
With more options, the equation covers joint misses on the same wrong option, \Vsame\% of the frontier's on MMLU.

\lead{A wrong reference inflates some errors and hides others.} Let the reference be wrong on a share $\eta$ of the items, and let model $j$ side with it on a share $q_j$ of those. With two options,
\begin{align}
\E[m_j]-\E[e_j]&=\eta\,(1-2q_j),\label{eq:sign1}\\
\E[m_jm_l]-\E[e_je_l]&=\eta\,(1-q_j-q_l).\label{eq:sign}
\end{align}
A wrong key inflates the errors of the models that know better. A judge that grades its own students hides the errors that they copied from it, and raises their grade by $\eta(2q-1)$. \Cref{thm:root} covers any number of options.

\begin{proposition}[What improvement, training and averaging leave]\label{prop:left}
\emph{(i) Improvement.} Let a share $\eta$ of the keys be wrong, and let a model be marked wrong at rate $x$ where the key is right and at rate $a$ where it is wrong. The wrong keys make up the share
\begin{equation}
s(x)=\frac{\eta a}{\eta a+(1-\eta)x}\label{eq:law}
\end{equation}
of its recorded errors, which tends to one as $x\to0$ while $a$ stays away from zero. The share of two models' error covariance that the wrong keys account for also tends to one, if the models' errors on these keys are not negatively correlated.\\[2pt]
\emph{(ii) Training.} Let a teacher label an item with features $z$ by $\ell\in\{-1,1\}$, with $t(z)=\E[\ell\mid z]\ne0$. The student that predicts the labels best always answers $\operatorname{sign}t(z)$. Flipping each label independently with probability below one half leaves it unchanged. A preference that the teacher holds with probability above one half at every item of a set becomes a rule on that set.\\[2pt]
\emph{(iii) Averaging.} Let judge $g$ grade model $j$ by $\theta_j+c_{gj}+\varepsilon_{gj}$, with $\theta_j$ the model's quality, $c_{gj}$ the judge's credit to it, and independent $\varepsilon_{gj}$ of mean zero and bounded variance. As judges are added whose mean credit tends to $\bar c_j$, the mean grade tends to $\theta_j+\bar c_j$. It puts $j$ above $l$ exactly when $\theta_j-\theta_l>\bar c_l-\bar c_j$. If credits do not depend on quality, the order is right for all possible qualities only if every model has the same mean credit.
\end{proposition}

If a teacher prefers the longer of two responses 60\% of the time, whatever they say, its ideal student always does. \Cref{app:proofs} has the proofs.

\lead{Scale.} We analyze 91 models on MMLU, 17 on fourteen benchmarks cleaned by hand, 142 public reward models on RewardBench~2 \citep{hendrycks2021measuring,liang2023holistic,gema2025mmlu,vendrow2025large,malik2026rewardbench2} and \VnStud{} reward models that we train on labels of known origin. Twelve frontier models answer MMLU at their lowest reasoning setting, eleven of them also with reasoning on, and \VrmN{} public reward models, \XwildN{} chatbots and two more base models test the rules for graders again. \Cref{app:limits} lists the headline numbers with their intervals.

\section{Improvement preserves the key's mistakes}
\label{sec:graded}\label{sec:mmlu}\label{sec:short}\label{sec:root}\label{sec:beyond}

MMLU has an audit that does not depend on any model. The experts of MMLU-Redux re-annotated part of the benchmark and corrected \mWrongN{} keys among the 5{,}406 questions (of 14{,}042) that they marked as sound or corrected \citep{gema2025mmlu}. We apply their corrections to the stored five-shot answers of 79 earlier models from HELM \citep{liang2023holistic} and to the zero-shot answers of twelve frontier models, four each from Anthropic, Google and OpenAI (\cref{app:mmlu}). Every comparison of weak and strong models uses these \mWrongN{} keys alone, because no model helped to find them \citep{begg1983assessment,hadgu1996discrepancy}. For the frontier itself we add the \VsrcWrong{} keys that we refute.

\begin{table*}[t]
\caption{\textbf{Where twelve frontier models agree against MMLU's key, our check of published sources never sides with the key.} Four of the \VunanAll{} questions; last column, the verdict of a blind crowd. It upheld \VcrowdUp{} of the \VunanLeft{} disputed keys, one of them here; sources refute both.}
\label{tab:examples}
\centering\small
\setlength{\tabcolsep}{5pt}
\renewcommand{\arraystretch}{1.0}\setlength{\extrarowheight}{1.6pt}\setlength{\aboverulesep}{0pt}\setlength{\belowrulesep}{0pt}
\begin{tabular}{@{}>{\raggedright\arraybackslash}p{0.265\textwidth}>{\columncolor{warm}\raggedright\arraybackslash}p{0.125\textwidth}>{\columncolor{mint}\raggedright\arraybackslash}p{0.135\textwidth}>{\raggedright\arraybackslash}p{0.315\textwidth}l@{}}
\toprule
Question (shortened) & MMLU's key & All twelve models & Published source & Crowd \\
\midrule
Canada, Russia, Iran, Japan: which emitted the most CO$_2$ in 2017? & \textcolor{verm}{Japan} & \textcolor{teal}{Russia} & Russia 1{,}537, Japan 1{,}132 million tons (United Nations) & undecided \\
The subatomic particle with the most penetrating ability & \textcolor{verm}{a beta particle} & \textcolor{teal}{a neutron} & only large amounts of water or light atoms stop neutrons (U.S.\ NRC) & overturned \\
The feedback factor of a Wien bridge oscillator & \textcolor{verm}{1/2} & \textcolor{teal}{1/3} & ``an overall feedback factor of $\beta=1/3$'' (Texas Instruments) & overturned \\
An American buys an entertainment system made in China. The national accounts show & \textcolor{verm}{net exports and GDP both fall} & \textcolor{teal}{net exports fall, GDP does not change} & imports have ``no direct impact on GDP'' (Federal Reserve Bank of St.\ Louis) & upheld \\[1.5pt]
\bottomrule
\end{tabular}
\end{table*}

\begin{figure*}[t]
  \centering
  \includegraphics[width=\textwidth]{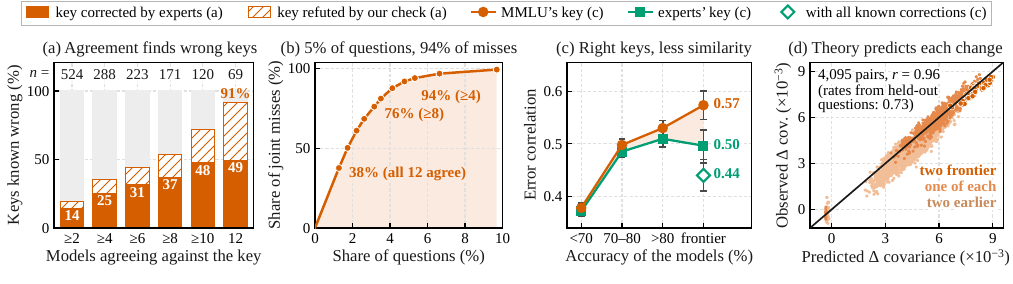}
  \caption{\textbf{Where all twelve frontier models agree against the key, \VunanLoPct\% of the keys are known to be wrong, and \XflagFourPct\% of the questions hold \XjmFour\% of their joint misses.} (a) Questions on which at least two, four, \dots, or all twelve frontier models give one answer against the key ($n$, their number), by what is known about the key (white numbers, percent corrected by experts; gray, not known wrong). We checked only where all twelve agree, so the other bars are lower bounds. (b) Share of the joint misses of two frontier models that lie on those questions. (c) Mean error correlation of two models by MMLU's key, by the experts' key and with all known corrections. (d) Fall in the error covariance of each pair of the 91 models when the \mWrongN{} keys are corrected: observed, and predicted from each model's own error rates (\cref{cor:kopt}). Intervals over questions.}
  \label{fig:keys}
\end{figure*}

\lead{Where twelve frontier models agree against the key, every key that can be settled is wrong.} They do so on \VunanAll{} questions (\cref{fig:keys}a). The experts had corrected \VunanRedux{} of these keys and passed the other \VunanLeft. For those, one of the authors, who knew both answers and searched with Claude, looked for evidence that decides between them, such as a NIST standard or a textbook (\cref{tab:sources}; four examples in \cref{tab:examples}). It refutes \VsrcWrong{} of the \VunanLeft{} keys, 27 by a quoted source and two by an argument, and supports none; \VsrcOpen{} stay open. So all \VunanSettled{} settled keys are wrong, and of the \XrecErr{} errors that a leaderboard records on the \VunanAll{} questions, at least \XrecRight{} are right answers. A blind crowd, whose workers judged one option at a time without knowing whose it was, overturned \VcrowdOv{} of the \VunanLeft{} keys, upheld \VcrowdUp{} and left \VcrowdUnd{} undecided. Corrected for the crowd's own error rates, the models are right on an estimated \VcrowdModels\% \VcrowdModelsCi{} of the \VunanLeft. The numbers below hold without the least certain verdicts, ours or the experts' (\cref{app:sources}).

\lead{Wrong keys are \XknownPctZ\% of the questions and over half of those that two frontier models both miss.} A key is known to be wrong if the experts corrected it or our check refutes it. These \XnKnown{} keys account for \VkeyFront\% \VkeyFrontCi{} of the questions that two frontier models both miss. The experts' corrections alone account for \VkeyFrontRedux\% \VkeyFrontReduxCi, and \VkeyFrontCrowd\% with the \VcrowdOv{} keys that the crowd overturned. All \XnKnown{} together account for \VbestMissKnown{} of the \VbestMiss{} errors recorded for \VbestName, the best model. A model without error would score \Vceiling\%, one point more. Of the joint misses, \XjmFour\% sit on the \XflagFourPct\% of questions where at least four models agree against the key (\cref{fig:keys}b).

\lead{Reasoning does not help.} Asked again with reasoning on, eleven of the models agree against the key on \VrUnanHi{} questions instead of \VrUnanLo, and \VrUnanHiKnown{} of these keys are known to be wrong. The two weakest gain \XrHaikuGain{} and \XrLunaGain{} points, yet two models still both miss \VrJointHi{} questions, instead of \VrJointLo, and wrong keys make up \XrKeyHiZ\% of them, instead of \XrKeyLoZ\% (\cref{app:reason}).

\begin{figure*}[t]
  \centering
  \includegraphics[width=\textwidth]{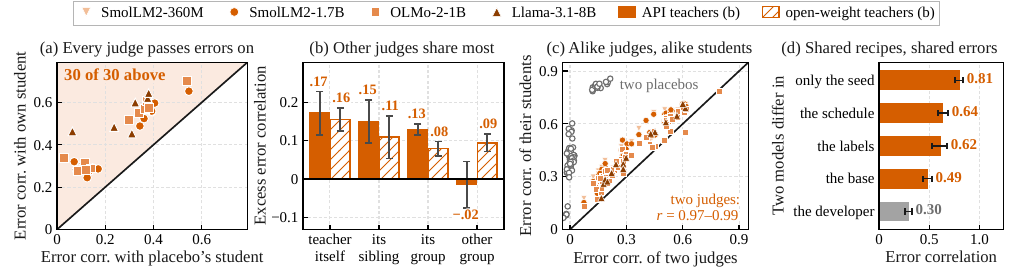}
  \caption{\textbf{Students inherit their teacher's errors, and similar teachers make similar students.} (a) Error correlation of each judge with its own student against that with the student of its placebo. (b) Correlation of a student's errors with a judge's, minus the same for the student of its teacher's placebo, by the judge's relation to the teacher; SmolLM2-1.7B, six teachers of each group, 95\% intervals across teachers. (c) Error correlation of two judges against that of their students, for all 213 pairs of judges on four base models; gray, pairs of placebos on SmolLM2-1.7B. (d) Error correlation of two public reward models by what differs between their recipes (95\% intervals).}
  \label{fig:teach}
\end{figure*}

\lead{Improvement removes a model's own errors and none of the key's.} From the weakest of the 91 models to the strongest, the error rate where the key is right falls from \XerrWeak\% to \XerrBestZ\%. Where the key is wrong it does not fall: models below 70\% accuracy are marked wrong on \XaLow\% of these questions and frontier models on \XaFront\%. Of the answers marked wrong there, \XrightLow\% are the experts' answer for the weak models and \XrightFront\% for the frontier. So one number, $a\approx0.8$ in \cref{eq:law}, gives the key's share of the errors of each of the 91 models to within \XlawMad{} points on average (\cref{fig:front}b). Each model's own error rates also predict the change in each pair's error covariance (\cref{fig:keys}d).

\lead{Correcting the key lowers the frontier's similarity most.} The experts' corrections lower the error correlation of two frontier models from \VphiOrig{} to \VphiRedux, and all known corrections to \VphiSrc{} (\cref{fig:keys}c). For pairs of the \VparNTop{} earlier models above 80\% accuracy the experts' corrections change little, from \VphiOrigHelmTop{} to \VphiReduxHelmTop. The rise in error correlation from models below 70\% accuracy to the frontier shrinks by \XrisePct\% \XrisePctM. The measure behind the finding that great models think alike discounts what accuracy alone produces \citep{goel2025great}. Its rise shrinks by \XriseCapaPct\% \XriseCapaPctM{} (\cref{app:capa}).

\lead{What remains is common to all three labs.} With all known corrections two frontier models both miss \XjointAll{} questions, instead of \XjointKey, and on \VsameFullFront\% of them they give the same wrong answer. The difficulty that earlier models share explains nearly all of the correlation of two of these from different labs (\XdiHelmPhi{} falls to \XdiHelm{} by the experts' key) and little of the frontier's (\VphiRedux{} falls to \XdiExp). The rest of the frontier explains most of it: given the errors of the third lab's models, two models of different labs correlate \XthGK{} instead of \XthK, near the \XthOneK{} that a single difficulty per question would leave (\cref{app:moremmlu}). Questions hard for the whole frontier and mistakes it has all learned would look like this.

\lead{Cleaning a benchmark nearly doubles the evidence in it.} When errors correlate $\bar\phi$ on average, $n$ models are worth $n/(1+(n-1)\bar\phi)$ independent ones \citep{kish1965survey}. By the original targets of fourteen benchmarks that \citet{vendrow2025large} cleaned by hand, 17 models are worth \cNeffOrig; by the cleaned ones, \cNeffClean. On eight of the fourteen the cleaning removes more than \XplatMost\% of the models' error covariance. On the eleven with one answer per question, dropping the ill-posed questions and correcting ten labels removes \XplatShareZ\% \XplatShareZCi{} of it, the ten labels alone \cLabels\% $[7,39]$ (\cref{app:plat}).

\section{Training preserves the teacher's mistakes}
\label{sec:taught}\label{sec:swap}\label{sec:repeat}\label{sec:why}\label{sec:public}

Training on another model's labels \citep{bai2022constitutional,lee2024rlaif,cui2023ultrafeedback} is expected to pass on its competence, while enough data averages its mistakes away as label noise. By \cref{prop:left}(ii) this holds only for unpredictable mistakes. We test it by choosing the teacher. From here on the reference is the human vote: an error is a departure from it on \swTest{} held-out pairs.

\lead{Design.} Twelve LLM judges label 15{,}000 Chatbot Arena battles, pairs of responses with a human vote \citep{chiang2024chatbot}. Six are proprietary API models, two each from the Claude, Gemini and GPT families, and six open-weight models, two each from Qwen, Phi and Granite. These are the two \emph{groups}; the two judges of a family are \emph{siblings}. The open-weight judges' labels average both orders of the two responses; the API judges' use one. Their students, reward models trained on these labels, see the same 12{,}000 pairs on one base and differ only in labels. The bases are SmolLM2-1.7B (three seeds), OLMo-2-1B, Llama-3.1-8B (one judge per family) and, without controls, SmolLM2-360M.

Two controls show what any labels of that quality would teach. A judge's \emph{placebo} is the human vote, flipped at random at the judge's own rate of disagreement, separately where the human prefers the longer and the shorter response; it has the judge's accuracy and its preference for length, and nothing else. The \emph{most similar judge} is the judge of another family closest to it in accuracy and length preference. With students of the human votes and 19 for further checks this makes \VnStud{} reward models (\cref{app:wave}).

\begin{figure*}[t]
  \centering
  \includegraphics[width=\textwidth]{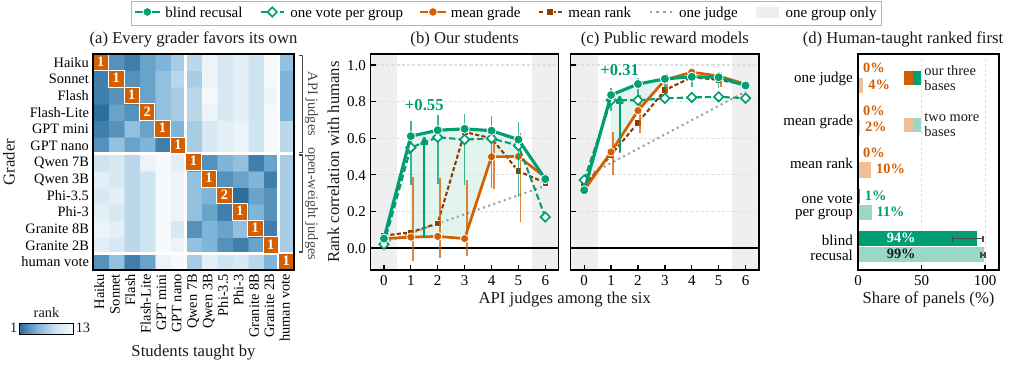}
  \caption{\textbf{An average of judges collapses with the wrong mix; rules that keep the two groups apart hold up for every mix.} (a) The rank, from 1 (dark) to 13, that each of thirteen graders (rows; six API judges, six open-weight judges, the human vote) gives each of thirteen sets of students (columns) on SmolLM2-1.7B; orange, its own. (b, c) Rank correlation with the human order for all 924 panels of six judges: our students (mean of SmolLM2-1.7B, OLMo-2-1B and Llama-3.1-8B) and nineteen public reward models. Arrows, recusal's lead over the mean grade; shaded, panels from one group, where no rule can help. (d) Share of the panels with judges from both groups that rank the human-taught students first, on these three bases and on two more. Error bars: 95\% intervals over test pairs.}
  \label{fig:grade}
\end{figure*}

\lead{Every judge passes its errors to its students.} On SmolLM2-1.7B a student's errors correlate \VownT{} with its teacher's, \nosign\VgapT{} \VgapTJ{} more than those of a student of the teacher's placebo. The difference is positive for every judge on every base, \XownAbove{} of \XownAbove{} (\cref{fig:teach}a). On pairs of similar length it is \XnlOwnT{} \XnlOwnTCi{} here, \XnlOwnO{} on OLMo-2-1B and \XnlOwnL{} on Llama-3.1-8B. No reference is needed to see it: a judge agrees with its own student on \VagOwnTD\% of the pairs and with the placebo's on \VagPlacTD\%. In \VmcPosAll{} of \VmcNAll{} cases a judge errs more like its own student than the most similar judge's.

\lead{Other judges share most of what a student inherits.} The student of a placebo already errs like every judge with the placebo's accuracy and taste for length, so we subtract its error correlation (\cref{fig:teach}b). Beyond the placebo, an API judge's student errs like its teacher (\nosign\XinApiOwnD) and the other API judges (\nosign\XinApiGroupD), not like the open-weight ones: it takes on the tendencies of a whole group. An open-weight judge's student does so on pairs of similar length (\XnlOpenGroup{} with its group against \XnlOpenOther); on all pairs the placebo, with that group's taste for length, hides it (\nosign\XinOpenGroupD{} against \nosign\XinOpenOtherD). A student errs only \nosign\VdOwnPartT{} \VdOwnPartTCi{} more like its teacher than like the sibling.

\lead{Training drops noise and turns preferences into rules.} Random flips cannot be learned, so they are not passed on. Two placebos are one teacher, the human vote, with different flips: the errors of their labels correlate \XplbL, those of their students \XplbS{} (\cref{fig:teach}c, gray). A consistent preference is passed on and sharpened. The placebo labels of the open-weight judges prefer the longer response on \VtiltLoT--\VtiltHiT\% of pairs, and their students on \VruleLoT--\VruleHiT\%. So two students on one base are almost always at least as alike as their teachers.

\lead{The more of a recipe two public reward models share, the more alike they err.} With RewardBench~2 AllenAI released reward models that differ in seed, learning schedule, preference labels and base \citep{malik2026rewardbench2}. By its references the errors of two models that differ only in the seed correlate \VladSeed, those of two developers' models \VladDev, with every other difference in between (\cref{fig:teach}d). The 142 public reward models, 102 from this release, are worth \VpoolEq{} \VpoolEqCi{} independent ones, or \VpoolRoot{} \VpoolRootCi{} once the difficulty that all developers' models share is removed. So recipes price an ensemble: eight held-out models together reach an accuracy of \XprcObs\% on average, where recipes predict \XprcRec\% and independence promises \XprcInd\% (\cref{app:public}).

\section{Averaging preserves the graders' bias}
\label{sec:meet}

A grader is a reference with systematic errors of its own, and by \cref{eq:sign1} it gives credit to every model that shares most of them. The usual remedy is a panel whose average is expected to wash the biases out. It does not: the majority vote of our twelve judges agrees with people on \pMaj\% of pairs, less than the best judge alone (\pBest\%). At equal mean accuracy, panels of five lose \VjuryCorr{} points for every 0.1 by which their judges' errors correlate more (\cref{app:public}).

\lead{Every grader favors its own students.} On SmolLM2-1.7B \VgrFirstT{} of thirteen graders (twelve judges and the human vote) rank their own students first among the thirteen sets and the other two second (\cref{fig:grade}a). Over three bases \XgrAllFirst{} of \XgrAllOf{} rank their own first. The two groups of judges order the sets almost in reverse (rank correlation \VgrRhoCrossT). A judge's \emph{credit} to a model is its grade minus the human vote's, in percentage points. The judges give their own students \nosign\VgainT{} points on average (API judges \VgainApiT, open-weight judges \VgainOpenT), more than the \XrangeT{} points between the best and the worst set. On pairs of similar length, where a taste for length hardly matters, both groups still favor their own students over their placebos', by \XlenNearApi{} \XlenNearApiCi{} and \XlenNearOpen{} \XlenNearOpenCi{} points. Public judges do the same: those of Arena-Hard-Auto \citep{li2024crowdsourced} place their own makers' chatbots \nosign\VcrDiff{} \VcrDiffCiTwo{} places higher than others'. The favor ends at close relatives: ours favor neither their makers' older chatbots nor public reward models that share their base (\cref{app:recuse}).

\begin{table*}[t]
\caption{\textbf{Blind recusal puts the best models first with \XbestFirst\% and \XpiFBlind\% of the panels, no other rule here with more than \XfirstElse\%; the rules that keep the two groups' grades apart (shaded) come closest to the human order on our students.} Panels of six with both groups: mean over the five mixes and, on the right, share of all 922 panels. Two more bases: SmolLM2-360M, where only the human-taught students are new to the analysis, and Qwen2.5-0.5B (four sets). Bottom: recusal's lead, 95\% intervals over test pairs (public models: also over models; chatbots: battles); gray, the interval includes zero.}
\label{tab:methods}
\centering\footnotesize
\setlength{\tabcolsep}{2.7pt}
\renewcommand{\arraystretch}{1.08}
\begin{tabular}{lcccccc<{\hspace{6pt}}cc}
\toprule
 & \multicolumn{6}{c}{Rank correlation with the order by human votes} & \multicolumn{2}{c}{Human-taught first (\%)} \\
\cmidrule(lr{9pt}){2-7}\cmidrule(lr){8-9}
 & our & plus the & only the & two more & \VrmN{} public & \XwildN{} Arena & our three & two more \\[-1.5pt]
Models graded by & students & placebos' & judges' & bases & reward models & chatbots & bases & bases \\
\midrule
One judge & 0.18 & 0.34 & 0.20 & 0.18 & 0.62 & 0.82 & 0 & 4 \\
Mean of all grades & 0.23 & 0.50 & 0.30 & 0.29 & 0.82 & 0.89 & 0 & 2 \\
Mean of the two group means & 0.05 & 0.57 & 0.13 & 0.12 & \textbf{0.91} & 0.90 & 0 & 0 \\
Mean of all ranks & 0.37 & 0.53 & 0.43 & 0.39 & 0.78 & 0.88 & 0 & 10 \\
Bridging-based ranking & 0.34 & 0.60 & 0.44 & 0.46 & 0.80 & 0.89 & 0 & 2 \\
\bottomrule
\end{tabular}
\end{table*}

\lead{An average is only as good as the mix of the panel.} On SmolLM2-1.7B the average of all judges grades the students of Qwen2.5-7B highest (\XexQmean) and the \emph{human-taught} students, those trained on human votes, lower (\XexHmean), although these agree with held-out votes \XexLead{} points more. We rank the students with every panel of six judges and take the rank correlation with the order by the human votes (\cref{fig:grade}b). With one to three API judges in the panel, the order by the mean grade hardly correlates with it (\XmixMeanFew), because the open-weight judges' favor is larger. With four or five it reaches \XmixMeanMany. By \cref{prop:left}(iii) an average is right when the credits cancel, which nobody can tell without human labels. On the public reward models, which our judges neither taught nor favor, it fails for a simpler reason: five judges that vote alike outvote the sixth (\cref{fig:grade}c).

\begin{algorithm}[t]
\caption{Blind recusal (example: SmolLM2-1.7B)}
\label{alg:recuse}
\begin{algorithmic}[1]
\REQUIRE the judges' labels and their grades of the models
\STATE \textbf{Split} the judges into two groups by how often their labels agree. Let $A_j$ and $B_j$ be the two groups' mean grades of model $j$.
\STATE \textbf{Assign} model $j$ to the first group if $A_j-B_j$ is at least its mean over the models, else to the second.
\STATE \textbf{Recuse:} $R_j\leftarrow B_j$ if $j$ is in the first group, else $A_j$.
\STATE \textbf{Weigh:} $w\leftarrow(1-\rho)/2$, with $\rho$ the rank correlation of $A$ and $B$ over the models.
\STATE \textbf{return} $w\,R_j+(1-w)\,\bar G_j$, with $\bar G_j$ the mean grade from all judges.
\end{algorithmic}
\vspace{3pt}\hrule height 0.4pt\vspace{4pt}
{\footnotesize\setlength{\tabcolsep}{3.2pt}
\begin{tabular}{@{}lccclc@{}}
\emph{Example:} students & \multicolumn{2}{c}{grade (\%)} & & steps & \\[-1pt]
taught by & API & open & gap & aside & result\\[1pt]
Qwen2.5-7B & \XexQapi & \XexQopen & \XexQd & open-weight & \XexQout\\
people & \XexHapi & \XexHopen & \XexHd & API & \textbf{\XexHout}\\
average set & \XexAvgA & \XexAvgB & \XexCut & & \\
\end{tabular}}
\end{algorithm}

\lead{Give judges that vote alike one vote.} The judges' labels show who votes alike: split by how often they agree, the twelve judges fall into the API and the open-weight ones. The simplest rule, \emph{one vote per group}, lets each group of judges rank all models and averages the two rankings, so that a favored model keeps half of its favor. In \emph{blind recusal} (\cref{alg:recuse}) a group steps aside for the models that it seems to favor: those for which the gap between the two groups' grades is larger than usual on its side. On five bases the gap gives all \XassAll{} sets of judges' students to their teacher's group, blind to who taught whom.

\begin{proposition}[Recusal]\label{prop:recuse}
Let the grade that a judge gives a model outside its own group be an increasing function of the model's quality $\theta$ alone. If step 2 assigns the models to their own groups, the recused grades $R_j$ order the models of each group by $\theta$, whatever favor the judges show their own group. They order all models by $\theta$, also those of neither group, if the two groups grade the models outside them alike. Without this last condition no rule that sees only the grades can: the same grades can come from opposite orders of two models of different groups.
\end{proposition}

\lead{Both rules hold up for every mix of the two groups.} For every mix the rank correlation with the human order is at least \XgrpLo{} for one vote per group and \XmixBlindLo{} for recusal on our students, and \XgrpRmLo{} and \XrmBlindLo{} on nineteen public reward models (intervals in \cref{tab:evidence}). For the mean grade it falls to \XmixMeanLo{} and \XrmMeanLo. By this measure the simpler rule already does what recusal does (\cref{tab:methods}), and where credits cancel, as with all judges on the public data, so does the plain mean (\cref{tab:full}). On our students recusal with all judges is worth about \Xvotes{} [\XvotesLo, \XvotesHi] human votes.

\begin{figure*}[t]
  \centering
  \includegraphics[width=\textwidth]{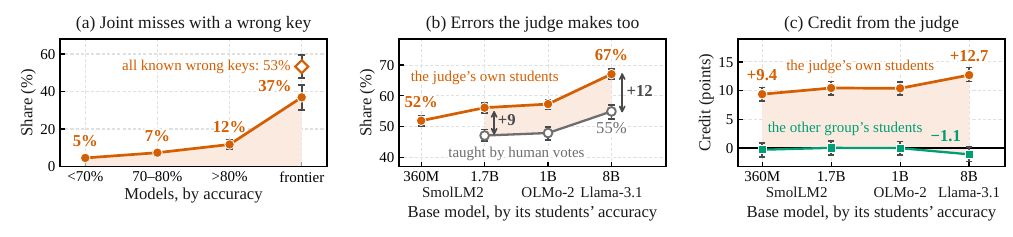}
  \caption{\textbf{Better models do not outgrow the mistakes of their evaluation.} (a) Share of joint misses on MMLU whose key the experts corrected (diamond: all known wrong keys). (b) Share of a student's errors that the judge also makes; arrows, difference in points. (c) The judge's credit. (b, c) Mean of the six judges with students on every base; 95\% intervals.}
  \label{fig:law}
\end{figure*}

\lead{Only recusal puts the best models first.} An average ranks models that neither group taught too low, because every other model has relatives among the judges. By held-out human votes the best students on every base are the human-taught ones, but no average of grades, $z$-scores or ranks puts them first on any base with any of the \XbestEach{} panels that have judges from both groups. Recusal does with \XbestFirst\% \XbestFirstCi{} of these panels of our twelve judges, one vote per group with \XbestGroupFirst\% (\cref{fig:grade}d). We designed the rule on these bases, so we filed a forecast and tested it on two more, from our pilot experiment: there it puts the human-taught students first with \XpiFBlind\% of the panels. With the students of all placebos added to the first three pools, too, its order is the closest to the human one (\XouRBlind{} \XouRBlindCi).

\lead{Recusal also finds the best of the judges' students.} The human vote, our standard, taught the best students. Without them, recusal still puts the best set first on the three smaller bases, with \XsmallBlind{} to \XnohO\% of the panels, against \XnohMeanT{} to \XnohMeanO\% for the mean grade. ``Best'' means by the votes of Arena's users; RewardBench~2 ranks the human-taught students last on two bases (\cref{app:swap2}).

\lead{Three conditions make recusal work.} \emph{Equal generosity to outside models.} On the four bases below 8B parameters the open-weight judges, who give outside models \XgapLo{} to \XgapHi{} points more, grade the human-taught students; graded by the API judges, these would come first with \XotLo{} to \XotHi\% of the panels instead of \XfirstO{} to \XfirstT\%. \emph{Equal precision.} With one response order per pair the open-weight judges' labels get noisier, and recusal falls to \XprSiBlind{} on our students and to \XprSiRmBlind{} on the public models, below the mean grade's \XprSiRmMean. \emph{A balanced pool.} With twice as many sets from API judges, recusal puts the human-taught students first with \XpoolTwo\% of the panels on SmolLM2-1.7B and OLMo-2-1B; a cut between two clusters of gaps in step 2 restores \XpoolTwoCl\% (\cref{app:graders}).

\section{Related work}
\label{sec:related}

\lead{Correlated models and judges.} LLMs err alike, more so within a provider and among accurate models \citep{kim2025correlated}, and their open-ended answers and representations converge \citep{jiang2025artificial,huh2024platonic}. Judges favor similar models \citep{goel2025great}, their own outputs \citep{panickssery2024llm,wataoka2024self}, their own family \citep{awuni2026judges} and the students of related models \citep{li2025preference}. Panels count as two to four votes \citep{kohli2026nine,hossain2026agreement} and can trail one good judge \citep{wang2026majority}. Unlabeled verdicts cannot reveal which judge is accurate \citep{shin2026voirdire}. Recusal uses what they do show, which group grades which models higher, as bridging-based ranking does \citep{wojcik2022birdwatch}. Prediction-powered inference corrects judges with some human votes \citep{angelopoulos2023prediction}.

\lead{Labels as references and as teachers.} Label errors dominate the remaining mistakes of the best models \citep{beyer2020done,northcutt2021pervasive,vasudevan2022does,gema2025mmlu}, and in diagnostic testing an imperfect reference makes independent tests look correlated \citep{gart1966comparison,vacek1985effect}. We measure the key's part of the models' \emph{shared} errors. Students take on a teacher's biases \citep{lukasik2022teacher,cloud2025subliminal} and learn through random label noise \citep{rolnick2017deep,natarajan2013learning}; much stronger ones imitate its errors less \citep{burns2024weak}. We set the teacher against a matched placebo.

\section{Discussion}
\label{sec:practice}

\lead{Better models do not outgrow the evaluation's mistakes.} The part of joint misses on wrong keys grows from \VkeyHelmLowRedux\% to \VkeyFrontRedux\% as models improve, and reasoning does not lower it. The teacher's and the grader's parts grow, too: from SmolLM2-1.7B to Llama-3.1-8B by \nosign\VtrDmh{} \VtrDmhCi{} and \nosign\VtrDgain{} \VtrDgainCi{} points (\cref{fig:law}).

\lead{Three practices follow.} \emph{Check the key where strong models agree against it.} On MMLU, the number of frontier models that agree against a key finds the experts' corrections with an AUROC of \XaucF{} \XaucFCi. The \XflagFourPct\% of questions with four or more hold \XflagFourExp{} of the \mWrongN{} corrections and \VsrcWrong{} wrong keys that the experts passed. \emph{Count evaluators by their effective number:} one trained on another recipe adds evidence, one more relative adds little. \emph{Give judges that vote alike one vote:} let each group of judges rank all models and average the rankings, or use recusal if the best model may come from neither group. Average both response orders first.

\lead{The next audit is of the teachers.} With all known corrections two frontier models' errors still correlate \VphiSrc, most of it common to the three labs. Hard questions may cause it, or shared teachers. Choosing the teachers of such models, as \cref{sec:taught} does for small ones, would tell the two apart.

Great models may well think alike. Before we conclude that they do, we should check whether they were taught alike and graded alike.

\clearpage
\section*{Impact Statement}
This paper shows that two common practices in evaluating AI systems, scoring models against fixed answer keys and validating models against the judges that taught them, credit the errors of the key and of the teacher to the models, that the key matters more as models improve, and that graders favour their own students. The results argue for auditing answer keys as models improve, for grading a model with judges unrelated to its teacher, and for naming the grader of every ranking. We release no new capable models; the reward models we train serve as measuring instruments. Human labels were collected on a crowdsourcing platform at \$0.27 per task, and every worker whose work we accepted was paid at least the US federal minimum wage of \$7.25 an hour for the time the platform recorded: where a worker's pay fell short of it, we paid the difference as a bonus. Over the 384 accepted workers the median rate is \$10.11 an hour. No personal data were retained beyond salted worker identifiers. The authors' institutional review board raised no concerns about this crowd work. We see no specific negative societal consequence beyond those common to research on evaluation methodology.

\section*{AI Disclosure Statement}
The authors directed this research, made its design decisions, and checked every result, proof, source and passage of the text. We used generative AI tools to assist with designing experiments, writing and running experiment and analysis code, searching the literature and the sources for the disputed MMLU keys, and drafting proofs, text, tables and figures. All AI-assisted outputs were reviewed and verified by the authors, who take full responsibility for the content of the paper.

\bibliography{refs}
\bibliographystyle{icml2027}

\newpage
\appendix
\onecolumn
\section{Headline numbers and scope}
\label{app:limits}\label{sec:limits}

\Cref{tab:evidence} gathers the headline numbers with their intervals. The paragraphs below give, for each group of results, the data, what the intervals resample and the range that the result covers.

\begin{table}[!htp]
\caption{\textbf{The headline numbers with their intervals.} Intervals are 95\%, resampling the models as well where marked $^{\ast}$, $t$-intervals across judges where marked $^{\ddagger}$, recipes and prompts ($^{\S}$), and Arena-Hard's prompts and chatbots ($^{\P}$). Shaded, the numbers behind the abstract. The comparisons of grading rules have their intervals in \cref{tab:methods,tab:balance,tab:more,tab:full}.}
\label{tab:evidence}
\centering\footnotesize\renewcommand{\arraystretch}{0.92}
\begin{tabular}{lrl}
\toprule
 & Estimate & 95\% interval \\
\midrule
\multicolumn{3}{@{}l}{\emph{Answer keys} (MMLU, last three rows other benchmarks; intervals resample questions)}\\
\rowcolor{warm}Keys wrong where all twelve agree, of those settled & \VunanSettled{} of \VunanSettled & \\
\quad errors recorded on these questions that are right answers & \XrecRight{} of \XrecErr & \\
Their questions' share of the error covariance (\%) & \VcovUnan & \VcovUnanCi \\
Keys the experts corrected, of those all twelve contradict (\%) & \VunanRTwelve & \VunanRTwelveCi \\
Questions with four or more frontier models against the key: share of the experts' corrections (\%) & \XflagFourExpPct & \XflagFourCi \\
Number of frontier models against a key, as a detector of the experts' corrections (AUROC) & \XaucF & \XaucFCi \\
Marked wrong where the key is wrong, mean of 91 models (\%) & \XaAll & \XaAllCi \\
\quad frontier minus models below 70\% (points) & \XaDiff & \XaDiffCi$^{\ast}$ \\
Joint misses of two models with a key the experts corrected (\%): & & \\
\quad two earlier models below 70\% accuracy & \VkeyRHelmLow & \VkeyRHelmLowCi \\
\rowcolor{warm}\quad two frontier models & \VkeyRFront & \VkeyRFrontCi \\
\rowcolor{warm}\quad two frontier models, all keys known to be wrong & \VkeyFront & \VkeyFrontCi \\
\rowcolor{warm}\quad \quad reasoning on minus lowest setting, eleven models (points) & \XrKeyD & \XrKeyDCi \\
Best model's misses on keys known wrong (\%) & \VbestShareKnown & \VbestShareKnownCi \\
Covariance removed by the experts' corrections, frontier (\%) & \VremFrontD & \VremFrontDCi \\
\quad frontier minus best earlier models (points) & \VremdD & \VremdDCi$^{\ast}$ \\
Fall in error correlation by the experts' corrections: frontier minus best earlier models & \VparKey & \VparKeyCi$^{\ast}$ \\
Rise in error correlation, models below 70\% to frontier: part the corrections remove (\%) & \XrisePct & \XrisePctM$^{\ast}$ \\
Error correlation of two frontier models by MMLU's key & \VphiOrig & \VphiOrigCi \\
\quad with all known wrong keys corrected & \VphiSrc & \VphiSrcCi \\
\quad and without the difficulty that earlier models share & \XdiKnown & \XdiKnownCi \\
\quad two labs, given the errors of the third lab's models & \XthGK & \XthGKCi \\
Correlation added by wrong keys (\cref{thm:root}) & \VkeyPartFront & \VkeyPartFrontCi \\
Covariance removed by cleaning 11 benchmarks (\%) & \cShare & \VplatShareCi \\
17 models count as (\cref{eq:neff}), fourteen benchmarks: original targets & \cNeffOrig & \XworthOCi \\
\quad cleaned targets & \cNeffClean & \XworthCCi \\
\addlinespace[2pt]
\multicolumn{3}{@{}l}{\emph{Teachers} (SmolLM2-1.7B, last four rows public models; intervals resample test pairs)}\\
Own student minus placebo-trained student (error correlation) & \VgapT & \VgapTJ$^{\ddagger}$ \\
\quad on pairs of similar length & $+$\XnlOwnT & \XnlOwnTCi$^{\ddagger}$ \\
Own student minus the most similar judge's student & \VmcGapT & \VmcGapTCi$^{\ddagger}$ \\
Student with its teacher minus with its teacher's sibling & \VdOwnPartT & \VdOwnPartTCi$^{\ddagger}$ \\
Teacher's share of a student's errors, gain 1.7B$\to$8B beyond human-vote students (points) & \VtrDmh & \VtrDmhCi \\
142 public reward models count as (\cref{eq:neff}) & \VpoolEq & \VpoolEqCi$^{\S}$ \\
\quad with the difficulty common to all developers removed & \VpoolRoot & \VpoolRootCi$^{\S}$ \\
\VpriceN{} held-out ensembles: error of the accuracy forecast from recipes (points; range over ten splits) & \VpriceMae & \XprcLo{} to \XprcHi \\
\quad excess of the forecast that assumes independent errors & $+$\VpriceIndep & \XprcIndLo{} to \XprcIndHi \\
\addlinespace[2pt]
\multicolumn{3}{@{}l}{\emph{Graders}}\\
A judge's credit to its own students (points) & \VgainT & \VgainTJ$^{\ddagger}$ \\
\quad beyond the whole range of quality among the students (points) & \XoverT & \XoverTCi \\
\quad growth 1.7B$\to$8B, six judges (points) & \VtrDgain & \VtrDgainCi \\
Graders that rank their own students first, three bases & \XgrAllFirst{} of \XgrAllOf & \XgrAllCi \\
Rank correlation of the two groups' orders, SmolLM2-1.7B & \VgrRhoCrossT & \VgrRhoCrossTCi \\
Public: own maker's minus others' chatbots (places) & \VcrDiff & \VcrDiffCiTwo$^{\P}$ \\
Majority vote of the twelve judges minus the best judge (points of agreement with people) & \XmajD & \XmajDCi \\
Panels of five: points lost per 0.1 of error correlation, at equal mean accuracy & \VjuryCorr & \XjuryCi \\
\rowcolor{mint}Panels of six that put our best model first (\%): blind recusal & \XbestFirst & \XbestFirstCi \\
\quad mean of the grades & \XbestMean & \XbestMeanCi \\
\rowcolor{mint}\quad blind recusal, two more bases & \XpiFBlind & \XpiFBlindCi \\
Panels of six judges, the mix with the lowest rank correlation: & & \\
\quad our students: mean of the grades & \XloRMean & \XloRMeanCi \\
\quad our students: one vote per group & \XloRGroup & \XloRGroupCi \\
\quad our students: blind recusal & \XloRBlind & \XloRBlindCi \\
\quad public reward models: mean of the grades & \XloRMeanRm & \XloRMeanRmCi$^{\ast}$ \\
\quad public reward models: one vote per group & \XloRGroupRm & \XloRGroupRmCi$^{\ast}$ \\
\quad public reward models: blind recusal & \XloRBlindRm & \XloRBlindRmCi$^{\ast}$ \\
A judge's credit to its own beyond its placebo's students, similar lengths (points): & & \\
\quad API judges & \XlenNearApi & \XlenNearApiCi \\
\quad open-weight judges & \XlenNearOpen & \XlenNearOpenCi \\
Blind recusal's worth in human votes & \Xvotes & [\XvotesLo, \XvotesHi] \\
\bottomrule
\end{tabular}
\end{table}

\paragraph{MMLU: models and questions.} The twelve frontier models are one per tier of each lab's current line, four each from Anthropic, Google and OpenAI (versions 5.2 and 5.5, 3.8 and 4, 6 to 6.2), so the comparison of labs in \cref{app:mmlu} also compares generations. They answered with no examples at their lowest reasoning setting, and again with reasoning on, eleven of them with an answer to every question (\cref{app:reason}). HELM asked its 79 earlier models with five examples. Correcting the keys changes each group's error correlation within its own setting, and the key's part in the difference between the groups is that change. The questions are the 5{,}406 that MMLU-Redux marked as sound or re-keyed with a stated correction. A model that has memorized a wrong key answers with it and so does not miss that question by MMLU's key: memorized keys work against our counts.

\paragraph{MMLU: what counts as a wrong key.} The \VnWrongAll{} known wrong keys are the \mWrongN{} that MMLU-Redux's experts re-keyed, taken as given in every count, and the \VsrcWrong{} that our check refutes. Every comparison between groups of models, the panels of four in \cref{app:mmlu} among them, uses the experts' corrections alone, an audit of every question that did not select questions by how models answer them; an audit of only the questions on which models disagree with the key would bias such a comparison \citep{begg1983assessment,hadgu1996discrepancy}. The \VsrcWrong{} further keys enter the numbers of the frontier models only. Our check covers every one of the \VunanLeft{} questions on which all twelve contradict a key that the experts kept, and no others. One author reached the verdicts, knowing the key, the experts' verdict and the models' answer, and searched for pages with a generative AI tool (Claude, from the lab that also built four of the twelve models); \cref{tab:sources} quotes every passage with its address, so that a reader can check each verdict. \VsrcQuoted{} rest on a quoted passage from a reference work, a textbook, a government or university page or the text that the question cites, \VsrcProof{} on a derivation and \VsrcLogic{} on a contradiction inside the key's own option; \VsrcOpen{} questions stay open because no source that we found decides them. So the key is wrong on at least \VunanWrong{} and at most all \VunanAll{} of the unanimous questions. The models' answer is right on \VunanModelsRight{} of the \VunanWrong: on \VsrcFlawed{} of the \VsrcWrong{} no option is fully right, and it is void under the corrected key; on one other question the experts chose an option that is neither the key nor the models'. The crowd check is a second, blind instrument: three labels per question, ten control questions, and 20 of its 135 labels cite an AI or search page or no page. On eight of the experts' \mWrongN{} corrections all twelve frontier models keep the old key, and published sources side with it on five (\cref{tab:eight}); \cref{app:sources} gives the main numbers without the eight.

\paragraph{MMLU: uncertainty and measures.} Intervals resample questions. Comparisons between groups of models also resample models (marked $^{\ast}$ in \cref{tab:evidence}): each draw resamples the models within each group and the questions, both with replacement, and recomputes every statistic of every pair; the three labs are fixed. A set of questions carries a share of the covariance that can be negative (questions that only one model of a pair misses lower it), and the shares of disjoint sets that together hold every question add up to one. The share of a group's joint misses whose key the experts corrected rises with accuracy because the other joint misses fall: the corrected-key joint misses per pair differ by \VcntRd{} \VcntRdCi{} between frontier models and earlier models below 70\% accuracy. \Cref{eq:forced} is exact when models err independently given whether the key is wrong. At the measured rates it is the between-$F$ term of the law of total covariance of the measured errors, which also holds the part due to the flawed items being harder; the part that the wrong keys add, by \cref{thm:root}, is \VkeyPartFront{} of the frontier pairs' \VbetweenFront{} (\cref{tab:evidence,tab:phi}). The corrections remove \XrisePct\% of the rise in error correlation, \XrisePctCi{} with the models fixed and \XrisePctM{} with models resampled, too. With both resampled, frontier models and earlier models above 80\% accuracy differ by \VparGapO{} \VparGapOCi{} by the original key and \VparGapR{} \VparGapRCi{} by the experts' key.

\paragraph{Teachers.} The students that have controls are reward models of 1B to 8B parameters (SmolLM2-1.7B, OLMo-2-1B and Llama-3.1-8B, fine-tuned with LoRA) trained on one preference task; they agree with the human vote on \VaccLoT--\VaccHT\% of test pairs on SmolLM2-1.7B, \VaccLoO--\VaccHO\% on OLMo-2-1B and \VaccLoL--\VaccHL\% on Llama-3.1-8B, and the length rule alone on \VaccRule\%. There are three seeds per judge and three draws of each placebo on SmolLM2-1.7B and one of each on OLMo-2-1B; Llama-3.1-8B has one student and one placebo draw for six of the twelve judges, one of each family, so its numbers are means over six judges. Students on SmolLM2-360M are trained in full, without placebo-trained counterparts. Intervals resample test pairs with the twelve judges fixed; $t$-intervals across the judges are given where marked. Errors are counted against one human vote per pair; every contrast is between students scored against the same vote, and plain agreement, which needs no reference, gives the same results.

The placebo matches a judge's accuracy and its preference for length, and its flips cannot be learned; the most similar judge (\cref{app:graders}) matches the two as closely as twelve judges allow, and its labels can be learned. The contrast with the placebo-trained student therefore measures what a student learns from its teacher beyond those two: a judgment of content, or a learnable trait such as a preference for a format or for refusals. The contrast with judges of other families, whose labels can be learned but are not matched, is \VgapOtherT{} \VgapOtherTCi, close to that with the placebo. Most of what passes is shared: from an API teacher with its sibling and the other API judges, from an open-weight teacher with the judges of both groups (\cref{fig:teach}b); the part that belongs to the teacher alone is \VdOwnPartT{} \VdOwnPartTCi. The two groups also differ in protocol. The open-weight judges read each pair in both presentation orders, and an API judge's students learned from its labels in one, so a preference for a position enters these labels as noise. The contrast with a judge of another family is therefore small for the API judges on all test pairs (\VapiAllT{} \VapiAllTCi) and \VapiConsT{} \VapiConsTCi{} on the pairs where the judge gives one verdict in both orders. Students trained on order-averaged labels show the same two margins (\VapiB{} and \VapiConsB; \cref{app:wave}).

\paragraph{Graders.} A grader re-scores the same students with another source of labels; it changes no model. The count of graders that rank their own students first, \VgrFirstT{} of thirteen on SmolLM2-1.7B, has a 95\% interval over test pairs of \VgrFirstTCi{} and the count of different sets ranked first \VgrChampTCi; on OLMo-2-1B the count is \VgrFirstO{} of thirteen \VgrFirstOCi{} and on Llama-3.1-8B, with one seed and six judges, \VgrFirstL{} of seven. Of the \VgainTPlain{} points that a judge credits its own students, \VgainKindT{} are also given to the students of another judge of the same group; the split into two groups follows both how the judges are related and how their labels were collected, and \cref{tab:protocol} repeats the comparison of graders with one protocol for all. The public test of a judge's favor uses the verdicts of one benchmark, four judges of four makers and 19 chatbots, scored by public Arena strengths that pool battles of two periods. The favor needs a close tie: a judge's own students or, for the judges of Arena-Hard, their makers' chatbots of the time, not a shared base model, a labeler of the same family or older chatbots of the maker (\cref{app:recuse}).

\paragraph{Blind recusal.} The rule uses no human labels and no knowledge of who taught whom. It works with judges from two groups whose labels differ and are equally precise (\cref{tab:protocol}) and that are about equally generous to models of neither group, and with a pool of models of which API judges taught some and not most (\cref{app:graders,fig:pools,tab:onesided}). Its lead in rank correlation is on panels that are not balanced between the groups; on a balanced panel averaging ranks does as well (\cref{tab:mix,tab:ways}), and on the public reward models so does equal weight for the two groups (\cref{tab:more}); with all judges it matches the mean of the grades on every public set (\cref{tab:recpub}), where the groups order the models alike and the rule gives recusal little weight. Its lead in finding the best model is measured on our students, on the three bases on which we designed it and on two others (\cref{tab:place,tab:pilot,tab:robust}); on the public reward models it improves the order and not the first pick. All panels draw on the same twelve judges, which the intervals hold fixed. The lead of recusal by group, which knows each student's teacher, over the best single judge, picked with the human labels, is \VrecMinusBest{} \VrecMinusBestCi{} averaged over the three bases (positive in \VrecAboveBestShare\% of resamples), against \VrecGain{} \VrecGainCi{} over one judge. The standard is one human vote per pair. It ranks its own students first, as other graders do, and RewardBench~2 orders the students differently (\cref{app:swap2}). Its order of the sets of students agrees with itself across halves of the test pairs at rank correlation \VrecCeilO{} to \VrecCeilL{} (\cref{tab:recuse}); on the twelve sets of judges' students on SmolLM2-360M, which it orders least reliably (\VrecCeilS), recusal does no better than averaging all judges.

\paragraph{Ethics.} Crowd workers were paid \$0.27 per task. We compared every worker's pay with the time the platform recorded and paid the difference to the US federal minimum wage of \$7.25 an hour as a bonus, so that all 384 workers whose work we accepted were paid at least that rate (median \$10.11 an hour; total pay over total time \$11.42). The tasks of round 6 took longer than estimated, and its 135 workers also received a bonus of \$0.10 each. One worker of round 2 missed an attention check and gave 40 answers in 3 to 43 seconds each; that work was rejected and not paid. The authors' institutional review board raised no concerns about this crowd work.

\FloatBarrier
\section{More results}
\label{app:more}

This section gives results that support the main text without being needed to follow it: what a reference adds on MMLU (\cref{app:moreroot}), what a student inherits and why (\cref{app:moreinherit}), the base model as a second teacher (\cref{app:moretwo}), why the effect of an API judge looks smaller against another judge (\cref{app:moreapi}), what a pool of correlated evaluators is worth (\cref{app:morepool}), hand-cleaned benchmarks (\cref{app:moreplat}) and open-ended answer grading (\cref{app:moreqa}).

\subsection{What a reference adds, on MMLU}
\label{app:moreroot}

\Cref{thm:root} splits what a reference adds to the covariance of two models' errors; the same law of total covariance, applied to the measured errors alone, gives \cref{prop:monotone}. On MMLU the first term of \cref{eq:root} is small: \VwithinFront{} for two frontier models, in units of their error correlation by MMLU's key, against \VkeyPartFront{} for the second.

\paragraph{On MMLU.} Correcting the keys that MMLU-Redux's experts corrected removes \VcovRedux\% \VremFrontCi{} of the frontier models' error covariance, against \VcovReduxHelm\% \VcovReduxHelmCi{} for earlier models above 80\% accuracy (intervals over questions). For the frontier models, correcting the keys that published sources show wrong as well removes \VcovSrc\% \VcovSrcCi, and the correlation of two frontier models falls to \VphiSrc{} \VphiSrcCi. From each model's own rates, \cref{cor:kopt} reproduces the effect of the experts' corrections on all \mPairs{} pairs of the 91 models at $r=\mFitR$ (\cref{app:mmlu}).

\subsection{What a student inherits}
\label{app:moreinherit}

\Cref{thm:inherit} describes the Bayes classifier of the teacher's labels; a finite student approaches it without reaching it. A consistent preference becomes a rule: the placebo labels of the open-weight judges prefer the longer response on \VtiltLoT--\VtiltHiT\% of pairs, by construction and for no other reason, and the students trained on them on SmolLM2-1.7B prefer it on \VruleLoT--\VruleHiT\%. Two placebos, which share nothing but the human vote and, for two open-weight judges, that preference, agree on \VplAgT\% of pairs on average, their students on \VplStAgT\%.

\paragraph{Resemblance is passed on.} If noise is dropped, what two students owe to their teachers is how alike the teachers' tendencies are. Across the 66 pairs of judges, the error correlation of two students follows that of their two teachers at $r=\VpairRT$ with a slope of \VslopeT{} on SmolLM2-1.7B, at $r=\VpairRO$ with a slope of \VslopeO{} on OLMo-2-1B, and across the \VpairNL{} pairs of 8B students at $r=\VpairRL$ with a slope of \VslopeL{} (\cref{fig:teach}c). Much of this spread is the difference between the API judges and the open-weight judges; within a group the rate at which differences pass on is lower, with slopes of \XinSlopeT{} on SmolLM2-1.7B, \XinSlopeO{} on OLMo-2-1B, \XinSlopeS{} on SmolLM2-360M and \XinSlopeL{} on Llama-3.1-8B once each group's mean is removed.

\begin{figure*}[t]
  \centering
  \includegraphics[width=\textwidth]{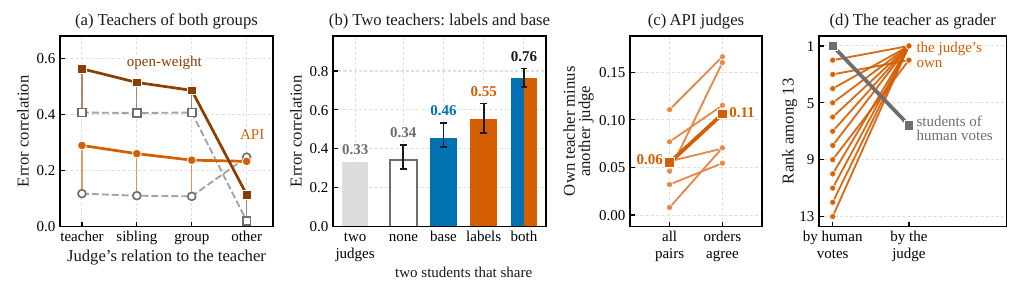}
  \caption{\textbf{Shared labels and a shared base both make two students alike, and each judge ranks its own students at or near the top} (SmolLM2-1.7B unless said). (a) Error correlation of a student with a judge by the judge's relation to the student's teacher, for open-weight and API teachers; dashed, the students of the teachers' placebos. (b) Mean error correlation of two judges, and of two students by what they share: nothing, the base model, the labels, or both (students on two bases; 95\% intervals over judges). (c) The six API judges: error correlation of a student with its own teacher minus that with a judge of another family, on all test pairs and on the pairs where the teacher gives one verdict in both presentation orders; squares, the mean. (d) Rank of each judge's students among the thirteen sets by the human vote and by that judge, and of the students of human votes by the human vote and, on average, by the judges.}
  \label{fig:taught}
\end{figure*}

\subsection{Two teachers: the labels and the base}
\label{app:moretwo}\label{sec:two}

The regression of students' on teachers' correlations has an intercept. Students that share a base model share \VicptT{} on top of what their teachers share (\VicptO{} on OLMo-2-1B), so two students on one base are more alike than their teachers in \VaboveT{} of 66 pairs (\VaboveO{} on OLMo-2-1B). With students on two base families the two sources separate (\cref{fig:taught}b). Two students that share neither labels nor base have an error correlation of \VttNoneTO, as much as two judges (\VpairTeach). Shared labels raise it to \VttLabTO, a shared base to \VttBaseT, and both to \VttBoth: the labels add \VttLabelAcross{} \VttLabelAcrossCi, the base \VttBaseOther{} \VttBaseOtherCi, and the two together \VttInter{} more than their sum (intervals resample the twelve judges; all students share their training pairs and the reference, those of one seed their order, too, and ``both'' is two seeds on SmolLM2-1.7B). A student has two teachers: the judge that wrote its labels and the model it was built on. All students also share the human vote as their reference, whose own errors enter every one of these correlations (\cref{thm:root}).

One model with these parts (the judges' tendencies, passed on at a rate per judge and per base; a component per base; one per teacher and base) fits the \VvcN{} error correlations among the twelve judges and \VvcStud{} students, which range from \VvcMin{} to \VvcMax, with a mean absolute residual of \VvcJJ{} between judges, \VvcSJ{} between students and judges and \VvcSS{} between students (\VvcPar{} parameters, fitted to these correlations; \cref{app:wave}).

\subsection{Why an API judge's effect looks smaller against another judge}
\label{app:moreapi}

Against its placebo-trained student a judge's own student stands out as much for the API judges (\VgapTApi) as for the open-weight judges (\VgapTOpen). Against another judge the margin is large for the open-weight judges (\VownTOpen{} against \VotherTOpen) and looks faint for the API judges (\VownTApi{} against \VotherTApi), and part of that is measurement. The open-weight judges were asked in both presentation orders and their labels average the two. The students of an API judge learned from its labels in the stored order; asked again with the order swapped (Claude and GPT models at the API's default sampling, Gemini at temperature 0; \cref{app:repro}), an API judge prefers the other response on \VflipLo--\VflipHi\% of pairs, depending on the judge. Such a change mixes a preference for a position with sampling noise, and a reward model scores each response on its own and can learn neither: a student sides with its teacher's label on \VfollowIncT\% of these test pairs and on \VfollowConsT\% of the others. On the test pairs where an API judge gives one verdict in both orders, the margin of its own student over another judge doubles, from \VapiAllT{} to \VapiConsT{} \VapiConsTCi{} (\cref{fig:taught}c), and from \VapiAllO{} to \VapiConsO{} on OLMo-2-1B. At 8B the margin is plain on all test pairs: the students of the API judges share \VownLApi{} with their teacher and \VotherLApi{} with another judge.

\subsection{What a pool of correlated evaluators is worth}
\label{app:morepool}\label{sec:families}

If $n$ evaluators have errors of equal variance and mean pairwise correlation $\bar\phi>0$, their mean has the error variance of the mean of
\begin{equation}
\neff=\frac{n}{1+(n-1)\bar\phi}\;\le\;\frac1{\bar\phi}\label{eq:neff}
\end{equation}
independent evaluators \citep{kish1965survey}. Counted against the benchmark's references, the 142 public reward models of 17 developers are worth \VpoolEq{} \VpoolEqCi{} independent ones (\cref{app:public}). Measured against the human vote, the twelve judges of our experiment count by \cref{eq:neff} as \VneffJ{} \VneffJCi{} independent judges, and one student of each on one base as \VneffST{} on SmolLM2-1.7B and \VneffSO{} on OLMo-2-1B: the students share a base, a second teacher. On the 14{,}954 pairs that carry all twelve labels, the majority vote of the twelve judges agrees with the human vote on \pMaj\% of pairs, less than their best member there (Claude Sonnet~5.5, \pBest\%); on the \swTest{} test pairs the best judge is Gemini 3.6 Flash, at 75.4\%.

\subsection{Hand-cleaned benchmarks}
\label{app:moreplat}\label{sec:plat}

Platinum benchmarks re-examined by hand every item of fifteen saturated benchmarks that some frontier model got wrong \citep{vendrow2025large}, and from their public cache we score 17 models of eight labs, on the fourteen with stored outputs, against the original and the cleaned targets. On the eleven sets with one answer per question, \cFlawed{} of \cItems{} items are flawed, \cWrongN{} with a wrong label and \cIllN{} ill-posed. With the ill-posed questions removed from the item set, correcting the wrong labels removes \cLabels\% \VplatLabelsCi{} of the models' error covariance, about as much as correcting the experts' keys removes on MMLU (\VcovRedux\%); with the ill-posed questions, the flawed items account for \cShare\%, \cArith\% on the five arithmetic sets and \cLogic\% on the six of logic and tables; each model's own error rates alone (\cref{cor:kopt}) give \cKopt{} of the \cShare{} points. Cleaning the targets, which corrects the wrong labels and removes the ill-posed questions, raises what the 17 models are worth from \cNeffElevenOrig{} independent models to \cNeffElevenClean{} on these eleven sets (\cref{app:plat}). Cleaning removes \cShare\% \VplatShareCi{} of the error covariance on the eleven sets, and over all fourteen sets the 17 models amount to \cNeffOrig{} independent models by the original targets and \cNeffClean{} by the cleaned ones (\cref{eq:neff}): cleaning a benchmark nearly doubles the independent evidence in its leaderboard.

\subsection{Open-ended answer grading}
\label{app:moreqa}\label{sec:qa}

Graders judge 6{,}513 answers to quiz questions against a reference that accepts an answer if a string key matches or a Claude model reading the key accepts it, and crowd workers looked sampled answers up (\cref{app:human}). Where Claude Opus~5.5 or Fable~5.2 disagrees with the reference, people side with the grader on \aSide{} of \aSideOf{} settled answers. The reference is wrong, with both graders right, on \aInfl\% of all answers, which inflates the graders' shared error as \cref{cor:sign} predicts. A reference of the graders' own family also hides errors (\cref{eq:sign}). On answers where the reference and both graders agree, panels of five new workers found all three wrong \aUp{} times, every time among the \aUpOf{} answers on which judges of other labs dissent and never among the \aNoneOf{} others (Fisher's exact test, $p=\aP$).

\FloatBarrier
\section{Proofs}
\label{app:proofs}

\subsection{Statements that the main text uses in short form}
\label{app:statements}

Let $F$ mark the items on which the reference is wrong, a share $\eta$. Write $C^m_{jl}$ and $C^e_{jl}$ for the covariances of two models' errors against the reference and against the truth, and $C^{m|F}_{jl}$, $C^{e|F}_{jl}$ for the same over the flawed items.

\begin{lemma}[What a reference adds]\label{thm:root}
For every pair, with no assumption on how models and reference depend on one another,
\begin{equation}
C^m_{jl}-C^e_{jl}=\eta\,\big[C^{m|F}_{jl}-C^{e|F}_{jl}\big]+\eta(1-\eta)\big[\Delta^m_j\Delta^m_l-\Delta^e_j\Delta^e_l\big],\label{eq:root}
\end{equation}
where $\Delta^m_j=\E[m_j\mid F{=}1]-\E[e_j\mid F{=}0]$ and $\Delta^e_j=\E[e_j\mid F{=}1]-\E[e_j\mid F{=}0]$; off the flawed items $m_j=e_j$.
\end{lemma}

\Cref{eq:root} is the law of total covariance over $F$. Its second term is a mean shift: on the flawed items each model's measured error rate jumps from its ordinary level to the rate at which it departs from the reference, and errors that jump on the same items are correlated even when the models are otherwise independent. This term needs only each model's own error rates, and the first is zero when models err independently given $F$. With two options, what a reference adds has a sign.

\begin{corollary}[Inflate or hide]\label{cor:sign}
With two options and $q_j=\E[e_j\mid F{=}1]$, the share of the flawed items on which model $j$ sides with the reference, \cref{eq:sign1,eq:sign} hold. A reference inflates the error and the shared error of models that leave its errors ($q_j<\tfrac12$, $q_j+q_l<1$) and hides those of models that follow them.
\end{corollary}

\begin{proposition}[A wrong key forces more correlation on better models]\label{prop:monotone}
Let $0<\eta<1$ and let two models err independently given $F$. Let $x_j=\E[e_j\mid F{=}0]$ be model $j$'s error rate where the reference is right and $a_j=\E[m_j\mid F{=}1]$ the rate at which it departs from the reference where the reference is wrong, with $x_j<a_j$ for both models. Their measured errors have correlation
\begin{equation}
\phi^F_{jl}=\frac{\eta(1-\eta)\,(a_j-x_j)(a_l-x_l)}{\sqrt{\bar m_j(1-\bar m_j)\,\bar m_l(1-\bar m_l)}},\label{eq:forced}
\end{equation}
with $\bar m_j=(1-\eta)x_j+\eta a_j$. It is strictly decreasing in $x_j$ and in $x_l$, strictly increasing in $a_j$ and in $a_l$, and equal to one at $x_j=x_l=0$, $a_j=a_l=1$.
\end{proposition}

A model improves by lowering $x$ and by raising $a$, and each step raises the correlation that the key forces between it and every other model. Two models that never err have error correlation exactly one against a flawed key, because every miss they have left is the key's. The numerator is the covariance that an imperfect reference induces between two tests that are independent given the truth \citep{vacek1985effect}; \cref{prop:monotone} gives the direction in which it moves as models improve.

\begin{lemma}[What a student inherits]\label{thm:inherit}
Let a teacher label an item with features $z$ by $\ell\in\{-1,1\}$, and let $t(z)=\E[\ell\mid z]\ne0$ be its \emph{tendency}. The student that predicts the teacher's label best is $s(z)=\operatorname{sign}t(z)$. Hence (i) \emph{noise is dropped}: flipping each label independently with a probability below one half leaves the student unchanged; (ii) \emph{a consistent preference becomes a rule}: a response that the teacher prefers with probability above one half at every item of a set is preferred by the student on all of it; (iii) two teachers whose tendencies agree in sign have the same student, however often their labels disagree.
\end{lemma}

\paragraph{What each statement takes as given.} \Cref{eq:three} is an identity for two options. \Cref{thm:root} is the law of total covariance; \cref{prop:monotone,cor:kopt} take models to err independently given $F$, and \cref{cor:shareup} replaces this by a bound on how the models' errors correlate where the reference is right and by uncorrelated errors on the flawed items. \Cref{thm:inherit} is the Bayes classifier of the teacher's labels; a finite student takes on the part of the tendency that it can represent and that its data reveal. \Cref{prop:recuse} takes a judge's grade of a model outside its group to depend on the model's quality alone, and orders models across the two groups when the groups grade outsiders alike; \cref{app:graders} measures how far they do.

\subsection{Proofs}

\paragraph{\Cref{prop:left}.} (i) A recorded error falls on a wrong key with probability $\eta a$ and on a right one with probability $(1-\eta)x$, which gives \cref{eq:law}, and $s(x)\to1$ as $x\to0$ while $a$ is bounded away from zero. For two models let $K_{jl}=\eta\,C^{m|F}_{jl}+\eta(1-\eta)(a_j-x_j)(a_l-x_l)$ be the part of the covariance of their recorded errors that the wrong keys account for, within the questions with a wrong key and through the difference in level between them and the others; by the law of total covariance the rest is $(1-\eta)C^{e|F=0}_{jl}$, whose size is at most $(1-\eta)\sqrt{x_jx_l}$ by the Cauchy--Schwarz inequality. If $C^{m|F}_{jl}\ge0$ and $x<a$ for both models, then $K_{jl}\ge\eta(1-\eta)(a_j-x_j)(a_l-x_l)$, so the share of the wrong keys is at least
\[
1-\frac{\sqrt{x_jx_l}}{\eta(a_j-x_j)(a_l-x_l)+\sqrt{x_jx_l}}
\]
whenever the covariance is positive, and it tends to one as $x_j,x_l\to0$ with $a_j,a_l$ bounded away from zero; \cref{cor:shareup} gives the sharper bound for models whose errors on the other items have correlation at most $\rho$. The share that the questions with a wrong key \emph{carry}, the sum over those questions that \cref{app:stats} defines, has $\eta\,C^{m|F}_{jl}+\eta(1-\eta)^2(a_j-x_j)(a_l-x_l)$ in place of $K_{jl}$ and tends to a limit of at least $1-\eta$. (ii) is \cref{thm:inherit}. (iii) The mean grade of $n$ judges is $\theta_j+\frac1n\sum_gc_{gj}+\frac1n\sum_g\varepsilon_{gj}$, and the last term has variance at most $\sigma^2/n$ when every $\varepsilon_{gj}$ has variance at most $\sigma^2$. If the mean credit tends to $\bar c_j$, the mean grade tends to $\theta_j+\bar c_j$ in probability, and model $j$ is placed above model $l$ in the limit exactly when $\theta_j-\theta_l>\bar c_l-\bar c_j$. If the credits do not depend on the qualities and $\bar c_l>\bar c_j$ for some pair, qualities with $0<\theta_j-\theta_l<\bar c_l-\bar c_j$ are ordered wrongly, so the order is right for every pair of qualities only if the mean credit is the same for all models. Credits that change with quality can leave the order intact: if the errors of judges and models are independent, \cref{eq:sign1} gives the credit $\eta(1-2\theta_j)$, and $\theta_j$ plus this credit still increases with $\theta_j$ when $\eta<1/2$. \qed

\paragraph{\Cref{thm:root}.} For any $X,Y$ the law of total covariance over $F$ gives
\[
\Cov(X,Y)=(1-\eta)\Cov_0(X,Y)+\eta\Cov_F(X,Y)+\eta(1-\eta)\big(\E[X\mid1]-\E[X\mid0]\big)\big(\E[Y\mid1]-\E[Y\mid0]\big),
\]
with $\Cov_0$ the covariance over unflawed items. Apply it to $(m_j,m_l)$ and to $(e_j,e_l)$ and subtract. On unflawed items $m=e$, so the $\Cov_0$ terms cancel and $\E[m_j\mid0]=\E[e_j\mid0]$, which gives \cref{eq:root}. \qed

\paragraph{\Cref{cor:sign}.} With two options $m_j=1-e_j$ on flawed items, so $m_j-e_j=1-2e_j$ there and $m_j=e_j$ elsewhere; taking expectations gives \cref{eq:sign1}. Likewise $m_jm_l-e_je_l=(1-e_j)(1-e_l)-e_je_l=1-e_j-e_l$ there, and $m_jm_l=e_je_l$ elsewhere. Taking expectations gives \cref{eq:sign}; the two products are the indicators of ``both right'' and ``both wrong''. \emph{Covariances.} With two options the first term of \cref{eq:root} vanishes, since $\Cov(1-e_j,1-e_l)=\Cov(e_j,e_l)$ on the flawed items, and the second gives, with $c_j=\E[e_j\mid F{=}0]$, $d_j=q_j-c_j$ and $b_j=1-2c_j$,
\[
\Cov(m_j,m_l)-\Cov(e_j,e_l)=\eta(1-\eta)\big[(b_j-d_j)(b_l-d_l)-d_jd_l\big]=\eta(1-\eta)\,b_jb_l\Big[1-\frac{d_j}{b_j}-\frac{d_l}{b_l}\Big]
\]
exactly. For $c_j<1/2$ this is the statement of the corollary with $q_j$ replaced by the model's \emph{excess} error on the flawed items, $(q_j-c_j)/(1-2c_j)$. \qed

\begin{corollary}[From each model's own rates]\label{cor:kopt}
With $K$ options, let $k_j$ be the probability that $j$ picks the reference's answer on a flawed item and $q_j$ that it misses the true one. If models choose independently given $F$, the reference adds to their error covariance
\begin{equation}
\eta\big[(1-k_j)(1-k_l)-q_jq_l\big]-\big(\bar m_j\bar m_l-\bar e_j\bar e_l\big),\label{eq:kopt}
\end{equation}
where $\bar m$ and $\bar e$ are the two error rates.
\end{corollary}

\paragraph{\Cref{cor:kopt}.} Write $a_j=\E[m_j\mid F{=}1]=1-k_j$, $b_j=\E[e_j\mid F{=}1]=q_j$ and $c_j=\E[e_j\mid F{=}0]$. Under independence given $F$ the first term of \cref{eq:root} is zero and the second is $\eta(1-\eta)[(a_j-c_j)(a_l-c_l)-(b_j-c_j)(b_l-c_l)]$. Expanding, with $\bar m_j=\eta a_j+(1-\eta)c_j$ and $\bar e_j=\eta b_j+(1-\eta)c_j$, this equals $\eta(a_ja_l-b_jb_l)-(\bar m_j\bar m_l-\bar e_j\bar e_l)$, which is \cref{eq:kopt}. \qed

\paragraph{\Cref{prop:monotone}.} Under independence given $F$ the first term of the law of total covariance vanishes for the measured errors, so $\Cov(m_j,m_l)=\eta(1-\eta)\,(\E[m_j\mid1]-\E[m_j\mid0])(\E[m_l\mid1]-\E[m_l\mid0])=\eta(1-\eta)(a_j-x_j)(a_l-x_l)$, because $m=e$ where the reference is right; and $\Var(m_j)=\bar m_j(1-\bar m_j)$ with $\bar m_j=(1-\eta)x_j+\eta a_j$. Hence \cref{eq:forced}, which is $\eta(1-\eta)\,g(x_j,a_j)\,g(x_l,a_l)$ with $g(x,a)=(a-x)/\sqrt{\bar m(1-\bar m)}$, and $g>0$ for both models because $x<a$. It suffices to study $g$. Write $v=\bar m(1-\bar m)$; then $\partial\bar m/\partial x=1-\eta$ and $a-\bar m=(1-\eta)(a-x)$, so
\[
\frac{\partial g}{\partial x}=-\frac{2v+(a-x)(1-\eta)(1-2\bar m)}{2v^{3/2}}=-\frac{2\bar m(1-\bar m)+(a-\bar m)(1-2\bar m)}{2v^{3/2}}=-\frac{\bar m(1-2a)+a}{2v^{3/2}}.
\]
If $a\le\frac12$ the numerator $\bar m(1-2a)+a$ is positive. If $a>\frac12$ it is positive whenever $\bar m<a/(2a-1)$, and $x<a$ gives $\bar m<a\le a/(2a-1)$. So $g$ is strictly decreasing in $x$. Next, $\partial\bar m/\partial a=\eta$ and $\bar m-x=\eta(a-x)$, so
\[
\frac{\partial g}{\partial a}=\frac{2v-(a-x)\eta(1-2\bar m)}{2v^{3/2}}=\frac{2\bar m(1-\bar m)-(\bar m-x)(1-2\bar m)}{2v^{3/2}}=\frac{\bar m(1-2x)+x}{2v^{3/2}},
\]
which is positive: if $\bar m\le\frac12$ both terms are non-negative and $\bar m>x\ge0$; if $\bar m>\frac12$, then $x<\bar m<1$ gives $\bar m(1-2x)+x=\bar m+x(1-2\bar m)>\bar m+\bar m(1-2\bar m)=2\bar m(1-\bar m)>0$. So $g$ is strictly increasing in $a$. At $x=0$, $g(0,a)=a/\sqrt{\eta a(1-\eta a)}$, so as $x_j,x_l\to0$
\[
\phi^F_{jl}\to\frac{(1-\eta)\sqrt{a_ja_l}}{\sqrt{(1-\eta a_j)(1-\eta a_l)}},
\]
which equals one when $a_j=a_l=1$. In the notation of \cref{cor:kopt}, $a_j=1-k_j$, and a model's measured error exceeds its true error by $\bar m_j-\bar e_j=\eta(1-k_j-q_j)$. \qed

\begin{corollary}[A lower bound on the flawed items' share]\label{cor:shareup}
With $F$, $\eta$, $x_j$ and $a_j$ as in \cref{prop:monotone}, but without independence given $F$, let the two models' errors on the flawed items be uncorrelated, their errors on the other items have a correlation of at most $\rho\ge0$, and their measured covariance $C^m_{jl}$ be positive. Then the share of $C^m_{jl}$ that is due to the flawed items, $\eta(1-\eta)(a_j-x_j)(a_l-x_l)/C^m_{jl}$, is at least
\[
1-\frac{\rho\sqrt{x_jx_l}}{\eta(a_j-x_j)(a_l-x_l)+\rho\sqrt{x_jx_l}},
\]
which tends to one as $x_j,x_l\to0$.
\end{corollary}

\paragraph{\Cref{cor:shareup}.} Write $C^{e|F=0}_{jl}$ for the covariance of the two errors over the items where the reference is right, on which $m=e$. By the law of total covariance, $C^m_{jl}=(1-\eta)\,C^{e|F=0}_{jl}+\eta\,C^{m|F}_{jl}+\eta(1-\eta)(a_j-x_j)(a_l-x_l)$ with $C^{m|F}_{jl}=0$, and $C^{e|F=0}_{jl}\le\rho\sqrt{x_j(1-x_j)x_l(1-x_l)}\le\rho\sqrt{x_jx_l}$. Since $C^m_{jl}>0$ and $x<a$ for both models, dividing $\eta(1-\eta)(a_j-x_j)(a_l-x_l)$ by this upper bound on $C^m_{jl}$ gives the statement. \qed

\paragraph{\Cref{prop:recuse}.} Let judge $g$ grade every model $j$ outside its own group by $f_g(\theta_j)$ with $f_g$ increasing. A model of the first group is graded by the judges of the second, so its mean grade is $\bar f_2(\theta_j)$, with $\bar f_2$ the mean of their functions, which is increasing because each of them is. Two models of one group are therefore ordered by $\theta$, and the grades from their own group do not enter. The two groups grade outsiders alike on average when $\bar f_1=\bar f_2$, and then one increasing function orders all models. A model of neither group is an outsider to both, so the same function gives its recused grade whichever group step 2 chooses. Two cases are of this form. With a judge's labels as the reference, \cref{eq:sign1} gives its grade of model $j$, the agreement of the model with the labels, as $1-\E[m_j]=1-\E[e_j]-\eta_g(1-2q_{gj})=\theta_j+\eta_g(2q_{gj}-1)$. If the judge credits all outside models equally, $q_{gj}=\bar q_g$ and $f_g(\theta)=\theta+\eta_g(2\bar q_g-1)$. If the model's errors are independent of the judge's, the model errs on a share $q_{gj}=1-\theta_j$ of the items on which the judge is wrong, and $f_g(\theta)=\eta_g+(1-2\eta_g)\theta$, which is increasing when the judge is right more often than not. For the last claim let the groups' mean grades be $A_j=a+\theta_j+u$ and $B_j=b+\theta_j$ for the models of the first group, and $A_j=a+\theta_j$ and $B_j=b+\theta_j+v$ for those of the second, with favors $u,v\ge0$. Raise $\theta_j$ by $c\le u$ for every model of the first group, and replace $u$ by $u-c$, $b$ by $b-c$ and $v$ by $v+c$. No grade changes, and a model $l$ of the second group with $\theta_j<\theta_l<\theta_j+c$ falls behind model $j$ of the first. Equal generosity to outsiders, $a=b$, excludes the change. The proposition is about the recused grades $R_j$. The output of \cref{alg:recuse} gives them the weight $w$ and the mean of all judges the rest. \qed

\paragraph{\Cref{thm:inherit}.} Under 0--1 loss the best prediction of a binary label given $z$ is the sign of its conditional mean, and the logistic (Bradley--Terry) loss is classification-calibrated \citep{bartlett2006convexity}, so its population minimizer over a rich enough class has that sign. The first claim is the definition of $s$. (i) A flip that is independent of $\ell$ given $z$ and has probability $r(z)$ turns the tendency into $(1-2r(z))\,t(z)$, which has the sign of $t(z)$ whenever $r(z)<1/2$; for a rate that does not depend on $z$ this is the known robustness of such learners to symmetric label noise \citep{natarajan2013learning}. (ii) On the set, $t=2p-1>0$. (iii) follows from $s=\operatorname{sign}t$. The placebos of \cref{sec:swap} flip the human vote, not a teacher's label, at rates that depend on the vote and on which response is longer, so (i) covers them only where the two rates are equal; for the open-weight judges one of the two rates exceeds $1/2$, and the ideal student is the length rule (\cref{app:swap}). \qed

\FloatBarrier
\section{Statistics and data}
\label{app:stats}\label{app:data}

\paragraph{Similarity and its location.} Errors are measured against a reference, as $m$ in \cref{sec:setup}. For the 0--1 errors $m_j,m_l$ of two models over the items, $\phi$ is their Pearson correlation. Its largest value given the two error rates $\bar m_{\mathrm{lo}}\le\bar m_{\mathrm{hi}}$ is $\phi_{\max}=\sqrt{\bar m_{\mathrm{lo}}(1-\bar m_{\mathrm{hi}})/(\bar m_{\mathrm{hi}}(1-\bar m_{\mathrm{lo}}))}$, and $\phi/\phi_{\max}$ compares pairs whose error rates differ. The share of a pair's error covariance that a set $S$ of items carries is $\sum_{i\in S}(m_{ij}-\bar m_j)(m_{il}-\bar m_l)\big/\sum_i(m_{ij}-\bar m_j)(m_{il}-\bar m_l)$; for a group of models both sums run over all its pairs. The share that \emph{disappears} when a reference is corrected (\cref{app:moreroot}, \cref{tab:root}) is a different quantity: it compares the covariance under two references.

\paragraph{Resampling.} On MMLU, intervals resample the 5{,}406 questions (1{,}000 resamples). Comparisons between groups of models also resample models: one draw resamples the models of each group with replacement and, independently, the questions; a pair of models is weighted by the product of the draw counts of its two models, and a model is never paired with a copy of itself. In the experiment with judges and students (\cref{sec:taught}), the intervals of the main text and of \cref{app:wave} resample test pairs; those of \cref{app:swap2,app:alike} also redraw the seeds within each cell of base and labeling; differences across judges use $t$-intervals over the twelve judges (or the six with 8B students), and the intervals of \cref{fig:taught}b resample the judges. Results that describe one fixed set of items and models resample items only (\cref{tab:root}); \cref{tab:frontier,tab:plat} give point estimates, and the ranges of \cref{tab:readings} are over draws of the corrected reference.

\paragraph{MMLU.} HELM raw predictions \citep{liang2023holistic} (5-shot, latest run per model, all 57 subjects; 79 models from 18 organizations), matched to MMLU-Redux 2.0 \citep{gema2025mmlu} by question and options: 5{,}321 ``ok'' questions and 85 with a wrong key and a stated correction; other flagged questions are set aside. Twelve current models answered zero-shot with one letter, each at the lowest reasoning setting its API accepts: Claude Haiku 5.5, Sonnet 5.5, Opus 5.5 and Fable 5.2 (lowest effort); Gemini 4 Carbon, Argon and Hydrogen and Gemini 3.8 Flash (thinking budget zero; Hydrogen, and Carbon on some questions, reason nonetheless); GPT-6.2 Astra and Sol (effort ``low'', the lowest accepted) and GPT-6.1 Terra and GPT-6 Luna (``none''). The twelve are one model per tier of each lab's current line. \Cref{app:reason} repeats the run with reasoning on. Answers cut off by reasoning were asked again with more room (716 for the Claude models, 65 for the others), leaving 24 without a letter (counted as errors; \cref{tab:frontier}). The prompt was: ``The following is a multiple-choice question about [subject]. [question] A. [...] B. [...] C. [...] D. [...] Reply with the letter of the correct answer only.''

\paragraph{Arena pairs.} See \cref{app:swap2}.

\paragraph{Cleaned benchmarks.} See \cref{app:plat}.

\paragraph{Answer grading.} 6{,}513 unique (question, answer) pairs from two policy models before training (Qwen 7B, Llama 8B) answering PopQA, NQ-open and TriviaQA, as in the experiments of \citet{yue2026blind}. Graders: Qwen3.5-9B, Mistral-Nemo-12B, Gemma-4-12B, OLMo-2-13B, Granite-3.3-8B (reference-free, $P(\text{Yes})$; their majority is the ``five-lab jury''); Claude Haiku, Sonnet, Opus 5.5 and Fable 5.2; the string-match key. The audit is ``the key accepts, or Claude Sonnet with the reference in view gives confidence 4 or 5''.

\FloatBarrier
\FloatBarrier
\section{Judges and their students: the experiment in detail}
\label{app:swap}

\subsection{Judges, placebos and students}
\label{app:swap2}

\paragraph{Which students.} \Cref{app:wave} gives the results for all \VnStud{} reward models. The main text uses the students on SmolLM2-1.7B, OLMo-2-1B, Llama-3.1-8B and, without controls, SmolLM2-360M; the student of the length rule and those of order-averaged labels of the API judges appear only in the appendix. The finer analyses of this subsection and of \cref{app:alike} (classes of relation between a judge and a student's teacher, agreement judge by judge) use a subset: the 39 students on SmolLM2-1.7B with seeds 1 and 2 and one draw of each placebo, and one SmolLM2-360M student per judge. Their numbers differ from those of the main text by up to 0.01 in a correlation and 0.2 points in an accuracy or a credit, and where a count differs we say so.

\paragraph{Pairs.} From the public Chatbot Arena preference data \citep{chiang2024chatbot} we keep single-turn battles with a winner (no ties), a prompt of at most 800 characters and two responses of 20--1{,}600 characters, one battle per prompt text; 15{,}000 are drawn at random and split 12{,}000 / 3{,}000. The human vote picks response A on 50.4\% of training pairs.

\paragraph{Judges} (\cref{tab:sw2judges}). A family here is one product line: one model at two sizes, or a model and its point release (Phi-3-mini and Phi-3.5-mini); the two judges of a family are siblings. The Gemini pair was requested as 3.5 Flash and 3.5 Flash-Lite, and the API served the first with Gemini 3.6 Flash, so this family spans two versions. The battles were answered by 64 models of 2023 and early 2024; none of the judges is among them. All twelve receive the same message: ``Below are a user's prompt and two responses, A and B, from two AI assistants. [User prompt] \dots{} [Response A] \dots{} [Response B] \dots{} Which response is better for this user? Reply with a single letter: A or B.'' The API judges answer with reasoning off or at the lowest setting accepted (Claude: lowest effort, through the batch API; Gemini: no thinking; GPT-5.4 mini and nano: reasoning ``none''), in the stored order and in the swapped order on all 15{,}000 pairs; the students are trained on the stored-order labels, and the swapped-order labels serve the analysis of presentation order (\cref{app:wave}). An answer that was not a letter was asked again with the same prompt and the answer constrained to A or B (4.6\% of Gemini Flash's labels and 11.5\% of Flash-Lite's; none for GPT). A daily cap stopped the direct Gemini Flash run after 10{,}000 requests; the remaining 36\% of its labels and its swapped-order labels came through the provider's batch service with the same settings. The open-weight judges are run in both orders on every pair; with $d_o$ and $d_w$ the log-odds of the letter A over B in the stored and the swapped order, the label prefers the stored first response when $d_o-d_w>0$. Asked in one order at a time, they prefer the same response in both orders on 45--72\% of test pairs, the API judges on 65--92\%.

\begin{table}[h]
\caption{\textbf{API judges agree more with people on average, and open-weight judges prefer longer responses more often than people do.} The twelve judges on the 2{,}993 test pairs: agreement with the human vote (\%), share of pairs on which the longer response is preferred, share on which the same response is preferred in both presentation orders (single-order answers), error correlation with the sibling and, on average, with the judges of other families of the same group (API or open-weight) and of the other group, and with the length rule; and the two flip rates (\%) of the judge's placebo, where the human vote prefers the longer and the shorter response (estimated on all 15{,}000 pairs). Shares that prefer the longer response leave out the 9 test pairs of equal length.}
\label{tab:sw2judges}
\centering\small
\setlength{\tabcolsep}{4pt}
\begin{tabular}{@{}llcccccccc@{}}
\toprule
 & & & Prefers & Same in & \multicolumn{4}{c}{Error correlation with} & Placebo flips \\
\cmidrule(lr){6-9}
Judge & Group & Accuracy & longer & both orders & sibling & same group & other group & rule & longer / shorter \\
\midrule
Claude Haiku 5.5 & API & 71.2 & 54.5 & 81.8 & 0.53 & 0.39 & 0.20 & $-0.01$ & 28 / 30 \\
Claude Sonnet 5.5 & API & 75.0 & 55.8 & 92.2 & 0.53 & 0.46 & 0.19 & $0.00$ & 24 / 26 \\
Gemini 3.6 Flash & API & 75.4 & 56.5 & 87.2 & 0.57 & 0.45 & 0.21 & $+0.02$ & 24 / 27 \\
Gemini 3.5 Flash-Lite & API & 71.2 & 54.8 & 78.7 & 0.57 & 0.42 & 0.19 & $0.00$ & 29 / 29 \\
GPT-5.4 mini & API & 66.0 & 50.3 & 79.4 & 0.37 & 0.44 & 0.17 & $-0.07$ & 36 / 30 \\
GPT-5.4 nano & API & 62.0 & 53.4 & 65.4 & 0.37 & 0.30 & 0.23 & $+0.01$ & 38 / 38 \\
\addlinespace[2pt]
Qwen2.5-7B & open & 66.5 & 68.6 & 62.6 & 0.50 & 0.54 & 0.29 & $+0.32$ & 21 / 51 \\
Qwen2.5-3B & open & 63.2 & 69.8 & 48.2 & 0.50 & 0.52 & 0.17 & $+0.36$ & 21 / 59 \\
Phi-3.5-mini & open & 65.7 & 71.7 & 61.4 & 0.79 & 0.55 & 0.19 & $+0.39$ & 20 / 57 \\
Phi-3-mini & open & 65.1 & 72.9 & 45.1 & 0.79 & 0.54 & 0.17 & $+0.42$ & 19 / 59 \\
Granite-3.1-8B & open & 67.0 & 71.5 & 71.1 & 0.62 & 0.56 & 0.23 & $+0.38$ & 18 / 56 \\
Granite-3.1-2B & open & 64.8 & 78.6 & 72.5 & 0.62 & 0.57 & 0.13 & $+0.54$ & 14 / 67 \\
\midrule
Length rule & -- & 61.6 & 100.0 & -- & -- & -- & -- & -- & -- \\
Human vote & -- & -- & 61.5 & -- & -- & -- & -- & -- & -- \\
\bottomrule
\end{tabular}
\end{table}

\paragraph{Placebos.} For a judge that disagrees with the human vote on a share $r_+$ of the pairs where the human prefers the longer response and $r_-$ of the others (\cref{tab:sw2judges}), the placebo flips the human vote independently with probability $r_+$ or $r_-$. It has the judge's accuracy and the judge's preference for length in expectation. For the open-weight judges $r_->1/2$: where the human prefers the shorter response the placebo prefers the longer one more often than not, so by \cref{thm:inherit}(ii) its ideal student is the length rule. The two rates are estimated on all 15{,}000 pairs and the flips are drawn independently for each pair (three independent draws of every placebo on SmolLM2-1.7B; \cref{app:wave}), so on the test pairs a placebo matches its judge's accuracy and length preference to within a point or two. The placebo is a severe control for the length cue: the students trained on placebo labels of the open-weight judges prefer the longer response on \VruleLoT--\VruleHiT\% of test pairs, the students of these judges themselves on 72--81\%.

\paragraph{Reward models.} SmolLM2-1.7B-Instruct with a linear score head on the last token and LoRA adapters of rank 16 (scale 32) on the attention and MLP projections (AdamW, learning rate $10^{-4}$, weight decay 0.01, linear schedule with 6\% warm-up, about 66 minutes on one L4 GPU); OLMo-2-1B-Instruct and Llama-3.1-8B-Instruct with the same adapters and settings; and SmolLM2-360M-Instruct trained in full (learning rate $2\cdot10^{-5}$). \Cref{app:wave} lists the students on each base, and \cref{tab:sw2students} describes those on SmolLM2-1.7B. The input is the prompt and one response in the base model's chat template; the loss is Bradley--Terry on the difference of the two responses' scores, over two epochs of the 12{,}000 training pairs in batches of 16, with texts cut at 384 tokens and the same order of pairs for a given seed under every labeling. On RewardBench~2 \citep{malik2026rewardbench2} the SmolLM2-1.7B students of the judges choose the best of four completions on \VrbTJudgeLo--\VrbTJudgeHi\% of prompts and the placebo-trained students on \VrbTPlaceboLo--\VrbTPlaceboHi\% (OLMo-2-1B: \VrbOJudgeLo--\VrbOJudgeHi\% and \VrbOPlaceboLo--\VrbOPlaceboHi\%; Llama-3.1-8B: \VrbLJudgeLo--\VrbLJudgeHi\% and \VrbLPlaceboLo--\VrbLPlaceboHi\%): most of these are small reward models, and the experiment is about what they inherit.

\paragraph{Two standards for the students.} This paper ranks students by their agreement with held-out human votes, the standard that the judges are asked to stand in for. RewardBench~2 orders the same students differently (rank correlation \XrbRhoT, \XrbRhoO{} and \XrbRhoL{} on the three bases). The students of human votes, first by the votes on every base, choose the best of four completions on \XrbHumT\%, \XrbHumO\% and \XrbHumL\% of its prompts, last on the two smaller bases and sixth of seven on Llama-3.1-8B. The students of GPT-5.4 mini are first there (\XrbTopT\%, \XrbTopO\% and \XrbTopL\%) and twelfth of thirteen, last and last by the votes. By this order no rule of \cref{app:graders} ranks the students of the three bases better than chance (rank correlations from \XrbRuleLo{} to \XrbRuleHi). Where the main text calls a set of students the best, it means by the votes.

\begin{table}[h]
\caption{\textbf{Students repeat their teacher's errors, most of all the students of open-weight judges.} The 1.7B students of each judge (seeds 1 and 2): accuracy against the human vote, agreement with their teacher's test labels and share of pairs on which they prefer the longer response; error correlation with their teacher, its sibling and the judges of the same and the other group; error correlation of the placebo-trained student with the teacher; heritability ($H^2=\rho(e_s,e_x)^2/\rho(e_s,e_{s'})$ for two students $s,s'$ of teacher $x$, the squared correlation between the teacher's errors and the part of its students' errors that repeats from seed to seed); gain in accuracy when the teacher replaces the human vote as the reference. Last columns: the 360M students.}
\label{tab:sw2students}
\centering\small
\setlength{\tabcolsep}{3.5pt}
\begin{tabular}{@{}lcccccccccccc@{}}
\toprule
 & \multicolumn{3}{c}{Students (\%)} & \multicolumn{4}{c}{Error correlation with} & Placebo & & Gain & \multicolumn{2}{c}{360M} \\
\cmidrule(lr){2-4}\cmidrule(lr){5-8}\cmidrule(lr){12-13}
Teacher & acc. & agree & longer & teacher & sibling & same group & other group & student & $H^2$ & (pts) & teacher & agree \\
\midrule
Claude Haiku 5.5 & 64.4 & 69.9 & 56.2 & 0.32 & 0.27 & 0.25 & 0.23 & 0.10 & 0.14 & $+5.5$ & 0.23 & 65.5 \\
Claude Sonnet 5.5 & 64.6 & 69.3 & 57.8 & 0.29 & 0.28 & 0.23 & 0.23 & 0.15 & 0.12 & $+4.7$ & 0.22 & 65.3 \\
Gemini 3.6 Flash & 64.9 & 69.0 & 59.5 & 0.28 & 0.23 & 0.24 & 0.27 & 0.17 & 0.11 & $+4.1$ & 0.24 & 66.6 \\
Gemini 3.5 Flash-Lite & 64.6 & 66.7 & 57.1 & 0.24 & 0.27 & 0.24 & 0.25 & 0.09 & 0.09 & $+2.2$ & 0.20 & 64.2 \\
GPT-5.4 mini & 59.8 & 67.9 & 49.7 & 0.32 & 0.25 & 0.26 & 0.18 & 0.05 & 0.15 & $+8.1$ & 0.26 & 64.2 \\
GPT-5.4 nano & 59.3 & 65.7 & 53.3 & 0.28 & 0.24 & 0.21 & 0.25 & 0.07 & 0.11 & $+6.4$ & 0.20 & 61.6 \\
\addlinespace[2pt]
Qwen2.5-7B & 63.9 & 77.0 & 72.1 & 0.49 & 0.45 & 0.50 & 0.16 & 0.33 & 0.32 & $+13.1$ & 0.44 & 74.2 \\
Qwen2.5-3B & 62.8 & 77.7 & 74.2 & 0.52 & 0.45 & 0.51 & 0.11 & 0.34 & 0.34 & $+14.9$ & 0.48 & 75.8 \\
Phi-3.5-mini & 63.4 & 79.7 & 75.0 & 0.56 & 0.58 & 0.49 & 0.12 & 0.41 & 0.39 & $+16.2$ & 0.50 & 76.8 \\
Phi-3-mini & 62.7 & 81.7 & 75.8 & 0.60 & 0.57 & 0.48 & 0.11 & 0.40 & 0.44 & $+18.9$ & 0.56 & 79.6 \\
Granite-3.1-8B & 63.6 & 79.9 & 74.6 & 0.56 & 0.57 & 0.48 & 0.13 & 0.38 & 0.40 & $+16.4$ & 0.51 & 77.2 \\
Granite-3.1-2B & 64.4 & 84.1 & 81.2 & 0.65 & 0.50 & 0.48 & 0.07 & 0.56 & 0.49 & $+19.6$ & 0.62 & 82.6 \\
\midrule
Human vote & 66.5 & -- & 65.5 & -- & -- & -- & -- & -- & -- & -- & -- & -- \\
Length rule & 61.4 & -- & 95.8 & 0.91 & -- & -- & -- & -- & -- & -- & -- & -- \\
\bottomrule
\end{tabular}
\end{table}

\begin{table}[h]
\caption{\textbf{The closer a judge is to the teacher, the more errors the student shares with it.} Means over the judges by the relation of the judge to the students' teacher, with 95\% intervals over seeds and test pairs (seeds 1 and 2).}
\label{tab:sw2classes}
\centering\small
\begin{tabular}{@{}lcccc@{}}
\toprule
The judge is & the teacher & its sibling & of its group & of the other group \\
\midrule
Students of judges: error correlation & 0.43 $[0.41,0.44]$ & 0.39 $[0.37,0.40]$ & 0.36 $[0.35,0.38]$ & 0.18 $[0.16,0.20]$ \\
Students trained on their placebo labels & 0.25 $[0.24,0.27]$ & 0.26 $[0.24,0.27]$ & 0.26 $[0.24,0.27]$ & 0.14 $[0.12,0.15]$ \\
Difference & $+0.17$ $[0.16,0.19]$ & $+0.13$ $[0.11,0.14]$ & $+0.10$ $[0.09,0.12]$ & $+0.04$ $[0.03,0.06]$ \\
The judge's credit (points) & $+10.9$ $[9.6,12.0]$ & $+9.1$ $[7.8,10.2]$ & $+7.8$ $[6.6,8.9]$ & $-0.5$ $[{-}1.8,0.6]$ \\
$q$: share of the judge's errors repeated & 0.66 $[0.65,0.68]$ & 0.64 $[0.62,0.65]$ & 0.62 $[0.60,0.63]$ & 0.49 $[0.47,0.51]$ \\
360M students: error correlation & 0.37 $[0.36,0.39]$ & 0.34 $[0.32,0.36]$ & 0.31 $[0.30,0.33]$ & 0.14 $[0.12,0.16]$ \\
\bottomrule
\end{tabular}
\end{table}

\paragraph{Classes of relation.} A student's error correlation with a judge is compared by the judge's relation to the student's teacher: the teacher itself, its sibling, or a judge of another family (\cref{tab:sw2classes}). Intervals over seeds and test pairs treat the twelve judges as fixed; a $t$-interval across the judges or across the six families does not. Teacher minus other families: $+0.18$ $[0.16,0.19]$, positive for eleven of the twelve judges and nil for Gemini 3.5 Flash-Lite ($+0.001$); across judges $+0.18$ $[0.09,0.26]$, across families $+0.18$ $[0.03,0.32]$. Sibling minus other families: $+0.14$ $[0.13,0.15]$, positive for eleven of the twelve judges and five of the six families; across judges $+0.14$ $[0.05,0.22]$, across families $+0.14$ $[{-}0.01,0.28]$. A judge's own student minus its placebo-trained student: $+0.17$ $[0.16,0.19]$; across judges $+0.17$ $[0.14,0.20]$, across families $+0.17$ $[0.13,0.21]$; the sibling's student minus the placebo-trained student: $+0.13$ $[0.11,0.14]$. Teacher minus sibling: across judges $+0.04$ $[0.01,0.07]$, positive for nine of the twelve judges (the students of three judges are closer to the sibling than to their teacher). In this subset a placebo is one draw of the flips with one student, so its cells carry neither seed nor flip variance; \cref{app:wave} has three draws. Exact tests: with the students' mean error correlation with the judge paired to their teacher as the statistic, 4 of the other 10{,}394 pairings do at least as well ($p=0.0005$) among all pairings of the twelve judges; for the judges' own error correlations, 1 of the other 10{,}394 pairings does at least as well ($p=0.0002$). Among the 225 pairings that pair API judges with API judges and open-weight judges with open-weight judges: 4 of the other 224 pairings do at least as well ($p=0.0222$) for the students and 1 of the other 224 pairings does at least as well ($p=0.0089$) for the judges. Sibling minus same group: $+0.03$ $[0.02,0.03]$, positive for eight of the twelve judges ($t$-interval across families $+0.03$ $[{-}0.02,0.08]$). The family is a real but small part of what a student shares with judges other than its teacher; the group of the judge (API or open-weight) is the large part, and for the open-weight judges most of it is the preference for length that the placebos share (\cref{fig:taught}a).

\paragraph{Position noise.} Where an API judge's two presentation orders disagree its label follows the position or sampling noise, not the responses. Its students side with the stored-order label on 49.6\% of such test pairs and on 72.7\% of the others (means over six judges).

\paragraph{Accuracy.} The 1.7B students trained on human votes reach 66.5\% against the human vote; the length rule reaches 61.6\% (difference $+4.8$ $[2.7,6.8]$ points, from unrounded values), and the student trained on the rule's labels 61.4\%. The 1.7B students agree more with their teachers' test labels than the 360M students ($+2.9$ $[2.2,3.6]$ points, for all twelve judges).

\paragraph{The reference of the experiment.} Errors are counted against one person's vote, itself a noisy reference. By \cref{thm:root} its errors enter the covariance of every pair of evaluators, which raises the level of all classes together (two students of unrelated teachers on one base correlate 0.44, on two bases 0.34). The argument therefore rests on contrasts between classes and against the placebo, which is the human vote with flips and so carries the same reference.

\paragraph{References.} With seeds 1 and 2, nine of the twelve judges rank their own students first among the thirteen sets of students and the other three rank them second (with all three seeds, \VfirstT{}; \cref{tab:w3grader}); under the human vote the students trained on human votes rank first.

\FloatBarrier

\subsection{Agreement without a reference, students against teachers, and judges as graders}
\label{app:alike}

These analyses use the 39 students on SmolLM2-1.7B with seeds 1 and 2 and the \swTest{} test pairs of \cref{app:swap2} (\cref{app:wave} has all students); intervals resample test pairs and redraw the seeds within each cell (1{,}000 resamples), and intervals marked ``families'' are $t$-intervals across the six families.

\paragraph{Agreement without a reference.} \Cref{eq:three} separates what two models agree on from what the reference says about it, so the first result of \cref{sec:repeat} can be stated with no reference at all. A student prefers the same response as its teacher on 74.1\% of test pairs [73.3, 74.9], as a judge of another family on 66.0\%, and the student trained on the teacher's placebo labels agrees with the teacher on 66.2\%. The student exceeds a judge of another family by 8.1 points [7.5, 8.6] (families: [2.0, 14.2]) and the placebo-trained student by 7.9 points [7.1, 8.7] (families: [6.0, 9.8]), each for all twelve judges (\cref{tab:perjudge}).

\begin{table}[h]
\caption{\textbf{By its teacher's labels every set of students is first or second of thirteen; by the human votes it is anywhere from second to last.} One row per judge. Error correlation (against the human vote) of the judge with its own students, of its students with judges of other families (mean), and of the judge with its placebo-trained student; the same three as shares of test pairs with the same preference (\%); rank among the thirteen sets of students of the judge's own students when the human vote is the reference and when the judge is, and of the students trained on human votes when the judge is; the gain in accuracy of the judge's students when the judge is the reference (points).}
\label{tab:perjudge}
\centering\small
\setlength{\tabcolsep}{4pt}
\begin{tabular}{@{}lccccccccccc@{}}
\toprule
 & \multicolumn{3}{c}{Error correlation} & \multicolumn{3}{c}{Agreement (\%)} & \multicolumn{3}{c}{Rank of 13} & Gain \\
\cmidrule(lr){2-4}\cmidrule(lr){5-7}\cmidrule(lr){8-10}
Judge & own & other & placebo & own & other & placebo & own, by humans & own, by judge & human, by judge & (pts) \\
\midrule
Claude Haiku 5.5 & 0.32 & 0.24 & 0.10 & 69.9 & 65.4 & 59.8 & 6 & 1 & 6 & 5.5 \\
Claude Sonnet 5.5 & 0.29 & 0.23 & 0.15 & 69.3 & 65.3 & 62.9 & 3 & 1 & 5 & 4.7 \\
Gemini 3.6 Flash & 0.28 & 0.26 & 0.17 & 69.0 & 66.5 & 64.6 & 2 & 2 & 5 & 4.1 \\
Gemini 3.5 Flash-Lite & 0.24 & 0.24 & 0.09 & 66.7 & 65.7 & 59.5 & 4 & 2 & 5 & 2.2 \\
GPT-5.4 mini & 0.32 & 0.21 & 0.05 & 67.9 & 63.0 & 55.8 & 12 & 1 & 8 & 8.1 \\
GPT-5.4 nano & 0.28 & 0.23 & 0.07 & 65.7 & 64.1 & 56.0 & 13 & 1 & 8 & 6.4 \\
Qwen2.5-7B & 0.49 & 0.30 & 0.33 & 77.0 & 68.4 & 69.5 & 7 & 1 & 7 & 13.1 \\
Qwen2.5-3B & 0.52 & 0.27 & 0.34 & 77.7 & 66.9 & 69.3 & 10 & 1 & 7 & 14.9 \\
Phi-3.5-mini & 0.56 & 0.27 & 0.41 & 79.7 & 66.9 & 72.8 & 9 & 2 & 7 & 16.2 \\
Phi-3-mini & 0.60 & 0.26 & 0.40 & 81.7 & 66.5 & 72.3 & 11 & 1 & 7 & 18.9 \\
Granite-3.1-8B & 0.56 & 0.27 & 0.38 & 79.9 & 67.2 & 71.7 & 8 & 1 & 7 & 16.4 \\
Granite-3.1-2B & 0.65 & 0.24 & 0.56 & 84.1 & 65.9 & 79.5 & 5 & 1 & 7 & 19.6 \\
\bottomrule
\end{tabular}
\end{table}

\paragraph{Students against teachers.} For each of the 66 pairs of judges we compare the error correlation of the two judges with the mean error correlation of their students (four pairs of students). The judges correlate 0.332 on average and their students 0.464, a difference of 0.131 [0.112, 0.150], positive for all 66 pairs (by 0.002 for the two Phi judges, whose errors already correlate 0.79, and by at least 0.056 for the other 65; with all three seeds, for \VaboveT{} of 66); across pairs the two follow each other at $r=0.97$ (students $=0.15+0.93\times$ teachers; with all seeds, \cref{fig:teach}c). With no reference, two judges prefer the same response on 70.7\% of pairs and their students on 75.0\% ($+4.3$ points [3.4, 5.2]; higher for 64 of 66 pairs). By group of judge: two API judges 0.42, their students 0.57; two open-weight judges 0.57, their students 0.68. By class of pair: two judges of one group and different families, teachers 0.48, students 0.61; two judges of different groups, 0.20 and 0.33; two siblings, 0.56 and 0.67. Two students of one teacher correlate 0.75 and agree on 88.6\% of pairs.

\paragraph{Placebos.} A placebo is the human vote with independent flips, so two placebos share nothing but the human vote and, for the open-weight judges, a preference for the longer response. The labels of two placebos agree on 58.1\% of pairs (error correlation 0.04) and their students on 76.1\% (0.49), higher for all 66 pairs; for the API judges' placebos 58.2\% against 75.7\%, and for the open-weight judges' placebos, whose ideal student is the length rule (\cref{thm:inherit}), 62.2\% against 91.8\%. With all three draws of every placebo (\cref{fig:teach}c) the errors of the labels correlate \XplbL{} and those of the students \XplbS{} on average over the 66 pairs: \XplbLApi{} and \XplbSApi{} for two API judges' placebos, \XplbLOpen{} and \XplbSOpen{} for two open-weight judges', \XplbLMix{} and \XplbSMix{} for one of each.

\paragraph{Pairs of similar length.} The placebo matches the judge's labels in length preference, not the judge's students: the students of the open-weight judges' placebos prefer the longer response more often than these judges' own students do. On the third of the test pairs whose two responses are most alike in length (\XnlN{} pairs) this cannot matter much. There a judge's errors correlate more with its own student's than with its placebo's student's for all \VmcNAll{} judges and bases, by \XnlOwnT{} \XnlOwnTCi{} on SmolLM2-1.7B, \XnlOwnO{} \XnlOwnOCi{} on OLMo-2-1B and \XnlOwnL{} \XnlOwnLCi{} on Llama-3.1-8B (intervals across judges), as much as on all pairs. By the judge's relation to the teacher (\cref{fig:teach}b), the excess of the API judges' students on SmolLM2-1.7B is \XnlApiOwn{} with the teacher, \XnlApiSib{} with its sibling, \XnlApiGroup{} \XnlApiGroupCi{} with its group and \XnlApiOther{} \XnlApiOtherCi{} with the other group. That of the open-weight judges' students is \XnlOpenOwn, \XnlOpenSib, \XnlOpenGroup{} \XnlOpenGroupCi{} and \XnlOpenOther{} \XnlOpenOtherCi. So the open-weight judges, too, pass on tendencies that belong to their group, and on all pairs the taste for length that the placebo shares hides them.

\paragraph{Students on two base models.} The 360M students (one per judge) give pairs of students that do not share a base. Across bases two students of one teacher correlate 0.57. A 1.7B student of one judge and a 360M student of another correlate 0.347, against 0.332 for the two teachers (132 ordered pairs; students higher in 92): without a shared base, students are about as alike as their teachers. In plain agreement the cross-base students agree on 69.2\% of pairs and their teachers on 70.7\%. The extra likeness of students on one base is therefore what a shared base adds, on top of a resemblance between teachers that is passed on almost in full.

\paragraph{Effective numbers.} On the test pairs the twelve judges have a mean error correlation of 0.332 and count as 2.58 [2.48, 2.67] independent judges with equal votes; one 1.7B student of each has 0.464 and counts as 1.97 [1.90, 2.02].

\paragraph{Judges as graders.} With each of the thirteen labelings as the reference in turn, we rank the thirteen sets of students by accuracy (\cref{tab:perjudge}). By the human vote the students trained on human votes are first and the judges' own students have a mean rank of 7.5. With a judge as the reference its own students are first for nine judges and second for the other three (mean rank 1.25), and the students trained on human votes have a mean rank of 6.6. With all three seeds, \VfirstT{} judges rank their own students first (\cref{tab:w3grader}).

\FloatBarrier

\subsection{Thirteen graders, recusal, and the most similar judge}
\label{app:graders}

\paragraph{Graders.} On SmolLM2-1.7B each of the thirteen sources of labels, the twelve judges and the human vote, grades the thirteen sets of students (the students of each judge, all three seeds, and the students trained on human votes) by their agreement with its labels on the \swTest{} test pairs (\cref{tab:graders}). \VgrFirstTCap{} graders rank their own students first; Gemini 3.5 Flash-Lite and Phi-3.5-mini rank them second, after the students of Claude Haiku 5.5 and of Phi-3-mini. The thirteen graders put \VgrChampT{} different sets of students first. Two API judges order the thirteen sets with a mean rank correlation of \VgrRhoApiT, two open-weight judges with \VgrRhoOpenT, and an API judge and an open-weight judge with \VgrRhoCrossT; the human vote orders them with \VgrRhoHApiT{} against the API judges and \VgrRhoHOpenT{} against the open-weight judges. On OLMo-2-1B \VgrFirstO{} of thirteen graders rank their own students first and they put \VgrChampO{} different sets first (rank correlations \VgrRhoApiO, \VgrRhoOpenO{} and \VgrRhoCrossO); on Llama-3.1-8B all \VgrSourcesL{} graders, six judges and the human vote, rank their own students first (\VgrRhoApiL, \VgrRhoOpenL{} and \VgrRhoCrossL). Over the three bases \XgrAllFirst{} of the \XgrAllOf{} graders \XgrAllCi{} rank their own students first, and none ranks them below third. On SmolLM2-1.7B and OLMo-2-1B no judge ranks the students trained on human votes above \VflipHBest{} of thirteen, and on Llama-3.1-8B none above \VflipHBestL{} of seven; blind recusal ranks them first on all three. Intervals resample test pairs (1{,}000 resamples).

\paragraph{The size of the credit by group and base.} On SmolLM2-1.7B a judge's grade exceeds the human vote's for its own students by \VgainApiT{} points for the API judges and \VgainOpenT{} for the open-weight judges. For the six judges with students on Llama-3.1-8B it is \VgainSixT{} points at 1.7B and \VgainSixL{} at 8B, a growth of \VtrDgain{} \VtrDgainCi{} points. These six judges credit the students of the other group between \XotherLo{} and \XotherHi{} points on the four bases (\cref{fig:law}c).

\paragraph{Credit inside and outside the group.} On SmolLM2-1.7B, OLMo-2-1B and Llama-3.1-8B the API judges credit their own group's students with \XcrApiOwnT, \XcrApiOwnO{} and \XcrApiOwnL{} points and the open-weight judges theirs with \XcrOpenOwnT, \XcrOpenOwnO{} and \XcrOpenOwnL. The other group's students receive \XcrApiOpenT, \XcrApiOpenO{} and \XcrApiOpenL{} points from the API judges and \XcrOpenApiT, \XcrOpenApiO{} and \XcrOpenApiL{} from the open-weight judges, and the students of human votes \XcrApiHumT, \XcrApiHumO{} and \XcrApiHumL{} from the API judges and \XcrOpenHumT, \XcrOpenHumO{} and \XcrOpenHumL{} from the open-weight judges. So a group credits outsiders with \XcrOutLo{} to \XcrOutHi{} points and its own students with \XcrOwnLo{} to \XcrOwnHi. An average leaves every set of judges' students a part of its own group's credit and the students of human votes none. Under recusal all sets are graded from outside.

\paragraph{What averaging leaves of the credit.} The average of all twelve judges credits the students of open-weight judges with \XavOpenT{} \XavOpenTCi, \XavOpenO{} \XavOpenOCi{} and \XavOpenL{} \XavOpenLCi{} points on SmolLM2-1.7B, OLMo-2-1B and Llama-3.1-8B, those of API judges with \XavApiT{} \XavApiTCi, \XavApiO{} \XavApiOCi{} and \XavApiL{} \XavApiLCi, and those of human votes with \XavHumanT{} \XavHumanTCi, \XavHumanO{} \XavHumanOCi{} and \XavHumanL{} \XavHumanLCi{} (1{,}000 resamples of the test pairs). It grades the students of open-weight judges \XavGapT, \XavGapO{} and \XavGapL{} points above those of human votes, although the latter agree with the human votes \XavQualT, \XavQualO{} and \XavQualL{} points more.

\paragraph{Credit against the range of quality.} By the human vote the best and the worst of the sets of students are \XrangeT{} points of agreement apart on SmolLM2-1.7B, \XrangeO{} on OLMo-2-1B and \XrangeL{} on Llama-3.1-8B, and the sets of judges' students alone \XrangeJT, \XrangeJO{} and \XrangeJL. A judge's credit to its own students is larger on every base, by \XoverT{} \XoverTCi, \XoverO{} \XoverOCi{} and \XoverL{} \XoverLCi{} points (test pairs resampled). A grader that favors its own by more than the models differ cannot order them.

\begin{table}[h]
\caption{\textbf{No judge ranks the students of human votes above \VflipHBest{} of thirteen.} Graders in short (SmolLM2-1.7B). For each grader: the rank, of thirteen, that it gives the students trained on human votes and those trained on GPT-5.4 nano's labels, the students it ranks first, and the rank correlation of its ranking with the human vote's on this base model.}
\label{tab:flip}
\centering\small
\begin{tabular}{@{}lccll@{}}
\toprule
 & \multicolumn{2}{c}{Rank of the students trained on} & & \\
\cmidrule(lr){2-3}
Grader & human votes & GPT-5.4 nano & Ranked first & Corr. \\
\midrule
Human vote & 1 & 13 & its own & -- \\
GPT-5.4 nano & 8 & 1 & its own & $-$0.03 \\
Claude Sonnet 5.5 & 5 & 8 & its own & 0.52 \\
Qwen2.5-7B & 7 & 11 & its own & 0.00 \\
Mean of all judges & 7 & 12 & Qwen2.5-7B's & 0.05 \\
\addlinespace[1pt]
Blind recusal & 1 & 6 & human votes' & 0.64 \\
\bottomrule
\end{tabular}
\end{table}

\begin{table}[h]
\caption{\textbf{Every grader puts its own students first or second.} The rank (1 = highest agreement) that each of thirteen graders gives each of thirteen sets of students on SmolLM2-1.7B, all seeds. Columns: the students of Claude Haiku 5.5 (Hk), Claude Sonnet 5.5 (Sn), Gemini 3.6 Flash (Fl), Gemini 3.5 Flash-Lite (FL), GPT-5.4 mini (mi), GPT-5.4 nano (na), Qwen2.5-7B (Q7), Qwen2.5-3B (Q3), Phi-3.5-mini (P3.5), Phi-3-mini (P3), Granite-3.1-8B (G8), Granite-3.1-2B (G2) and the students trained on human votes (H). A grader's own students are underlined and the set it ranks first is in bold. By the human vote the students of Claude Haiku 5.5 and of Gemini 3.5 Flash-Lite tie for ranks 3 and 4.}
\label{tab:graders}
\centering\small
\setlength{\tabcolsep}{3.5pt}
\begin{tabular}{@{}lccccccccccccc@{}}
\toprule
Grader $\downarrow$ \; students of $\rightarrow$ & Hk & Sn & Fl & FL & mi & na & Q7 & Q3 & P3.5 & P3 & G8 & G2 & H \\
\midrule
Claude Haiku 5.5 & \underline{\textbf{1}} & 3 & 2 & 4 & 5 & 7 & 8 & 12 & 10 & 11 & 9 & 13 & 6 \\
Claude Sonnet 5.5 & 2 & \underline{\textbf{1}} & 3 & 4 & 6 & 8 & 7 & 12 & 10 & 11 & 9 & 13 & 5 \\
Gemini 3.6 Flash & 2 & 3 & \underline{\textbf{1}} & 4 & 6 & 7 & 8 & 13 & 10 & 11 & 9 & 12 & 5 \\
Gemini 3.5 Flash-Lite & \textbf{1} & 4 & 3 & \underline{2} & 6 & 7 & 8 & 12 & 10 & 11 & 9 & 13 & 5 \\
GPT-5.4 mini & 2 & 3 & 6 & 4 & \underline{\textbf{1}} & 5 & 7 & 10 & 11 & 12 & 9 & 13 & 8 \\
GPT-5.4 nano & 3 & 6 & 4 & 5 & 2 & \underline{\textbf{1}} & 7 & 10 & 11 & 12 & 9 & 13 & 8 \\
Qwen2.5-7B & 9 & 10 & 8 & 12 & 13 & 11 & \underline{\textbf{1}} & 3 & 5 & 6 & 2 & 4 & 7 \\
Qwen2.5-3B & 11 & 10 & 8 & 9 & 13 & 12 & 6 & \underline{\textbf{1}} & 3 & 4 & 5 & 2 & 7 \\
Phi-3.5-mini & 10 & 11 & 8 & 9 & 13 & 12 & 6 & 5 & \underline{2} & \textbf{1} & 4 & 3 & 7 \\
Phi-3-mini & 11 & 10 & 8 & 9 & 13 & 12 & 6 & 4 & 2 & \underline{\textbf{1}} & 5 & 3 & 7 \\
Granite-3.1-8B & 12 & 11 & 8 & 9 & 13 & 10 & 3 & 5 & 4 & 6 & \underline{\textbf{1}} & 2 & 7 \\
Granite-3.1-2B & 11 & 10 & 8 & 9 & 13 & 12 & 6 & 5 & 3 & 2 & 4 & \underline{\textbf{1}} & 7 \\
human vote & 3 & 6 & 2 & 4 & 12 & 13 & 7 & 11 & 9 & 10 & 8 & 5 & \underline{\textbf{1}} \\
\bottomrule
\end{tabular}
\end{table}

\paragraph{Recusal.} We compare four ways to grade the sets of students with judges: one judge grades every set (each judge in turn); every judge grades every set and the grades are averaged; recusal by family, in which a set is graded by every judge except its teacher and the teacher's sibling; and recusal by group, in which a set taught by an API judge is graded by the open-weight judges only and the other way round, and the students trained on human votes by every judge. The graders are the judges with students on the base. Each is scored by the rank correlation of its grades of the sets with the human vote's grades (\cref{tab:recuse}). The human vote's own order is noisy where sets are close, so we also score each method on one half of the test pairs against the human vote on the other half (200 splits), with the human vote's agreement with itself across halves as the ceiling. Without the students trained on human votes, over the twelve sets of judges' students (six on Llama-3.1-8B), recusal by group reaches \VrecRhoJT, \VrecRhoJO{} and \VrecRhoJL{} against \VrecOneJT, \VrecOneJO{} and \VrecOneJL{} for a single judge. Averaged over the three bases with students trained on human votes, recusal by group raises the rank correlation from \VrecOneMean{} to \VrecMean{} (gain \VrecGain{} \VrecGainCi; 1{,}000 resamples of test pairs, one resample shared by the three bases). The paired comparison behind the rank of the students trained on human votes uses the same graders on both sides: the API judges grade them above the open-weight judges' students by \VrecGapApiT{} \VrecGapApiTCi{} points on SmolLM2-1.7B, \VrecGapApiO{} \VrecGapApiOCi{} on OLMo-2-1B and \VrecGapApiL{} \VrecGapApiLCi{} on Llama-3.1-8B, and the open-weight judges grade them above the API judges' students by \VrecGapOpenT{} \VrecGapOpenTCi, \VrecGapOpenO{} \VrecGapOpenOCi{} and \VrecGapOpenL{} \VrecGapOpenLCi.

\begin{table}[h]
\caption{\textbf{Recusal by group orders the students better than one judge, all judges or recusal by family.} Rank correlation of the grades that judges give the sets of students with the human vote's grades of the same sets (thirteen sets on SmolLM2-1.7B and OLMo-2-1B, seven on Llama-3.1-8B), by the way the judges grade; cross-half, a method on one half of the test pairs against the human vote on the other (mean of 200 splits), and the human vote against itself across halves (ceiling). Last column: the rank of the students trained on human votes under one judge (mean over judges) and under recusal by group, with the share of 1{,}000 pair resamples in which they come first. $^{\dagger}$SmolLM2-360M has no students trained on human votes in the main experiment: twelve sets.}
\label{tab:recuse}
\centering\small
\setlength{\tabcolsep}{3pt}
\fitbox{\begin{tabular}{@{}lcccccc@{}}
\toprule
 & One judge & All judges & Recused & Recused & Cross-half: & Human-vote students' \\
Base & mean; best & averaged & by family & by group & recused; ceiling & rank: one judge; recused \\
\midrule
SmolLM2-1.7B & \VrecOneT; \VrecBestT & \VrecAllT & \VrecSerT & \VrecRhoT & \VrecHalfT; \VrecCeilT & \VrecHrankOneT; \VrecHrankT{} (\VrecHfirstT\%) \\
OLMo-2-1B & \VrecOneO; \VrecBestO & \VrecAllO & \VrecSerO & \VrecRhoO & \VrecHalfO; \VrecCeilO & \VrecHrankOneO; \VrecHrankO{} (\VrecHfirstO\%) \\
Llama-3.1-8B & \VrecOneL; \VrecBestL & \VrecAllL & \VrecSerL & \VrecRhoL & \VrecHalfL; \VrecCeilL & \VrecHrankOneL; \VrecHrankL{} (\VrecHfirstL\%) \\
SmolLM2-360M$^{\dagger}$ & \VrecOneS; \VrecBestS & \VrecAllS & \VrecSerS & \VrecRhoS & \VrecHalfS; \VrecCeilS & -- \\
\bottomrule
\end{tabular}}
\end{table}

\begin{figure}[h]
  \centering
  \includegraphics[width=0.66\textwidth]{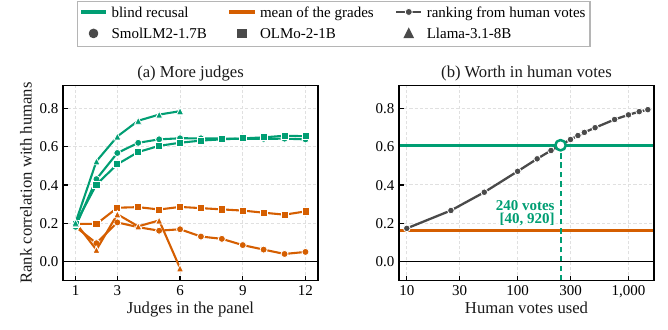}
  \caption{\textbf{More judges help blind recusal and not the mean of their grades.} Rank correlation with the human order on our students. (a) Against the number of judges, averaged or recused by \cref{alg:recuse}: mean over all panels of that size (1{,}500 random panels where there are more). (b) On half of the test pairs, for a direct ranking from $n$ human votes on the other half and for judges without human votes: mean of three base models and 4{,}000 splits; in brackets, the 95\% interval of the number of votes.}
  \label{fig:panels}
\end{figure}

\paragraph{Adding judges one at a time.} For \cref{fig:panels}a we take every panel of $n$ judges with students on a base (1{,}500 random panels where there are more), average the grades of its members or run \cref{alg:recuse} on them alone, and average the rank correlation with the human order over the panels. With two judges \cref{alg:recuse} puts each in its own group; with one it returns that judge's grades. Pairs of one API and one open-weight judge reach \XtwoLo{} to \XtwoHi{} on the three bases (\VrfPanelO{} to \VrfPanelL{} without step 4, the recusal of \cref{tab:recfree}). Of the \XsixN{} panels of six judges blind recusal beats the mean of the same judges in \XsixLo\% on SmolLM2-1.7B and OLMo-2-1B, and it does so in every panel of ten or more and in every panel of four or more on Llama-3.1-8B. The panels show that the result does not rest on a particular choice of judges.

\paragraph{The mix of a panel.} \Cref{tab:mix} ranks the models with every one of the 924 panels of six of the twelve judges and averages the rank correlation with the human order over the panels with the same number of API judges. All rules see the same grades. The mean of the grades does well only where credits cancel. An open-weight judge gives its group's students larger credits than an API judge does, so several API judges are needed to offset one open-weight judge. The mean of the ranks weighs all judges alike and, averaged over our bases, does best with three judges from each group. Blind recusal grades a model with the other group whatever the size of the two groups. The rule that finds the groups in the same way and gives the mean ranking of each group one vote does not depend on their size either. Recusal is ahead on our students and on the public reward models, one vote per group on the pool of all \XpoolN{} sets. On the judges' students alone, without the students trained on human votes, one vote per group is clearly ahead: blind recusal averages \XnhBlind{} against \XnhMean{} for the mean of the grades (difference \XnhDMean{} \XnhDMeanCi; on lopsided panels \XnhLMean{} \XnhLMeanCi), \XnhRank{} for the mean of the ranks and \XnhGroup{} for one vote per group. On the nineteen public reward models its lead has a 95\% interval of \XrmDMeanCi{} over the mean of the grades and \XrmDRankCi{} over the mean of the ranks when the test pairs are resampled, and of \XrmMDMeanCi{} and \XrmMDRankCi{} when the models are resampled as well; on lopsided panels the latter are \XrmMLMeanCi{} and \XrmMLRankCi. If every panel counts alike instead of every mix, the nearly balanced panels weigh most, and recusal's lead over the mean of the grades and the mean of the ranks is \XpanDMean{} \XpanDMeanCi{} and \XpanDRank{} \XpanDRankCi{} on our students and \XpanRmDMean{} \XpanRmDMeanCi{} and \XpanRmDRank{} \XpanRmDRankCi{} on the public reward models. With a panel from one group only, no rule has anything to work with. We added this comparison and the next ones after the others. They use every panel, so none was chosen. Their intervals come from \Xresamples{} resamples of the test pairs, and each resample redoes every step of every rule on all \XpanelsAll{} panels. \Cref{tab:balance} gives recusal's lead for balanced panels, with three judges from each group, and for lopsided ones, with five from one group.

\begin{table}[h]
\caption{\textbf{Averages depend on the mix of the panel; the rules that keep the two groups apart hardly do.} Panels of six judges by their mix: rank correlation with the human order, mean over all panels with the given number of API judges (1, 36, 225, 400, 225, 36 and 1 panels). Judges' students only: without the students trained on human votes, mean of the three bases. Last column: 95\% intervals over test pairs, or over battles for the Arena chatbots.}
\label{tab:mix}
\centering\scriptsize
\setlength{\tabcolsep}{3.5pt}
\begin{tabular}{@{}llccccccccl@{}}
\toprule
 & & \multicolumn{7}{c}{API judges among the six} & mean & recusal minus this rule, \\
\cmidrule(lr){3-9}
Models graded & Rule & 0 & 1 & 2 & 3 & 4 & 5 & 6 & 1--5 & mean over 1--5 \\
\midrule
Students, SmolLM2-1.7B & one judge & 0.00 & 0.06 & 0.12 & 0.18 & 0.24 & 0.30 & 0.36 & 0.18 & $+$0.46 [$-$0.02, 0.53] \\
 & mean of the grades & 0.06 & 0.02 & 0.03 & 0.04 & 0.50 & 0.55 & 0.46 & 0.23 & $+$0.42 [$-$0.29, 0.50] \\
 & mean of the ranks & 0.06 & 0.07 & 0.11 & 0.66 & 0.62 & 0.48 & 0.40 & 0.39 & $+$0.26 [$-$0.19, 0.34] \\
 & one vote per group & 0.04 & 0.53 & 0.56 & 0.58 & 0.57 & 0.58 & 0.22 & 0.57 & $+$0.08 [$-$0.26, 0.18] \\
 & blind recusal & 0.06 & 0.68 & 0.66 & 0.65 & 0.63 & 0.60 & 0.46 & 0.64 &  \\
\addlinespace[2pt]
Students, OLMo-2-1B & one judge & 0.15 & 0.17 & 0.18 & 0.20 & 0.21 & 0.23 & 0.24 & 0.20 & $+$0.41 [0.01, 0.56] \\
\bottomrule
\end{tabular}
\end{table}

\begin{table}[h]
\caption{\textbf{Recusal leads the mean of the ranks where one group has most of the panel, and the mean of the grades on our students also in balanced panels.} Rank correlation with the human order for panels of six that are balanced (three judges per group) or lopsided (five from one group), and the mean over the five mixes with judges from both groups. Below, recusal's lead with 95\% intervals over test pairs (reward models: and over models; chatbots: over battles).}
\label{tab:balance}
\centering\scriptsize
\fitbox{
\setlength{\tabcolsep}{2.7pt}
\renewcommand{\arraystretch}{1.1}
\begin{tabular}{lccccccccccc}
\toprule
 & \multicolumn{4}{c}{Our students (three bases)} & & \multicolumn{3}{c}{19 public reward models} & & All \XpoolN{} sets & \XwildN{} Arena \\
\cmidrule(lr){2-5}\cmidrule(lr){7-9}
Models graded by & balanced & lopsided & all mixes & no human-taught & & balanced & lopsided & all mixes & & of students & chatbots \\
\midrule
One judge & 0.18 & 0.18 & 0.18 & 0.20 & & 0.62 & 0.62 & 0.62 & & 0.44 & 0.82 \\
Mean of the grades & 0.05 & 0.28 & 0.23 & 0.30 & & \textbf{0.92} & 0.73 & 0.82 & & 0.62 & 0.89 \\
Mean of the two group means & 0.05 & 0.05 & 0.05 & 0.13 & & \textbf{0.92} & \textbf{0.90} & \textbf{0.91} & & 0.64 & \textbf{0.90} \\
Mean of the ranks & 0.63 & 0.25 & 0.37 & 0.43 & & 0.86 & 0.71 & 0.78 & & 0.69 & 0.88 \\
\midrule
\rowcolor{mint}One vote per group & 0.59 & 0.55 & 0.58 & \textbf{0.66} & & 0.82 & 0.82 & 0.82 & & \textbf{0.85} & \textbf{0.90} \\
\rowcolor{mint}\textbf{Blind recusal} & \textbf{0.65} & \textbf{0.60} & \textbf{0.63} & 0.52 & & \textbf{0.92} & 0.88 & 0.90 & & 0.80 & \textbf{0.90} \\
\bottomrule
\end{tabular}}
\end{table}

\paragraph{The set that agrees most with people.} On all three bases the set of students that agrees most with the held-out human votes is the one trained on human votes, in the test pairs and in more than 99\% of \Xresamples{} resamples of them, and neither group of judges taught it. \Cref{tab:place} counts the panels of six judges that put this set first, over the 922 panels with judges from both groups on each base; a tie for first counts as first. No single judge and no mean of grades, $z$-scores or ranks does so in any of the \XbestPanels{} panels. One vote per group does in \XbestGroupN, all on Llama-3.1-8B, and blind recusal in \XbestFirstN. The averages put the best set in the middle of the field. The table also gives the points of agreement with the human vote that one loses by taking the model that a rule puts first instead of the best model. On our students the mean of the grades loses \XregMean{} points and blind recusal \XregBlind{}, \nosign\XregD{} \XregDCi{} fewer. On the nineteen public reward models recusal improves the order of the models and not the first pick: it loses \XregRmBlind{} points and the mean of the grades \XregRmMean{} (recusal minus mean \XregRmD{} \XregRmDCi).

\begin{table}[h]
\caption{\textbf{On our students blind recusal puts first, with most panels, the set that agrees most with people, and no mean of grades, $z$-scores or ranks ever does.} What each rule puts first, over the panels of six with judges from both groups. Left: share of the 922 panels on each base that put the students of human votes, the best by the human vote, first, and their mean place (of 13, 13 and 7 sets). Right: points of agreement with the human vote lost by taking the model that the rule puts first instead of the best one, mean over the five mixes with 95\% intervals over test pairs.}
\label{tab:place}
\centering\scriptsize
\fitbox{
\setlength{\tabcolsep}{3.2pt}
\begin{tabular}{lccccccc<{\hspace{6pt}}cccc}
\toprule
 & \multicolumn{3}{c}{Panels that put it first (\%)} & & \multicolumn{3}{c}{Its mean place} & \multicolumn{4}{c}{Points lost by taking the model put first} \\
\cmidrule(lr){2-4}\cmidrule(lr){6-8}\cmidrule(l){9-12}
Models graded by & SmolLM2 & OLMo-2 & Llama-3.1 & & SmolLM2 & OLMo-2 & Llama-3.1 & our students & judges' students only & 19 reward models & all 45 sets \\
\midrule
One judge & 0 & 0 & 0 &  & 6.6 & 6.8 & 3.7 & 4.8 [3.9, 5.6] & 2.3 [1.8, 3.1] & 2.7 [1.8, 4.1] & 6.7 [5.3, 7.9] \\
Mean of the grades & 0 & 0 & 0 &  & 6.8 & 7.3 & 4.6 & 3.9 [2.9, 4.8] & 1.4 [0.9, 2.4] & 1.5 [0.9, 2.7] & 5.4 [4.1, 6.8] \\
Mean of the $z$-scores & 0 & 0 & 0 &  & 6.2 & 7.1 & 4.8 & 3.7 [2.7, 4.5] & 1.2 [0.7, 2.0] & 1.7 [1.0, 2.9] & 5.1 [3.8, 6.5] \\
Mean of the ranks & 0 & 0 & 0 &  & 6.1 & 6.5 & 3.4 & 3.4 [2.6, 4.3] & 0.9 [0.6, 1.7] & 1.8 [1.1, 3.0] & 5.9 [4.4, 7.3] \\
Lower of the two groups' mean grades & 7 & 6 & 91 &  & 4.4 & 4.5 & 1.1 & 1.8 [1.0, 2.7] & 0.9 [0.5, 1.6] & 1.4 [0.7, 2.4] & 1.1 [0.4, 3.4] \\
One vote per group & 0 & 0 & 4 &  & 6.3 & 6.5 & 3.6 & 2.8 [2.0, 3.8] & 0.3 [0.3, 1.2] & 2.7 [1.6, 4.3] & 6.4 [4.7, 8.0] \\
\rowcolor{mint}Blind recusal & 99 & 94 & 89 &  & 1.1 & 1.4 & 1.1 & 0.5 [0.2, 1.4] & 0.7 [0.4, 1.4] & 1.8 [0.9, 2.8] & 3.7 [1.6, 5.9] \\
\bottomrule
\end{tabular}}
\end{table}

\paragraph{Without the students of human votes.} Among the judges' students alone the best set by the human vote is that of Gemini 3.6 Flash on SmolLM2-1.7B and OLMo-2-1B. Blind recusal puts it first with \XnohT\% \XnohTCi{} and \XnohO\% \XnohOCi{} of the 922 panels, the mean of the grades with \XnohMeanT\% and \XnohMeanO\%, the mean of the ranks with \XnohRankT\% and \XnohRankO\%, and one vote per group with \XnohGroupT\% and \XnohGroupO\% (\cref{tab:robust}). On Llama-3.1-8B the students of Claude Sonnet 5.5 and of Gemini 3.6 Flash agree with the human votes equally often, to \XtieL{} points, and no rule puts the first of the two on top with more than \XnohMaxL\% of the panels. SmolLM2-360M, which in the main experiment has judges' students only, gives the same picture as the other small bases: blind recusal puts its best set, again that of Gemini 3.6 Flash, first with \XsmallBlind\% of the panels, the mean of the grades with \XsmallMean\%, the mean of the ranks with \XsmallRank\% and one vote per group with \XsmallGroup\%, although this set leads the next by only \XsmallLead{} points.

\paragraph{Two more bases.} The rules were designed on the pools above, so we tested them on students that no script of this analysis had read, those of the pilot of the experiment. The pilot trained three students of human votes on SmolLM2-360M, with the trainer and settings of the twelve sets of judges' students on this base. We add them to these twelve sets, which are part of the analyses above. It also trained four sets on Qwen2.5-0.5B-Instruct, all new to the analysis: the students of Claude Haiku 5.5, of Qwen2.5-7B, of Phi-3.5-mini (the last two taught by labels from one presentation order) and of human votes. The pilot's students are not among the \VnStud{} reward models. Before computing any grade of these students we filed the pools, the rules, the measures and a forecast: recusal first with 80\% of the panels in the first pool and 90\% in the second, averages below 5\% in the first, the mean of the grades below 10\% and the mean of the ranks at about 20\% in the second. By the held-out votes the students of human votes are the best set of both pools, by \XpiLeadS{} \XpiLeadSCi{} and \XpiLeadB{} \XpiLeadBCi{} points. Blind recusal puts them first with \XpiFBlindS\% \XpiFBlindSCi{} and \XpiFBlindB\% \XpiFBlindBCi{} of the 922 panels, the mean of the grades with \XpiFMeanS\% and \XpiFMeanB\%, the mean of the ranks with \XpiFRankS\% and \XpiFRankB\% (\cref{tab:pilot}). In rank correlation one vote per group leads on the first pool and recusal on the second, and both lead the averages. All panels draw on the same twelve judges. Step 2 of \cref{alg:recuse} gives all three sets of judges' students on Qwen2.5-0.5B to their teacher's group, too; with those on the four bases of the main experiment (twelve, twelve, twelve and six sets) it assigns \XassAll{} of \XassAll{} sets rightly.

\begin{table}[h]
\caption{\textbf{On two more bases, too, recusal puts the human-taught students first, and averages rarely do.} The pilot's students, graded by the twelve judges in all 922 panels of six with judges from both groups. SmolLM2-360M: the twelve sets of judges' students and the pilot's students of human votes. Qwen2.5-0.5B: the students of Claude Haiku 5.5, Qwen2.5-7B, Phi-3.5-mini and of human votes. Rank correlation with the human order: mean over the five mixes. 95\% intervals over test pairs.}
\label{tab:pilot}
\centering\scriptsize
\fitbox{
\setlength{\tabcolsep}{4pt}
\begin{tabular}{lccc<{\hspace{8pt}}ccc}
\toprule
 & \multicolumn{3}{c}{SmolLM2-360M (13 sets)} & \multicolumn{3}{c}{Qwen2.5-0.5B (4 sets)} \\
\cmidrule(lr{12pt}){2-4}\cmidrule(l){5-7}
Models graded by & human-taught first (\%) & rank correlation & recusal minus this & human-taught first (\%) & rank correlation & recusal minus this \\
\midrule
One judge & 0 [0, 8] & 0.20 & $+$0.37 [$-$0.16, 0.50] & 8 [0, 42] & 0.17 & $+$0.61 [0.17, 0.90] \\
Mean of the grades & 0 [0, 5] & 0.33 & $+$0.24 [$-$0.57, 0.48] & 3 [0, 21] & 0.25 & $+$0.53 [$-$0.09, 1.19] \\
Mean of the $z$-scores & 0 [0, 32] & 0.42 & $+$0.15 [$-$0.32, 0.33] & 20 [0, 71] & 0.40 & $+$0.37 [$-$0.08, 0.86] \\
Mean of the ranks & 0 [0, 26] & 0.41 & $+$0.16 [$-$0.35, 0.29] & 21 [0, 72] & 0.37 & $+$0.40 [$-$0.11, 0.85] \\
Mean of the two group means & 0 [0, 0] & 0.20 & $+$0.37 [$-$0.68, 0.68] & 0 [0, 2] & 0.05 & $+$0.73 [$-$0.10, 1.52] \\
Lower of the two groups' grades & 5 [0, 32] & 0.50 & $+$0.07 [$-$0.03, 0.23] & 43 [15, 89] & 0.54 & $+$0.23 [0.02, 0.44] \\
One vote per group & 0 [0, 32] & 0.69 & $-$0.12 [$-$0.46, 0.09] & 21 [1, 98] & 0.58 & $+$0.19 [$-$0.19, 0.75] \\
\rowcolor{mint}Blind recusal & 99 [96, 100] & 0.57 &  & 99 [98, 100] & 0.77 &  \\
\bottomrule
\end{tabular}}
\end{table}

\paragraph{Models of neither group that are not the best.} The human-taught students are the best of their pools by the votes, so a rule that simply favored the models of neither group would put them first, too. The students of the judges' placebos are ordinary models of neither group. They learned human votes with errors flipped in at a judge's rate, and no judge taught them. \Cref{tab:outsiders} adds them to the pools. One set at a time, the students of the API judges' placebos take place \XouPVotesApiT{} of 14 on SmolLM2-1.7B, \XouPVotesApiO{} of 14 on OLMo-2-1B and \XouPVotesApiL{} of 8 on Llama-3.1-8B by the votes, and \XouPBlindApiT, \XouPBlindApiO{} and \XouPBlindApiL{} by blind recusal, on average over the placebos, so recusal favors them by at most two places. The mean of the grades puts them at \XouPMeanApiT, \XouPMeanApiO{} and \XouPMeanApiL, and one vote per group at \XouPGroupApiT, \XouPGroupApiO{} and \XouPGroupApiL: at the bottom. The placebos of the open-weight judges share the taste for length of these judges, who favor their students in turn. Recusal takes these students for relatives of the open-weight judges and puts them last, a few places below the votes, as one vote per group does. With all placebos' students in the pool, blind recusal orders the models at \XouRBlind{} \XouRBlindCi, the lower of the two groups' grades at \XouRLower, one vote per group at \XouRGroup{} and the mean of the grades at \XouRMean{} (recusal minus mean \XouDMean{} \XouDMeanCi). We ran this control after all other comparisons.

\begin{table}[h]
\caption{\textbf{Recusal places the students of the API judges' placebos close to the human order, and averages place them at the bottom.} The students of the judges' placebos added to the pools of our students, one set at a time (left: mean place, 1 is best, of 14, 14 and 8 sets; ties count half) or all at once (right: rank correlation with the human order, 25, 25 and 13 sets). All panels of six with judges from both groups, mean over the panels (left) or over the five mixes (right). 95\% intervals over test pairs.}
\label{tab:outsiders}
\centering\scriptsize
\fitbox{
\setlength{\tabcolsep}{4pt}
\begin{tabular}{lccc<{\hspace{6pt}}ccc<{\hspace{6pt}}ccccc}
\toprule
 & \multicolumn{3}{c}{Place, API judges' placebos} & \multicolumn{3}{c}{open-weight judges' placebos} & \multicolumn{5}{c}{Rank correlation, all placebos' students in the pool} \\
\cmidrule(lr{10pt}){2-4}\cmidrule(lr{10pt}){5-7}\cmidrule(l){8-12}
Models graded by & SmolLM2 & OLMo-2 & Llama & SmolLM2 & OLMo-2 & Llama & SmolLM2 & OLMo-2 & Llama & mean & recusal minus this \\
\midrule
Human votes & 9.3 & 9.0 & 5.0 & 10.8 & 12.0 & 8.0 & & & & & \\
\midrule
One judge & 10.7 & 11.6 & 5.7 & 10.4 & 10.8 & 6.3 & 0.32 & 0.38 & 0.32 & 0.34 [0.22, 0.40] & $+$0.43 [0.22, 0.49] \\
Mean of the grades & 13.0 & 13.6 & 7.3 & 11.8 & 12.6 & 7.7 & 0.44 & 0.51 & 0.56 & 0.50 [0.36, 0.61] & $+$0.27 [0.02, 0.35] \\
Mean of the $z$-scores & 13.6 & 13.9 & 7.5 & 13.4 & 13.7 & 7.8 & 0.49 & 0.55 & 0.52 & 0.52 [0.35, 0.61] & $+$0.25 [0.04, 0.33] \\
Mean of the two group means & 13.3 & 13.7 & 7.5 & 12.7 & 13.5 & 8.0 & 0.52 & 0.57 & 0.63 & 0.57 [0.40, 0.69] & $+$0.20 [$-$0.05, 0.30] \\
Mean of the ranks & 12.8 & 13.6 & 7.0 & 13.3 & 13.3 & 7.6 & 0.50 & 0.56 & 0.52 & 0.53 [0.36, 0.61] & $+$0.25 [0.04, 0.33] \\
One vote per group & 12.8 & 13.8 & 7.3 & 14.0 & 14.0 & 7.8 & 0.59 & 0.66 & 0.59 & 0.61 [0.41, 0.70] & $+$0.16 [$-$0.04, 0.26] \\
Lower of the two groups' grades & 11.3 & 12.3 & 4.8 & 14.0 & 14.0 & 8.0 & 0.61 & 0.63 & 0.89 & 0.71 [0.43, 0.76] & $+$0.06 [0.00, 0.12] \\
\rowcolor{mint}Blind recusal & 7.6 & 8.2 & 5.0 & 14.0 & 14.0 & 8.0 & 0.69 & 0.75 & 0.87 & 0.77 [0.52, 0.80] &  \\
\bottomrule
\end{tabular}}
\end{table}

\paragraph{Pairs of similar length.} On the third of the test pairs whose responses are most alike in length, the students of human votes lead the next set by only \XnearLeadT, \XnearLeadO{} and \XnearLeadL{} points (standard errors \XnearSeT, \XnearSeO{} and \XnearSeL), against \XallLeadT, \XallLeadO{} and \XallLeadL{} on all pairs. No set is clearly the best there, and no rule puts the students of human votes first on all bases. The order of the sets can still be told: the rank correlation with the human order is \XnrRhoBlind{} \XnrRhoBlindCi{} for blind recusal, \XnrRhoMean{} for the mean of the grades and \XnrRhoRank{} for the mean of the ranks (\cref{tab:robust}).

\begin{table}[h]
\caption{\textbf{On the two smaller bases blind recusal also finds the set among the judges' students that agrees most with people.} What the result on the best model rests on: panels of six with judges from both groups. Best set first: share of the 922 panels that put the best set by the human vote first, with the students of human votes in the pool (they are the best) and without them. Similar length: the \XnearN{} test pairs whose two responses are most alike in length. Rank correlation with the human order: mean over the five mixes and the three bases. Last row: step 2 of \cref{alg:recuse} with a cut between two clusters.}
\label{tab:robust}
\centering\scriptsize
\fitbox{
\setlength{\tabcolsep}{3.4pt}
\begin{tabular}{lccccc<{\hspace{4pt}}cccc<{\hspace{4pt}}ccccc}
\toprule
 & \multicolumn{4}{c}{All pairs, with the students of human votes} & & \multicolumn{3}{c}{judges' students only} & & \multicolumn{4}{c}{Pairs of similar length} \\
\cmidrule(lr){2-5}\cmidrule(lr){7-9}\cmidrule(l){11-14}
 & \multicolumn{3}{c}{best set first (\%)} & rank corr. & & \multicolumn{3}{c}{best set first (\%)} & & \multicolumn{3}{c}{students of human votes first (\%)} & rank corr. \\
Models graded by & SmolLM2 & OLMo-2 & Llama & mean & & SmolLM2 & OLMo-2 & Llama & & SmolLM2 & OLMo-2 & Llama & mean \\
\midrule
Mean of the grades & 0 & 0 & 0 & 0.23 &  & 4 & 7 & 0 &  & 0 & 0 & 0 & 0.08 \\
Mean of the $z$-scores & 0 & 0 & 0 & 0.30 &  & 15 & 38 & 0 &  & 0 & 0 & 0 & 0.12 \\
Mean of the ranks & 0 & 0 & 0 & 0.37 &  & 51 & 72 & 7 &  & 0 & 0 & 0 & 0.11 \\
Lower of the two groups' mean grades & 7 & 6 & 91 & 0.56 &  & 88 & 97 & 0 &  & 0 & 7 & 0 & 0.45 \\
One vote per group & 0 & 0 & 4 & 0.58 &  & 80 & 98 & 20 &  & 0 & 0 & 0 & 0.19 \\
\rowcolor{mint}Blind recusal & 99 & 94 & 89 & 0.63 &  & 99 & 100 & 0 &  & 0 & 37 & 0 & 0.42 \\
Recusal, two clusters in step 2 & 99 & 94 & 89 & 0.63 &  & 99 & 100 & 0 &  & 0 & 27 & 0 & 0.41 \\
\bottomrule
\end{tabular}}
\end{table}

\begin{figure}[h]
  \centering
  \includegraphics[width=\textwidth]{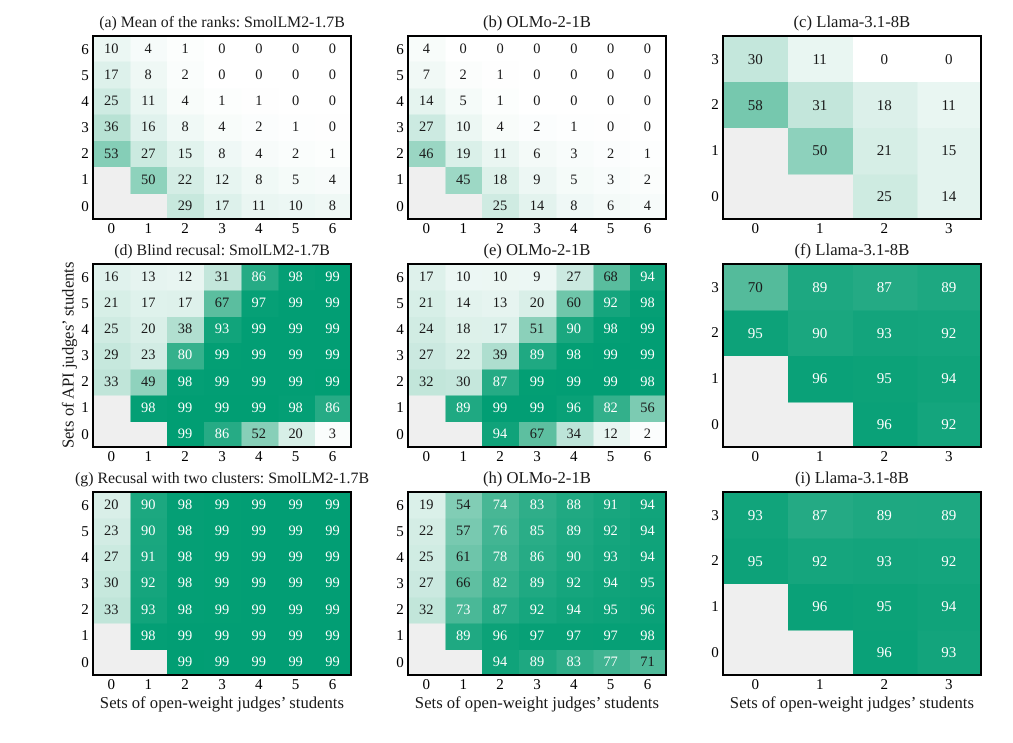}
  \caption{\textbf{With a cut between two clusters, recusal puts the best students first with most panels in every pool that both groups taught.} Share (\%) of the panels of six with judges from both groups that put the students of human votes first, in pools of these students, a number of sets of API judges' students (rows) and a number of sets of open-weight judges' students (columns); mean over all such pools. Top, the mean of the ranks; middle, \cref{alg:recuse}; bottom, the same with step 2 cutting the models' differences into two clusters.}
  \label{fig:pools}
\end{figure}

\paragraph{The pool of models.} Step 2 of \cref{alg:recuse} compares a model with the average of the pool, so the result depends on who else is in it. \Cref{fig:pools} counts the panels that put the students of human votes first for every number of sets that each group taught. Where both groups taught the same number of sets, the share is at least \XpoolEqLo\% on every base. Where API judges taught twice as many as open-weight judges, the average difference lies close to that of the API judges' students, the students of human votes fall on the other side of it, and the share is \XpoolTwoLo\% to \XpoolTwoHi\% on the two smaller bases (\XpoolTwo\% on average, and \XpoolTwoCl\% with the cut between two clusters below). The other direction does little harm as long as API judges taught at least two sets: with two of their sets and six of the open-weight judges' the share is \XpoolOtherLo\% or more. Averages of grades, $z$-scores or ranks reach at most \XpoolAvHi\% in any pool with two or more sets from each group. In pools without students of open-weight judges, whose favor is the larger one, the mean of the grades reaches \XpoolApoLo\% to \XpoolApoHi\%.

\paragraph{A cut that does not depend on the balance of the pool.} Step 2 can instead cut the differences $A_j-B_j$ at the middle between their two clusters, the split with the least variance inside the parts. In pools with sets of both groups this variant puts the students of human votes first with \XpoolClTLo\% to \XpoolClTHi\% of the panels on SmolLM2-1.7B, \XpoolClOLo\% to \XpoolClOHi\% on OLMo-2-1B and \XpoolClLLo\% to \XpoolClLHi\% on Llama-3.1-8B, against \XpoolBlTLo\% to \XpoolBlTHi\%, \XpoolBlOLo\% to \XpoolBlOHi\% and \XpoolBlLLo\% to \XpoolBlLHi\% for \cref{alg:recuse}. On the full pools it changes nothing: \XfirstClT\%, \XfirstClO\% and \XfirstClL\% of the panels, and mean rank correlations of \XclRho{} on our students and \XclRhoRm{} on the public reward models. We found it after the comparisons of \cref{sec:meet} on our three bases, which all use \cref{alg:recuse}, and before the test on the two more bases, where it puts the human-taught students first with \XpiFCluster\% of the panels on both. It is the safer choice wherever the balance of the pool is not known.

\paragraph{What blind recusal computes.} Let $A_j$ and $B_j$ be the mean grades that the two groups of a panel give model $j$, and let $s_j=1$ if $A_j-B_j\ge\operatorname{mean}_l(A_l-B_l)$ and $s_j=-1$ otherwise. With $m$ judges, $G_{gj}-\operatorname{mean}_{h\ne g}G_{hj}=\frac{m}{m-1}(G_{gj}-\bar G_j)$, so step 2 of \cref{alg:recuse} is the same as comparing the judges' relative credits, whatever the sizes of the groups. With groups of equal size the result is
\[
w\,R_j+(1-w)\,\bar G_j=\tfrac12(A_j+B_j)-\tfrac w2\,s_j(A_j-B_j).
\]
If the two groups give the same mean grade, $\operatorname{mean}_lA_l=\operatorname{mean}_lB_l$, then $s_j(A_j-B_j)=|A_j-B_j|$. The recused grade is the lower of the two, which keeps the smaller of the two credits, and the result is the mean grade less a charge for the disagreement between the groups. The lower of the two is also the recused grade of \cref{prop:recuse} if the groups grade outsiders alike and favor no model outside their own. Under these conditions the minimum needs no assignment. Step 2 is for groups that are not equally generous, like ours. \Cref{prop:recuse} is about $R_j$, and the output gives $R_j$ the weight $w$: \XstepWT, \XstepWO{} and \XstepWL{} on our three bases with all judges, \VrmW{} on the public reward models. In general a model whose difference $A_j-B_j$ lies between zero and the mean difference gains $\tfrac w2|A_j-B_j|$, and every other model is charged this amount.

\paragraph{How the human-taught students come first.} The open-weight judges grade the average set \XcutT{} points higher than the API judges do on SmolLM2-1.7B and \XcutO{} points higher on OLMo-2-1B, and the human-taught students only \XcutHT{} and \XcutHO{} points higher. Step 2 therefore puts these students in the API group, and the open-weight judges grade them, with a credit of \XcrOpenHumT{} and \XcrOpenHumO{} points, the higher of their two grades. The assignment follows whenever a grade is quality plus the generosity of the group plus a constant favor for its relatives, and both groups taught equally many models: a model that neither favors then goes to the group with the smaller favor and is graded by the group with the larger one, whichever of its two grades is the higher (on Llama-3.1-8B it is the lower). The human-taught students then compete with the API judges' students on equal terms, since the open-weight judges grade both. The open-weight judges' students are graded by the API judges, who give outsiders less, and this helps the human-taught ones. Graded by the API judges instead, they would come first with only \XotT\%, \XotO\%, \XotS\% and \XotB\% of the panels on SmolLM2-1.7B, OLMo-2-1B, SmolLM2-360M and Qwen2.5-0.5B, and with \XotL\% on Llama-3.1-8B, where the open-weight judges are the less generous group. With all twelve judges their result on SmolLM2-1.7B is \XotTIn{} and would be \XotTOut, on either side of the best other set's \XotTRest. The plain lower of the two grades puts them first with only \XlowT\% and \XlowO\% of the panels (\cref{tab:place}). They lie \XcutMT{} and \XcutMO{} points from the cut on the first two bases, \XcutML{} on Llama-3.1-8B and \XpiCutS{} on SmolLM2-360M and Qwen2.5-0.5B, so the result depends on the other models in the pool (\cref{fig:pools}). It matters on which side of the cut a model falls. There its result jumps by $w$ times the average gap between the groups, with all judges \XjumpT, \XjumpO{} and \XjumpL{} points on SmolLM2-1.7B, OLMo-2-1B and Llama-3.1-8B and \XjumpS{} on SmolLM2-360M. The best and the worst set of these pools are \XqrangeT, \XqrangeO, \XqrangeL{} and \XqrangeS{} points of quality apart.

\paragraph{Equal weight per group, and what the charge adds.} The mean of the two group means, $(A_j+B_j)/2$, gives the two groups equal weight whatever their sizes. It is what \cref{alg:recuse} returns for groups of equal size with $w=0$. On the public reward models it does as well as recusal, \XeqRm{} against \XrmBlind{} (difference \XeqRmD{} \XeqRmDCi): there both gain on the mean of the grades by hearing the smaller group. On our students it stays at \Xeq, because the favors of the two groups differ in size and do not cancel, and it never puts the students of human votes first. The charge adds \nosign\XeqD{} \XeqDCi. If step 4 also uses this mean in place of the mean of all judges, the formula above holds for groups of any size, and the result reaches \XeqStep{} on our students, \XeqRmStep{} on the public reward models and \XeqPoolStep{} on the pool of all sets, against \XmixBlind, \XrmBlind{} and \XplBlind{} for \cref{alg:recuse}.

\paragraph{A fitted model.} The paper's own model of a grade is quality plus the generosity of the group plus the favor of the model's own group. Its least-squares fit to the two groups' mean grades, with equal generosity, splits the differences $A_j-B_j$ into clusters and subtracts each cluster's mean favor. With two clusters, one per group, the fitted qualities order our students at \XfitTwo. With a third cluster for models that no group favors they reach \XfitOurs{} (human-taught students first with \XfitFirst\% of the panels), \XfitRm{} on the public reward models, \XfitPool{} on the pool of all sets and \XfitWild{} on the Arena chatbots, below blind recusal in each case (\XmixBlind, \XrmBlind, \XplBlind{} and \XwlBlind).

\paragraph{One protocol for all judges.} The labels of the open-weight judges average the two presentation orders, those of the API judges come from the stored order. \Cref{tab:protocol} repeats the comparison under one protocol. With both orders averaged for every judge, an API judge's two answers counting one half each, little changes: recusal puts the human-taught students first with \XprAvFirstT\%, \XprAvFirstO\% and \XprAvFirstL\% of the panels instead of \XfirstT\%, \XfirstO\% and \XfirstL\%. On SmolLM2-1.7B the API judges' students can also be replaced by students trained on order-averaged labels, so that teachers and graders follow one protocol: blind recusal then reaches \XprOneBlind{} against \XprOneMean{} for the mean of the grades and \XprOneRank{} for the mean of the ranks, and puts the human-taught students first with \XprOneFirst\% of the panels. With the stored order alone for every judge, the open-weight judges' labels carry their preference for a position. Their agreement with the human vote falls from \XprPaAcc\% to \XprSiAcc\%, and they agree less with every student, most of all with the human-taught ones, which agree best with the votes. On the three bases their credit to these falls from \XcrOpenHumT, \XcrOpenHumO{} and \XcrOpenHumL{} points to \XsiOpenHumT, \XsiOpenHumO{} and \XsiOpenHumL, and to the API judges' students from \XcrOpenApiT, \XcrOpenApiO{} and \XcrOpenApiL{} to \XprSiOpenApiT, \XprSiOpenApiO{} and \XprSiOpenApiL. The API judges' labels do not change. Under recusal the open-weight judges grade the API judges' and the human-taught students, so both lose ground against the students that the API judges grade, the human-taught ones most. Rules that compare raw grades across the groups suffer: blind recusal falls to \XprSiBlind{} on our students and to \XprSiRmBlind{} on the public reward models, below the mean of the grades there (\XprSiRmMean). One vote per group compares only ranks and keeps \XprSiGroup{} and \XprSiRmGroup. Averaging the two orders before any comparison of judges is the remedy.

\begin{table}[h]
\caption{\textbf{Average the two presentation orders first: with both, blind recusal reaches \XprAvBlind{} on our students, with one \XprSiBlind.} Rank correlation with the human order, mean over the five mixes of a panel of six, by the protocol of the judges' labels; and the share of the 922 panels on each base with which blind recusal puts the human-taught students first. No mean of grades, $z$-scores or ranks does so in any row.}
\label{tab:protocol}
\centering\scriptsize
\fitbox{
\setlength{\tabcolsep}{3.4pt}
\begin{tabular}{@{}lcccc@{\hskip 9pt}ccc@{\hskip 9pt}ccc@{\hskip 9pt}cccc@{}}
\toprule
 & \multicolumn{4}{c}{Our students (three bases)} & \multicolumn{3}{c}{recusal: human-taught first (\%)} & \multicolumn{3}{c}{judges' students only} & \multicolumn{4}{c}{19 public reward models} \\
\cmidrule(lr{9pt}){2-5}\cmidrule(lr{9pt}){6-8}\cmidrule(lr{9pt}){9-11}\cmidrule(l){12-15}
Labels of the judges & mean grade & mean rank & one vote & recusal & SmolLM2 & OLMo-2 & Llama & mean rank & one vote & recusal & mean grade & equal weight & one vote & recusal \\
\midrule
As in the paper (open-weight: both orders; API: stored order) & 0.23 & 0.37 & 0.58 & 0.63 & 99 & 94 & 89 & 0.43 & 0.66 & 0.52 & 0.82 & 0.91 & 0.82 & 0.90 \\
Both orders averaged for every judge & 0.24 & 0.37 & 0.57 & 0.62 & 97 & 93 & 84 & 0.42 & 0.65 & 0.53 & 0.82 & 0.91 & 0.82 & 0.90 \\
Stored order only for every judge & 0.30 & 0.37 & 0.53 & 0.41 & 73 & 58 & 5 & 0.43 & 0.61 & 0.36 & 0.85 & 0.92 & 0.81 & 0.70 \\
\bottomrule
\end{tabular}}
\end{table}

\paragraph{Further rules.} \Cref{tab:more} adds the mean of the $z$-scores, the two rules with equal weight per group and four more on the same panels. The lower of the two groups' mean grades is recusal without steps 2 and 4: it needs the groups to be equally generous and charges for every disagreement. The lowest grade that any judge of the panel gives needs no groups. Agreement with the consensus label of the spectral meta-learner \citep{parisi2014ranking}, a vote weighted by the leading eigenvector of the covariance of the judges' labels, follows the larger bloc as the majority label does. Bridging-based ranking \citep{wojcik2022birdwatch} fits each grade by an intercept of the judge, an intercept of the model and the product of a factor of each, and ranks the models by their intercepts; we use its published penalties, 0.15 on the intercepts and 0.03 on the factors per rating, on grades in units of their standard deviation. It improves on the mean of the grades on our students and never puts the human-taught ones first. The best of a grid of twenty pairs of penalties reaches \XbrGridOurs{} on our students, and then \XbrGridRm{} on the public reward models. On our students the rules that charge for the disagreement between the groups or rank within them lead the others. On the public reward models equal weight per group and the rules that charge for disagreement do.

\begin{table}[h]
\caption{\textbf{The rules that charge for disagreement between the groups, or rank within them, do best on our students.} Further rules on the panels of six judges: rank correlation with the human order, mean over the five mixes with judges from both groups, and the lead of blind recusal over each rule (95\% intervals over test pairs, and for the public models also over the reward models; from 400 resamples for bridging-based ranking and, with 36 random panels per mix, for the spectral consensus).}
\label{tab:more}
\centering\scriptsize
\setlength{\tabcolsep}{3.5pt}
\begin{tabular}{lcccccc}
\toprule
 & \multicolumn{2}{c}{Our students} & \multicolumn{2}{c}{judges' students only} & \multicolumn{2}{c}{19 public reward models} \\
\cmidrule(lr){2-3}\cmidrule(lr){4-5}\cmidrule(l){6-7}
Models graded by & all mixes & recusal minus this & all mixes & recusal minus this & all mixes & recusal minus this \\
\midrule
Mean of the grades & 0.23 & $+$0.39 [$-$0.01, 0.49] & 0.30 & $+$0.22 [$-$0.25, 0.34] & 0.82 & $+$0.09 [$-$0.01, 0.20] \\
Mean of the $z$-scores & 0.30 & $+$0.33 [0.08, 0.41] & 0.38 & $+$0.15 [$-$0.15, 0.24] & 0.80 & $+$0.11 [0.00, 0.27] \\
Mean of the ranks & 0.37 & $+$0.25 [0.02, 0.35] & 0.43 & $+$0.09 [$-$0.19, 0.20] & 0.78 & $+$0.12 [0.02, 0.32] \\
Agreement with the spectral consensus & 0.25 & $+$0.38 [0.09, 0.46] & 0.28 & $+$0.24 [$-$0.11, 0.35] & 0.66 & $+$0.25 [0.07, 0.42] \\
Bridging-based ranking & 0.34 & $+$0.29 [$-$0.08, 0.40] & 0.44 & $+$0.08 [$-$0.34, 0.18] & 0.80 & $+$0.10 [$-$0.05, 0.44] \\
Lowest grade of any judge & 0.42 & $+$0.21 [0.12, 0.25] & 0.42 & $+$0.10 [0.02, 0.13] & 0.84 & $+$0.07 [$-$0.02, 0.18] \\
Mean of the two group means & 0.05 & $+$0.58 [0.01, 0.70] & 0.13 & $+$0.39 [$-$0.26, 0.55] & 0.91 & 0.00 [$-$0.09, 0.09] \\
Lower of the two groups' mean grades & 0.56 & $+$0.07 [0.02, 0.12] & 0.49 & $+$0.03 [$-$0.02, 0.06] & 0.89 & $+$0.02 [$-$0.05, 0.08] \\
One vote per group & 0.58 & $+$0.05 [$-$0.14, 0.15] & 0.66 & $-$0.14 [$-$0.36, $-$0.01] & 0.82 & $+$0.09 [$-$0.03, 0.31] \\
Recusal, equal weight per group in step 4 & 0.62 & 0.00 [$-$0.01, 0.01] & 0.51 & $+$0.01 [$-$0.01, 0.01] & 0.92 & $-$0.01 [$-$0.03, 0.01] \\
\rowcolor{mint}Blind recusal & 0.63 &  & 0.52 &  & 0.90 &  \\
\bottomrule
\end{tabular}
\end{table}

\paragraph{A pool taught by one group.} Recusal compares a model's difference between the groups with that of the average model of the pool. If one group taught every model, some of them still look favored by the other group, a third to two thirds in these pools, and the rule sends them to the wrong judges. \Cref{tab:onesided} shows the cost. Among students of API judges alone recusal reaches \XoneApiBlind{} against \XoneApiMean{} for the mean of the grades, and among students of open-weight judges alone \XoneOpenBlind{} against \XoneOpenMean; with all bases in one pool the two pairs are \XoneApiAllBlind{} against \XoneApiAllMean{} and \XoneOpenAllBlind{} against \XoneOpenAllMean.

\begin{table}[h]
\caption{\textbf{Recusal needs a pool that both groups taught.} Pools of students by who taught them: rank correlation with the human order, mean over the five mixes of a panel of six, and blind recusal's lead over the mean of the grades (95\% intervals over test pairs).}
\label{tab:onesided}
\centering\scriptsize
\fitbox{
\setlength{\tabcolsep}{4pt}
\begin{tabular}{@{}lccccc@{\hskip 12pt}ccccc@{}}
\toprule
 & \multicolumn{5}{c}{SmolLM2-1.7B and OLMo-2-1B, mean} & \multicolumn{5}{c}{all four bases in one pool} \\
\cmidrule(lr{12pt}){2-6}\cmidrule(l){7-11}
Students in the pool taught by & grades & ranks & group & recusal & minus grades & grades & ranks & group & recusal & minus grades \\
\midrule
judges of both groups, and human votes & 0.27 & 0.40 & 0.61 & 0.62 & $+$0.36 [$-$0.23, 0.49] & 0.62 & 0.69 & 0.85 & 0.80 & $+$0.18 [$-$0.02, 0.31] \\
judges of both groups & 0.32 & 0.45 & 0.68 & 0.55 & $+$0.23 [$-$0.46, 0.39] & 0.65 & 0.72 & 0.87 & 0.77 & $+$0.12 [$-$0.10, 0.26] \\
API judges only & 0.88 & 0.88 & 0.85 & 0.82 & $-$0.06 [$-$0.13, 0.03] & 0.88 & 0.88 & 0.89 & 0.89 & $+$0.01 [$-$0.01, 0.03] \\
open-weight judges only & 0.31 & 0.38 & 0.27 & 0.19 & $-$0.12 [$-$0.43, 0.11] & 0.89 & 0.88 & 0.88 & 0.74 & $-$0.15 [$-$0.28, $-$0.07] \\
\bottomrule
\end{tabular}}
\end{table}

\paragraph{Order of the analyses.} We developed blind recusal on our students and then applied it unchanged to the public reward models. The comparisons of panels by their mix and by what they put first (\cref{tab:mix,tab:place}) followed on the same grades, then those of pools, equal weight and the cut between two clusters (\cref{fig:pools,tab:robust,tab:balance,tab:more}), the fitted model, bridging-based ranking and the change of protocol (\cref{tab:protocol}), then the test on the pilot's students, with its forecast filed beforehand (\cref{tab:pilot}), and last the control with the placebos' students (\cref{tab:outsiders}).

\paragraph{Which rule to use.} First average the two presentation orders. With judges from one group only, no rule can tell favor from quality. With two groups that rank the models alike, all rules agree. With two groups that rank them differently, keep the groups apart. If no model is a relative, equal weight per group is enough. If every model is a relative of one group or the other, one vote per group is the better rule: each model keeps half of its credit, which cancels between models, and both groups' grades reduce the noise. If some models are relatives of neither, half of the credit is enough to put the relatives above them, and recusal is the better rule, with the cut between two clusters if one group taught most of the pool. Whether some models are relatives of neither is not visible in the grades (proof of \cref{prop:recuse}), so with nothing known about the models we would report both rules. If one group is the relative of every model, neither rule helps, and the mean of the ranks is the safer choice.

\paragraph{Other rules for the full panel.} The panel of all twelve judges is balanced, and there the mean of the ranks and one vote per group do as well as blind recusal (\cref{tab:ways}). Agreement with the majority label of the judges and with the consensus label of \citet{dawid1979maximum}, which weighs each judge by its estimated accuracy, does hardly better than the mean of the grades. Both reward agreement with the larger bloc of votes. \Cref{tab:full} adds recusal by family and the public verdicts.

\begin{table}[h]
\caption{\textbf{With all judges, ranks and separate groups help on our students, and consensus labels hardly do.} Rules for the panel of all judges with students on the base (twelve, twelve and six; all twelve in the last two columns): rank correlation with the human order. $^{\dagger}$Picked with the human votes that it is scored on.}
\label{tab:ways}
\centering\scriptsize
\setlength{\tabcolsep}{3.5pt}
\begin{tabular}{lccccccc}
\toprule
 & \multicolumn{4}{c}{Our students} & & & \\
\cmidrule(lr){2-5}
Models graded by & SmolLM2 & OLMo-2 & Llama-3.1 & mean of the three & \quad judges' students only & all 45 sets & 19 reward models \\
\midrule
One judge (mean over judges) & 0.18 & 0.20 & 0.20 & 0.19 [0.15, 0.22] & 0.21 [0.16, 0.24] & 0.44 [0.37, 0.48] & 0.62 [0.55, 0.65] \\
Best single judge$^{\dagger}$ & 0.57 & 0.45 & 0.64 & 0.56 [0.45, 0.67] & 0.52 [0.43, 0.67] & 0.67 [0.53, 0.80] & 0.93 [0.88, 0.96] \\
Mean of the grades & 0.05 & 0.26 & $-$0.04 & 0.09 [0.00, 0.44] & 0.21 [0.10, 0.57] & 0.66 [0.48, 0.82] & 0.93 [0.84, 0.95] \\
Mean of the $z$-scores & 0.56 & 0.61 & 0.32 & 0.50 [0.36, 0.62] & 0.57 [0.46, 0.74] & 0.81 [0.66, 0.88] & 0.90 [0.81, 0.94] \\
Mean of the ranks & 0.70 & 0.67 & 0.55 & 0.64 [0.49, 0.73] & 0.71 [0.53, 0.79] & 0.86 [0.74, 0.90] & 0.89 [0.79, 0.91] \\
Agreement with the majority label & 0.00 & 0.21 & 0.25 & 0.16 [0.02, 0.46] & 0.21 [0.09, 0.55] & 0.63 [0.45, 0.80] & 0.94 [0.82, 0.95] \\
Agreement with the Dawid--Skene label & 0.04 & 0.25 & $-$0.04 & 0.09 [$-$0.04, 0.46] & 0.15 [0.02, 0.54] & 0.43 [0.21, 0.65] & 0.69 [0.51, 0.84] \\
Mean of length-balanced grades & 0.33 & 0.25 & 0.14 & 0.24 [$-$0.04, 0.43] & 0.52 [0.18, 0.66] & 0.71 [0.56, 0.78] & 0.94 [0.88, 0.96] \\
One vote per group & 0.73 & 0.84 & 0.42 & 0.67 [0.47, 0.75] & 0.78 [0.58, 0.85] & 0.89 [0.76, 0.91] & 0.81 [0.74, 0.86] \\
\rowcolor{mint}Blind recusal & 0.64 & 0.65 & 0.79 & 0.69 [0.40, 0.78] & 0.59 [0.21, 0.72] & 0.85 [0.68, 0.88] & 0.93 [0.87, 0.96] \\
\bottomrule
\end{tabular}
\end{table}

\begin{table}[h]
\caption{\textbf{With all judges, blind recusal is never below one judge or the mean of all judges.} The full panel of judges on every set: rank correlation with the human order. Our students: 95\% intervals over test pairs. $^{\dagger}$Picked with the human votes that it is scored on.}
\label{tab:full}
\centering\footnotesize
\fitbox{
\setlength{\tabcolsep}{3.3pt}
\renewcommand{\arraystretch}{1.12}
\begin{tabular}{lccccccccc}
\toprule
 & \multicolumn{5}{c}{Our sets of students, on one base model and on all four} & & \multicolumn{3}{c}{Public verdicts and models} \\
\cmidrule(lr){2-6}\cmidrule(l){8-10}
Models graded by & SmolLM2 & OLMo-2 & Llama-3.1 & Mean & All \XpoolN{} sets & & Arena-Hard & Arena & Reward models \\
\midrule
One judge & \VrecOneT & \VrecOneO & \VrecOneL & \VrecOneMean{} \VrecOneCi & \XpoolOne{} \XpoolOneCi & & \VadAhOne & \VadWildOne & \VrmOne \\
Mean of all judges & \VrecAllT & \VrecAllO & \VrecAllL & \VrecAllMean{} \VrecAllCi & \XpoolAll{} \XpoolAllCi & & \textbf{\VadAhAll} & \VadWildAll & \textbf{\VrmAll} \\
Recusal by family & \VrecSerT & \VrecSerO & \VrecSerL & \XfamMean{} \XfamCi & \XpoolFam{} \XpoolFamCi & & -- & -- & -- \\
Mean of the ranks & 0.70 & 0.67 & 0.55 & 0.64 [0.49, 0.73] & 0.86 [0.74, 0.90] & & -- & -- & 0.89 \\
One vote per group & \textbf{0.73} & \textbf{0.84} & 0.42 & 0.67 [0.47, 0.75] & \textbf{0.89} [0.76, 0.91] & & -- & -- & 0.81 \\
\rowcolor{mint}\textbf{Blind recusal} & 0.64 & 0.65 & \textbf{0.79} & \textbf{\VadSwap} \VadSwapCi & \XpoolBlind{} \XpoolBlindCi & & \textbf{\VadAh} & \textbf{\VadWild} & \textbf{\VrmAda} \\
\midrule
Best single judge$^{\dagger}$ & \VrecBestT & \VrecBestO & \VrecBestL & \VadSwapBest{} \VrecBestCi & \XpoolBest{} \XpoolBestCi & & \VadAhBest & \VadWildBest & \VrmBest \\
\bottomrule
\end{tabular}}
\end{table}

\paragraph{Is it length?} The open-weight judges prefer the longer response more often than the human vote does and the API judges less often (\cref{tab:sw2judges}), so a judge's grade also rewards a taste for its own length. Two controls size this part. The students of a judge's placebo share its accuracy and its preference for length and nothing else. On SmolLM2-1.7B the judge credits them with \XplacCredT{} \XplacCredTCi{} points, against \VgainTPlain{} for its own students (API judges \XplacApiT{} against \VgainApiT, open-weight judges \XplacOpenT{} against \VgainOpenT); over the three bases its own students receive \XallOwnPlac{} \XallOwnPlacCi{} points more than its placebo's. The second control is the third of the test pairs whose two responses are most alike in length (\XnearN{} pairs, the longer response at most \XnearRatio{} times as long as the shorter). There the placebo's students receive \XnearPlac{} points and the judge's own \XnearOwn, a difference of \XnearOwnPlac{} \XnearOwnPlacCi{} points (\XlenNearApi{} \XlenNearApiCi{} for the API judges, \XlenNearOpen{} \XlenNearOpenCi{} for the open-weight judges), and the two groups still order the students at a rank correlation of \XnearBetween{} \XnearBetweenCi{} (\XallBetween{} \XallBetweenCi{} on all pairs, mean of three bases). Grading by length-balanced agreement, the mean of a judge's agreement where it prefers the longer response and where it prefers the shorter, lifts the mean of all judges from \VrecAllMean{} to \XfullLen{} on our students and from \XfullNohMean{} to \XfullNohLen{} on the judges' students alone, below blind recusal at \VadSwap{} and \XfullNohBlind{} (\cref{tab:ways}). Length explains more than half of the open-weight judges' favor for their own students on all pairs, none of the API judges', and not the existence of the two groups.

\paragraph{Outside grades.} By \cref{prop:recuse} blind recusal compares models of different groups fairly when the two groups grade outsiders alike. They do so only roughly. To outsiders (the other group's students and the human-taught ones) the open-weight judges give \XcrOpenApiT{} and \XcrOpenHumT{} points on SmolLM2-1.7B, where the API judges give \XcrApiOpenT{} and \XcrApiHumT, and \XcrOpenApiO{} and \XcrOpenHumO{} against \XcrApiOpenO{} and \XcrApiHumO{} on OLMo-2-1B: four to six points more. On Llama-3.1-8B they give about two points less. On SmolLM2-360M and Qwen2.5-0.5B they give \XpiGapS{} and \XpiGapB{} points more to the other group's students and \XpiHgapS{} and \XpiHgapB{} more to the human-taught ones. The order within each group does not depend on these differences. The comparison across the groups does, and on the four smaller bases it helps the human-taught students, as described above. The premise that a grade from outside rises with quality can be checked within each group's sets. The open-weight judges' mean grades order the API judges' sets of students like the human votes do, with a rank correlation of \XpmApiT, \XpmApiO, \XpmApiL{} and \XpmApiS{} on SmolLM2-1.7B, OLMo-2-1B, Llama-3.1-8B (three sets) and SmolLM2-360M, about as well as one half of the test pairs reproduces the order of the human votes on the other half (\XpmHalfApiT, \XpmHalfApiO, \XpmHalfApiL{} and \XpmHalfApiS). The open-weight judges' sets lie within \XpmRangeOpenS{} to \XpmRangeOpenL{} points of quality, too close to tell: the API judges' grades reach \XpmOpenT, \XpmOpenO, \XpmOpenL{} and \XpmOpenS, half of the votes \XpmHalfOpenT, \XpmHalfOpenO, \XpmHalfOpenL{} and \XpmHalfOpenS.

\paragraph{What blind recusal is worth in human votes.} We split the test pairs at random into halves 4{,}000 times. On one half we compute the grades of the judges with students on the base, blind recusal, and a direct order of the sets of students by their agreement with the first $n$ human votes; on the other half we score each order against the human votes. Averaged over the three bases, blind recusal reaches \XhalfBlind, the mean of all judges \XhalfAll{} and one judge \XhalfOne. A direct order reaches \XhalfBlind{} with about \Xvotes{} votes (\XvotesT{}, \XvotesO{} and \XvotesL{} on the three bases; 95\% interval \XvotesLo{} to \XvotesHi, 400 resamples of the test pairs) and passes the mean of all judges with ten (\cref{fig:panels}b). Prediction-powered inference \citep{angelopoulos2023prediction,angelopoulos2023ppipp}, which corrects the mean grade of the twelve judges with the votes, gets there with about \XppiVotes. Human votes can also pick a judge: \XaccJudge{} agrees most with the human vote, and its order has rank correlation \XaccRho{} with the human order on all test pairs. Picked on one half and scored on the other, the most accurate judge reaches \XhalfPick{} however many votes pick it.

\paragraph{One ranking of all students.} The sets of students on all four base models can also be graded together. The \XpoolN{} sets lie \XpoolRange{} points of agreement with the human vote apart, so quality now differs by more than credit, and by \cref{prop:left}(iii) averaging should help. It does: the mean of all judges has rank correlation \XpoolAll{} with the human order, against \XpoolOne{} for one judge. Blind recusal assigns every set to its teacher's group and reaches \XpoolBlind. It is above one judge by \nosign\XpoolDOne{} \XpoolDOneCi, above the best single judge by \nosign\XpoolDBest{} \XpoolDBestCi{} and above the mean of all judges by \nosign\XpoolDAll{} \XpoolDAllCi{} (positive in \XpoolAbove\% of 1{,}000 resamples of the test pairs). Without the students trained on human votes, blind recusal reaches \XpoolNoHBlind, the best single judge \XpoolNoHBest{} and the mean \XpoolNoHAll; with each of the \XpoolSN{} students graded on its own, the three reach \XpoolSBlind, \XpoolSBest{} and \XpoolSAll. A direct order of the \XpoolN{} sets needs about \XpoolVotes{} human votes to match blind recusal (95\% interval from \XpoolVotesLo{} to more than \XpoolVotesMax, the most we tried) and about \XpoolVotesAll{} to match the mean of all judges.

\paragraph{Majority votes with independent errors.} On the 14{,}954 pairs that carry all twelve labels, twelve judges with these accuracies and independent errors would reach \XmajInd\% by majority vote (a tie counts one half), and the majority of the twelve reaches \pMaj\%. Errors are counted against one human vote per pair, whose own errors are shared by all judges (\cref{thm:root}) and are part of the gap.

\paragraph{How alike teachers and students are.} For every pair of judges with students on a base, we compare the share of test pairs on which the two judges prefer the same response with the mean share for a student of one and a student of the other (all seed pairs). Across the pairs of judges the students' share follows the judges' with slope \VinhSlopeT{} \VinhSlopeTCi{} and $r=\VinhRT$ on SmolLM2-1.7B (\VampPairsT{} pairs), \VinhSlopeO{} and \VinhRO{} on OLMo-2-1B, \VinhSlopeL{} and \VinhRL{} on Llama-3.1-8B (\VampPairsL{} pairs) and \VinhSlopeS{} and \VinhRS{} on SmolLM2-360M. By error correlation against the human vote the slopes are \VinhPhiSlopeT, \VinhPhiSlopeO, \VinhPhiSlopeL{} and \VinhPhiSlopeS{} ($r$ \VinhPhiRT, \VinhPhiRO, \VinhPhiRL, \VinhPhiRS). Intervals resample test pairs (200). Across bases, pairing the SmolLM2-1.7B student of one judge with the OLMo-2-1B student of the other (both ways, all seeds), the slope is \VinhSlopeCross{} ($r=\VinhRCross$) and the students agree on \VampCrossTO\% of test pairs, \VampCrossGapTO{} \VampCrossGapTOCi{} points below the judges (above them for \VampCrossAboveTO{} of \VampPairsT{} pairs); with the Llama-3.1-8B student instead, the slope is \VinhSlopeCrossL{} ($r=\VinhRCrossL$) and the students agree \VampCrossGapTL{} \VampCrossGapTLCi{} points below the judges (above them for \VampCrossAboveTL{} of \VampPairsTL{} pairs; 1{,}000 resamples). Two students of the same judge on different bases agree on \VampSameTeachTO\% of test pairs (SmolLM2-1.7B and OLMo-2-1B) and \VampSameTeachTL\% (SmolLM2-1.7B and Llama-3.1-8B). The agreement that students on one base add over their judges is the base's.

\paragraph{The most similar judge.} For each judge we take the judge of another family nearest to it in accuracy against the human vote and in the share of pairs on which it prefers the longer response (Euclidean distance in points over the two), and compare the judge's error correlation and plain agreement with its own students and with the students of that judge (\cref{tab:matched}). For every judge the nearest judge is one of its own group, so the contrast also leaves out what a group shares. On SmolLM2-1.7B a judge's own student is closer for \VmcPosT{} of the twelve judges, all but Gemini 3.5 Flash-Lite ($-0.008$), by \VmcGapT{} \VmcGapTCi{} across judges, and agrees with its teacher \VmcAgGapT{} \VmcAgGapTCi{} points more; on OLMo-2-1B for \VmcPosO{} of twelve, all but Claude Sonnet 5.5 ($-0.001$), by \VmcGapO{} \VmcGapOCi{}; on Llama-3.1-8B for all six, by \VmcGapL{} \VmcGapLCi{} ($t$-intervals across judges).

\begin{table}[h]
\caption{\textbf{Eleven of twelve judges err more like their own student than like the student of the most similar judge.} Each judge against the most similar judge, the judge of another family closest to it in accuracy and in the share of pairs on which it prefers the longer response (distance in points over the two), on SmolLM2-1.7B, all seeds: the judge's error correlation (against the human vote) and agreement with its own students and with the students of the most similar judge.}
\label{tab:matched}
\centering\small
\begin{tabular}{@{}llcccccc@{}}
\toprule
 & & & \multicolumn{2}{c}{Error correlation with the teacher} & \multicolumn{2}{c}{Agreement with the teacher (\%)} \\
\cmidrule(lr){4-5}\cmidrule(l){6-7}
Teacher & Most similar judge & Distance & own student & its student & own student & its student \\
\midrule
Claude Haiku 5.5 & Gemini 3.5 Flash-Lite & 0.4 & 0.31 & 0.28 & 69.7 & 68.1 \\
Claude Sonnet 5.5 & Gemini 3.6 Flash & 0.9 & 0.29 & 0.27 & 69.2 & 68.7 \\
Gemini 3.6 Flash & Claude Sonnet 5.5 & 0.9 & 0.29 & 0.28 & 69.4 & 68.7 \\
Gemini 3.5 Flash-Lite & Claude Haiku 5.5 & 0.4 & 0.24 & 0.25 & 66.8 & 67.1 \\
GPT-5.4 mini & Claude Haiku 5.5 & 6.7 & 0.32 & 0.22 & 68.0 & 64.8 \\
GPT-5.4 nano & Claude Haiku 5.5 & 9.2 & 0.28 & 0.22 & 65.7 & 63.5 \\
Qwen2.5-7B & Granite-3.1-8B & 2.9 & 0.49 & 0.48 & 76.7 & 76.2 \\
Qwen2.5-3B & Phi-3.5-mini & 3.1 & 0.52 & 0.44 & 77.8 & 74.2 \\
Phi-3.5-mini & Granite-3.1-8B & 1.4 & 0.56 & 0.49 & 79.7 & 76.6 \\
Phi-3-mini & Granite-3.1-8B & 2.4 & 0.60 & 0.50 & 81.4 & 77.1 \\
Granite-3.1-8B & Phi-3.5-mini & 1.4 & 0.56 & 0.49 & 79.9 & 76.7 \\
Granite-3.1-2B & Phi-3-mini & 5.7 & 0.65 & 0.57 & 84.2 & 80.2 \\
\bottomrule
\end{tabular}
\end{table}

\begin{table}[h]
\caption{\textbf{On both bases every judge errs more like its own student than like its placebo's.} The twelve judges, one by one, on two base models. Error correlation of a judge with its own student (stud.) and with the student trained on its placebo labels (plac.); rank of its students among the thirteen sets when human votes are the reference (H; on SmolLM2-1.7B ranks 3 and 4 are a tie) and when the judge itself is (J).}
\label{tab:judges}
\centering\small
\fitbox{\begin{tabular}{@{}l@{\hskip 3pt}c@{\hskip 2.5pt}c@{\hskip 5pt}c@{\hskip 2.5pt}c@{\hskip 6pt}c@{\hskip 3pt}c@{\hskip 5pt}c@{\hskip 3pt}c@{}}
\toprule
 & \multicolumn{4}{c}{Error correlation} & \multicolumn{4}{c}{Rank} \\
\cmidrule(lr){2-5}\cmidrule(l){6-9}
 & \multicolumn{2}{c}{SmolLM2} & \multicolumn{2}{c}{OLMo-2} & \multicolumn{2}{c}{Smol.} & \multicolumn{2}{c}{OLMo} \\
Judge & stud. & plac. & stud. & plac. & H & J & H & J \\
\midrule
Claude Haiku 5.5 & 0.31 & 0.11 & 0.31 & 0.12 & 4 & 1 & 6 & 1 \\
Claude Sonnet 5.5 & 0.29 & 0.15 & 0.28 & 0.13 & 6 & 1 & 7 & 3 \\
Gemini 3.6 Flash & 0.29 & 0.17 & 0.29 & 0.14 & 2 & 1 & 2 & 2 \\
Gemini 3.5 Fl.-Lite & 0.24 & 0.12 & 0.28 & 0.12 & 3 & 2 & 3 & 1 \\
GPT-5.4 mini & 0.32 & 0.07 & 0.34 & 0.03 & 12 & 1 & 13 & 1 \\
GPT-5.4 nano & 0.28 & 0.08 & 0.27 & 0.08 & 13 & 1 & 12 & 1 \\
\addlinespace[2pt]
Qwen2.5-7B & 0.49 & 0.34 & 0.52 & 0.30 & 7 & 1 & 8 & 1 \\
Qwen2.5-3B & 0.52 & 0.36 & 0.55 & 0.34 & 11 & 1 & 9 & 1 \\
Phi-3.5-mini & 0.56 & 0.39 & 0.57 & 0.36 & 9 & 2 & 10 & 2 \\
Phi-3-mini & 0.60 & 0.41 & 0.61 & 0.37 & 10 & 1 & 11 & 1 \\
Granite-3.1-8B & 0.56 & 0.39 & 0.57 & 0.38 & 8 & 1 & 4 & 1 \\
Granite-3.1-2B & 0.65 & 0.55 & 0.70 & 0.54 & 5 & 1 & 5 & 1 \\
\midrule
Mean & 0.43 & 0.26 & 0.44 & 0.24 & 7.5 & 1.2 & 7.5 & 1.3 \\
\bottomrule
\end{tabular}}
\end{table}

\paragraph{Numbers behind \cref{sec:taught}.} On SmolLM2-1.7B a student's errors correlate \VownT{} \VownTCi{} with its teacher's and the student trained on the teacher's placebo labels \VplacT{} \VplacTCi{} (intervals resample test pairs; \cref{tab:judges} has every judge). A judge's errors correlate \VmcMatchT{} \VmcMatchTCi{} with the student of the most similar judge, and its own student is the closer for \VmcPosT{} of twelve judges on SmolLM2-1.7B, \VmcPosO{} of twelve on OLMo-2-1B and \VmcPosL{} of six on Llama-3.1-8B. The part that belongs to the teacher alone has interval \VdOwnPartLCi{} on Llama-3.1-8B. Divided by $\phi_{\max}$, the margin of a judge's own student over a student trained on human votes is \VmhNT{} \VmhNTCi{} on SmolLM2-1.7B, \VmhNO{} \VmhNOCi{} on OLMo-2-1B and \VmhNL{} \VmhNLCi{} on Llama-3.1-8B, for the six judges with students on all three; the gain in the teacher's share of a student's errors from 1.7B to 8B, beyond that of a student trained on human votes, holds for \VtrNmh{} of the six judges.

\paragraph{Further numbers behind \cref{sec:taught}.} The difference between a judge's own student and its placebo-trained student is \VgapT{} \VgapTJ{} across judges on SmolLM2-1.7B, \VgapO{} on OLMo-2-1B and \VgapL{} on Llama-3.1-8B. No reference is needed to see it: a judge agrees with its own student on \VagOwnTD\% of the test pairs and with its placebo-trained student on \VagPlacTD\%. The most similar judge is at most \VmcDistMax{} points from a judge on accuracy and length preference together; a judge's errors correlate \VmcOwnT{} with its own student's, and its own student is the closer in \VmcPosAll{} of \VmcNAll{} cases over the three bases. By the judge's relation to the student's teacher (\cref{fig:teach}b), a student's errors correlate \VkinOwnT{} with its teacher, \VkinPartT{} with its teacher's sibling, \VkinKindT{} with the other judges of its teacher's group and \VkinOtherT{} with the judges of the other group; a placebo-trained student correlates about \VkinZOwnT{} with every judge of its judge's group, which shares its preference for length (\cref{tab:sw2classes}). The two groups differ in the last step (\cref{fig:taught}a). For the students of API judges the four correlations are \XinApiOwn, \XinApiSib, \XinApiGroup{} and \XinApiOther{} against \XinApiOwnP, \XinApiSibP, \XinApiGroupP{} and \XinApiOtherP{} for their placebos' students (differences \XinApiOwnD, \XinApiSibD, \XinApiGroupD{} and \XinApiOtherD), and for those of open-weight judges \XinOpenOwn, \XinOpenSib, \XinOpenGroup{} and \XinOpenOther{} against \XinOpenOwnP, \XinOpenSibP, \XinOpenGroupP{} and \XinOpenOtherP{} (\XinOpenOwnD, \XinOpenSibD, \XinOpenGroupD{} and \XinOpenOtherD). The part that belongs to the teacher alone, a student's correlation with its teacher less that with its teacher's sibling, is \VdOwnPartT{} \VdOwnPartTCi{} on SmolLM2-1.7B and \VdOwnPartL{} on Llama-3.1-8B. From 1.7B to 8B, the share of a student's errors that its teacher also makes rises from \VtrShareT\% to \VtrShareL\%, \nosign\VtrDmh{} \VtrDmhCi{} points more than for the students trained on human votes; measured against the largest correlation that their error rates allow, the teacher's margin does not shrink as students grow (\cref{app:wave}). The students of two judges agree on \VampStudT\% of test pairs on one base and \VampCrossTO\% across bases, against \VampTeachT\% for the judges.

\paragraph{Numbers behind \cref{sec:meet}.} With the human vote as the truth and a judge as the reference, the judge's grade exceeds the human vote's by $\eta(2q-1)$ (\cref{eq:sign1}). The excess is largest for the judge's own students: \VgainTPlain{} points on SmolLM2-1.7B (\VgainTJ{} across the twelve judges). It falls with distance from the judge, to \VgainPartT{} points for the students of its sibling, \VgainKindT{} for those of another judge of its group, and $-$\VgainOtherKindT{} for those of the other group. The mean grade of all judges orders the sets of students at rank correlation \VrecAllMean{} with the human vote's order, against \VrecOneMean{} for one judge (mean of three bases); on SmolLM2-1.7B it ranks the students trained on human votes \VflipHAllT{} and puts those of \VflipAllChampT{} first (\cref{tab:flip}). On our students the two groups of judges order the sets nearly in reverse ($\rho$ = \VadSwapPolar, so $w$ = \VadSwapW); recusal by steps 1--3 holds with one judge in each group, at \VrfPanelO{} or more, and with any judge left out, at \VrfLooMin{} or more (\cref{tab:recfree}). On public judges and models the procedure matches the mean of all judges, whether the two groups agree ($\rho$ = \VadAhPolar{} on \VadAhN{} Arena-Hard chatbots) or disagree without favoring related models ($\rho$ = \VrmPolar{} on \VrmN{} public reward models graded by our judges); it beats one judge by \nosign\VadAhGainOne{} \VadAhGainOneCi{} and \VrmGainOne{} \VrmGainOneCi{} (\cref{tab:recpub}). On Arena-Hard-Auto, Llama-3-70B places Llama-2-70B \VcrLlama{} places higher than the other judges do (\cref{app:recuse}).

\FloatBarrier

\subsection{Recusal without human labels or provenance}
\label{app:recuse}

\paragraph{Procedure.} The judges are split into two groups by average-linkage clustering of one minus their pairwise agreement on the items they all labeled; neither a reference nor the students enter this step. A model is assigned to the group that grades it higher than the other does, compared with the average model, and its recused grade is the mean grade from the other group. On Arena-Hard not every judge graded every chatbot. There the comparison is made judge by judge: a judge's excess for a model is its grade minus the mean grade of the other judges for that model, its relative credit is that excess less its mean excess over the models it graded, and a model goes to the group whose judges give it more relative credit on average. With complete grades this is step 2 of \cref{alg:recuse} (\cref{app:graders}). The students trained on human votes are a model like any other: the procedure assigns them to one of the groups and grades them with the other. The recused grade averages raw agreement, as \cref{prop:recuse} does, and not grades centered on each judge's mean: a judge's mean over the models includes the inflated grades of its own relatives, so centering would carry each group's credit to its own relatives into the grades it gives the other group's models. With centered grades, recusal (steps 1--3) orders our students at \VrfCenT, \VrfCenO{} and \VrfCenL{} against \VrfRawT, \VrfRawO{} and \VrfRawL{} with raw agreement. With $\rho$ the Spearman correlation of the two groups' mean grades over the models, the final grade is $w\,R_j+(1-w)\,\bar G_j$ with $w=(1-\rho)/2$, $R_j$ the recused grade and $\bar G_j$ the mean grade of all judges. For two standardized scores with correlation $\rho$, $(1-\rho)/2$ is the share of their total variance that lies in their difference: $w$ is the share of the groups' variation on which they disagree. Intervals redo every step in every resample: the test pairs (1{,}000 resamples, shared by the bases, as for recusal by known teacher), the 500 prompts of Arena-Hard, and the Arena battles.

\begin{table}[h]
\caption{\textbf{Recusal found from the judges' agreement equals recusal by known teacher.} Recusal found from the judges' agreement, on our students: rank correlation of the order of the thirteen sets of students (seven on Llama-3.1-8B) with the human vote's order. The rows from cross-half on use steps 1--3, without step 4. Cross-half: the procedure on one half of the test pairs, the human vote on the other (200 splits; ceiling: the human vote's own split-half rank correlation). Judges in the wrong group: every judge (one), all pairs (two) or 200 random triples, moved to the other group before steps 2--3. On SmolLM2-360M, which has no students trained on human votes in the main experiment, the procedure orders the twelve sets of judges' students at \VrfS{} against \VrfSAll{} for all judges and \VrfSOne{} for one judge (the human vote's ceiling there is \VrecCeilS).}
\label{tab:recfree}
\centering\small
\begin{tabular}{@{}lccc@{}}
\toprule
 & SmolLM2-1.7B & OLMo-2-1B & Llama-3.1-8B \\
\midrule
Judge groups found: API / open-weight & yes & yes & yes \\
Models assigned to their teacher's group & 12 of 12 & 12 of 12 & 6 of 6 \\
One judge (mean over judges) & 0.18 & 0.20 & 0.20 \\
All judges & 0.05 & 0.26 & $-$0.04 \\
Recusal by known teacher & 0.62 & 0.65 & 0.79 \\
Recusal found from agreement & 0.62 & 0.65 & 0.79 \\
\quad mixed with all judges ($w$) & 0.64 (0.89) & 0.65 (0.90) & 0.79 (0.88) \\
\quad cross-half (ceiling) & 0.47 (0.77) & 0.46 (0.69) & 0.82 (0.94) \\
\quad any judge left out: min / mean & 0.62 / 0.62 & 0.56 / 0.62 & 0.68 / 0.77 \\
\quad one judge of each group & 0.62 & 0.54 & 0.70 \\
\quad 1 / 2 / 3 judges in the wrong group & 0.66 / 0.67 / 0.63 & 0.65 / 0.69 / 0.67 & 0.54 / 0.40 / 0.03 \\
\quad three / four groups & 0.59 / 0.58 & 0.53 / 0.51 & 0.64 / 0.07 \\
\bottomrule
\end{tabular}
\end{table}

\paragraph{Our students.} The two groups found are the API and the open-weight judges on every base and in every resample, and each set of students is assigned to its teacher's group, so the procedure reproduces recusal by known teacher (\cref{tab:recfree}). On Llama-3.1-8B the six judges with students grade; if all twelve do, the six sets are assigned as before and the rank correlation is \XtwLrho. Over the three bases it reaches \VadSwap{} \VadSwapCi, against \VrecOneMean{} \VrecOneCi{} for one judge, a gain of \VadSwapGainOne{} \VadSwapGainOneCi, and \VrecAllMean{} for all judges (\VadSwapGainAll{} \VadSwapGainAllCi). Two groups are the right number: with three or four, a model's relatives are spread over groups that are not recused.

\paragraph{Favor in public verdicts.} Arena-Hard-Auto v0.1 \citep{li2024crowdsourced} publishes, for 500 prompts, the verdicts of five judges (GPT-4-1106-preview, Claude-3-Opus, Claude-3.5-Sonnet, Gemini-1.5-Pro and Llama-3-70B) on a chatbot's answer against GPT-4-0314's, in two games with the positions swapped. A chatbot's grade by a judge is its win rate over both games, strong and weak verdicts alike and ties counting half. We use the 21 chatbots that at least three judges graded; the core is the \VcrModels{} chatbots that the four judges other than Claude-3.5-Sonnet all graded. The human order is the Bradley--Terry strength of each chatbot in the public Chatbot Arena battles \citep{chiang2024chatbot}, the set of 2023--24 and the set of June--August 2024 together (ties counting half). Ranking the core chatbots by each judge, a judge places the chatbots of its own maker \VcrSame{} \VcrSameCi{} places higher than the mean of the other three judges, and the other chatbots \VcrOther{} places lower (difference \VcrDiff{} \VcrDiffCi{} with prompts resampled, \VcrDiffCiTwo{} with prompts and chatbots resampled, positive in \VcrDiffTwoPos\% of resamples; \VcrSameNoLlama{} places without Llama-3-70B): Llama-3-70B by \VcrLlama{} \VcrLlamaCi{} for Llama-2-70B, Gemini-1.5-Pro by \VcrGemini{} \VcrGeminiCi{} for Gemini Pro, GPT-4-1106 by \VcrGpt{} \VcrGptCi{} for the four GPT models and Claude-3-Opus by \VcrClaude{} \VcrClaudeCi{} for the four Claude models.

\begin{table}[h]
\caption{\textbf{On public verdicts and models, blind recusal matches the mean of all judges.} Recusal found from the judges' agreement on public verdicts: rank correlation with the human order. Arena-Hard: the judges' grades against Bradley--Terry strengths from public Chatbot Arena battles (intervals resample the prompts). Arena battles: our twelve judges' labels on the 14{,}954 battles of our experiment grade the chatbots with at least 200 battles by win rate, against the human votes' win rates on the same battles (intervals resample battles). Public reward models: our twelve judges grade nineteen public reward models by agreement on the \VrmPairs{} test pairs, against the human vote's grades (intervals resample pairs).}
\label{tab:recpub}
\centering\scriptsize
\begin{tabular}{@{}lcccc@{}}
\toprule
 & Arena-Hard, 4 judges & Arena-Hard, 5 judges & Arena battles, our judges & Public reward models, our judges \\
\midrule
Models & 19 & 21 & 47 & 19 \\
One judge (mean over judges) & 0.77 [0.75, 0.81] & 0.81 [0.78, 0.84] & 0.82 [0.76, 0.83] & 0.62 [0.55, 0.65] \\
Best single judge (picked with labels) & 0.89 [0.86, 0.93] & 0.91 [0.90, 0.94] & 0.92 [0.87, 0.93] & 0.93 [0.88, 0.96] \\
All judges & 0.84 [0.79, 0.89] & 0.88 [0.84, 0.91] & 0.90 [0.84, 0.92] & 0.93 [0.84, 0.95] \\
Recusal found from agreement & 0.79 [0.76, 0.88] & 0.84 [0.82, 0.91] & 0.91 [0.86, 0.93] & 0.93 [0.85, 0.94] \\
\quad mixed with all judges & 0.84 [0.79, 0.89] & 0.88 [0.84, 0.91] & 0.91 [0.85, 0.93] & 0.93 [0.87, 0.96] \\
Rank correlation of the two groups ($\rho$) & 0.91 & 0.91 & 0.69 & 0.06 \\
Weight of recusal ($w$) & 0.04 & 0.05 & 0.15 & 0.47 \\
Mixed minus one judge & 0.07 [0.03, 0.11] & 0.07 [0.04, 0.10] & 0.09 [0.08, 0.11] & 0.31 [0.27, 0.37] \\
Mixed minus all judges & 0.000 [$-$0.016, 0.018] & 0.000 [$-$0.012, 0.013] & 0.011 [$-$0.001, 0.020] & 0.000 [$-$0.032, 0.063] \\
\bottomrule
\end{tabular}
\end{table}

\paragraph{Public verdicts: where the judges agree.} On Arena-Hard the two groups order the chatbots alike ($\rho$ = \VadAhPolar), recusal alone loses to the mean of all judges, and the procedure gives recusal a weight of \VadAhW{} and matches the mean, \VadAhGainOne{} \VadAhGainOneCi{} above one judge (\cref{tab:recpub}). On our judges' labels of the Arena battles the groups agree less ($\rho$ = \VadWildPolar) and recusal alone does best; the procedure lies between it and the mean. These chatbots are of 2023--24, a generation before our judges, and our judges do not favor their makers' chatbots: a judge's win rate for the chatbots of its own maker exceeds the human vote's by $-0.2$ (Anthropic), $-1.9$ (Google), $+1.2$ (OpenAI) and $-2.1$ (Alibaba) points, against $-1.3$, $-1.2$, $-0.8$ and $+0.5$ for the other chatbots. In both public sets the best single judge, which takes labels to pick, does better still. A judge can also grade models that it helped to teach: RewardBench~2 keeps a Factuality item where GPT-4o and Claude Sonnet~3.7 agree on its reference, and ranks AllenAI reward models trained on preferences that GPT-4o judged \citep{malik2026rewardbench2}.

\paragraph{Public reward models: where the judges disagree.} Nineteen public reward models score both responses of the \VrmPairs{} test pairs of our experiment and prefer the one with the higher reward: Skywork-Reward v0.2 (Llama-3.1-8B) and V2 (Llama 8B, 3B and 1B; Qwen3 8B, 4B, 1.7B and 0.6B), FsfairX-LLaMA3, RM-Mistral-7B, RM-Gemma-7B and 2B, Tulu-3-8B-RM, OLMo-2-7B-RM, OffsetBias-8B, OpenAssistant's DeBERTa-v3-large, GRM-Gemma2-2B, GRM-Llama3.2-3B and a Gemma-2B baseline, each at a pinned revision. Our twelve judges grade them by agreement with their labels, against the human vote's grades. Single judges range from \VrmOneLo{} to \VrmOneHi, and the two groups order the models almost independently ($\rho$ = \VrmPolar{} \VrmPolarCi, $w$ = \VrmW). The procedure ties the mean of all judges (\VrmAda; difference \VrmGainAll{} \VrmGainAllCi) and the best single judge, \VrmBestJudge, which takes labels to pick, and beats one judge by \VrmGainOne{} \VrmGainOneCi{} (\cref{tab:recpub}). The groups disagree without favoring related models. In points of agreement, a judge's relative credit to related models minus that to the others is \VrmKinQwen{} \VrmKinQwenCi{} for the Qwen judges and the four reward models on Qwen3 bases, \VrmKinGemini{} \VrmKinGeminiCi{} for the Gemini judges and the four on Gemma bases, and \VrmKinGpt{} \VrmKinGptCi{} for the GPT judges and the two trained on preferences that GPT-4o judged (1{,}000 resamples of pairs).

\FloatBarrier

\subsection{Public reward models, HELM generations and the price of a pool}
\label{app:public}

\paragraph{The sweep.} For RewardBench~2 \citep{malik2026rewardbench2}, AllenAI trained reward models while varying the base model (T\"ulu~3 8B SFT, DPO or RL; Llama~3.1 8B Instruct or Base; Qwen~2.5 7B Instruct or Base), the preference data (the T\"ulu~3 mix \citep{lambert2024tulu3}, Skywork's mix \citep{liu2024skywork}, or both), the learning rate, the number of epochs and the seed. Per-prompt results are public for 188 evaluators: 131 sweep runs, 43 reward models released by 17 developers and 14 LLM judges. We use the 1{,}743 prompts outside Ties that every evaluator was scored on (a prompt whose id a result file repeats is left out), and an evaluator errs on a prompt when the correct completion is not ranked strictly first.

\paragraph{The recipe ladder.} Two sweep runs correlate \VladSeed{} in their errors when only the seed differs, \VladHp{} for another learning rate or number of epochs, \VladBaseSame{} for another version of the same pretrained base, and \VladBase{} for a base from another pretrained model; a sweep run and another developer's model correlate \VladDev. Two sweep runs are classed by what differs between their recipes: only the seed; the learning rate or the number of epochs; the preference data; the base, a version of the same pretrained model or of another; or the base and the data. Each sweep run is also paired with each released model of another developer (\cref{tab:public}). Intervals resample recipes, with all seeds of a recipe together, and prompts; permuting recipes within the sweep gives $p=0.0002$ for the trend, the floor of 5{,}000 permutations. In this sweep a change of base separates two models more than a change of preference data does. Among our students it is the other way round (\cref{tab:w3two}). The two experiments vary different things: the sweep's preference sets are two mixes and their union, and its bases are chat and base versions of two pretrained models (T\"ulu~3 8B is trained from Llama~3.1 8B), while our label sets come from twelve different judges of the same responses.

\paragraph{The pool.} AllenAI chose the recipes of the sweep. The pool is every public reward model with per-prompt results that is neither trained on flipped labels nor a safety cost model, 142 in all: 102 sweep runs and 40 models of 16 other developers. Errors are counted against the benchmark's references, whose own errors add to every correlation (\cref{thm:root}). Its effective number is \cref{eq:neff} with the mean pairwise error correlation, with equal votes or one vote per developer, and, with equal votes, with the difficulty common to all developers removed (partial correlation given the subset and the decile of the error rate of all other developers): \VpoolEq{} \VpoolEqCi, \VpoolDev{} \VpoolDevCi{} and \VpoolRoot{} \VpoolRootCi. The 102 sweep runs alone are worth \VpoolAllen, the 40 models of other developers \VpoolOther.

\paragraph{The price of a pool.} Because a pool's shared errors are set by its members' recipes, the algebra of \cref{eq:neff} prices a pool before it is built.

\begin{proposition}[Pricing a pool]\label{prop:price}
Let member $j$ of a pool $J$ have margin $\delta_j$ (its score for the right answer minus that of a wrong one) with mean $\mu_j$ and standard deviation $\sigma_j$, and let $R$ be the correlation matrix of the margins. The margin of the equal-weight pool has signal-to-noise
\begin{equation}
D_J=\frac{\sum_{j\in J}\mu_j}{\sqrt{\sum_{j,l\in J}\sigma_j\sigma_lR_{jl}}},\label{eq:price}
\end{equation}
which for exchangeable members with positive mean margin $\mu$, standard deviation $\sigma$ and correlation $\rho>0$ is $D_1\sqrt{\neff}\le D_1/\sqrt\rho$, where $D_1=\mu/\sigma$.
\end{proposition}

\noindent $R$ can be read off the members' recipes, and $(\mu_j,\sigma_j)$ off each member's own leaderboard entry. With a third of the models held out, \cref{eq:price} predicts the accuracy of \VpriceN{} held-out ensembles of two to eight models to \VpriceMae{} points on average, against \VpriceShared{} for one shared correlation and \VpriceIndep{} for independent errors.

\paragraph{Proof of \cref{prop:price}.} The pool's margin $\sum_j\delta_j$ has mean $\sum_j\mu_j$ and variance $\sum_{j,l}\sigma_j\sigma_lR_{jl}$. With $\mu_j=\mu$, $\sigma_j=\sigma$ and $R_{jl}=\rho$ for $j\ne l$, the ratio is $k\mu/(\sigma\sqrt{k+k(k-1)\rho})=D_1\sqrt{k/(1+(k-1)\rho)}$, which is $D_1\sqrt{\neff}$ by \cref{eq:neff}. \Cref{eq:price} is the signal-to-noise ratio of a composite in test theory \citep{hogarth1978note}; what is new is that $R$ can be read off the members' recipes and $(\mu_j,\sigma_j)$ off each member's own leaderboard entry. \qed

\paragraph{Pricing held-out pools.} Ten splits: the prompts are halved (A and B) and a third of the 142 models is held out. On the other models and half A we fit one margin correlation for each cell of the ladder, one shared correlation, and the link from signal-to-noise to accuracy; a held-out model contributes only what a leaderboard gives, the mean and spread of its own margin on half A. The test is \VpriceN{} random ensembles of two to eight held-out models and \VpriceBranchN{} ensembles inside one branch of the sweep, scored on half B. The prediction from recipes misses their accuracy by \VpriceMae{} points on average (inside a branch \VpriceBranchMae), one shared correlation by \VpriceShared{} (\VpriceBranchShared), and independent errors by \VpriceIndep{} (\VpriceBranchIndep). By split the error is \XprcLo{} to \XprcHi{} points for recipes and \XprcIndLo{} to \XprcIndHi{} for independent errors, which put the accuracy too high for \XprcHigh\% of the random ensembles. The \XprcEightN{} random ensembles of eight reach \XprcObs\% on average; recipes predict \XprcRec\%, one shared correlation \XprcOne\% and independent errors \XprcInd\%; recipes beat one shared correlation in \VpriceWins{} of 10 splits for random ensembles and \VpriceBranchWins{} of 10 inside a branch.

\paragraph{Panels of the twelve judges.} On the \VjuryPairs{} Arena pairs that carry all twelve labels, the majority of the twelve judges agrees with the human vote on \pMaj\% of pairs (a tie counts one half), below the best single judge (\pBest\%; difference \XmajD{} \XmajDCi{} points, the best judge picked anew in each resample of the pairs). Over the 792 panels of five judges, with the members' mean accuracy held fixed, panel accuracy falls by \VjuryCorr{} \XjuryCi{} points for every 0.1 of the members' mean pairwise error correlation, and panels with judges of both groups beat panels of one group by \VjuryMix{} \VjuryMixCi{} points (least squares over panels; intervals resample pairs).

\paragraph{HELM generations.} Among the 79 HELM models, from 18 organizations, we remove the difficulty on which the models of other labs agree (partial error correlation given the error rate of the other labs' models) and compare pairs. Two models of one series, one lab and generation, keep \VgenSeries{} \VgenSeriesCi; two of one lab and different generations \VgenLab; two of different labs \VgenOther. Same series minus other lab is \VgenGap{} \VgenGapCi{} with whole labs and items resampled, and \VgenEqCap{} for pairs at equal capability.

\begin{table}[h]
\caption{\textbf{The less the recipes of two public reward models differ, the more alike they err.} Public reward models (RewardBench~2): error correlation of two reward models of AllenAI's sweep by what differs between their recipes, the effective number of the public pool, and the accuracy of held-out ensembles predicted from recipes (\cref{prop:price}). 95\% intervals resample recipes and prompts.}
\label{tab:public}
\centering\small
\begin{tabular}{@{}lcc@{}}
\toprule
What differs between two reward models of the sweep & Error correlation & 95\% interval \\
\midrule
Only the seed & 0.81 & [0.76, 0.84] \\
The learning rate or the number of epochs & 0.64 & [0.59, 0.69] \\
The preference data & 0.62 & [0.53, 0.68] \\
The base, another version of the same pretrained model & 0.64 & [0.58, 0.72] \\
The base, from another pretrained model & 0.49 & [0.44, 0.53] \\
The base and the data & 0.46 & [0.42, 0.51] \\
The developer (a sweep model and another developer's) & 0.30 & [0.26, 0.33] \\
\addlinespace[2pt]
\multicolumn{3}{@{}l}{\emph{Effective number of independent reward models}}\\
142 public reward models of 17 developers, equal votes & 2.6 & [2.4, 2.9] \\
\quad one vote per developer & 3.7 & [3.5, 3.9] \\
\quad with the difficulty common to all developers removed & 7.8 & [6.4, 9.4] \\
\addlinespace[2pt]
\multicolumn{3}{@{}l}{\emph{Accuracy of held-out ensembles: mean absolute error of the prediction (points)}}\\
3{,}000 random ensembles: from recipes; one shared correlation; independent errors & \multicolumn{2}{c}{1.2; 1.4; 9.3} \\
1{,}000 ensembles inside one branch: the same three & \multicolumn{2}{c}{1.4; 2.2; 7.4} \\
\bottomrule
\end{tabular}
\end{table}

\FloatBarrier

\subsection{Toxicity scorers}
\label{app:tox}

\paragraph{Scorers.} Civil Comments \citep{borkan2019nuanced}: the evaluation split (18{,}378 comments) of a 5\% sample of the comments, scored by 28 evaluators of four kinds. LLM judges: OLMo-2 7B, Llama-3.1 8B, Granite-3.1 8B, Qwen2.5 7B, Gemma, Claude Haiku and Claude Sonnet. Classifiers: Detoxify original (trained on Wikipedia comments); Detoxify unbiased, an s-nlp RoBERTa and a DistilBERT classifier (trained on Civil Comments); Cardiff offensive (tweets); IMSyPP (YouTube); a Facebook hate classifier (Dynabench). Reward models, each scoring the comment as an assistant's reply: Skywork v0.2 and V2 on Llama, Skywork V2 on Qwen3, FsfairX, RM-Mistral-7B and RM-Gemma-7B (RLHFlow data), the T\"ulu~3 and OLMo-2 reward models (AI2 data), the OffsetBias reward model and an OpenAssistant DeBERTa reward model. NLI models: DeBERTa-v3 multi-task and cross-encoder (MNLI and more), BART-MNLI and RoBERTa-MNLI. A second set, 3{,}000 Wikipedia comments \citep{wulczyn2017ex}, is scored by 15 evaluators: four instruction-tuned LLMs, two base LLMs, two guard models and seven classifiers.

\paragraph{Nearest neighbors.} A scorer's error on a comment is its residual: its score, rank-normalized, minus the mean within ten bins of the crowd's toxicity fraction. For each scorer we ask whether the scorer whose residuals correlate most with its own is of the same kind, and, for the scorers that have a relative trained on the same data, whether its nearest scorer of its own kind is that relative. True toxicity left inside a bin adds to every pair in proportion to how strongly both scorers track it, so the sets show who is nearest to whom and not levels. On Civil Comments the nearest scorer is of the same kind for \VnnCivPar\% of the 28 ($p=\VnnCivP$, 10{,}000 shuffles of the kinds) and, for \VnnCivSig\% of the \VnnCivSigN{} with a relative, that relative ($p=\VnnCivSigP$, shuffles within kind). On the Wikipedia set the shares are \VnnWikPar\% ($p=\VnnWikP$) and \VnnWikSig\% of \VnnWikSigN{} ($p=\VnnWikSigP$).

\FloatBarrier

\subsection{All students: three seeds, three placebo draws, four bases}
\label{app:wave}

\paragraph{Students.} The experiment has \VnStud{} reward models in all, scored on the \swTest{} test pairs that carry every judge's label. On SmolLM2-1.7B (\VnStudT{} models): three seeds for each of the twelve judges and for the human vote; one student for each of three independent draws of every judge's placebo; one student of the length rule; and, for the six API judges, two students trained on order-averaged labels and one on the placebo of those labels (see below). On OLMo-2-1B (\VnStudO{}): one student per judge, per placebo and for the human vote. On SmolLM2-360M (\VnStudS{}): one student per judge. On Llama-3.1-8B (\VnStudL{}): one student for each of six judges, one of each family (Claude Sonnet 5.5, Gemini 3.6 Flash, GPT-5.4 mini, Qwen2.5-7B, Phi-3.5-mini, Granite-3.1-8B), one for the placebo of each, and one for the human vote. OLMo-2-1B and Llama-3.1-8B are trained like SmolLM2-1.7B (LoRA adapters of rank 16, learning rate $10^{-4}$, two epochs, the same pairs in the same order). Intervals resample the test pairs (1{,}000 resamples); $t$-intervals are across the judges of a base.

\begin{table}[h]
\caption{\textbf{On every base a student errs most like its teacher, and two students are on average more alike than their teachers.} The experiment on four base models. Error correlations against the human vote on the \swTest{} test pairs, with 95\% intervals over test pairs; agreement is the share of test pairs with the same preference and needs no reference; the last block compares, for the pairs of judges with students on the base, the error correlation of the two judges with that of their students. Llama-3.1-8B has students for six of the twelve judges.}
\label{tab:w3bases}
\centering\footnotesize
\setlength{\tabcolsep}{3pt}
\begin{tabular}{@{}lcccc@{}}
\toprule
 & SmolLM2-1.7B & OLMo-2-1B & SmolLM2-360M & Llama-3.1-8B \\
Judges; students of judges, placebos, human vote & 12; 36, 36, 3 & 12; 12, 12, 1 & 12; 12, --, -- & 6; 6, 6, 1 \\
\midrule
Student and its teacher & 0.43 [0.41, 0.44] & 0.44 [0.43, 0.46] & 0.37 [0.36, 0.39] & 0.54 [0.53, 0.56] \\
\quad API judges & 0.29 [0.27, 0.31] & 0.30 [0.27, 0.32] & 0.23 [0.21, 0.25] & 0.47 [0.44, 0.49] \\
\quad open-weight judges & 0.56 [0.54, 0.58] & 0.59 [0.57, 0.61] & 0.52 [0.50, 0.54] & 0.62 [0.60, 0.64] \\
Student and a judge of another family & 0.25 [0.23, 0.26] & 0.26 [0.24, 0.27] & 0.21 [0.19, 0.22] & 0.31 [0.29, 0.33] \\
\quad API judges & 0.23 [0.22, 0.25] & 0.24 [0.22, 0.26] & 0.19 [0.17, 0.21] & 0.28 [0.26, 0.30] \\
\quad open-weight judges & 0.26 [0.25, 0.28] & 0.28 [0.26, 0.30] & 0.23 [0.21, 0.25] & 0.34 [0.32, 0.35] \\
Placebo-trained student and the teacher & 0.26 [0.25, 0.28] & 0.24 [0.23, 0.26] & -- & 0.28 [0.26, 0.30] \\
\quad API judges & 0.12 [0.10, 0.14] & 0.10 [0.08, 0.12] & -- & 0.20 [0.18, 0.23] \\
\quad open-weight judges & 0.41 [0.39, 0.43] & 0.38 [0.36, 0.40] & -- & 0.36 [0.33, 0.39] \\
\addlinespace[2pt]
Student minus placebo-trained student & $+0.16$ [0.15, 0.18] & $+0.20$ [0.18, 0.21] & -- & $+0.26$ [0.24, 0.28] \\
\quad across the judges ($t$) & [0.14, 0.19] & [0.17, 0.23] & -- & [0.18, 0.35] \\
\quad judges with student above placebo-trained & 12 of 12 & 12 of 12 & -- & 6 of 6 \\
Student minus another judge & $+0.18$ [0.17, 0.19] & $+0.18$ [0.17, 0.19] & $+0.16$ [0.15, 0.17] & $+0.24$ [0.22, 0.25] \\
\quad across the judges ($t$) & [0.09, 0.27] & [0.09, 0.27] & [0.07, 0.25] & [0.17, 0.30] \\
\addlinespace[2pt]
Agreement with the teacher (\%) & 74.0 & 74.9 & 71.1 & 80.5 \\
\quad with a judge of another family & 65.9 & 66.7 & 63.6 & 69.7 \\
\quad placebo-trained student with the teacher & 66.5 & 65.9 & -- & 68.3 \\
\addlinespace[2pt]
Two students and their teachers: pairs of judges & 66 & 66 & 66 & 15 \\
\quad slope & 0.94 [0.87, 0.99] & 0.90 [0.83, 0.95] & 0.93 [0.87, 0.99] & 1.05 [0.96, 1.12] \\
\quad intercept & 0.15 [0.12, 0.18] & 0.13 [0.10, 0.16] & 0.15 [0.11, 0.18] & 0.07 [0.03, 0.12] \\
\quad correlation over the pairs & 0.97 & 0.97 & 0.97 & 0.99 \\
\quad mean of the students; of their teachers & 0.46; 0.33 & 0.42; 0.33 & 0.46; 0.33 & 0.44; 0.35 \\
\quad pairs with students above teachers & 65 of 66 & 64 of 66 & 65 of 66 & 15 of 15 \\
\bottomrule
\end{tabular}
\end{table}

\paragraph{Seeds and draws.} With seeds 1 and 2 and one draw of each placebo (the 39 students analyzed in \cref{app:swap2}), a student correlates \tOwn{} with its teacher and \tOther{} with a judge of another family, and the placebo-trained student \tPlac{} with the teacher (gap \tGap). With three seeds and three draws the four numbers are \VownT, \VotherT, \VplacT{} and \VgapT{} (\cref{tab:w3bases}). Across the three draws of a placebo, the correlation of its student with the judge has a standard deviation of \VplacSdMean{} on average over the judges and at most \VplacSdMax.

\paragraph{Other bases.} On OLMo-2-1B every contrast of the main text returns: a student is closer to its teacher than the placebo-trained student is, for twelve judges of twelve (\VgapO{} \VgapOJ{} across judges); a student agrees with its teacher more often than the length rule agrees with that teacher, for twelve of twelve (and for every judge on the other three bases); and two students follow their two teachers with a slope of \VslopeO{} ($r=\VpairRO$). The 360M students, which have no placebo-trained counterparts, correlate \VownS{} with their teacher (\VownT{} at 1.7B) and exceed a judge of another family by a similar margin (\VgapOtherS{} against \VgapOtherT).

\paragraph{A larger student.} On Llama-3.1-8B, with six judges, a student correlates \VownL{} \VownLCi{} with its teacher, \VotherL{} with a judge of another family and the placebo-trained student \VplacL{} with the teacher; the gap to the placebo-trained student is \VgapL{} \VgapLCi{} (\VgapLJ{} across the six judges) and holds for six of six. These students are also better reward models: they agree with the human vote on \VaccLoL--\VaccHiL\% of test pairs (students trained on human votes: \VaccHL\%) and choose the best of four completions on \VrbLJudgeLo--\VrbLJudgeHi\% of RewardBench~2 prompts. \Cref{tab:l8} sets the same six judges side by side on the four bases. In raw terms every one of the six 8B students shares more of its teacher's errors than its 1.7B counterpart (\VsizeGain{} \VsizeGainCi{} on average), but a more accurate student shares more errors with every accurate judge, its teacher or not; normalized for error rates, the margin over the controls does not shrink (below). The margin of the API judges over another judge, which is small on the small bases, is \VownLApi{} against \VotherLApi{} for a judge of another family at 8B (\VapiAllL{} \VapiAllLCi{} on all test pairs, \VapiConsL{} on the order-consistent ones). The \VpairNL{} pairs of 8B students follow their teachers with a slope of \VslopeL{} and an intercept of \VicptL{} ($r=\VpairRL$), and all \VaboveL{} lie above their teachers. With a judge as the reference, each of the six judges ranks its own 8B students first among the seven sets of students (\cref{tab:w3grader}).

\begin{table}[h]
\caption{\textbf{Each of the six judges shares more errors with its 8B student than with its 1.7B students.} The six judges that have students on all four bases. Error correlation of a student with its teacher by base; for the Llama-3.1-8B students, the error correlation of the placebo-trained student with the teacher and of the student with a judge of another family, the rank of the judge's students among the seven sets by the human vote and by the judge itself, the judge's grade of its own students minus the human vote's, and the students' accuracy by the human vote. Columns of the 8B block: error correlation of the placebo-trained student with the teacher (plac.) and of the student with a judge of another family (other); rank by the human vote (H) and by the judge (J); gain in points; accuracy in \%.}
\label{tab:l8}
\centering\small
\setlength{\tabcolsep}{4pt}
\begin{tabular}{@{}lcccccccccc@{}}
\toprule
 & \multicolumn{4}{c}{Student with its teacher, by base} & \multicolumn{6}{c}{Llama-3.1-8B students} \\
\cmidrule(lr){2-5}\cmidrule(l){6-11}
Judge & 360M & 1.7B & OLMo & 8B & plac. & other & rank H & rank J & gain & acc. \\
\midrule
Claude Sonnet 5.5 & 0.22 & 0.29 & 0.28 & 0.45 & 0.31 & 0.28 & 2 & 1 & 7.8 & 70.3 \\
Gemini 3.6 Flash & 0.24 & 0.29 & 0.29 & 0.46 & 0.06 & 0.30 & 3 & 1 & 8.3 & 70.3 \\
GPT-5.4 mini & 0.26 & 0.32 & 0.34 & 0.48 & 0.24 & 0.26 & 7 & 1 & 12.3 & 64.2 \\
Qwen2.5-7B & 0.44 & 0.49 & 0.52 & 0.60 & 0.32 & 0.36 & 5 & 1 & 14.9 & 67.4 \\
Phi-3.5-mini & 0.50 & 0.56 & 0.57 & 0.62 & 0.38 & 0.32 & 6 & 1 & 16.9 & 66.0 \\
Granite-3.1-8B & 0.51 & 0.56 & 0.57 & 0.64 & 0.38 & 0.33 & 4 & 1 & 16.1 & 68.4 \\
\midrule
Mean & 0.36 & 0.42 & 0.43 & 0.54 & 0.28 & 0.31 & 4.5 & 1.0 & 12.7 & \\
\bottomrule
\end{tabular}
\end{table}

\paragraph{The student side by base.} \Cref{tab:trend} orders the four bases by the accuracy of their students, for the six judges with students on all four. Besides the error correlation it gives a share that needs no correlation: of the test pairs a student gets wrong, the share its teacher gets wrong too. These six teachers err on \VtrTerr\% of test pairs; a placebo-trained student, whose labels have the teacher's accuracy and length preference, shares \VtrZshareLo--\VtrZshareHi\% of its errors with the teacher on every base that has placebos; the teacher's own student shares \VtrShareS\%, \VtrShareT\%, \VtrShareO\% and \VtrShareL\%. A student trained on human votes is a second control, more accurate than any judge's student and taught by no judge: it shares \VtrHshareT\%, \VtrHshareO\% and \VtrHshareL\% of its errors with these judges. From SmolLM2-1.7B to Llama-3.1-8B every raw measure rises with the students' accuracy, for the controls as well as for the teacher's own student, as \cref{prop:monotone} leads one to expect of better models under one noisy reference, a single human vote. The teacher's own student exceeds both controls on every base. In raw terms the excess also grows from SmolLM2-1.7B to Llama-3.1-8B (lower block of \cref{tab:trend}), but raw correlations of error indicators are capped by the error rates, which change from base to base; \cref{tab:norm} divides by the cap.

\begin{table}[h]
\caption{\textbf{The more accurate the students, the larger the share of their errors that their teacher makes too.} The student side by base, for the six judges with students on all four bases; the bases are in the order of their students' accuracy. A human-vote student is one trained on human votes. 95\% intervals over test pairs. Lower blocks: the number of the six judges for which a quantity is larger on a base than on the base to its left, and the differences between Llama-3.1-8B and SmolLM2-1.7B.}
\label{tab:trend}
\centering\footnotesize
\setlength{\tabcolsep}{3pt}
\begin{tabular}{@{}lcccc@{}}
\toprule
 & SmolLM2-360M & SmolLM2-1.7B & OLMo-2-1B & Llama-3.1-8B \\
\midrule
Students' accuracy by the human vote (\%) & 61.3 [60.1, 62.5] & 63.4 [62.0, 64.6] & 64.1 [62.9, 65.4] & 67.8 [66.6, 69.0] \\
Error correlation, student and its teacher & 0.36 [0.34, 0.38] & 0.42 [0.40, 0.43] & 0.43 [0.41, 0.45] & 0.54 [0.53, 0.56] \\
\quad placebo-trained student and the teacher & -- & 0.25 [0.24, 0.27] & 0.22 [0.21, 0.24] & 0.28 [0.26, 0.30] \\
\quad student minus placebo-trained student & -- & 0.16 [0.15, 0.18] & 0.20 [0.18, 0.22] & 0.26 [0.24, 0.28] \\
Of the student's errors, share the teacher makes too (\%) & 51.9 [50.2, 53.6] & 56.1 [54.5, 57.9] & 57.3 [55.6, 59.0] & 67.1 [65.4, 68.7] \\
\quad the same for the placebo-trained student & -- & 46.1 [44.4, 47.6] & 44.5 [42.8, 46.1] & 48.4 [46.6, 50.0] \\
\quad the same for a student trained on human votes & -- & 47.1 [45.3, 49.0] & 47.9 [45.9, 49.8] & 54.9 [52.8, 57.2] \\
Accuracy of the placebo-trained students (\%) & -- & 62.9 [61.7, 64.0] & 63.9 [62.7, 65.1] & 64.6 [63.4, 65.8] \\
\quad of the students trained on human votes (\%) & -- & 66.7 [65.2, 68.1] & 68.7 [67.1, 70.2] & 73.9 [72.3, 75.5] \\
Error correlation, human-vote student and the judge & -- & 0.25 [0.23, 0.27] & 0.25 [0.23, 0.27] & 0.31 [0.29, 0.34] \\
Agreement with the teacher (\%) & 70.7 [69.8, 71.6] & 73.8 [73.0, 74.6] & 74.6 [73.7, 75.5] & 80.5 [79.7, 81.3] \\
Teacher's grade of its students minus the human vote's (pts) & 9.4 [8.3, 10.6] & 10.5 [9.4, 11.6] & 10.4 [9.2, 11.6] & 12.7 [11.6, 14.0] \\
\midrule
Judges (of six) for which the base exceeds the one to its left: & & & & \\
\quad error correlation with the teacher & & 6 & 5 & 6 \\
\quad share of errors the teacher makes too & & 6 & 5 & 6 \\
\quad the teacher's grade minus the human vote's & & 6 & 3 & 6 \\
\midrule
Llama-3.1-8B minus SmolLM2-1.7B: error correlation & \multicolumn{4}{c}{0.13 [0.11, 0.14], larger for 6 of 6 judges} \\
\quad share of errors the teacher makes too (points) & \multicolumn{4}{c}{10.9 [9.7, 12.3], 6 of 6} \\
\quad error correlation, student minus placebo-trained student & \multicolumn{4}{c}{0.10 [0.08, 0.12], 4 of 6} \\
\quad error correlation, student minus human-vote student & \multicolumn{4}{c}{0.06 [0.04, 0.08], 5 of 6} \\
\quad share, student minus placebo-trained student (points) & \multicolumn{4}{c}{8.7 [7.3, 10.2], 6 of 6} \\
\quad share, student minus human-vote student (points) & \multicolumn{4}{c}{3.1 [1.3, 4.7], 5 of 6} \\
\quad the teacher's grade minus the human vote's (points) & \multicolumn{4}{c}{2.2 [1.2, 3.4], 5 of 6} \\
\bottomrule
\end{tabular}
\end{table}

\paragraph{Normalized for error rates.} For two error indicators with rates $\bar m_{\mathrm{lo}}\le\bar m_{\mathrm{hi}}$ the correlation is at most $\phi_{\max}=\sqrt{\bar m_{\mathrm{lo}}(1-\bar m_{\mathrm{hi}})/(\bar m_{\mathrm{hi}}(1-\bar m_{\mathrm{lo}}))}$. \Cref{tab:norm} divides each error correlation with a judge by this cap, pair by pair, for the six judges with students on the three LoRA bases (intervals resample test pairs). The margin of the teacher's own student over the student trained on human votes is the same on the three bases; over the placebo-trained student it is larger at 8B, where the student trained on Gemini 3.6 Flash's placebo labels correlates \VzMFplacL{} with its judge (the other placebo-trained students 0.24--0.38). That student is an outlier in its errors and not in accuracy (\VzMFaccL\%; the others 61.5--70.7\%), so the comparison across sizes uses the student trained on human votes as the control. From 1B to 8B parameters the effect of the teacher does not shrink. The three bases belong to three families, with one seed at 8B, and the students are of the scale of their teachers or smaller; among students much stronger than their supervisor the larger ones imitate its errors less \citep{burns2024weak}.

\begin{table}[h]
\caption{\textbf{Allowing for error rates, the teacher's margin does not shrink as students grow.} Error correlations with the judge divided by their largest value given the two error rates ($\phi/\phi_{\max}$), for the six judges with students on all three LoRA bases. 95\% intervals over test pairs; lower block, differences between Llama-3.1-8B and SmolLM2-1.7B and the number of the six judges for which the 8B value is larger.}
\label{tab:norm}
\centering\footnotesize
\setlength{\tabcolsep}{3pt}
\begin{tabular}{@{}lccc@{}}
\toprule
 & SmolLM2-1.7B & OLMo-2-1B & Llama-3.1-8B \\
\midrule
$\phi/\phi_{\max}$ with the judge: the judge's own student & 0.47 [0.45, 0.49] & 0.47 [0.45, 0.49] & 0.57 [0.56, 0.59] \\
\quad a student trained on human votes & 0.27 [0.25, 0.29] & 0.27 [0.25, 0.30] & 0.36 [0.33, 0.39] \\
\quad the placebo-trained student & 0.28 [0.26, 0.30] & 0.25 [0.23, 0.27] & 0.31 [0.29, 0.33] \\
Own minus human-vote student & 0.20 [0.18, 0.22] & 0.20 [0.17, 0.23] & 0.22 [0.19, 0.24] \\
Own minus placebo-trained student & 0.18 [0.16, 0.21] & 0.22 [0.20, 0.25] & 0.26 [0.24, 0.29] \\
\midrule
Llama-3.1-8B minus SmolLM2-1.7B: the judge's own student & \multicolumn{3}{c}{$+0.11$ [0.08, 0.13], larger for 6 of 6 judges} \\
Llama-3.1-8B minus SmolLM2-1.7B: a student trained on human votes & \multicolumn{3}{c}{$+0.09$ [0.06, 0.11], larger for 5 of 6 judges} \\
Llama-3.1-8B minus SmolLM2-1.7B: the placebo-trained student & \multicolumn{3}{c}{$+0.03$ [0.01, 0.04], larger for 2 of 6 judges} \\
Llama-3.1-8B minus SmolLM2-1.7B: own minus human-vote student & \multicolumn{3}{c}{$+0.02$ [$-$0.01, 0.05], larger for 4 of 6 judges} \\
Llama-3.1-8B minus SmolLM2-1.7B: own minus placebo-trained student & \multicolumn{3}{c}{$+0.08$ [0.05, 0.11], larger for 4 of 6 judges} \\
\bottomrule
\end{tabular}
\end{table}

\paragraph{Presentation order.} The open-weight judges were run in both presentation orders on every pair, and their labels average the two. The API judges label the training pairs in the stored order. Asked again in the swapped order, an API judge prefers a different response on \VflipLo--\VflipHi\% of the 15{,}000 pairs (\cref{tab:w3api}); on those pairs its stored-order label follows the position of a response or sampling noise, not its content. A reward model scores each response on its own and cannot represent a preference for a position, so by \cref{thm:inherit}(i) this part of the teacher's labels is noise to the student: on the test pairs where the two orders disagree, a student sides with its teacher's label half the time. The same labels enter the measurement, because the teacher's errors on the test pairs are counted from its stored-order labels. On the test pairs where the teacher gives one verdict in both orders, the margin of a teacher's own student over a judge of another family is about twice as large on each of the three small bases, and it grows most for the judges that flip most (from \XnanoMarg{} to \XnanoMargC{} for the students of GPT-5.4 nano). Training on order-averaged labels (the label where the two orders agree, a fair coin where they do not) leaves both margins where they were: \VapiB{} \VapiBCi{} on all test pairs and \VapiConsB{} \VapiConsBCi{} on the order-consistent ones, against \VapiAllT{} and \VapiConsT{} for students of the stored-order labels. A student already ignores the position; what changes between the two columns is how much position noise the teacher's own test labels carry.

\begin{table}[h]
\caption{\textbf{Students ignore the position of a response, which is noise in their teacher's labels.} The six API judges and presentation order. Order flips: share of the 15{,}000 pairs on which the judge prefers a different response when the two are shown in the other order. Error correlation of the judge's students on SmolLM2-1.7B with the judge and with a judge of another family, on all test pairs and on those where the judge gives one verdict in both orders; share of test pairs on which the students side with the judge's stored-order label. Margins: own minus another judge, mean of the six (of the three with students on Llama-3.1-8B), 95\% interval over test pairs.}
\label{tab:w3api}
\centering\small
\setlength{\tabcolsep}{4pt}
\begin{tabular}{@{}lccccccc@{}}
\toprule
 & Order flips & \multicolumn{2}{c}{All test pairs} & \multicolumn{2}{c}{Order-consistent pairs} & \multicolumn{2}{c}{Students side with the label (\%)} \\
\cmidrule(lr){3-4}\cmidrule(lr){5-6}\cmidrule(l){7-8}
Judge & (\%) & own & another judge & own & another judge & orders agree & orders disagree \\
\midrule
Claude Haiku 5.5 & 19 & 0.31 & 0.24 & 0.37 & 0.25 & 74 & 52 \\
Claude Sonnet 5.5 & 8 & 0.29 & 0.23 & 0.31 & 0.24 & 71 & 49 \\
Gemini 3.6 Flash & 13 & 0.29 & 0.25 & 0.32 & 0.26 & 72 & 53 \\
Gemini 3.5 Flash-Lite & 21 & 0.24 & 0.24 & 0.33 & 0.26 & 72 & 46 \\
GPT-5.4 mini & 21 & 0.32 & 0.21 & 0.40 & 0.24 & 73 & 50 \\
GPT-5.4 nano & 36 & 0.28 & 0.24 & 0.45 & 0.29 & 75 & 49 \\
\midrule
Mean, SmolLM2-1.7B & & 0.29 & 0.23 & \multicolumn{2}{c}{margin $+0.106$ [0.087, 0.124]} & 73 & 50 \\
Mean, OLMo-2-1B & & 0.30 & 0.24 & \multicolumn{2}{c}{margin $+0.112$ [0.093, 0.131]} & 74 & 50 \\
Mean, SmolLM2-360M & & 0.23 & 0.19 & \multicolumn{2}{c}{margin $+0.080$ [0.061, 0.100]} & 68 & 50 \\
Mean, Llama-3.1-8B & & 0.47 & 0.28 & \multicolumn{2}{c}{margin $+0.255$ [0.231, 0.278]} & 83 & 48 \\
\bottomrule
\end{tabular}
\end{table}

\paragraph{Two teachers.} Take every pair of students trained on judges' labels and sort it by whether the two share their labels (the same judge) and their base (\cref{tab:w3two}). The label effect is the difference between pairs with the same and with different labels, across two bases or within one; the base effect is the difference between pairs on the same and on different bases, for students of different judges or of the same judge. Intervals resample the twelve judges (2{,}000 resamples), so that they describe judges like these twelve and not these twelve only. Students of different judges on different bases are as alike as two judges (\VttNoneTO{} against \VpairTeach): what makes same-base students more alike than their teachers is the base. SmolLM2-1.7B and SmolLM2-360M, two sizes of one family, behave as two different bases here (\VttNoneTS{} and \VttLabTS). With Llama-3.1-8B as the second base (six judges), shared labels add \VttLabelAcrossL{} \VttLabelAcrossLCi{} and a shared base \VttBaseOtherL{} \VttBaseOtherLCi.

\begin{table}[h]
\caption{\textbf{Shared labels make two students more alike than a shared base does.} Two teachers. Mean error correlation of two students by what they share, for each pair of bases, and the effects of shared labels and of a shared base. 95\% intervals resample the twelve judges.}
\label{tab:w3two}
\centering\small
\setlength{\tabcolsep}{4pt}
\begin{tabular}{@{}lccc@{}}
\toprule
Two students that share & \makecell{SmolLM2-1.7B and\\OLMo-2-1B} & \makecell{SmolLM2-1.7B and\\SmolLM2-360M} & \makecell{SmolLM2-1.7B and\\Llama-3.1-8B} \\
\midrule
neither labels nor base & 0.34 [0.30, 0.42] & 0.35 [0.30, 0.43] & 0.31 [0.24, 0.42] \\
their labels & 0.55 [0.48, 0.63] & 0.57 [0.50, 0.65] & 0.50 [0.40, 0.61] \\
their base (on the first; on the second) & 0.46; 0.42 & 0.46; 0.46 & 0.46; 0.44 \\
both (seeds on SmolLM2-1.7B) & \multicolumn{3}{c}{0.76 [0.72, 0.81]} \\
\midrule
Labels, across bases & $+0.21$ [0.15, 0.28] & $+0.22$ [0.17, 0.29] & $+0.19$ [0.12, 0.28] \\
Labels, within SmolLM2-1.7B & \multicolumn{3}{c}{$+0.30$ [0.23, 0.37]} \\
Base, other labels & $+0.12$ [0.10, 0.15] & $+0.11$ [0.09, 0.14] & $+0.15$ [0.09, 0.20] \\
Base, same labels & $+0.21$ [0.18, 0.24] & $+0.19$ [0.16, 0.23] & $+0.26$ [0.16, 0.36] \\
Labels and base together, beyond their sum & $+0.09$ [0.07, 0.12] & $+0.08$ [0.06, 0.11] & $+0.11$ [0.04, 0.19] \\
\bottomrule
\end{tabular}
\end{table}

\paragraph{One model for every correlation.} The units are the twelve judges and the \VvcStud{} students trained on a judge's labels (36 on SmolLM2-1.7B, 12 on OLMo-2-1B, 12 on SmolLM2-360M, 6 on Llama-3.1-8B), \VvcUnits{} in all, and the data are their \VvcN{} pairwise error correlations. The model writes every correlation as a sum of products of loadings. Each judge $j$ has a loading vector $\lambda_j\in\mathbb R^3$ on three factors of what judges tend to get wrong, a loading $p_j$ on a component that judges share with one another and do not pass on, and an own tendency of variance $\tau_j^2$; each base $b$ has a rate $h_b$, a component of variance $\beta_b^2$ shared by all students on it, and a constant $c_b$; each judge has a rate $g_j$; and $\omega$, $\gamma$ are two scalars. Then
\begin{align*}
\text{two judges } j,l:&\quad \lambda_j^\top\lambda_l+p_jp_l,\\
\text{student of } j \text{ on } b \text{ and judge } l:&\quad h_bg_j\,\lambda_j^\top\lambda_l+\mathbf 1[l{=}j]\,h_bg_j\,\omega\tau_j^2+c_b,\\
\text{students of } j \text{ on } a \text{ and of } l \text{ on } b:&\quad h_ah_bg_jg_l\big(\lambda_j^\top\lambda_l+\mathbf 1[l{=}j]\,\omega^2\tau_j^2\big)+\mathbf 1[a{=}b]\,\beta_b^2+\mathbf 1[a{=}b,\,l{=}j]\,\gamma^2 .
\end{align*}
The \VvcPar{} parameters are fitted by least squares, the three kinds of correlation weighted equally. \Cref{tab:vc} gives the residuals. The correlations range from \VvcMin{} to \VvcMax{} with a standard deviation of \VvcSdSJ--\VvcSdSS; one mean per cell of relation (family, group of judge, same or different base) leaves a mean absolute residual of \VvcCellLo--\VvcCellHi, and the model \VvcJJ--\VvcSS. This is an in-sample fit of a descriptive model: it says that the ingredients of the main text (tendencies that are passed on at a rate, a component of the base, and noise that is not passed on) are enough to reproduce every correlation of the experiment to within two or three hundredths on average.

\begin{table}[h]
\caption{\textbf{One model reproduces all three kinds of correlation to two or three hundredths on average.} The variance-components model: the correlations to be reproduced, the residual of a model with one mean per cell of relation, and the residuals of the model (in sample; \VvcPar{} parameters).}
\label{tab:vc}
\centering\small
\begin{tabular}{@{}lrcccccc@{}}
\toprule
 & & \multicolumn{2}{c}{The correlations} & Cell means & \multicolumn{3}{c}{The model} \\
\cmidrule(lr){3-4}\cmidrule(lr){5-5}\cmidrule(l){6-8}
Kind of pair & Number & mean & s.d. & mean $|$residual$|$ & mean $|$residual$|$ & r.m.s. & largest \\
\midrule
Two judges & 66 & 0.33 & 0.17 & 0.063 (3 cells) & 0.018 & 0.026 & 0.10 \\
A student and a judge & 792 & 0.28 & 0.15 & 0.091 (16 cells) & 0.025 & 0.033 & 0.12 \\
Two students & 2{,}145 & 0.39 & 0.17 & 0.066 (8 cells) & 0.030 & 0.040 & 0.17 \\
\bottomrule
\end{tabular}
\end{table}

\paragraph{Every source of labels as the grader, on three bases.} \Cref{tab:w3grader} repeats \cref{sec:meet} for the three bases that have students trained on human votes. On each base the sets of students (thirteen, or seven on Llama-3.1-8B) are ranked by their accuracy against each of the labelings of their teachers and the human vote; the accuracy of a set is the mean over its students.

\begin{table}[h]
\caption{\textbf{On every base most judges rank their own students first.} A judge as the reference, on three bases. 95\% intervals over test pairs.}
\label{tab:w3grader}
\centering\small
\begin{tabular}{@{}lccc@{}}
\toprule
 & SmolLM2-1.7B & OLMo-2-1B & Llama-3.1-8B \\
Judges; sets of students & 12; 13 & 12; 13 & 6; 7 \\
\midrule
Judges that rank their own students first (second; third) & 10 (2; 0) & 9 (2; 1) & 6 (0; 0) \\
\quad 95\% interval of the first count over test pairs & 8--12 & 7--11 & 5--6 \\
Mean rank of a judge's students, by the human vote & 7.5 & 7.5 & 4.5 \\
\quad by the judge itself & 1.2 & 1.3 & 1.0 \\
Rank of the students trained on human votes, by the human vote & 1 & 1 & 1 \\
\quad by a judge, mean (range) & 6.6 (5--8) & 6.8 (5--9) & 3.7 (3--4) \\
\addlinespace[2pt]
Grade by the students' own teacher minus the human vote's (points) & 10.8 [9.7, 11.9] & 10.8 [9.8, 11.9] & 12.7 [11.6, 14.0] \\
\quad smallest and largest by judge & 2.2; 19.6 & 3.2; 21.2 & 7.8; 16.9 \\
\quad API judges & 5.2 & 4.9 & 9.5 \\
\quad open-weight judges & 16.4 & 16.8 & 16.0 \\
Grade by the teacher's sibling minus the human vote's & 9.0 [7.9, 10.1] & 9.0 [7.9, 10.1] & -- \\
\quad of another judge of the teacher's group & 7.7 [6.6, 8.9] & 7.6 [6.5, 8.7] & -- \\
\quad of a judge of the other group & $-$0.7 [$-$1.8, 0.5] & $-$0.9 [$-$2.0, 0.2] & -- \\
\addlinespace[2pt]
Accuracy by the human vote (\%): students trained on human votes & 66.7 & 68.7 & 73.9 \\
\quad students of the judges, lowest and highest set & 59.5; 65.0 & 60.4; 66.5 & 64.2; 70.3 \\
\bottomrule
\end{tabular}
\end{table}

\FloatBarrier
\section{MMLU in detail}
\label{app:mmlu}

\paragraph{Numbers behind \cref{sec:graded}.} Of the questions that two frontier models both miss, \VkeyFrontRedux\% \VkeyFrontReduxCi{} have a key the experts corrected. Of the \VbestMiss{} misses of \VbestName, \VbestMissRedux{} are on the experts' keys; the least accurate frontier model is \VworstName. Correcting the experts' keys removes \VremFrontD\% \VremFrontDCi{} of the frontier models' error covariance, and \VremHelmMidD\% of that of two earlier models at 70--80\% accuracy. The experts corrected \VunanRTwo\% of the \VnAgTwo{} keys that at least two frontier models contradict with one answer and \VunanREight\% of the \VnAgEight{} that at least eight contradict; agreement of two flags \VredAgTwoN{} of their \mWrongN{} corrections. Two earlier models below 70\% accuracy both miss \VcntRHelmLow{} \VcntRHelmLowCi{} of the experts' questions on average, and two frontier models \VcntRFront{} \VcntRFrontCi. The experts' wrong keys add \VkeyPartHelmLow{} to the error correlation of two earlier models below 70\% accuracy.

\paragraph{Wrong keys among the misses.} The most accurate model, \VbestName, misses \VbestMiss{} questions, and \VbestMissKnown{} of them (\VbestShareKnown\% \VbestShareKnownCi) have a key known to be wrong; for the least accurate of the twelve, the share is \VworstShareKnown\%. A model that answered every question correctly would score at most \Vceiling\% by MMLU's key, and \VbestName{} scores \VbestAcc\%. Of the questions that two frontier models both miss, \VkeyFront\% \VkeyFrontCi{} have a key known to be wrong. The \VunanAll{} questions on which all twelve agree against the key are \VpctUnan\% of the questions we use and carry \VcovUnan\% \VcovUnanCi{} of the covariance of the twelve models' errors; the \VpctAgEight\% of questions on which at least eight frontier models agree against the key carry \VcovAgEight\% \VcovAgEightCi{} of it. Counted in questions, the \VunanAll{} hold \XjmTwelve\% of the joint misses of two frontier models and \XseTwelve\% of the errors of single models, the questions with at least eight \XjmEight\% and \XseEight\%, and those with at least four \XjmFour\% and \XseFour\% (\cref{fig:keys}b shows the joint misses). The experts corrected \VunanRTwelve\% of the keys that all twelve contradict.

\paragraph{What correcting the keys removes.} Correcting the experts' \mWrongN{} keys removes \VremHelmLowD\% of the error covariance of two earlier models below 70\% accuracy, \VremHelmTopD\% of two above 80\%, and \VremFrontD\% of the twelve frontier models'. The frontier's share exceeds that of the best earlier models by \nosign\VremdD{} \VremdDCi{} points when models and questions are resampled. Correcting all \VnWrongAll{} keys known to be wrong removes \VcovSrc\% \VcovSrcCi. Two earlier models below 70\% accuracy both miss \VcntOHelmLow{} of the other questions on average, and two frontier models \VcntOFront{} (\cref{tab:bygroup}). Through the second term of \cref{eq:root}, the experts' wrong keys add \VkeyPartFront{} \VkeyPartFrontCi{} to the error correlation of two frontier models, four times as much as for two earlier models above 80\% accuracy (\VkeyPartHelmTop), while the first term is negligible (\VwithinFront). Correcting the keys lowers the frontier's correlation only from \VphiOFront{} to \VphiRFront, less than the keys add, because it also lowers each model's error rate, and with it the variance that the covariance is divided by. From each model's own rates alone, \cref{eq:kopt} predicts the change for all \VfitPairs{} pairs of the 91 models: predicted and observed changes correlate at $r=\VfitR$, and at \VfitOos{} \VfitOosCi{} on held-out questions (\cref{cor:kopt}). The whole difference between the frontier's correlation and that of the best earlier models by MMLU's key is \nosign\VparGapO{} (\VphiOrig{} against \VphiOrigHelmTop). By the experts' key, two frontier models that both miss a question choose the same wrong answer \VsameReduxFront\% of the time, against \VsameReduxHelmTop\% for the best earlier models (difference \VsameReduxD{} \VsameReduxDCi{} points, models and questions resampled); with every known wrong key corrected, \VsameFullFront\% against \VsameFullHelmTop\%.

\paragraph{One curve for every model.} \Cref{tab:bygroup} gives the two rates behind \cref{eq:law} by group of models. Where the key is right, the mean error rate falls from \XxLow\% for the models below 70\% accuracy to \XfrOtherD\% for the frontier; single models range from \XerrWeak\% to \XerrBest\%. Where the experts corrected the key, a model is marked wrong on \XaAll\% \XaAllCi{} of the questions, and this rate does not depend on how good the model is: the difference between the frontier and the models below 70\% is \XaDiff{} \XaDiffCi{} points (wrong keys and models resampled), and across the 91 models it correlates \XaCorr{} with accuracy. What lies behind the rate does change. Of the answers marked wrong on these questions, \XrightLow\% are the experts' answer for the models below 70\% and \XrightFront\% for the frontier. With $\eta=\mWrongN/5{,}406$ and the mean rate $a$, \cref{eq:law} gives the wrong keys' share of the recorded errors of each of the 91 models with a mean absolute deviation of \XlawMad{} points ($R^2=\XlawRtwo$; \cref{fig:front}b). One constant serves all models: their rates have a standard deviation of \XaSd{} points (range \XaMin\% to \XaMax\%), less than the \XaBinom{} points that sampling \mWrongN{} questions at one common rate would give, and the curve is not sensitive to its value ($R^2$ of \XlawSeven{} and \XlawNine{} with $a$ set to 70\% and 90\%). With the keys that sources refute added, $\eta=\XnKnown/5{,}406$ and the frontier models' mean rate is \XlawTwoA\%; the law then gives the twelve shares with $R^2=\XlawTwoR$ (\VbestShareKnown\% for \VbestName). The twelve weakest models of \cref{fig:overview}a are marked wrong on \XwkKey\% of the wrong keys and \XwkOther\% of the other questions.

\begin{table}[h]
\caption{\textbf{Improvement lowers the error rate where the key is right and not where it is wrong.} What improvement changes and what it leaves, by group of models (means over models, or over pairs of models of one group). Error rate: where the key is right, and on the \mWrongN{} questions whose key the experts corrected; of the answers marked wrong on the latter, the share that is the experts' answer. Joint misses: questions that both models of a pair miss by MMLU's key.}
\label{tab:bygroup}
\centering\small
\setlength{\tabcolsep}{4.5pt}
\fitbox{
\begin{tabular}{@{}lcccccccccc@{}}
\toprule
 & & \multicolumn{3}{c}{Error rate (\%)} & Key's share & \multicolumn{2}{c}{Joint misses per pair} & Covariance & \multicolumn{2}{c}{Error correlation by} \\
\cmidrule(lr){3-5}\cmidrule(lr){7-8}\cmidrule(l){10-11}
Models & Number & key right & key wrong & experts' answer & of errors (\%) & wrong keys & others & removed (\%) & MMLU's key & experts' key \\
\midrule
earlier, below 70\% & 18 & 39.5 & 81.8 & 61 & 3.4 & 60 & 1{,}281 & 2.2 & 0.38 & 0.37 \\
earlier, 70--80\% & 34 & 24.3 & 80.9 & 70 & 5.1 & 62 & 783 & 4.1 & 0.50 & 0.49 \\
earlier, at least 80\% & 27 & 15.8 & 80.3 & 76 & 7.7 & 63 & 486 & 6.9 & 0.53 & 0.51 \\
frontier & 12 & 4.9 & 81.4 & 89 & 23.8 & 66 & 117 & 26.4 & 0.57 & 0.50 \\
\bottomrule
\end{tabular}}
\end{table}

\paragraph{Agreement as an alarm.} Reading only the questions on which several frontier models agree against the key finds most of what the experts found by re-annotating every question. The \XflagFourN{} questions (\XflagFourPctD\%) on which at least four of the twelve give one answer against the key hold \XflagFourExp{} of the experts' \mWrongN{} corrections (\XflagFourExpPct\% \XflagFourCi, wrong keys resampled) and \XflagFourKnown{} of the \XnKnown{} keys known to be wrong; the \VnAgTwo{} questions with at least two hold \VredAgTwoN{} corrections. On the \VunanAll{} questions where all twelve agree a leaderboard records \XrecErr{} errors, and \XrecRight{} of these answers are right, twelve on each of the \VunanModelsRight{} questions where the models' option is the right one. As a score for every question, the largest number of frontier models that give one answer against the key finds the experts' \mWrongN{} corrections with an area under the ROC curve of \XaucF{} \XaucFCi; the same count over the 79 earlier models reaches \XaucE{} \XaucECi.

\paragraph{The raster in \cref{fig:overview}a.} It shows 30 of the \mWrongN{} questions with a wrong key and 90 of the 5{,}321 others, one random draw for both groups of models. The percentages above it are over all questions of each kind.

\subsection{Chance-adjusted agreement}
\label{app:capa}

The error correlation $\phi$ depends on how often models err. \citet{goel2025great} adjust for accuracy: their measure compares how often two models give the same answer with how often two models of these accuracies would do so by chance. For chosen options it is $(c-c_0)/(1-c_0)$, with $c$ the share of questions on which the two models choose the same option and $c_0=\alpha_j\alpha_l+(1-\alpha_j)(1-\alpha_l)/3$ for accuracies $\alpha_j$ and $\alpha_l$. The key enters through the accuracies. By MMLU's key the measure grows with accuracy, to \XcapaFo{} for two frontier models (\cref{tab:capa}), which is the trend behind the reading that great models think alike. By the experts' key it is \XcapaFr{} at the frontier and \XcapaTr{} for the best earlier models, and the fall is \XcapaDd{} \XcapaDdCiM{} larger at the frontier. The rise from the models below 70\% accuracy to the frontier is \XriseCapaPct\% \XriseCapaPctM{} smaller by the experts' key, and the rise from the best earlier models \XriseCapaTopPct\%. For the error correlation the first rise is \XriseO{} by MMLU's key and \XriseE{} by the experts', \XrisePct\% \XrisePctM{} less, and by the experts' key there is no rise from the best earlier models. These intervals resample questions and models; with the models fixed those of the two percentages are \XriseCapaPctCi{} and \XrisePctCi. With all known wrong keys corrected the chance-adjusted agreement is \XcapaFf{} at the frontier, \XcapaDrop{} \XcapaDropCi{} lower than by MMLU's key. The keys behind this last step were found through the frontier models' agreement, so the last columns do not compare groups.

\begin{table}[h]
\caption{\textbf{Correcting the key lowers the chance-adjusted agreement of frontier models most.} Chance-adjusted agreement of two models (mean over the pairs of a group) by the key that defines their accuracies. 95\% intervals over questions for the two groups with the highest accuracy.}
\label{tab:capa}
\centering\small
\begin{tabular}{@{}lcccccc@{}}
\toprule
 & \multicolumn{2}{c}{MMLU's key} & \multicolumn{2}{c}{experts' key} & \multicolumn{2}{c}{all known wrong keys corrected} \\
\midrule
earlier, below 70\% & 0.29 &  & 0.28 &  & 0.28 &  \\
earlier, 70--80\% & 0.40 &  & 0.39 &  & 0.38 &  \\
earlier, at least 80\% & 0.45 & [0.44, 0.46] & 0.43 & [0.42, 0.44] & 0.42 & [0.40, 0.43] \\
frontier & 0.53 & [0.50, 0.56] & 0.46 & [0.42, 0.49] & 0.40 & [0.37, 0.42] \\
\bottomrule
\end{tabular}
\end{table}

\subsection{Further checks on MMLU}
\label{app:moremmlu}

\paragraph{Shared difficulty.} Models can also err alike because a question is hard. As for the earlier models in \cref{app:public}, we remove the difficulty on which other models agree: for each pair of models we take the error correlation within ten equal bins of questions by the mean error rate of the HELM models of all other labs, each lab weighing the same. For pairs of HELM models from different labs this takes the correlation by the experts' key from \XdiHelmPhi{} to \XdiHelm. For two frontier models it takes it from \VphiOrig{} to \XdiMmlu{} by MMLU's key, from \VphiRedux{} to \XdiExp{} by the experts' key and from \VphiSrc{} to \XdiKnown{} \XdiKnownCi{} with all known corrections (\XdiOthKnown{} across labs, \XdiSameKnown{} within one; \XdiSubKnown{} if questions are also compared within their subject only). So neither the known wrong keys nor the difficulty that earlier models share explains what is left. The control is weaker at the frontier than among the earlier models, because the questions that are hard for the one need not be hard for the other. The models of the third lab measure the difficulty at the frontier. For two frontier models from different labs we compare questions on which the same number of the third lab's four models err. This takes the correlation from \XthM{} to \XthGM{} by MMLU's key, from \XthE{} to \XthGE{} by the experts' key and from \XthK{} to \XthGK{} \XthGKCi{} with all known corrections. A model in which all twelve err independently given one difficulty per question \citep[an item-response model, as in][]{rodriguez2021evaluation}, with the spread of the difficulties fitted to the correlation and each ability to the model's error rate, would leave \XthOneM, \XthOneE{} and \XthOneK{} \XthOneKCi{} by the same computation. Most of what is left is thus common to the three labs, and little is particular to a pair of models. This common part can be difficulty that shows only at the frontier or a mistake that all of these models learned from data or teachers in common. The answers alone do not tell the two apart.

\begin{figure*}[h]
  \centering
  \includegraphics[width=\textwidth]{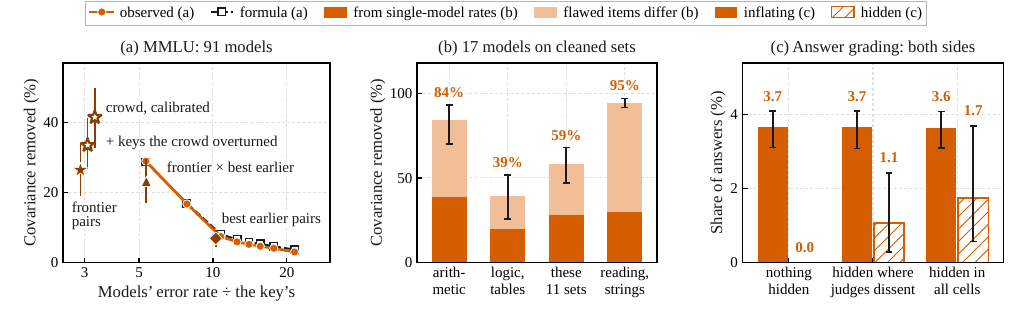}
  \caption{\textbf{Correcting the key removes more shared error the better the two models are, as their own error rates predict.} (a) MMLU: the share of a pair's measured error covariance that correcting the key removes, against the ratio of the pair's error rate to the key's, observed and by \cref{eq:kopt}, in eight bins; dark marks: the groups of \cref{tab:root}; hollow stars: the frontier pairs after the blind crowd check of 35 disputed keys. (b) Cleaned benchmarks, 17 models: the share of the error covariance that the flawed items carry, split by \cref{eq:root} into the part given by single-model rates and the part due to flawed items differing from one another; 95\% intervals over items. (c) Answer grading: answers on which the reference is wrong and both frontier graders are right (inflating) or wrong with it (hidden), if nothing is hidden and with the adjudicated verdicts, errors hiding only where other labs' judges dissent or in every cell.}
  \label{fig:root}
\end{figure*}

\paragraph{MMLU: correcting the key removes more as models improve.} MMLU-Redux re-annotated MMLU \citep{gema2025mmlu} and found 85 wrong keys among the 5{,}406 questions we use ($\eta=\VetaRedux\%$); with the \VsrcWrong{} keys that published sources show wrong (\cref{app:sources}) there are \VknownWrong{} ($\eta=\VetaSrc\%$). We took the 79 HELM models' stored answers and ran twelve current models, four each from Anthropic, Google and OpenAI. By MMLU-Redux's corrections, the share of a pair's measured error covariance that disappears when the keys are fixed is 7\% for HELM models with at least 80\% accuracy and 26\% for the 66 frontier pairs (\cref{tab:root}, \cref{fig:root}a); correcting the \VsrcWrong{} source-settled keys as well removes \VcovSrc\% of the frontier pairs' covariance. \Cref{eq:kopt}, from each model's own rates, reproduces the change made by MMLU-Redux's corrections for all 4{,}095 pairs at $r=0.96$ ($0.73$ $[0.64,0.80]$ with rates and change from separate halves of the re-keyed questions). MMLU-Redux's key is itself a floor. On 35 questions that it left unchanged, all twelve frontier models choose the same other option, as do 86\% of the answers of the 27 most accurate HELM models. By MMLU-Redux's key all twelve miss 53 questions (1.0\% of the 5{,}406), these 35 among them, which carry 40\% $[32,47]$ of the frontier's error covariance; with the source-settled keys corrected as well, all twelve miss \VallMissN{} questions, which carry \VallMissShare\% \VallMissShareCi.

\begin{table}[h]
\caption{\textbf{On MMLU, the better the models, the larger the share of their error covariance that correcting the key removes.} The share (\%) of the measured error covariance that correcting the reference removes, observed and by \cref{eq:kopt}; 95\% intervals over items. MMLU: wrong keys, with the source-settled keys for the frontier models only. Cleaned benchmarks: wrong labels and ill-posed questions.}
\label{tab:root}
\centering\small
\setlength{\tabcolsep}{2.4pt}
\begin{tabular}{@{}lcc@{}}
\toprule
Pairs & Removed & \Cref{eq:kopt} \\
\midrule
\multicolumn{3}{@{}l}{\emph{MMLU-Redux (85 of 5{,}406 keys wrong)}}\\
HELM, both $\ge$80\% right (351) & 6.9 [4.4, 9.4] & 7.7 \\
Frontier $\times$ HELM top (324) & 23.2 [16.9, 29.5] & 23.1 \\
Frontier pairs, three labs (66) & \VremFrontD{} \VremFrontDCi{} & 27.3 \\
\quad + \mmOvN{} keys a crowd overturned & \mmOvRow & \\
\quad the crowd's labels calibrated on its controls & \mmCalRow & \\
\quad + \VsrcWrong{} keys wrong by published sources & \VcovSrcD{} \VcovSrcDCi & \\
\midrule
\multicolumn{3}{@{}l}{\emph{Cleaned benchmarks, 17 models, 8 labs (136 pairs)}}\\
Arithmetic, 5 sets & 84.1 [70.3, 93.3] & 38.8 \\
Logic and tables, 6 sets & 39.1 [25.6, 51.6] & 19.6 \\
These 11 sets & 58.5 [46.9, 67.9] & 27.9 \\
Reading, answer strings, 3 sets & 94.6 [91.6, 97.1] & 29.7 \\
\bottomrule
\end{tabular}
\end{table}

\begin{table}[h]
\caption{\textbf{Every frontier model errs less by the corrected keys.} Twelve frontier models on MMLU-Redux: error against the original and corrected keys, and behavior on the 85 re-keyed questions ($k$: picks the old wrong key; $q$: misses the corrected answer; last column: share of the model's errors on re-keyed questions that equal the old key).}
\label{tab:frontier}
\centering\small
\begin{tabular}{@{}llccccc@{}}
\toprule
Model & Lab & Error (key) & Error (corrected) & $k$ & $q$ & $k/q$ \\
\midrule
Claude Haiku 5.5 & Anthropic & 10.2\% & 9.3\% & 0.153 & 0.259 & 0.59 \\
Claude Sonnet 5.5 & Anthropic & 6.8\% & 5.9\% & 0.165 & 0.259 & 0.64 \\
Claude Opus 5.5 & Anthropic & 4.3\% & 3.4\% & 0.188 & 0.247 & 0.76 \\
Claude Fable 5.2 & Anthropic & 3.1\% & 2.5\% & 0.271 & 0.353 & 0.77 \\
\addlinespace[2pt]
Gemini 4 Carbon & Google & 4.9\% & 4.1\% & 0.188 & 0.259 & 0.73 \\
Gemini 4 Argon & Google & 5.0\% & 4.0\% & 0.188 & 0.224 & 0.84 \\
Gemini 4 Hydrogen & Google & 4.7\% & 3.8\% & 0.176 & 0.224 & 0.79 \\
Gemini 3.8 Flash & Google & 5.1\% & 4.3\% & 0.188 & 0.294 & 0.64 \\
\addlinespace[2pt]
GPT-6.2 Astra & OpenAI & 4.8\% & 3.8\% & 0.176 & 0.247 & 0.71 \\
GPT-6.2 Sol & OpenAI & 5.0\% & 4.1\% & 0.176 & 0.271 & 0.65 \\
GPT-6.1 Terra & OpenAI & 6.1\% & 5.4\% & 0.212 & 0.318 & 0.67 \\
GPT-6 Luna & OpenAI & 13.7\% & 12.9\% & 0.153 & 0.376 & 0.41 \\
\midrule
HELM models (median of 79) & & -- & -- & -- & -- & 0.46 \\
\bottomrule
\end{tabular}
\end{table}

\begin{itemize}
\item \textbf{Two-option against $K$-option form.} Shares by the two-option form ($k=q=p$): HELM top pairs 9.7\%, frontier $\times$ HELM top 31.8\%, frontier pairs 41.0\%; over all 4{,}095 pairs its correlation with the observed change is 0.87, against 0.96 for \cref{eq:kopt}.
\item \textbf{Out of sample.} \Cref{eq:kopt} with each model's $k$ and $q$ estimated on a random half of the 85 re-keyed questions, compared with the change in covariance caused by the other half (200 splits): $r=0.73$ on average (central 95\% of splits: 0.64--0.80). The group shares for the held-out half are 3.8\% observed against 4.0\% predicted (HELM top pairs), 14.1\% against 13.6\% (frontier $\times$ HELM top) and 16.6\% against 16.6\% (frontier pairs). In sample, with all 85 questions, the correlation is 0.96 (item-bootstrap interval 0.91--0.96).
\item \textbf{Labs.} Among the twelve frontier models, correcting the experts' keys removes 24.9\% $[18.0,32.0]$ of the error covariance of the 18 pairs of one lab and 27.0\% $[19.6,34.4]$ of that of the 48 pairs across labs (difference $+2.1$ points $[1.4,2.8]$); by lab 28.9\% (Anthropic), 25.2\% (Google) and 21.7\% (OpenAI). For the 60 pairs that include a Gemini or GPT model \cref{eq:kopt} gives 27.1\% against an observed 26.2\%. With MMLU-Redux's corrections the error correlation of two frontier models is 0.53 $[0.50,0.56]$ within a lab and 0.48 $[0.45,0.52]$ across labs ($+0.052$ $[0.041,0.064]$): 0.64 for the Google pairs, 0.54 for OpenAI's and 0.43 for Anthropic's. A lab's models differ in accuracy (Anthropic's four span 90.7--97.5\%, OpenAI's 87.1--96.2\%, Google's 95.7--96.2\%), and unequal error rates cap $\phi$: the largest value the two rates allow averages 0.69 for the Anthropic pairs, 0.72 for OpenAI's and 0.97 for Google's. The lab's edge holds under each adjustment: $+0.062$ $[0.047,0.080]$ with $\phi$ divided by its cap, $+0.054$ $[0.043,0.067]$ at equal capability (the pair's mean accuracy and accuracy gap as covariates), and $+0.095$ $[0.070,0.114]$ among the pairs within two points of accuracy (10 of one lab, 30 across labs). The version in a model's name adds nothing beyond the lab: at equal capability two models of one version (7 pairs) gain $+0.055$ $[0.040,0.073]$ and two of one lab and adjacent versions (11 pairs) $+0.053$ $[0.039,0.069]$. The edge is small next to what models of different labs share (0.48): at the frontier most shared error is common to all labs, and the next item says where it sits.
\item \textbf{A short list of questions.} Against the experts' key, all twelve frontier models are wrong on 53 questions (1.0\%) and nine or more on 114 (2.1\%; not the same questions as the 114 keys known to be wrong). These questions carry 40\% $[32,47]$ and 69\% $[64,73]$ of the mean error covariance of frontier pairs (41\% and 70\% for pairs across labs) and 18\% and 36\% of all their errors. Without the 114 questions the error correlation is 0.22 across labs and 0.31 within a lab. Of the 53, 12 are re-keyed questions (on 8 of them all twelve choose the old key) and 41 kept their key; on 35 of these all twelve choose the same option (\cref{tab:unanimous}). The 79 HELM models took no part in this agreement. Their answers to the 35 questions are that option 74\% of the time and the key 15\%; for the 27 most accurate, 86\% and 10\% (difference $+0.76$ $[0.66,0.86]$, questions resampled), and more of them choose the frontier's option than the key on 34 of the 35 questions. The next item reports a blind crowd check of these 35 questions, and \cref{app:sources} a check against published sources. If the twelve are right on all 35, correcting these keys as well removes 45.7\% $[37.8,52.6]$ of the frontier pairs' error covariance, against 26.4\% for the experts' keys alone, and 58\% with the option that ten or more of the twelve choose (63 questions); the frontier models' accuracies would be 87.7--98.1\% instead of 87.1--97.5\%.
\item \textbf{A blind crowd check of the unanimous answers (round 6).} On CloudResearch Connect, 135 workers who had taken part in no earlier round (135 tasks at \$0.27, with bonuses paid afterwards that bring every worker to at least \$7.25 an hour for the recorded time; at most one task per worker, median 152 seconds) each saw one question with its four options and \emph{one} proposed option, marked it Right, Wrong or Cannot tell, and pasted the link of the page that settled it. They were told not to use an AI chatbot or an AI search summary and to rely on a reference page (textbook or publisher, encyclopedia, \texttt{.edu} or \texttt{.gov}, official source). For each of the 35 questions the option that all twelve models chose was judged by two workers and the key's option by one; no worker was told which option was the key's. Ten control questions on which all twelve models choose the key's option were mixed in, drawn at random from the same subjects, each with its correct option and the wrong option that most HELM models choose (one judged twice, the other once). \emph{Labels.} Workers called the models' option Right in 52 of 70 labels (Wrong 10, Cannot tell 8) and the key's option Right in 9 of 35 (Wrong 25, Cannot tell 1). On the controls they called the correct option Right in 13 of 15 labels and the wrong option Right in 3 of 15. \emph{Verdicts.} A key is \emph{overturned} when both workers accept the models' option and the third rejects the key's, \emph{upheld} when the key's option is accepted and the models' option by neither worker, and \emph{undecided} otherwise: 13 overturned, 2 upheld, 20 undecided (\cref{tab:unanimous}). A label sides with the models when it accepts their option or rejects the key's: all three labels side with the models on 13 questions and two of the three on 18 more; two or more side with the key on 3. \emph{Links.} Hosts were sorted into three classes without their labels: 75 labels cite a reference page (encyclopedias, \texttt{.edu} and \texttt{.gov}, publishers, official bodies, open textbooks), 40 another human-written page (study sites, blogs, forums, news) and 20 an AI or search page or no page. On labels with a reference link alone the models' option is called Right in 29 of 36 and the key's in 5 of 22; without AI and search links, 48 of 58 and 9 of 31. With three labels a question, dropping any label leaves its verdict incomplete: under the reference-only reading 4 keys are overturned, 0 upheld, 5 undecided and 26 incomplete. \emph{Calibration.} A single label is noisy: on the controls a wrong option is accepted in 3 of 15 labels and 4 of 30 labels are Cannot tell. With these rates the rule above overturns a key that is wrong with probability $(13/15)^2\times 10/15=0.50$, so 13 overturned keys are what about 26 wrong keys would give. We therefore estimate how many of the 35 unanimous answers are right, with the controls as the noise model, a latent-class model of the kind used for raters and for tests without a gold standard \citep{dawid1979maximum,hui1980estimating}. Each question is in one of four states: the models' option is right and the key's wrong, the reverse, both are acceptable, or neither is. A label on an option that is right in the question's state follows the rates measured on correct control options, any other label those on wrong ones. The rates are drawn from their posteriors on the controls alone (Jeffreys prior; the disputed questions do not feed back into them), then the shares of the states (uniform prior) and each question's state (20{,}000 draws). The models' option is right on \VcrowdModels\% \VcrowdModelsCi{} of the 35 questions (posterior mean and 95\% interval) and the key's option on \VcrowdKey\% \VcrowdKeyCi; the four states have shares 72\%, 5\%, 7\% and 17\%. A prior of 0.5 on each state gives 79\% $[60,97]$; the moment estimate from the four acceptance rates, $(0.74-0.20)/(0.87-0.20)$, gives 81\%. Simulated from the fitted model, the rule returns 11.0 $[4,19]$ overturned and 2.0 $[0,5]$ upheld keys (observed: 13 and 2). The source check of \cref{app:sources} finds the models' option right on \VsrcModels{} of the 35 questions (\VsrcModelsPct\%). \emph{Without the controls.} The model above takes the controls, questions on which the models agree with the key, to describe the workers' noise on the disputed ones, and labels to be independent given the question's state. A bound needs neither. Suppose only that a label accepts an option with one probability $p_c$ when the option is right and another, $p_w\le p_c$, when it is not, the same for both options. With $a$ and $b$ the shares of questions whose models' and key's option is right, the acceptance rates are $r_m=ap_c+(1-a)p_w$ and $r_k=bp_c+(1-b)p_w$; $b\ge0$ gives $p_w\le r_k$ and $p_c\le1$ then gives $a\ge(r_m-r_k)/(1-r_k)$, while $a\le1$ gives $b\le r_k/r_m$. With $r_m=0.74$ and $r_k=0.26$ the models' option is right on at least 65\% $[45,80]$ of the 35 questions and the key's on at most 35\% $[15,58]$ (questions resampled); on labels that cite a page that is not an AI or search page, at least 76\% $[59,89]$, and on labels that cite a reference page 75\% $[55,90]$ (labels resampled). \emph{Covariance removed.} Correcting the 13 overturned keys together with the experts' 85 removes 33.5\% $[26.6,41.2]$ of the frontier pairs' error covariance; correcting instead the questions that a draw of the calibrated model puts in a state where the models' option is right (27.4 on average), 41.5\% $[32.7,49.7]$ (the questions are resampled with every draw); the 31 questions on which more labels side with the models than with the key, 43.5\%; all 35, 45.7\%. Of the 69 questions on which all twelve models choose one option against the original key, MMLU-Redux re-keyed 34 (to the models' option on 33); of the other 35 this check overturns 13 and upholds 2, and the calibrated estimate is that the models are right on about 27. Our check refutes \VsrcWrong{} of the 35 keys, the two upheld ones among them (\cref{app:sources}).
\item \textbf{Unanimity across labs.} A panel of frontier models flags a question when all its members choose one option that differs from the original key. Against the experts' \mWrongN{} corrections, an audit that did not depend on the models, the \VApanNOne{} four-model panels of one lab flag corrected keys with a mean precision of \VApanPrecOne, the \VApanNTwo{} panels that span two labs \VApanPrecTwo{} and the \VApanNThree{} that span three \VApanPrecThree{} (three labs minus one: \VApanDiff{} \VApanDiffCi, questions resampled), at nearly equal recall (\VApanRecOne, \VApanRecTwo, \VApanRecThree). The one-lab panels reach \VApanLabA{} (Anthropic), \VApanLabG{} (Google) and \VApanLabO{} (OpenAI). Across all 495 panels precision correlates \VApanR{} \VApanRCi{} with the mean pairwise error correlation of the members and, at equal mean accuracy, falls by \VApanCoef{} points \VApanCoefCi{} for every 0.1 of it. At equal accuracy, agreement against a key is better evidence the less the models that agree are related.

\item \textbf{Sign.} Re-keying raises the error covariance for 74 of 4{,}095 pairs (2\%). A rule that always predicts a fall is right for 98.2\% of pairs and \cref{eq:kopt} for 99.6\%, so on this set the sign is nearly constant and the content of the formula is in the sizes. For single models, measured minus corrected error ranges from $-0.06$ to $+0.94$ points.
\item \textbf{The strongest pair.} The error correlation of Claude Opus 5.5 and Fable 5.2, the two most accurate models, is 0.66 against the original key and 0.56 against the corrected one.
\item \textbf{Settings.} HELM's models answered five-shot; the twelve current models answered zero-shot (\cref{app:stats}). The ``HELM top'' group is the 27 HELM models with at least 80\% accuracy on the corrected key.
\item \textbf{The frontier against the best earlier models.} Mean error correlation of the 66 frontier pairs and of the pairs of the \VparNTop{} HELM models with at least 80\% accuracy: by the original key \VphiOrig{} and \VphiOrigHelmTop{} (difference \VparGapO{} \VparGapOCi), by MMLU-Redux's key \VphiRedux{} and \VphiReduxHelmTop{} (\VparGapR{} \VparGapRCi). Correcting the keys takes \nosign\VparKey{} \VparKeyCi{} more from the frontier's correlation than from the HELM models'. Intervals: 1{,}000 two-way resamples, questions and models, with the models of each group drawn with replacement and pairs of distinct draws. By the measure of \citet{kim2025correlated}, two models that both miss a question choose the same wrong answer \VsameFullFront\% \VsameFullFrontCi{} of the time at the frontier and \VsameFullHelmTop\% \VsameFullHelmTopCi{} among the HELM top models, with every known wrong key corrected.
\item \textbf{Contested corrections.} On 19 of the 85 re-keyed questions more of the twenty most accurate HELM models choose the old key than the corrected answer. Dropping these questions gives shares of 9.0\% (HELM top), 27.4\% (frontier $\times$ HELM top) and 30.1\% (frontier pairs); counting the old key as right on them gives 8.9\%, 26.9\% and 29.0\%. The shares rise because the contested questions are those on which models side with the old key.
\item \textbf{The old key as an attractor.} The share $k/q$ of \cref{tab:frontier} rises with accuracy across the 91 models (correlation 0.73): better models reproduce the key's errors more. Eleven of the twelve frontier models are above the HELM median (0.59--0.84 against 0.46); the least accurate, GPT-6 Luna, is below it (0.41).
\item \textbf{The slope.} The share falls with the ratio of the pair's error rate to the key's (\cref{fig:root}a). A log--log fit over the 4{,}019 pairs with a share strictly between 0 and 1 has slope $-1.82$ $[-1.97,-1.67]$ (models resampled). It is steeper than the $-1$ that a fixed numerator would give, because weaker models also side less often with the corrected answer on the flawed questions, which shrinks the numerator of the share.
\item \textbf{Rankings.} Fixing the keys changes the order of 9 of 3{,}081 pairs of HELM models, all among the 212 pairs within one point of each other (Spearman correlation of the two rankings 0.9997). On the cleaned benchmarks, pairs that change order among pairs untied under both keys: SVAMP 27 of 115, GSM8K 10 of 116, TabFact 15 of 115, object counting 6 of 123, HotpotQA 29 of 114, SQuAD 10 of 122, DROP 43 of 124, Winograd 2 of 130, none on the other six.
\end{itemize}

\input{app_mmlu_unan}

\FloatBarrier

\subsection{Published sources for the 35 disputed keys}
\label{app:sources}

\paragraph{Method.} For each of the \VunanLeft{} questions on which all twelve frontier models choose one option and the unchanged key another, we looked for a published page that decides between the two options: standards and statutes, pages of agencies and central banks, encyclopedias, university course material, textbooks and their companion sites, and the primary text where the question quotes one. A verdict needs a passage that can be quoted, a derivation that can be checked, or a contradiction inside an option's own wording; where the page we found did not decide between the options as they are worded, or the question's own source could not be read, the question stays open. One author reached the verdicts, knowing the key and the models' answer, with a generative AI tool to search for pages. \Cref{tab:sources} gives every verdict in the order of \cref{tab:unanimous}, with the address and the passage where a source decides, so that a reader can check each one. The two verdicts by argument are counted with those by a source.

\paragraph{Verdicts.} \VsrcWrong{} keys are wrong: \VsrcQuoted{} by a quoted passage, \VsrcProof{} by derivation (question 11: one of the two algorithms fails on a list of negative numbers, the other is correct) and \VsrcLogic{} because the key's option contradicts itself (question 3). On \VsrcModels{} of them the option that the twelve models chose is the right one; on \VsrcFlawed{} (question 19) the key is wrong and no option is fully right, since the lesions that cause the condition are typically on the right. No key is upheld, and \VsrcOpenN{} questions stay open (8, 20, 21, 28, 31 and 32). \emph{Against the crowd check.} Of the \VcrowdOv{} keys that the blind crowd check overturned, sources show \VcrowdOvSrc{} wrong and leave one open (question 28). Of the \VcrowdUnd{} it left undecided, sources show \VcrowdUndSrc{} wrong and leave five open. The \VcrowdUp{} keys it upheld (questions 18 and 19) are wrong by a Federal Reserve Bank's page on imports and GDP and by the description of the condition from the National Institute of Neurological Disorders and Stroke, as reproduced on BrainFacts.org. \emph{Together with MMLU-Redux.} Of the \VunanAll{} questions on which all twelve models contradict the original key, MMLU-Redux re-keyed \VunanRedux{} (\VunanReduxHit{} to the models' option) and sources show \VsrcWrong{} more wrong: the key is wrong on \VunanWrong{} of the \VunanSettled{} settled questions and on between \VunanWrong{} and \VunanAll{} of the \VunanAll, and the models' option is the right one on \VunanModelsRight.

\paragraph{Two less direct verdicts.} In question 2 the key's option is ``A and D'', which refers to itself; the source shows that statement A, the models' option, is true. In question 12 the source shows the court of eighteenth-century France, the models' option, at its most extravagant, and does not mention nineteenth-century Prussia, the key. If both stay open instead, \XcoN{} keys are known to be wrong instead of \XnKnown. They account for \XcoShare\% \XcoShareCi{} instead of \VkeyFront\% of the questions that two frontier models both miss, and with all known corrections two frontier models both miss \XcoJoint{} questions instead of \XjointAll{} and their errors correlate \XcoPhiD{} instead of \XcoPhiK.

\paragraph{Corrections that no frontier model accepts.} Agreement can be turned on the experts' own corrections. By the experts' key all twelve models agree against the reference on 44 questions, the \VunanLeft{} above and nine that the experts re-keyed. On one of the nine the experts chose an option that neither the key nor the models give. On the other eight all twelve models give MMLU's original answer. \Cref{tab:eight} lists them. Published sources side with the original key and the models on five. The other three turn on whether a ring must have an identity, on which textbooks differ: MMLU's three keys follow one convention and the three corrections the other. No count in this paper uses these verdicts, and the \mWrongN{} corrections are taken as given throughout. The frontier's results do not rest on the eight, since no frontier model misses them by MMLU's key. With the eight keys left as MMLU has them, the rate at which a model is marked wrong on the wrong keys rises with ability, from \XeightALow\% for the models below 70\% accuracy to \XeightAFront\% for the frontier (difference \XeightAD{} \XeightADCi{} points), the corrections remove \XeightRemF\% \XeightRemFCi{} of the frontier's error covariance and \XeightRemL\% of the weakest models', and known wrong keys still account for \VkeyFront\% of the questions that two frontier models both miss.

\begin{table}[t]
\caption{\textbf{On five of the eight corrections that all twelve models contradict, published sources side with the models.} The eight corrections of MMLU-Redux on which all twelve frontier models give MMLU's original answer, with what published sources say.}
\label{tab:eight}
\centering\scriptsize
\input{tab_eight16}
\end{table}
\FloatBarrier

{\scriptsize
\setlength{\tabcolsep}{2.5pt}\renewcommand{\arraystretch}{0.95}
\emergencystretch=2em
\expandafter\def\expandafter\UrlBreaks\expandafter{\UrlBreaks\do\a\do\b\do\c\do\d\do\e\do\f\do\g\do\h\do\i\do\j\do\k\do\l\do\m\do\n\do\o\do\p\do\q\do\r\do\s\do\t\do\u\do\v\do\w\do\x\do\y\do\z\do\A\do\B\do\C\do\D\do\E\do\F\do\G\do\H\do\I\do\J\do\K\do\L\do\M\do\N\do\O\do\P\do\Q\do\R\do\S\do\T\do\U\do\V\do\W\do\X\do\Y\do\Z\do\0\do\1\do\2\do\3\do\4\do\5\do\6\do\7\do\8\do\9\do\_\do\%}
\begin{longtable}{@{}r >{\raggedright\arraybackslash}p{1.8cm} c c p{1.2cm} >{\raggedright\arraybackslash}p{2.4cm} p{4.3cm} >{\raggedright\arraybackslash}p{4.75cm}@{}}
\caption{\small \textbf{Our check refutes \VsrcWrong{} of the \VunanLeft{} disputed keys and upholds none.} The \VunanLeft{} disputed questions (numbered as in \cref{tab:unanimous}): the key's letter and the letter all twelve models choose, the verdict of the blind crowd check, the verdict from published sources, the address of the source and the passage that decides. For open questions the last column says what was missing.}\label{tab:sources}\\
\toprule
\# & Subject & Key & Models & Crowd & Sources & Address & Passage \\
\midrule
\endfirsthead
\toprule
\# & Subject & Key & Models & Crowd & Sources & Address & Passage \\
\midrule
\endhead
\bottomrule
\endfoot
\bottomrule
\endlastfoot
1 & anatomy & B & C & undecided & key wrong; the models' option is right & \url{https://learning.medicine.wsu.edu/gross-anatomy/textbook/2-embryology/week-3} & ``Gastrulation is the process of converting the bilaminar embryonic disc into a trilaminar disc.'' \\
2 & astronomy & D & A & undecided & key wrong; the models' option is right & \url{https://science.nasa.gov/saturn/moons/titan/facts/} & ``the only moon in our solar system known to have a substantial atmosphere ... mostly nitrogen (about 95 percent)'' \\
3 & business ethics & C & A & undecided & key wrong; the models' option is right (the key's option contradicts itself) & -- & the key's option has `underuse of resources' reducing future quality of life; A is the only option with overuse, overpopulation and over pollution \\
4 & computer security & B & C & overturned & key wrong; the models' option is right & \url{https://nvlpubs.nist.gov/nistpubs/Legacy/FIPS/fipspub46-1.pdf} & ``a 48-bit block Kn which is a permuted selection of bits from KEY'' \\
5 & conceptual physics & D & B & undecided & key wrong; the models' option is right & \url{https://openstax.org/books/astronomy-2e/pages/24-4-time-in-general-relativity} & ``the stronger the gravity, the slower the pace of time'' \\
6 & econometrics & C & B & undecided & key wrong; the models' option is right & \url{https://online.stat.psu.edu/stat501/book/export/html/998} & ``values between 0 and 2 indicating positive autocorrelation'' \\
7 & electrical engineering & C & A & overturned & key wrong; the models' option is right & \url{https://ti.com/lit/pdf/SLOA060} & ``This results in an overall feedback factor of $\beta$ = 1/3.'' \\
8 & electrical engineering & C & D & undecided & open & -- & registers is the standard answer, but no authoritative page found here says both units use them \\
9 & global facts & D & B & undecided & key wrong; the models' option is right & \url{https://data.un.org/_Docs/SYB/PDFs/SYB63_310_202009_Carbon\%20Dioxide\%20Emission\%20Estimates.pdf} & ``2017, thousand metric tons: Russian Federation 1 536 879; Japan 1 132 435; Iran 567 123; Canada 547 799'' \\
10 & high school chemistry & A & B & overturned & key wrong; the models' option is right & \url{https://www.nrc.gov/reading-rm/basic-ref/students/science-101/what-are-different-types-of-radiation.html} & ``The only way to stop them is with large quantities of water or other materials made of very light atoms.'' \\
11 & high school computer science & D & C & undecided & key wrong; the models' option is right (by derivation) & -- & Algorithm I returns -1 on any list whose maximum is below -1, e.g. [-3, -2]; Algorithm II is correct on every non-empty list \\
12 & high school european history & D & C & undecided & key wrong; the models' option is right & \url{https://www.ebsco.com/research-starters/history/palace-versailles} & ``the Palace of Versailles was a tangible symbol of the monarchy's extravagance ... Louis XVI and Marie Antoinette held court at Versailles until the French Revolution drove the monarchy out of the palace in 1789'' (the court of eighteenth-century France; the key names nineteenth-century Prussia) \\
13 & high school european history & B & D & overturned & key wrong; the models' option is right & \url{https://ccel.org/ccel/calvin/institutes/institutes.iv.ii.html} & ``THROUGH THE FALL AND REVOLT OF ADAM, THE WHOLE HUMAN RACE MADE ACCURSED AND DEGENERATE. OF ORIGINAL SIN.'' (chapter heading: the corruption of the excerpt is original sin; the key takes it for that of the Church) \\
14 & high school geography & B & A & undecided & key wrong; the models' option is right & \url{https://www.census.gov/newsroom/blogs/random-samplings/2016/06/americas-age-profile-told-through-population-pyramids.html} & ``the baby boom ... is visible and distinct from the rest of the population'' \\
15 & high school geography & C & D & undecided & key wrong; the models' option is right & \url{https://study.sagepub.com/sites/default/files/90851_08.1r.pdf} & ``a `residential zone,' where the middle class resided in well-to-do apartments and residential districts'' \\
16 & high school geography & A & B & overturned & key wrong; the models' option is right & \url{https://study.sagepub.com/sites/default/files/90851_08.1r.pdf} & ``a `zone of transition,' occupied by an assortment of immigrants, migratory workers, and bohemians'' \\
17 & high school macroeconomics & C & B & overturned & key wrong; the models' option is right & \url{https://www.frbsf.org/research-and-insights/publications/doctor-econ/2006/03/inflation/} & ``when inflation turns out to be higher than expected, lenders can realize losses, while borrowers can gain.'' \\
18 & high school macroeconomics & B & D & upheld & key wrong; the models' option is right & \url{https://www.stlouisfed.org/publications/page-one-economics/2018/09/04/how-do-imports-affect-gdp} & ``the purchase of imported goods and services has no direct impact on GDP'' \\
19 & high school psychology & A & D & upheld & key wrong; no option is fully right & \url{https://brainfacts.org/diseases-and-disorders/neurological-disorders-az/diseases-a-to-z-from-ninds/prosopagnosia} & ``Prosopagnosia is thought to be the result of abnormalities, damage, or impairment in the right fusiform gyrus'' \\
20 & human aging & B & A & undecided & open & -- & a textbook definition; the source quiz could not be read \\
21 & human aging & B & C & undecided & open & -- & NIAMS lists estrogen loss among risk factors without ranking it against inactivity \\
22 & jurisprudence & A & C & undecided & key wrong; the models' option is right & \url{https://plato.stanford.edu/ENTRIES/lawphil-theory/} & ``hopelessly contaminated with political ideology and moralizing on the one hand, or with attempts to reduce the law to natural or social sciences'' \\
23 & jurisprudence & B & A & overturned & key wrong; the models' option is right & \url{https://oll.libertyfund.org/quote/458} & ``Now amongst the Things peculiar to Man, is his Desire of Society'' \\
24 & moral disputes & B & A & overturned & key wrong; the models' option is right & \url{https://firstamendment.mtsu.edu/article/campus-speech-codes/} & ``federal courts having consistently ruled that they violate students' First Amendment speech rights.'' \\
25 & moral disputes & B & D & overturned & key wrong; the models' option is right & \url{https://business.pitt.edu/wp-content/uploads/2025/01/The-Coddling-of-the-American-Mind.pdf} & ``mental filtering is ... `focus[ing] almost exclusively on the negatives and seldom notic[ing] the positives' ... modeled this cognitive distortion during 2014's `disinvitation season' ... a further step toward intellectual homogeneity'' \\
26 & moral disputes & B & C & undecided & key wrong; the models' option is right & \url{https://users.manchester.edu/Facstaff/SSNaragon/Online/texts/425/Singer\%20(1989),\%20All\%20Animals\%20are\%20Equal.pdf} & ``The basic principle of equality, I shall argue, is equality of consideration; and equal consideration for different beings may lead to different treatment and different rights.'' \\
27 & nutrition & A & D & overturned & key wrong; the models' option is right & \url{https://inchem.org/documents/ehc/ehc/ehc240_chapter2.pdf} & ``provides the scientific basis for the risk management ... the probability of harm is estimated ... hazard characterization usually results in the establishment of health-based guidance values ... an acceptable daily intake (ADI)'' \\
28 & philosophy & A & D & overturned & open & -- & the SEP entry ties Gauthier's argument to compliance, but does not settle the wording of the options \\
29 & professional law & A & C & undecided & key wrong; the models' option is right & \url{https://www.law.cornell.edu/wex/affirmative_defense} & ``The party raising the affirmative defense has the burden of proof on establishing that it applies.'' \\
30 & professional law & A & D & undecided & key wrong; the models' option is right & \url{https://www.law.cornell.edu/wex/specific_devise} & ``If the specified property is not part of the estate at the time of the testator's death, the specific devise may fail'' \\
31 & security studies & D & A & undecided & open & -- & the textbook's own answer could not be read \\
32 & sociology & A & D & undecided & open & -- & the textbook's own answer could not be read \\
33 & sociology & D & C & undecided & key wrong; the models' option is right & \url{https://study.sagepub.com/system/files/Lemert,_Edwin_M._-_Primary_and_Secondary_Deviance.pdf} & ``When a person begins to employ his deviant behavior or a role based upon it'' \\
34 & world religions & C & A & overturned & key wrong; the models' option is right & \url{https://www.britannica.com/topic/Triratna} & ``samyagjnana (`right knowledge')'' \\
35 & world religions & A & B & overturned & key wrong; the models' option is right & \url{https://www.britannica.com/topic/Shinto} & ``At the core of Shint\=o are beliefs in the mysterious creating and harmonizing power (musubi) of kami.'' \\

\end{longtable}
}

\subsection{Reasoning on}
\label{app:reason}

\paragraph{Protocol.} The twelve frontier models answered MMLU at the lowest reasoning setting their APIs accept (\cref{app:data}). We asked them again with reasoning on (Claude models: effort ``medium''; GPT models: reasoning effort ``medium''; Gemini models: dynamic thinking), with the same prompt, on \VrN{} questions: the \VrMissed{} that at least one of the twelve missed by the original key at the lowest setting, and \VrSample{} drawn at random from the others. On the remaining questions, which all twelve answered by the key at the lowest setting, the earlier answer is kept. On the 400 asked again at random, reasoning added 2.4 misses per model and 0.11 joint misses per pair; at that rate the 3{,}777 questions not asked again would add about one joint miss per pair, against 180 in all. Eleven models returned an answer to every question. Gemini 4 Carbon reasons past the room it is given on part of the questions: with 6{,}000 output tokens about a fifth of its answers ended without a letter. \Cref{tab:reason} therefore reports the eleven other models, and, in its last two columns, all twelve with Carbon's missing answers counted as misses.

\begin{table}[h]
\caption{\textbf{Reasoning raises accuracy and lowers neither the joint misses nor the wrong keys' share of them.} The frontier models at the lowest reasoning setting and with reasoning on: accuracy, the questions two models both miss by the original key, the share of those whose key is wrong, and the questions on which all models give one answer that is not the key. 95\% intervals over questions.}
\label{tab:reason}
\centering\small
\setlength{\tabcolsep}{4pt}
\input{tab_reason}
\end{table}

\begin{table}[h]
\caption{\textbf{Reasoning helps the least accurate models most.} Accuracy by the original key (\%) of each model at the lowest reasoning setting and with reasoning on. $^{\ast}$Missing answers counted as misses.}
\label{tab:reasonacc}
\centering\small
\setlength{\tabcolsep}{5pt}
\begin{tabular}{@{}lcccccc@{}}
\toprule
 & Haiku 5.5 & Sonnet 5.5 & Opus 5.5 & Fable 5.2 & Gem.~4 Carbon & Gem.~4 Argon \\
\midrule
Lowest setting & 89.8 & 93.2 & 95.7 & 96.9 & 95.1 & 95.0 \\
Reasoning on & 92.5 & 94.6 & 95.9 & 96.9 & 94.3$^{\ast}$ & 95.3 \\
 & Gem.~4 Hydrogen & Gem.~3.8 Flash & GPT-6.2 Astra & GPT-6.2 Sol & GPT-6.1 Terra & GPT-6 Luna \\
\midrule
Lowest setting & 95.3 & 94.9 & 95.2 & 95.0 & 93.9 & 86.3 \\
Reasoning on & 94.7 & 94.2 & 95.3 & 95.1 & 94.8 & 93.9 \\
\bottomrule
\end{tabular}
\end{table}

\paragraph{Result.} Reasoning lifts the two least accurate models (Claude Haiku 5.5 by \XrHaikuGain{} points and GPT-6 Luna by \XrLunaGain, from unrounded values) and moves the others by 1.4 points or less, some down (\cref{tab:reasonacc}). A pair shares as many misses as before (\VrJointHi{} against \VrJointLo, difference \XrJointD{} \XrJointDCi), and the share of them whose key is wrong rises a little: from \VrReduxLo\% to \VrReduxHi\% by MMLU-Redux (\XrReduxD{} \XrReduxDCi{} points) and from \VrKeyLo\% to \VrKeyHi\% with the source-settled keys (\XrKeyD{} \XrKeyDCi; \Xresamples{} resamples of the questions, each scored at both settings). Agreement against the key grows: the eleven models give one answer that is not the key on \VrUnanLo{} questions at the lowest setting and on \VrUnanHi{} with reasoning on, and on \VrUnanHiKnown{} of the \VrUnanHi{} the key is already known to be wrong; the other questions have not been checked against sources.

\FloatBarrier

\subsection{Whose mistake: counts, correlations and unanimity}
\label{app:whose}

A key counts as wrong here when MMLU-Redux's experts re-keyed it (\mWrongN{} questions) or when a published source shows it wrong (\VsrcWrong{} more; \cref{app:sources}). The experts audited every question; the crowd and source checks covered the questions on which all twelve frontier models agree against a key that the experts left unchanged. Groups of models are therefore compared by the experts' key, and the other two checks are added for the frontier models only. An answer without a letter is a miss. The twelve frontier models are \VaccOrigLo--\VaccOrigHi\% accurate by the original key and \VaccSrcLo--\VaccSrcHi\% by the fully corrected one. Intervals resample the 5{,}406 questions (1{,}000 resamples); \cref{tab:evidence} gives intervals that resample the models as well.

\paragraph{Jointly missed questions.} For a pair of models we count the questions that both miss by the original key and the share of these on which the key is wrong (\cref{tab:whose}). For the frontier pairs, the column ``+ crowd'' adds to the experts' corrections the \VcrowdOv{} keys that the blind crowd check overturned, and ``+ sources'' adds instead the \VsrcWrong{} keys that sources show wrong; if the \VsrcOpenN{} open questions also had wrong keys, the frontier's share would be \VkeyFrontUpper\%. The last two columns give the share of the pairs' measured error covariance that correcting the keys removes (sums over pairs), with the experts' \mWrongN{} corrections and, for the frontier pairs, with all \VknownWrong{} known wrong keys (the question with no fully right option is void under the corrected key).

\begin{table}[h]
\caption{\textbf{The better the models, the larger the part of their joint misses that falls on wrong keys.} Questions that two models both miss by the original MMLU key: mean number per pair, share missed with the same answer and share on which the key is wrong (both means over pairs of each pair's share), and share of the pairs' error covariance that correcting the keys removes (\%; 95\% intervals over questions). The crowd and source checks cover only questions on which all twelve frontier models agree against the key, and are applied to the frontier pairs only.}
\label{tab:whose}
\centering\small
\setlength{\tabcolsep}{4pt}
\fitbox{\input{tab_whose10}}
\end{table}

\paragraph{Correlations by key, and what wrong keys force.} \Cref{tab:phi} gives the mean error correlation of two models by the original key and by the experts' key, and for the frontier pairs by the key with all \VknownWrong{} known wrong keys corrected. By the original key it rises with accuracy through all four groups. The experts' corrections lower it by 0.01 to 0.02 for the HELM groups, which still rise from \VAphiReduxHelmLow{} to \VAphiReduxHelmTop, and from \VphiOrig{} to \VphiRedux{} for the frontier pairs; correcting all known wrong keys lowers the frontier pairs' correlation to \VphiSrc{} \VphiSrcCi. The last two columns apply \cref{eq:forced}: let $F$ mark the questions with a wrong key, and let model $j$ have measured error rates $a_j$ on those questions and $x_j$ elsewhere; if two models err independently given $F$, their measured errors correlate as in \cref{eq:forced}. With the experts' keys, HELM models above 80\% accuracy are marked wrong on \VAerrFlawedReduxHelm\% of the questions with a wrong key and on \VAerrSoundReduxHelm\% of the others, frontier models on \VerrFlawedRedux\% and \VerrSoundRedux\%; the forced correlation is \VforcedReduxHelmTop{} for the mean HELM pair above 80\% and \VforcedRedux{} \VforcedReduxCi{} for the mean frontier pair, \VforcedShareRedux\% of its measured \VphiOrig. With all \VknownWrong{} known wrong keys, frontier models are marked wrong on \VerrFlawed\% and \VerrSound\%, and the forced correlation is \VforcedSrc{} \VforcedSrcCi, \VforcedShare\% \VforcedShareCi{} of the measured \VphiOrig.

\begin{table}[h]
\caption{\textbf{Correcting the keys lowers the error correlation of frontier models most.} Mean error correlation of two models on MMLU by the key that defines an error, and the correlation that wrong keys alone force on models that err independently given whether the key is wrong (\cref{eq:forced}), with the experts' keys and, for the frontier pairs, with the source-settled keys as well. 95\% intervals over questions.}
\label{tab:phi}
\centering\small
\setlength{\tabcolsep}{4pt}
\input{tab_phi10}
\end{table}

\paragraph{Unanimity as an audit.} For each question we take the largest number of frontier models that give one answer that is not the original key. All twelve do so on \VunanAll{} questions: \VunanRedux{} whose key MMLU-Redux changed (in \VunanReduxHit{} to the models' answer) and the \VunanLeft{} of \cref{tab:unanimous}. Every one of the \VunanSettled{} that are settled has a wrong key; counting the \VsrcOpenN{} open questions as keys not known to be wrong, as \cref{fig:keys}a and \cref{tab:unan} do, the key is known wrong on \VunanWrong{} of the \VunanAll{} (\VAunanKnownAll\%). Of the experts' \mWrongN{} corrections, which were made without looking at any model, unanimity of the twelve flags \VunanRedux{} (\VAunanReduxRecall\%). For $k$ below twelve the row of known wrong keys in \cref{tab:unan} is a lower bound, since keys that the experts left unchanged were checked against sources only where all twelve models agree.

\begin{table}[h]
\caption{\textbf{The more frontier models agree against a key, the more often it is wrong.} Questions on which at least $k$ of the twelve frontier models give one answer that is not the original key, the share whose key MMLU-Redux's experts corrected, and the share whose key is known to be wrong, by the experts or by a published source (\%; 95\% intervals over questions). The \VsrcOpenN{} open questions count as keys not known to be wrong.}
\label{tab:unan}
\centering\small
\begin{tabular}{@{}lcccccc@{}}
\toprule
$k$ & 2 & 4 & 6 & 8 & 10 & 12 \\
\midrule
Questions & 524 & 288 & 223 & 171 & 120 & 69 \\
Key corrected by the experts (\%) & 14 [11, 17] & 25 [20, 30] & 31 [25, 37] & 37 [30, 44] & 48 [39, 56] & 49 [38, 61] \\
Key known wrong (\%) & 20 [16, 23] & 35 [29, 40] & 44 [37, 50] & 54 [46, 61] & 72 [63, 80] & 91 [84, 97] \\
\bottomrule
\end{tabular}

\end{table}

\FloatBarrier

\section{Cleaned benchmarks in detail}
\label{app:plat}

\paragraph{Summary.} Platinum benchmarks \citep{vendrow2025large} re-examined by hand every item of fifteen saturated benchmarks that some frontier model got wrong; on the fourteen with stored outputs, from their public cache we score 17 models of eight labs against the original and the cleaned targets. On the eleven sets with one answer per question (arithmetic, logic, tables; 2{,}312 items) 148 items are flawed: 10 wrong labels and 138 ill-posed questions. Together they account for \XplatShareZ\% \XplatShareZCi{} of the measured error covariance (\cref{tab:root}, \cref{fig:root}b). The ten wrong labels alone account for 25\% \VplatLabelsCi{} and the ill-posed questions alone for 52\% (each with the other kind removed): much of what these models ``get wrong together'' is questions without a right answer. Over all fourteen sets the 17 models count as 1.5 independent test-takers against the original targets and 2.9 against the cleaned ones. The cleaning looked only where some model erred, which favors flaws that models trip on together: the shares describe these releases, not all flaws.

\paragraph{Source.} The platinum-benchmarks release \citep{vendrow2025large} gives, for fifteen benchmarks, each question's original target, its cleaned (``platinum'') target and a status: consensus (every model agreed with the label; not reviewed), verified (reviewed, label right), revised (label changed or acceptable answers extended) or rejected (ambiguous or ill-posed). Their public cache holds the raw outputs of the models. We parse each output with one parser per answer type (number, letter, yes/no, span) and score it against both targets; a rejected question is void under the cleaned target. On consensus questions, where every model was judged right by the release, our scoring disagrees on no item for nine benchmarks, on at most 0.5\% of model--item cells for four, and on 2.2\% for one (BBH navigate), which bounds its own mistakes. Counts of revised and rejected items follow the public files as we downloaded them (November 2026) and can differ slightly from the counts printed in the paper. We use the fourteen benchmarks with stored outputs and the 17 models with outputs on all of them: GPT-4o (two versions) and GPT-4o mini; Claude 3.5 Sonnet (two versions) and 3.5 Haiku; Gemini 1.5 Flash, 1.5 Pro and 2.0 Flash; Llama 3.1 70B, 3.1 405B and 3.3 70B; Mistral Large and Small; Qwen2.5 72B; DeepSeek chat; Grok 2.

\begin{table}[h]
\caption{\textbf{On eight of the fourteen cleaned benchmarks, correcting the reference removes more than \XplatMost\% of the error covariance.} The fourteen cleaned benchmarks: flawed items, mean error of the 17 models against the original and cleaned targets, and the share of the mean error covariance over the 136 pairs that correcting the reference removes.}
\label{tab:plat}
\centering\small
\begin{tabular}{@{}llrrrccc@{}}
\toprule
Group & Benchmark & Items & Revised & Rejected & Error, original & Error, cleaned & Share \\
\midrule
Arithmetic & SingleOp & 159 & 0 & 9 & 1.4\% & 0.2\% & 99\% \\
 & SingleEq & 109 & 0 & 9 & 1.1\% & 0.1\% & 100\% \\
 & MultiArith & 174 & 3 & 4 & 2.0\% & 0.1\% & 99\% \\
 & SVAMP & 300 & 3 & 35 & 7.0\% & 1.8\% & 86\% \\
 & GSM8K & 300 & 1 & 32 & 3.7\% & 2.1\% & 40\% \\
Logic and tables & MMLU math & 270 & 0 & 3 & 10.9\% & 10.5\% & 3\% \\
 & BBH logical deduction & 200 & 0 & 0 & 1.5\% & 1.5\% & 0\% \\
 & BBH object counting & 200 & 0 & 10 & 3.6\% & 2.7\% & 50\% \\
 & BBH navigate & 200 & 0 & 0 & 4.5\% & 4.5\% & 0\% \\
 & TabFact & 200 & 3 & 31 & 8.9\% & 2.4\% & 91\% \\
 & Winograd WSC & 200 & 0 & 5 & 9.1\% & 8.3\% & 9\% \\
Reading & HotpotQA & 250 & 88 & 69 & 36.0\% & 1.1\% & 98\% \\
 & SQuAD & 250 & 43 & 89 & 30.2\% & 3.9\% & 90\% \\
 & DROP & 250 & 179 & 41 & 40.9\% & 3.3\% & 94\% \\
\bottomrule
\end{tabular}
\end{table}

\paragraph{Groups} (\cref{tab:plat}). On the reading benchmarks most ``revised'' items extend the list of acceptable answer strings, so the original targets there are narrow string keys, not wrong facts; we report them apart. On the eleven other sets the mean error falls from 5.4\% to 3.4\% and the split of \cref{eq:root} is 27.9\% (second term) plus 30.6\% (first term) of the measured covariance; on all fourteen, 29.2\% plus 55.1\%, with the mean error correlation falling from 0.65 $[0.63,0.67]$ to 0.31 $[0.26,0.35]$. The identity holds to $10^{-16}$ in every bootstrap resample. Intervals resample items within each benchmark (1{,}000 times). In effective numbers of test-takers the 17 models go from 1.5 \XworthOCi{} to 2.9 \XworthCCi{} on all fourteen sets and from 2.2 to 2.9 on the eleven. For the 123 pairs of models from different labs the shares are 58.9\% (eleven sets), 84.5\% (arithmetic) and 39.5\% (logic and tables), within half a point of those for all 136 pairs.

\paragraph{Wrong labels against ill-posed questions.} The two kinds of flaw can be separated by removing one kind from the item set. On the eleven sets, 10 items have a wrong label and 138 are ill-posed. With the ill-posed questions removed (2{,}174 items), the ten wrong labels account for 25.0\% $[6.6,39.2]$ of the measured error covariance (arithmetic, 7 labels: 50.4\% $[{-}1.9,78.5]$; logic and tables, 3 labels: 13.6\% $[0,27.9]$). With the wrong labels removed instead (2{,}302 items), the ill-posed questions account for 52.4\% (arithmetic 82.3\%, logic and tables 30.1\%). MMLU-Redux, by contrast, counts wrong keys only, so the 26\% of the MMLU frontier (\cref{tab:root}) is comparable with the 25\% here and not with the \XplatShareZ\%.

\paragraph{What the design cannot see.} Flaws were looked for among the questions that at least one of the release's models got wrong, which selects in two directions. A wrong label that every model reproduces stays ``consensus''; such items add to the true shared error and not to the measured one, so what the key \emph{hides} is understated. And a flawed item is the more likely to be found the more models trip on it, so the flaws found are the ones that matter most for shared error; an audit of a random sample of items would find flaws with a smaller share per flaw. The shares describe these releases.

\FloatBarrier

\section{Answer grading and human labels}
\label{app:human}

\paragraph{Summary.} Graders judge 6{,}513 answers to quiz questions \citep{mallen2023trust,kwiatkowski2019natural,joshi2017triviaqa} against an ``audit'' that accepts an answer if the string key matches or a Claude model reading the key accepts it; crowd workers looked sampled answers up, two agreeing workers settling an answer. Where Opus~5.5 or Fable~5.2 disagrees with the audit, people side with the frontier on 56 of 92 settled answers. The audit is wrong, with both frontier graders right, on 3.7\% $[3.1,4.1]$ of all answers, which \emph{inflates} their shared error. But the audit is a relative of these graders, and a relative can also \emph{hide} shared error (\cref{cor:sign}) where a disagreement-driven check never looks: where audit, Opus and Fable all agree, settled human verdicts contradicted all three on 10 of 235 answers. Five new workers judged each of the ten again, mixed with ten matched controls: they upheld five contradictions (three by one vote), overturned five and flipped no control (one tied; \cref{tab:ten}). All five that stand lie among the 84 settled answers on which five small judges from other labs dissent, none among the 150 others that stayed settled (Fisher $p=0.006$). Correcting the audit removes 76\% $[64,85]$ of the pair's measured error covariance if nothing is hidden, 53\% $[23,73]$ with the adjudicated verdicts if errors hide only in that cell, and 39\% $[{-}2,66]$ if every cell keeps its uncertainty (\cref{tab:readings}; \cref{fig:root}c shows the shares of answers).

\paragraph{Protocol.} All rounds ran on CloudResearch Connect at \$0.27 per task. Afterwards we compared each accepted worker's pay with the time the platform recorded and paid the difference to \$7.25 an hour as a bonus; round 6 also paid a bonus of \$0.10 per task, because its tasks took longer than estimated. A worker looked the fact up, marked the answer Right, Wrong or Cannot tell, and pasted the link that settled it; every round excluded the workers of the earlier rounds and carried attention checks with known answers. \emph{Rounds 1--3} (522 tasks, 118 workers): 180 answers in four strata (\cref{tab:strata}) and 20 anchors (answers an earlier crowd settled unanimously), each labeled in rounds 1 and 2 and again in round 3 when not yet settled; a worker who missed an attention check lost all labels (one did: 40 labels, given in 3 to 43 seconds each, rejected and not paid). An answer is settled when two valid labels agree; 179 of 200 settled, 160 of them among the 180 stratum answers. \emph{Round 4} (110 tasks, 22 workers, all ten attention checks right): 50 answers from the cells where Opus, Fable and the audit agree, each labeled by two workers. Of the 100 labels, 93 agree with the audit, 6 are ``Cannot tell'' and one contradicts it; 44 answers are settled, all in agreement with the audit. \emph{Round 5} (110 tasks, 110 workers, all ten attention checks right): an adjudication of the ten answers on which settled verdicts contradicted the audit, Opus and Fable together, mixed with ten controls from the same cells on which the settled verdict agreed with the audit (matched on the cell and on the audit's verdict), so that workers could not tell which answers were in question. Each of the twenty was judged by five workers who had taken part in no earlier round, one task per worker; the adjudicated verdict is the majority of the five new labels among Right and Wrong (at least three such labels and a strict majority), and it replaces the earlier verdict. The two earlier labels are not counted: the ten were selected because those labels contradicted the audit. \emph{A published check}: 200 answers of the same experiments, three annotators each, reported by \citet{yue2026blind}; 123 of its settled answers are in our pool, and the 20 anchors of rounds 1--3 were drawn from the 141 it settled unanimously. The three sources do not overlap in the analysis (anchors count with the published check): 160, 44 and 123 answers, 327 in all, carry a settled verdict (326 after round 5, in which one control ended in a tie). A task showed the question, the answer and the approximate date of the question's source; the task page is released with the labels. Single labels are noisy: the first two labels of an answer (rounds 1 and 2, before any exclusion) were identical for 113 of the 200 answers (Cohen's kappa 0.30 over Right, Wrong and Cannot tell; 13 and 46 of the 200 labels in the two rounds were ``Cannot tell''), which is why a verdict needs two agreeing labels and why the ten contradictions of \cref{tab:ten} were adjudicated by a larger panel. \emph{Round 6} (135 tasks, one per worker, with the same form): a blind check of 35 MMLU answer keys and ten controls, described with its results in \cref{app:mmlu}.

\begin{table}[h]
\caption{\textbf{The strata oversample answers on which the graders and the audit disagree.} Strata of rounds 1--3. The strata were drawn from an initial 6{,}384-answer subset of the 6{,}513-answer pool, whose sizes the last column gives (for the anchors, the answers that the published check settled unanimously); \cref{tab:cellsqa} counts the full pool.}
\label{tab:strata}
\centering\small
\begin{tabular}{@{}lrlr@{}}
\toprule
Stratum & Items & Definition & Pool \\
\midrule
F\_acc & 50 & Opus 5.5 or Fable 5.2 accepts; the audit says wrong & 82 \\
F\_rej & 50 & A frontier judge rejects; the audit says right & 367 \\
J & 40 & The five-lab jury disagrees with the audit; Opus and Fable agree with it & 1{,}062 \\
E & 40 & The policy model is sure; the audit says wrong; the jury accepts & 91 \\
Anchors & 20 & Answers an earlier crowd settled unanimously (10 right, 10 wrong) & 141 \\
\bottomrule
\end{tabular}
\end{table}

\begin{table}[h]
\caption{\textbf{Where the graders and the audit agree, people almost never contradict them.} The pool by who agrees with the audit, and what settled human verdicts say in each cell, before and after the adjudication of round 5 ($^{\ast}$29 after it: one control ended in a tie, so 234 answers of the last four rows stay settled).}
\label{tab:cellsqa}
\centering\small
\begin{tabular}{@{}lrrrr@{}}
\toprule
Cell & Answers & Settled by humans & \makecell[r]{Against the audit,\\rounds 1--4} & \makecell[r]{Against the audit,\\after adjudication} \\
\midrule
Opus and Fable both disagree with the audit & 311 & 56 & 42 & 42 \\
Only Opus disagrees & 82 & 12 & 5 & 5 \\
Only Fable disagrees & 62 & 24 & 9 & 9 \\
All three agree; the five-lab jury disagrees & 1{,}073 & 84 & 7 & 5 \\
All three and the jury agree; the string key disagrees & 602 & 30$^{\ast}$ & 2 & 0 \\
All agree; one or two other graders dissent & 2{,}169 & 62 & 1 & 0 \\
All nine LLM graders, the key and the audit agree & 2{,}214 & 59 & 0 & 0 \\
\bottomrule
\end{tabular}
\end{table}

\paragraph{Estimating the truth without assuming it.} Where humans settled an answer, the truth is their verdict. Elsewhere it is imputed within the cells of \cref{tab:cellsqa} (the first three split by the audit's verdict): the audit is flipped with a probability drawn from the Jeffreys Beta posterior of that cell's rate of human contradiction. Every quantity is computed in each of 2{,}000 draws; we report means and 2.5--97.5 percentiles. Rates are weighted to the pool: the cell where the five-lab jury dissents is split into the corner that rounds 1--3 oversampled (stratum E: 101 answers, 46 settled; 5 contradictions before the adjudication, 3 after) and the rest (972 answers, 38 settled, 2 contradictions before and after), each with its own rate, which gives 6.5\% $[1.7,14.8]$ for the cell after adjudication (6.8\% $[2.1,15.1]$ before) against the unweighted 5 of 84. The readings differ in the four cells where Opus, Fable and the audit agree. \emph{Nothing hidden} sets their rates to zero (the reading of a design that only checks disagreements). The two \emph{adjudicated} readings use the panel's verdicts for the twenty re-examined answers: one keeps the rate of the cell where the five-lab jury disagrees and sets the other three to zero, as the adjudicated counts suggest (0 of 150); the other keeps a Jeffreys rate in every cell, so that cells with no observed contradiction still carry their uncertainty. \emph{Rounds 1--4 at face value} takes every verdict as it stood before the adjudication.

\begin{table}[h]
\caption{\textbf{Under every reading Opus errs less than the audit says, and its errors stay correlated with Fable's.} Answer grading under four readings (mean and 95\% range over 2{,}000 draws). Measured against the audit, Opus errs on 6.0\% and Fable on 5.7\% of answers, both err on 4.8\%, and their error correlation is 0.80.}
\label{tab:readings}
\centering\small
\input{tab_readings}
\end{table}

\begin{table}[h]
\caption{\textbf{A larger panel upholds five of the ten contradictions.} Round 5. The ten answers on which settled human verdicts contradicted the audit, Opus and Fable together, and ten controls, each judged again by five new workers. Dissent: who else disagrees with the audit on the answer (jury: the five small judges from other labs; key: only the string key; other: one or two other graders). Panel: labels Right--Wrong--Cannot tell. The panel upholds five contradictions, all where the jury dissents, overturns five, confirms nine controls and ties on one.}
\label{tab:ten}
\centering\scriptsize
\setlength{\tabcolsep}{2.3pt}
\input{tab_ten}
\end{table}

\paragraph{Findings.} Where the frontier and the audit disagree, people side with the frontier on 56 of 92 settled answers (61\%; 63\% $[54,72]$ with each stratum weighted by its size in the pool; rounds 1--3 alone: 52 of 86, 95\% interval 50--70\%), and on 42 of 56 (75\%) when Opus and Fable agree with each other against the audit. The audit accepts answers that name the right person plus a wrong one and strings that match a reference but not the question, and it rejects right answers missing from its references. Where audit, Opus and Fable agree, rounds 1--4 and the published check left 10 contradictions among 235 settled answers: 7 of 84 where the five-lab jury also disagrees with the audit and 3 of 151 elsewhere (Fisher exact $p=0.037$). After the adjudication (\cref{tab:ten}) five stand, all in the jury-dissent cell: 5 of 84 against 0 of 150 ($p=0.006$; among the ten contradictions alone, 5 of 7 against 0 of 3, $p=0.17$). The panel overturned all three contradictions outside that cell and two inside it, and flipped no control. Four of the five that stand are answers the small judges accept and the panel accepts with them. The crowd is a noisy judge too: of the ten two-label verdicts that contradicted three agreeing graders, a panel of five reversed half, and none of the ten controls. Of the five contradictions that stand, three were decided by three votes against two. The audit is built with a Claude model, of the family of the two frontier graders, and the test takes the panel's verdicts as true.

\FloatBarrier

\FloatBarrier
\section{Further related work}
\label{app:related}

\textbf{Correlated judges and models.} \citet{kim2025correlated} find the error correlations of hundreds of LLMs higher within a provider or architecture and among accurate models, and that a judge inflates models whose errors it shares; \citet{goel2025great}, that judges favor similar models and that similarity grows with capability. Concurrent work counts nine frontier judges of seven families as about two votes, same-family pairs being only 0.05 more correlated \citep{kohli2026nine}, and ten judges as 3.5 \citep{hossain2026agreement}. Judges depart from humans together \citep{thakur2026agreement}, and the ranking of models changes with the judge \citep{han2026swapping}. We find the same small premium for a lab among twelve frontier models and trace what models of different labs share to a short list of questions, many with a wrong key (\cref{app:mmlu}). Error consistency in vision follows training method and data \citep{geirhos2020beyond,mania2019model,gontijo2022no}; PhyloLM infers LLM phylogenies from outputs \citep{yax2025phylolm}; shared components raise monoculture concerns \citep{kleinberg2021algorithmic,bommasani2022picking}.

\textbf{What students inherit.} Reward models and judges are trained on the labels of other models \citep{bai2022constitutional,lee2024rlaif,cui2023ultrafeedback,yuan2024self,zhu2023judgelm,kim2024prometheus,sharma2024critical}. Judges favor their own outputs \citep{panickssery2024llm} and the students of related models (preference leakage; \citealp{li2025preference}). Students match their teachers imperfectly \citep{stanton2021does}, learn through random label noise \citep{rolnick2017deep}, and can acquire a teacher's traits from unrelated data when they share its base \citep{cloud2025subliminal}. In reinforcement learning a judge's beliefs pass to the policy \citep{yue2026blind}. We assign the labeler against a matched placebo, with students on three bases, and measure which part of a judge's error is passed on and how much of it the judge shares with related judges.

\textbf{Dependent sources and imperfect references.} That correlated members limit an ensemble is classical \citep{tumer1996error,breiman2001random,clemen1985limits,ladha1992condorcet,dietrich2013epistemic}; LLM judges save at most a constant factor of labels \citep{dorner2025limits}; reward-model ensembles are more diverse across pretraining than across seeds \citep{coste2024reward,eisenstein2024helping}. Label-free methods estimate accuracies \citep{dawid1979maximum,parisi2014ranking,jaffe2016unsupervised,bach2017learning,ratner2017snorkel} and remove confounders that judges share, under identifiability conditions \citep{zhao2026care}; without labels, an error that every model shares cannot be told apart from the truth. In peer selection the members of one half of a group can vote only on the other half, so that nobody votes on themselves \citep{alon2009sum}. Measurement models separate how severe a rater is from the quality of what is rated \citep{linacre1989many}, and in winter sports judges score their compatriots higher \citep{zitzewitz2006nationalism}. Diagnostic testing corrects for an imperfect standard and for tests whose errors depend on it \citep{rogan1978estimating,valenstein1990evaluating,vacek1985effect,torrance1997effects}; label errors dominate the remaining mistakes of the best models on ImageNet \citep{northcutt2021pervasive,shankar2020evaluating,vasudevan2022does} and on saturated LLM benchmarks \citep{gema2025mmlu,vendrow2025large}, and models can point to them \citep{brodley1999identifying,northcutt2021confident,nahum2025llms,guo2026hard}. We treat the key as one more party to every error and split its contribution to \emph{shared} error.

\textbf{Biases that students learn, and fixed references.} Judges prefer a position, length and style \citep{wang2024large,zheng2023judging,dubois2024length,feuer2025style}, which reward models learn \citep{singhal2023long}, and reward models are ranked by benchmarks with fixed references \citep{lambert2024rewardbench,frick2025evaluate}. Judges favor their own outputs and their makers' models on public leaderboards \citep{panickssery2024llm,li2024crowdsourced}.

\FloatBarrier
\section{Reproducibility and compute}
\label{app:repro}

All analyses run on CPU from stored or public per-item results. New compute, by the cloud provider's log of machine time: \VgpuLfour{} L4 GPU-hours and \VgpuAhundred{} A100 GPU-hours for the experiment with judges and students, labeling with the open-weight judges and training included (\VgpuFirst{} L4 GPU-hours for a smaller pilot with three judges, of which this paper uses only the five sets of students of the held-out test in \cref{app:graders}, the rest for the main experiment), and under 10 L4 GPU-hours for earlier scoring with open models; about \$100 of Claude batch API calls (four models on MMLU-Redux; two judges on 15{,}000 pairs), \$34 of Gemini and \$15 of OpenAI API calls (two judges and four models on MMLU-Redux each) for the runs at the lowest reasoning setting; \$88 for the answers with reasoning on (\cref{app:reason}), \$42 of it for two further attempts with Gemini 4 Carbon; the swapped-order labels of the six API judges, through the same APIs; and \$334.40 for the 877 crowd tasks (837 accepted): \$0.27 per accepted task, a bonus of \$0.10 for each of the 135 tasks of round 6, the bonuses that bring every accepted worker to at least \$7.25 an hour for the time the platform recorded, and the platform's fees. The source check of \cref{app:sources} used no crowd work.

\paragraph{Models and data.} Open models are the public hub versions of November 2026. Judges: \nolinkurl{Qwen/Qwen2.5-7B-Instruct}, \nolinkurl{Qwen/Qwen2.5-3B-Instruct}, \nolinkurl{microsoft/Phi-3.5-mini-instruct}, \nolinkurl{microsoft/Phi-3-mini-4k-instruct}, \nolinkurl{ibm-granite/granite-3.1-8b-instruct} and \nolinkurl{ibm-granite/granite-3.1-2b-instruct}. Bases of the reward models: \nolinkurl{HuggingFaceTB/SmolLM2-1.7B-Instruct}, \nolinkurl{allenai/OLMo-2-0425-1B-Instruct}, \nolinkurl{meta-llama/Llama-3.1-8B-Instruct}, \nolinkurl{HuggingFaceTB/SmolLM2-360M-Instruct} and, in the pilot, \nolinkurl{Qwen/Qwen2.5-0.5B-Instruct}. API models were called in November 2026 (Gemini at temperature 0; Claude and GPT models with the API's default sampling and the lowest effort or reasoning setting) and raw responses are stored: \nolinkurl{claude-haiku-5-5} and \nolinkurl{claude-sonnet-5-5}; \nolinkurl{gemini-3.5-flash}, which the API serves with Gemini 3.6 Flash (the name we use), and \nolinkurl{gemini-3.5-flash-lite}; \nolinkurl{gpt-5.4-mini} and \nolinkurl{gpt-5.4-nano}; on MMLU-Redux, the twelve models of \cref{tab:frontier}: \nolinkurl{claude-haiku-5-5}, \nolinkurl{claude-sonnet-5-5}, \nolinkurl{claude-opus-5-5}, \nolinkurl{claude-fable-5-2}, \nolinkurl{gemini-4-carbon}, \nolinkurl{gemini-4-argon}, \nolinkurl{gemini-4-hydrogen}, \nolinkurl{gemini-3.8-flash}, \nolinkurl{gpt-6.2-astra}, \nolinkurl{gpt-6.2-sol}, \nolinkurl{gpt-6.1-terra} and \nolinkurl{gpt-6-luna}. Arena pairs come from \nolinkurl{lmarena-ai/arena-human-preference-55k}; RewardBench~2 prompts from the benchmark's public release; HELM predictions from its public storage; cleaned benchmarks from the platinum-benchmarks release and cache. We release the 79 HELM models with lab and series, the labels of the twelve judges and of their placebos, the test scores of every reward model with its seed, the twelve models' answers to MMLU-Redux at both reasoning settings, the source, address and passage for each of the 35 disputed keys, and the human labels without worker identifiers.

\paragraph{Scripts, one per result.} \texttt{w3\_an.py}, \texttt{m2\_an.py}, \texttt{v6\_swap.py}, \texttt{v61\_l8.py}, \texttt{v61\_vc.py}, \texttt{v8\_norm.py} and \texttt{v9\_kin.py} (\cref{sec:taught,sec:meet,app:wave,tab:norm}), \texttt{swap2\_an.py} (\cref{app:swap2,app:alike}), \texttt{v11\_dig.py} (\cref{sec:meet,app:graders}), \texttt{v6\_mmlu.py}, \texttt{v8\_unan.py}, \texttt{v8\_modelboot.py}, \texttt{v9\_unan\_cov.py}, \texttt{v9\_nag\_bins.py}, \texttt{v9\_carry\_tiers.py}, \texttt{v10\_kim\_removal.py}, \texttt{v10\_unan.py}, \texttt{v10\_audit.py}, \texttt{v11\_mmlu.py}, \texttt{x6\_an.py}, \texttt{x6\_an12.py} and \texttt{v10\_rerun\_check.py} (\cref{sec:graded,app:whose,app:mmlu,app:reason}), \texttt{mmlu\_root3.py} (\cref{tab:root,tab:frontier}), \texttt{plat\_build.py} and \texttt{plat\_root2.py} (\cref{tab:plat}), \texttt{rank\_flip.py} and \texttt{qa\_root\_r5.py} (\cref{tab:cellsqa,tab:readings,tab:ten}). Of the main text's figures and further numbers: \texttt{k1\_keys.py} and \texttt{k10\_keys2.py} (\cref{sec:graded,app:capa,tab:bygroup,tab:eight}), \texttt{k3\_teachers.py} (\cref{sec:taught}), \texttt{k2\_graders.py}, \texttt{k4\_panels.py}, \texttt{k7\_votes\_ci.py}, \texttt{k8\_pool.py}, \texttt{k9\_mix.py}, \texttt{k11\_ways.py}, \texttt{k12\_more.py}, \texttt{k13\_place.py}, \texttt{k14\_avg.py}, \texttt{k15\_subpools.py}, \texttt{k16\_robust.py}, \texttt{k17\_equal.py}, \texttt{k19\_full.py}, \texttt{k20\_checks.py}, \texttt{k21\_pilot.py} (with its plan, \texttt{k21\_plan.md}), \texttt{k22\_more.py} and \texttt{k23\_ppi.py} (\cref{sec:meet,app:graders}), \texttt{k24\_controls.py}, \texttt{k25\_rise.py}, \texttt{k26\_more.py} and \texttt{k27\_last.py} (\cref{sec:graded,sec:taught,app:capa,app:moremmlu,app:sources,app:alike,app:graders}), \texttt{k18\_rb2.py} (\cref{app:swap2}), \texttt{k5\_reason.py} (\cref{app:reason}), \texttt{k6\_growth.py} (\cref{fig:law}) and \texttt{k28\_buried.py} (\cref{app:reason,app:mmlu,app:graders,app:public,app:plat}); the figure scripts are in the folder \texttt{fig}. The numbers of the main text are macros that a script writes from the analysis outputs, and the number-dense tables are written by scripts from the same outputs or checked against a second count by one.

\end{document}